\documentclass{article}
\usepackage{microtype}
\usepackage{graphicx}
\usepackage{booktabs}
\usepackage[hyperfootnotes=false]{hyperref}

\usepackage[preprint]{icml2027}
\usepackage{bookmark}
\usepackage{refcount}
\usepackage{amsmath,amssymb,mathtools,amsthm}
\hypersetup{pdfsubject={Local conservation laws for gradient flow and simultaneous gradient steps on real matrix products}}
\ifdefined\pdfinfoomitdate\pdfinfoomitdate=1\fi
\ifdefined\pdftrailerid\pdftrailerid{}\fi
\ifdefined\pdfsuppressptexinfo\pdfsuppressptexinfo=15\fi

\theoremstyle{plain}
\newtheorem{theorem}{Theorem}
\newtheorem{lemma}[theorem]{Lemma}
\newtheorem{proposition}[theorem]{Proposition}
\newtheorem{corollary}[theorem]{Corollary}
\newcommand{\R}{\mathbb R}
\newcommand{\C}{\mathbb C}
\newcommand{\LL}{\mathcal L}
\newcommand{\vv}{\mathfrak v}
\newcommand{\ii}{\mathrm i}
\newcommand{\eps}{\varepsilon}
\newcommand{\T}{^{\mathsf T}}
\newcommand{\mT}{^{-\mathsf T}}
\newcommand{\dd}{\mathrm d}
\DeclareMathOperator{\im}{im}
\newcommand{\rs}{R_{\rm step}}
\newcommand{\ds}{D_{\rm step}}
\newcommand{\sh}{\mathrm{sh}}
\newcommand{\mcI}{\mathcal I}
\newcommand{\mcV}{\mathcal V}
\newcommand{\mcP}{\mathcal P}
\DeclareMathOperator{\rk}{rank}
\DeclareMathOperator{\tr}{tr}
\DeclareMathOperator{\diag}{diag}
\DeclareMathOperator{\ad}{ad}
\DeclareMathOperator{\Sym}{Sym}
\DeclareMathOperator{\SO}{SO}
\DeclareMathOperator{\GL}{GL}
\DeclareMathOperator{\so}{\mathfrak{so}}

\renewcommand{\today}{December 29, 2026}
\icmltitlerunning{Lost in Discretization}
\begin{document}
\twocolumn[
  \icmltitle{Lost in Discretization: Which Conservation Laws\texorpdfstring{\\}{ }Survive Gradient Steps?}
  \begin{icmlauthorlist}
    \icmlauthor{Jinran Yi}{utokyo,dtucompute}
    \icmlauthor{Lei You}{sdu,dtuengtech}
  \end{icmlauthorlist}
  \icmlaffiliation{utokyo}{Department of Computer Science, Graduate School of Information Science and Technology, The University of Tokyo}
  \icmlaffiliation{dtucompute}{Department of Applied Mathematics and Computer Science, Technical University of Denmark}
  \icmlaffiliation{sdu}{The Maersk Mc-Kinney Moller Institute, University of Southern Denmark}
  \icmlaffiliation{dtuengtech}{Department of Engineering Technology and Didactics, Technical University of Denmark}
  \icmlcorrespondingauthor{Lei You}{\mbox{leyo@mmmi.sdu.dk}}
  \icmlkeywords{deep linear networks, conservation laws, gradient flow, gradient descent, momentum, weight decay, ReLU networks, transformers, Lie brackets, accessibility, matrix factorization}
  \vskip 0.3in
]
\printAffiliationsAndNotice{}

\begin{abstract}
Gradient flow on a deep linear network preserves the Gram differences between adjacent layers, called balances. We prove that the balances determine every continuous local conservation law common to all smooth losses on the product wherever the balance map has maximal differential rank. This holds at arbitrary depth when all hidden widths are at least two and the input and output are not both scalar. For the same widths, only layers wider than their two neighbors combined can contribute laws shared by all sufficiently small gradient steps. At equal widths every such law is locally constant. Momentum changes which laws survive. A heavy ball step with any learning rate multiplies certain skew-symmetric combinations of the weights and the momentum by a constant factor, while Nesterov momentum keeps nothing at equal widths of at least two. For general networks, two rank conditions at a single point yield complete lists for all these rules. At generic weights we obtain these lists for transformers of any depth with multi-head attention, residual connections and RMS normalization with or without trained gains, under mild assumptions on widths and activation, and Lean 4 verifies them. For ReLU networks of any depth, we determine the laws of flow and steps under conditions that hold with probability tending to one in random networks as their common hidden width grows. For linear networks with all widths at least two and squared loss, both classifications also follow from invariance under every adjacent exchange in one epoch of a large generic dataset, for all nearby starts along a common sequence of vanishing durations. In two passes over handwritten digits with a $3\to7\to3\to3$ network, redistributing a fixed time per image moves the endpoint in 18 independent directions under flow and 45 under steps. With $m$ equal steps per presentation, the 27 extra singular values decay as $1/m$.
\end{abstract}
\section{Introduction}\label{intro}

Train a linear network on two passes through the same images. Give each image a fixed amount of training time, but allow that time to be divided differently between the two passes. In how many independent directions can the final weights move?

\begin{figure}[t]
\centering
\includegraphics[width=.99\columnwidth]{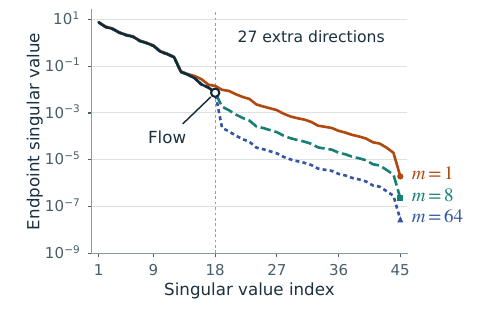}
\caption{\textbf{The extra directions shrink as the steps get shorter.}
Each of 136 digit images appears twice. We move time from its second presentation to its first, holding the total fixed. Curves show median positive singular values of the endpoint derivative over five samples (one start each) of a $3\to7\to3\to3$ network. Each presentation uses $m$ equal Euler steps, each updating all layers simultaneously. The flow spectrum ends at 18. The step spectra extend to 45, with the last 27 values decaying as $1/m$ in the limit (Sections~\ref{sec:refine} and~\ref{sec:example}).}
\label{fig:geometry}
\end{figure}

In the example in Figure~\ref{fig:geometry}, the answer is 18 under gradient flow and 45 under simultaneous gradient descent with one step per presentation. The data, the order of presentation and the initial weights are identical. If we also fix the final predictor of each training rule, meaning the product of its weight matrices, the counts are 9 and 36. What accounts for the difference, and how much of it can affect future predictions?

Analyses of implicit acceleration and convergence in deep linear networks often assume that adjacent layers stay balanced along gradient flow \citep{ach,bah}, whereas practical training uses finite steps. For consecutive matrices, the Gram difference between incoming and outgoing weights is constant along gradient flow \citep{ach,dhl}, and we call these differences the \emph{balances}. A simultaneous step changes this difference by a term quadratic in the step size \citep{das}. These two facts leave two questions open. A deeper network could conserve quantities involving many layers at once. Some combination of the balances could also survive every finite step.

After Proposition~4.1, \citet{mgp} ask whether deeper networks admit any additional conservation laws. For linear networks they prove completeness for two factors $W_1,W_2$ where the matrix $[W_1,W_2\T]$ has full rank, and they report numerical evidence for selected deeper chains. We resolve the linear case at arbitrary depth when all hidden widths are at least two and the input and output are not both scalar. Near every point where the balance map has maximal differential rank, the balances determine every continuous local conservation law common to all smooth losses on the product.

The list for simultaneous gradient steps is shorter. A hidden layer can retain the subspace spanned by the columns of its incoming matrix and the rows of its outgoing matrix. Only a layer wider than its two neighbors combined can contribute a variable subspace. At equal widths every continuous local law shared by all sufficiently small steps is locally constant. In the $3\to7\to3\to3$ example both rules attain their rank bounds on the same schedule. The gap of 27 is exactly the loss of independent local constraints, from 33 to six.

Weight decay does not alter the list for finite steps. If the layers have pairwise distinct decay coefficients, however, gradient flow can already lose the balances and keep only the subspaces. At equal widths no nonconstant local law then remains.

The linear result also describes ReLU networks of any depth, with or without trained biases, when the input dimension is at least two. Each input selects a linear chain of active units, and a law of the network must be a law of all these chains. Gradient flow keeps the balance of every unit that some input activates, the balances between units that are active on almost every input, and every weight or bias that no input uses. These lists are complete near typical weights, a question that \citet[Section~4]{mgp} left open. Finite steps then keep only the unused weights and biases. The conditions behind these statements hold with probability tending to one in random networks with equal hidden widths as the width grows.

The loss of laws is not a property of discretization as such. Heavy ball momentum keeps skew-symmetric counterparts of the balances, which combine the weights with the momentum buffer. Every step multiplies them by the same factor, however large the learning rate is. Nesterov momentum has the same continuous limit and keeps nothing at equal widths of at least two. The difference comes from two kinds of symmetry. Symmetric generators, such as rescalings of a hidden layer, give laws of gradient flow. Skew generators, such as rotations, give laws of heavy ball. For a network that is analytic in its weights, two rank conditions at a single point imply that no other laws exist at generic weights. We prove these conditions for transformers of any depth with multi-head attention, residual connections and RMS normalization, under mild assumptions on the widths and the activation function. At generic weights gradient flow then keeps only the balances of the single heads. Heavy ball keeps a skew matrix for every query--key and value--output pair and one further matrix that couples all layers through the residual stream. Gradient steps and Nesterov momentum keep nothing. Trained gains in the normalization layers change both lists. The flow keeps one further quantity for every gain. Heavy ball loses the matrix of the residual stream, because the rotation of the states is then a symmetry that is not linear. Earlier complete lists for attention concern gradient flow and a single block \citep{res,modern}. Lean~4 verifies both theorems on transformers.

Data order is a familiar source of variation in practice. The classification leads to a test using just one fixed dataset. Suppose we ask only that a statistic take the same value at the end of an epoch after any exchange of adjacent examples. This test makes no comparison with the initial value. For squared loss and sufficiently many generic examples, agreement for all nearby starts along a sequence of durations tending to zero already forces conservation. The proof separates the leading effect of an exchange on the weights from its smaller effect on the balances.

Returning to Figure~\ref{fig:geometry}, we show that when each presentation is split into $m$ equal steps, all 27 additional singular values decay as $1/m$ in the limit, and we ask which directions can be detected by future training examples. At a fixed predictor, hidden rotations make 18 of the 36 step directions invisible to all future predictions. A one-parameter change of two adjacent factors hides one more direction from every future flow and every single step. Testing all possible single updates therefore distinguishes 17 directions. Allowing sequences of two distinguishes 18. Sections~\ref{sec:main}--\ref{sec:mechanism} give the classifications for linear networks and the proof strategy. Section~\ref{sec:beyond} treats weight decay and ReLU networks. Section~\ref{sec:symmetry} treats momentum and transformers. Section~\ref{sec:order} derives the linear classifications from sample order. Sections~\ref{sec:refine}--\ref{sec:example} return to the two passes in Figure~\ref{fig:geometry}.

\section{Two complete lists of local laws}\label{sec:main}

Take $L\ge1$ factors $W_i\in\R^{n_i\times n_{i-1}}$ and call $(n_0,\ldots,n_L)$ the \emph{profile}. For a \emph{control} $H\in\R^{n_L\times n_0}$ use Frobenius inner products and write
\[
 F(W)=W_L\cdots W_1,\qquad Y_H(W)=DF(W)^*H .
\]
A \emph{law} is a continuous real function on an open set $\Omega$ of weights satisfying one of the following requirements.

\emph{Flow.} The law is constant along every trajectory segment in $\Omega$ of $\dot W=-\nabla_W\ell(F(W))$, for every smooth real loss $\ell$ and every initial condition.

\emph{Steps.} A law $g$ satisfies $g(T_H(W))=g(W)$ for
\begin{equation}\label{eq:step}
 T_H(W)=W+Y_H(W),\qquad \rk H\le1 ,
\end{equation}
locally for all sufficiently small $H$. That is, every $W_*\in\Omega$ has an $\varepsilon>0$ such that $T_H(W)\in\Omega$ and the identity holds whenever $\|W-W_*\|_F<\varepsilon$ and $\|H\|_F<\varepsilon$.

For hidden layers $1\le i<L$ write
\begin{equation}\label{eq:model}
\begin{aligned}
 C_i&=W_iW_i\T-W_{i+1}\T W_{i+1},\\
 M_i&=[W_i, W_{i+1}\T],\qquad S_i=\im M_i.
\end{aligned}
\end{equation}
Set $C=(C_i)_i$, $k_i=n_{i-1}+n_{i+1}$, $h_i=(n_i-k_i)_+$, $x_+=\max(x,0)$ and $b(n)=n(n+1)/2$. A property holds \emph{generically} if it holds on a nonempty real Zariski open set, hence on a dense open set of full measure.

\begin{theorem}[What survives discretization]\label{thm:main}
Assume that every hidden width is at least two and that the input and output widths are not both one. The generic numbers of independent laws for flow and steps are, with sums over the hidden layers,
\begin{equation}\label{eq:R}
 \boxed{R=\textstyle\sum_i[b(n_i)-b(h_i)],\qquad
         \rs=\textstyle\sum_i k_i h_i.}
\end{equation}
\emph{Flow.} The maximum rank of $DC$ is $R$. Near every point attaining it, the flow laws are precisely the continuous functions of any $R$ balance entries with independent differentials there. For $L=1$ they are locally constant.

\emph{Steps.} At every point $W_*$ put
\[
 \mcI_* = \{i:h_i>0,\ \rk M_i(W_*)=k_i\}.
\]
The step laws near $W_*$ are precisely the continuous functions of $(S_i)_{i\in\mcI_*}$. For an empty list they are locally constant. Every step law on the entire weight space is constant.
\end{theorem}

In both classifications the neighborhood may be shrunk, and a $C^1$ law has a $C^1$ representing function. The counts in~\eqref{eq:R} are maxima for $C^1$ laws with linearly independent differentials.

\paragraph{Counting the lost constraints.}
Write $r_i=\min(n_i,k_i)$ and $\mcI=\{i:h_i>0\}$. Generically $\mcI_*=\mcI$. The space of $k_i$-planes in $\R^{n_i}$, identified with their orthogonal projectors, has $k_i h_i$ local coordinates when $i\in\mcI$, as seen by writing nearby planes as graphs over a reference $k_i$-plane. At full column rank of $M_i$,
\begin{equation}\label{eq:imC}
 C_i=M_i\diag(I,-I)M_i\T
 \quad\Longrightarrow\quad \im C_i=S_i .
\end{equation}
Since $S_i=\im C_i$ is determined by $C_i$ whenever $M_i$ has full column rank, every step law is also a flow law. The maximum number of step laws with independent differentials at $W_*$ is $\sum_{i\in\mcI_*} k_i h_i$. A stack $M_i$ of deficient rank, $\rk M_i<k_i$, supplies no plane coordinate to the local classification. At generic weights the two counts differ by
\begin{equation}\label{eq:loss}
 R-\rs=\sum_{i=1}^{L-1}b(r_i).
\end{equation}
For example, in a $2\to5\to2$ network, $14$ independent balance entries reduce to four coordinates for a four-plane in $\R^5$.

\paragraph{Equal widths.}
At common width $n$, every hidden layer has $h_i=0$ and all $(L-1)b(n)$ independent balance laws disappear under finite steps, regardless of how small the steps are.

\subsection{Testing with individual examples}\label{sec:tests}

A law is required to hold for every smooth loss. For one fixed loss the flow follows a single field, which has $N-1$ independent local laws near any weights where it does not vanish, with $N$ the number of weights. A complete list is informative only for a family of losses, and it then describes what the architecture and the training rule conserve for any data. A single dataset is enough once its examples can be presented in different orders (Section~\ref{sec:order}).

Write $J_W=DF(W)$. Flow under a smooth loss uses $Y_H$ with $H=-\nabla\ell(F(W))$. Linear losses supply every constant $H$. In a simultaneous gradient step, $H$ also absorbs the learning rate. In particular a single example $(x,y)$ with loss $\frac12\|F(W)x-y\|^2$ at any fixed $\eta>0$ gives
\[
 H=\eta(y-F(W)x)x\T .
\]
At a given $W$ we can realize any $a x\T$ by taking $y=F(W)x+a/\eta$. The theorem therefore applies when the step identity is tested on all singleton examples with unrestricted real inputs and targets. It also holds for all sufficiently small $H$ of any rank, since the surviving planes are invariant for this larger family.

For the flow, a weaker condition suffices. For a smooth loss $\ell_0(F(W)x,y)$ suppose that, at each prediction $z$, the vectors $\nabla_z\ell_0(z,y)$ span $\R^{n_L}$ as $y$ varies \citep[Theorem~2.14 and Proposition~2.16]{mgp}. Their outer products with the input span the space of product gradients when the input varies as well. Lemma~\ref{lem:laws} in Appendix~\ref{sec:rank} explains why these examples give the same continuous flow laws. A linear span of gradients alone gives no such test for finite steps.

\subsection{The boundary at width one}\label{sec:one}

Theorem~\ref{thm:main} allows one scalar end, and both of its assumptions on the widths are needed. For $(1,r,r,1)$ with $r\ge2$ there is one product entry. Where its gradient is nonzero, the flow-box theorem straightens the field to a coordinate vector. The number of independent local flow laws is $(r^2+2r)-1=2b(r)+(r-1)$. There are only $2b(r)$ balance entries. In particular $(1,2,2,1)$ admits seven laws with independent differentials and six balance entries. A related one-field argument appears in a residual ReLU model \citep[Example~4.8]{res}.

Wide input and output layers do not rescue a scalar hidden layer. In $(p,1,r,r,1,q)$ every law of the middle chain $(1,r,r,1)$ remains a flow law by the chain rule. The two new scalar balances have independent differentials in the outer factors when both are nonzero. The lower bound still exceeds the balance count by $r-1$.

For steps, use $(1,2,1)$ with factors $u,v\T$. Then $(u\pm v)^+=(1\pm t)(u\pm v)$ for scalar $H=t$. Each nonzero direction of $u\pm v$ is locally conserved, although the hidden width is exactly the sum of its neighbors. We leave open the profiles with two scalar ends or a scalar hidden layer.

\section{How the two classifications arise}\label{sec:mechanism}

\subsection{The two rank problems}\label{nav:the-two-rank-problems}

The proof compares two ways of producing motion from the same fields. Let $N=\sum_i n_i n_{i-1}$ be the number of weights. The fields $Y_H$ and all their Lie brackets generically span $N-R$ dimensions, exactly tangent to the balance level. This is the hard part of the flow classification. A separate argument extends the classification from generic points to every point where $DC$ has its maximum rank, which we call \emph{regular for $C$}.

For simultaneous steps, put
\[
 Q_{H,i}=(Y_H)_i(Y_H)_i\T-(Y_H)_{i+1}\T(Y_H)_{i+1}.
\]
The quadratic identity
\begin{equation}\label{eq:drift}
 C(T_{tH}(W))=C(W)+t^2 Q_H(W)
\end{equation}
follows from tangency and is known \citep[Proposition~7]{das}. Even when $Q_H$ is nonzero, some combination of balance entries might stay fixed. We show that after removing redundant hidden coordinates, these drifts $Q_H$ span the entire balance target when evaluated on an arbitrarily small patch of the same generic balance level. Combining this with the Lie rank gives an open set of forward endpoints in $N-\rs$ dimensions. Continuity then determines all step laws, including at starts where no motion is possible.

\subsection{Directions along a balance level}\label{nav:directions-along-a-balance-level}
Let $\LL(W)$ be the span at $W$ of the fields $Y_H$ with constant $H$ and all their iterated Lie brackets. We use $[X,Y]f=X(Yf)-Y(Xf)$ on smooth test functions. Put $D=N-R$ and let $a(n)=n(n-1)/2$ denote the dimension of the skew matrices.

\begin{proposition}[Generic bracket generation]\label{prop:generic}
If every hidden width is at least two and the input and output widths are not both one, then at generic $W$,
\begin{equation}\label{eq:main}
 \LL(W)=\ker DC(W),\qquad \dim\LL(W)=D.
\end{equation}
\end{proposition}

To see the inclusion $\LL\subseteq\ker DC$ in~\eqref{eq:main}, differentiate the product, with empty products denoting identities. This gives
\begin{equation}\label{eq:grad}
 (Y_H)_i=(W_L\cdots W_{i+1})\T H(W_{i-1}\cdots W_1)\T.
\end{equation}
It follows that $(Y_H)_i W_i\T=W_{i+1}\T(Y_H)_{i+1}$. Adding the transpose proves $Y_H C_i=0$. Every bracket preserves these entries, and hence $\LL\subseteq\ker DC$ everywhere.

The opposite inclusion requires independent motion along a whole balance level. It is enough to find one tuple at which the Lie span reaches dimension $D$. A nonzero minor of the evaluated brackets is a polynomial, so the same lower bound then holds generically. In this argument we can use smooth linear combinations of the original fields. The product rule for the bracket shows that they generate no new directions.

\subsection{How rotations generate the missing directions}\label{sec:generate}

In a chain of common width $n$, set $W_i=s_iI_n$ for distinct $s_i>0$ and put $P_0=\prod_i s_i$. At this tuple a velocity in $\ker DC$ has symmetric parts $B_0/s_i$ for one symmetric $B_0$. These are exactly the symmetric velocities supplied by $Y_{B_0/P_0}$. Its skew parts are unconstrained. We must generate a separate rotation in every layer for each coordinate two-plane.

Fix one such plane. Allow the blocks there to act by multiplication by nonzero complex scalars $z_i$, fixing all other entries. Controls supported on the plane and given there by multiplication by $\xi\in\C$ preserve this submanifold. Transpose on these blocks is complex conjugation. Thus~\eqref{eq:grad} becomes
\[
  \dot z_i=\xi\prod_{j\ne i}\overline z_j .
\]
Choose $\xi=1/\overline{\prod_j z_j}$ and $\xi=\ii/\overline{\prod_j z_j}$ in turn. Both are smooth combinations of the two real controls. In coordinates $y_i=|z_i|^2$ and $\alpha_i=\arg z_i$ the two fields are
\begin{equation}\label{eq:plane}
 X=2\sum_i\partial_{y_i},\qquad T=\sum_i y_i^{-1}\partial_{\alpha_i}.
\end{equation}
The first field shifts all squared scales equally. The second rotates the layers with relative speeds that change under this shift. In a two-factor example with $y_1=1+u$, $y_2=4+u$, the ratio of angular speeds is $(1+u)/(4+u)$. Two different scales give two independent angular directions.

Write $\ad_X T=[X,T]$. For arbitrary $L$ the angular coefficients of $\ad_X^k T$ are
\[
 (-2)^k k!\, y_i^{-k-1},\qquad 0\le k<L.
\]
At $y_i=s_i^2$ these form a Vandermonde matrix in the distinct $s_i^{-2}$ up to nonzero row and column scalings. We can therefore rotate each layer individually. The smooth control coefficients extend locally off the submanifold, and brackets of tangent fields restrict to the brackets of their restrictions. Repeating on every plane generates all $L a(n)$ skew directions. Together with the $b(n)$ symmetric directions these give $D$ and prove Proposition~\ref{prop:generic} at equal widths. In particular $W=(I_3,2I_3,3I_3)$ has Lie rank $15$.

In a rectangular chain the adjacent matrices need not share coordinate planes. We insert a square factor into a shorter chain, recover the rotations of that factor while keeping the shorter chain fixed to first order, and then widen the incident layers. The main difficulty is to separate rotations driven by the same product gradient. Appendices~\ref{sec:overview}--\ref{app:blocks} give the induction.

Where the Lie span is full on the level, short concatenations of flows reach a relative neighborhood. Thus a continuous law is constant there. Even at a regular point where this span drops, one can take real analytic coordinates along the level and extend constancy across the exceptional set. Appendix~\ref{sec:rank} proves this step. A five-factor example there has maximal balance rank and vanishing Lie span. A companion Lean~4 formalization verifies the maximum balance rank for all profiles, the classification of $C^1$ flow laws at equal widths, and the reduction from a single Lie-rank witness to the $C^1$ flow classification for arbitrary rectangular profiles (Appendix~\ref{app:formal}).
\subsection{The invariant subspaces and exact compression}\label{sec:compression}

At a hidden layer $i$ put
\[
 G_i=(W_L\cdots W_{i+2})\T H(W_{i-1}\cdots W_1)\T .
\]
Then $(Y_H)_i=W_{i+1}\T G_i$ and $(Y_H)_{i+1}\T=W_iG_i\T$. Thus, for every matrix $H$,
\begin{equation}\label{eq:support}
 M_i(T_H(W))=M_i(W)
 \begin{pmatrix} I & G_i\T \\ G_i&I\end{pmatrix}.
\end{equation}
The column space can only shrink. The multiplier is invertible for $\|G_i\|_{\rm op}<1$, so small steps preserve the column space. This bound holds uniformly near each fixed tuple for sufficiently small $H$. Thus all listed functions of the planes are step laws.

\paragraph{Exact reduction of the widths.}
Choose matrices $E_i$ with orthonormal columns spanning $S_i$ or any superspace of it, and use identity matrices at the endpoints. At the initial tuple,
\[
 W_i=E_i\bar W_i E_{i-1}\T,\qquad
 \bar W_i=E_i\T W_i E_{i-1}.
\]
The insertions $E_i\T E_i=I$ telescope in both the product and~\eqref{eq:grad}. Hence $F(W)=F(\bar W)$ and
\[
 (Y_H(W))_i=E_i (Y_H(\bar W))_i E_{i-1}\T.
\]
Training only the smaller factors exactly reproduces every future product under common controls, including large steps and arbitrary matrix controls. The embedding of the subspaces drops out of the entire response.

We call a profile \emph{reduced} when $n_i\le k_i$ at each hidden layer. Indices in $\mcI$ cannot be neighbors, since $n_i>n_{i-1}+n_{i+1}$ and $n_{i+1}>n_i+n_{i+2}$ would give $n_{i-1}+n_{i+2}<0$. Thus the matrices in their stacks are disjoint, and we can replace every excess width simultaneously by $k_i$, obtaining the reduced widths $r_i$. Each replacement still exceeds either neighbor. For any tuple of $k_i$-planes $P_i$, $i\in\mcI$, the linear space
\begin{equation}\label{eq:slice}
 \mcV(P)=\{W:\im M_i(W)\subseteq P_i,\ i\in\mcI\}
\end{equation}
is isometric to the entire reduced weight space. Its dimension is
\[
 \ds=N-\rs=\sum_{i=1}^L r_ir_{i-1},
\]
with $r_0=n_0$, $r_L=n_L$. Indeed each affected stack loses $k_i(n_i-k_i)$ entries. Every trajectory starting in this space remains in it.

\subsection{From quadratic changes to full rank}\label{sec:drift-main}

For an initial tuple $W$ define the endpoint map
\[
 \Phi_j^W((a_t,x_t)_{t=1}^j)
 =T_{a_jx_j\T}\circ\cdots\circ T_{a_1x_1\T}(W).
\]
All ranks of this map are with respect to the $j$ control pairs, holding $W$ fixed.

\begin{theorem}[Forward endpoints]\label{thm:step-rank}
Under the assumptions of Theorem~\ref{thm:main} on the widths, the endpoint rank is at most $\ds$ at every start and every length. At a generic start, this rank is attained with arbitrarily small rank-one controls and all intermediate states arbitrarily close to the start. The endpoints contain a relatively open set in $\mcV(P)$ with $P_i=S_i(W)$ for $i\in\mcI$. With $d_1=n_0+n_L-1$, at most $\ds-d_1+1$ steps suffice, and at least $\lceil\ds/d_1\rceil$ are necessary.
\end{theorem}

The upper bound on rank follows from~\eqref{eq:slice}. The key to the matching lower bound is the next lemma.

\begin{lemma}[Span of the balance changes]\label{lem:drift}
Suppose the widths satisfy the assumptions of Theorem~\ref{thm:main} and the profile is reduced. For generic $W$, let $U$ be any relative neighborhood of $W$ in its balance level. Then
\begin{equation}\label{eq:driftspan}
 \operatorname{span}\{Q_H(V):V\in U,\ \rk H=1\}=\mathcal B ,
\end{equation}
where $\mathcal B=\bigoplus_{i=1}^{L-1}\Sym(n_i)$ is the balance target.
\end{lemma}

\paragraph{Why vary the point?}
Take $(2,4,2)$ with factors $A,B$. For $H=ax\T$ the drift at one fixed tuple is
\[
 \|x\|^2 B\T aa\T B-\|a\|^2 Axx\T A\T.
\]
The two $2\times2$ symmetric inputs $\|x\|^2aa\T$ and $\|a\|^2xx\T$ have equal trace. Consequently the span at a fixed tuple has dimension at most five. The balance target has dimension ten. Appendix~\ref{app:pair-drift} shows directly how moving along the level supplies the missing five dimensions.

\paragraph{Square factors.}
Take $W_i(t)=\sqrt{s_i^2+t}\,I$ with distinct positive $s_i$. This curve lies on one regular balance level. For a unit vector $v$ take $H=vv\T$. With $P(t)=\prod_i(s_i^2+t)$ the drift at layer $i$ is
\[
 P(t)\left(\frac{1}{s_i^2+t}-\frac{1}{s_{i+1}^2+t}\right)vv\T .
\]
The $L-1$ scalar functions are linearly independent on every interval near zero. After dividing by $P(t)$, the pole at $-s_1^2$ forces the first coefficient of any relation to vanish, and the other poles do the same in succession. As the $vv\T$ span the symmetric matrices, this proves full span along the curve. Appendix~\ref{app:drift} shows why one such witness suffices for genericity and proves the rectangular result by a second induction. The blocks in Figure~\ref{fig:blocks} in Appendix~\ref{sec:reduction} keep the witnesses in the regular part of one level.

\paragraph{From span to rank.}
To see how the span yields the rank, consider the first length at which appending a step fails to increase the maximal endpoint rank. Near a maximizing string the image is then a manifold containing, from each nearby endpoint, every short ray in a rank-one gradient direction. Tangency puts an open piece of the balance level in the manifold. The quadratic changes along the rays force its image under $C$ to carry every direction in~\eqref{eq:driftspan}. This proves full rank in the reduced space. Appendix~\ref{sec:steps} gives the argument, including the extension to deficient stacks. For three $3\times3$ factors the lower bound of six steps is attained (Appendices~\ref{sec:six} and~\ref{app:witness}).
\paragraph{An obstruction to returning.}
For $M_i$ of full column rank its column volume is $\mathrm{vol}_i=\sqrt{\det(M_i\T M_i)}$. For rank-one $H$, the Schur complement in~\eqref{eq:support} gives
\begin{equation}\label{eq:volume}
 \mathrm{vol}_i^+=\mathrm{vol}_i\,|1-\|G_i\|_F^2|.
\end{equation}
In $(2,4,2)$ one has $G_1=H$. Every nonzero small step strictly decreases the volume at full column rank. An open set of endpoints exists at generic starts, yet no neighborhood of the start is reachable by such steps. This profile has no nonconstant local step law.

\section{Weight decay and ReLU networks}\label{sec:beyond}

The identity~\eqref{eq:support} describes a step through its effect on the stacks $M_i=[W_i,W_{i+1}\T]$. The same view covers weight decay. A ReLU network acts as a linear chain on the units that an input activates, and Theorem~\ref{thm:main} describes this chain if at least two units are active in each hidden layer. Table~\ref{tab:laws} compares the resulting counts.

\begin{table}[t]
\caption{\textbf{Independent local laws at generic weights.} Sums run over the hidden layers. Rows two and three of the first two blocks add weight decay with one positive coefficient for all layers or with pairwise distinct coefficients. Here $\mu$ is the number of hidden layers with $n_i\ge k_i$. The chains have at least two factors and widths at least two. The ReLU layer has $r$ units and inputs of dimension at least two. The last block is Theorem~\ref{thm:deep} under its three conditions, with $U$ unused weights and, in layer $i$, $n_i^\circ$ used and $s_i$ always active units.}
\label{tab:laws}
\centering
\begin{tabular}{@{}lcc@{}}
\toprule
& Flow & Steps\\
\midrule
Linear chain & $R$ & $\rs$\\
\quad one decay coefficient & $R-1$ & $\rs$\\
\quad distinct coefficients & $\rs+(\mu-1)_+$ & $\rs$\\
\midrule
One ReLU layer & $r$ & $0$\\
\quad one decay coefficient & $r-1$ & $0$\\
\quad distinct coefficients & $0$ & $0$\\
\midrule
ReLU network & $U+\sum_i n_i^\circ+\sum_i\binom{s_i}{2}$ & $U$\\
\bottomrule
\end{tabular}
\end{table}

\paragraph{Weight decay.}
Give layer $i$ a decay coefficient $\lambda_i\ge0$. The flow becomes $\dot W_i=(Y_H)_i-\lambda_iW_i$ with $H=-\nabla\ell(F(W))$. A simultaneous step with learning rate $\eta>0$ becomes
\begin{equation}\label{eq:decay-step}
 W_i^+=(1-\eta\lambda_i)W_i+(Y_H)_i .
\end{equation}
Laws are defined as in Section~\ref{sec:main}, for all smooth losses under flow and for all sufficiently small $\eta$ and $H$ with $\rk H\le1$ under steps.

\begin{theorem}[Weight decay]\label{thm:decay}
Let the widths be as in Theorem~\ref{thm:main}.
\begin{itemize}
\item \emph{Steps.} For all coefficients, the step laws near every point are those of Theorem~\ref{thm:main}.
\item \emph{Flow, one coefficient.} Suppose $L\ge2$ and every $\lambda_i$ equals the same $\lambda>0$. Near a regular point with $C\ne0$ the flow laws are precisely the continuous functions of $C$ that are unchanged under $C\mapsto sC$ for $s$ near one. Exactly $R-1$ are independent.
\item \emph{Flow, distinct coefficients.} Suppose all widths are at least two, the $\lambda_i$ are pairwise distinct and at most one hidden layer has $n_i\ge k_i$. Then the flow laws near every point are precisely the step laws of Theorem~\ref{thm:main}.
\end{itemize}
\end{theorem}

Two adjacent hidden layers cannot both have $n_i\ge k_i$. A chain with at most three factors therefore has at most one such layer, and a chain of equal widths has none. With one coefficient every balance decays as $\dot C=-2\lambda C$ \citep[Appendix~A.1, Eq.~17]{ach}, so the list is the old one up to a common scale. In the last case the continuous trajectory already loses the balances and keeps only what finite steps keep.

\paragraph{Three groups acting on a stack.}
Without decay the flow gives $\dot M_i=M_i\left(\begin{smallmatrix}0&G_i\T\\G_i&0\end{smallmatrix}\right)$. As $G_i$ varies, these generators preserve the form $\diag(I_{n_{i-1}},-I_{n_{i+1}})$, and the matching invariant is $C_i$ by~\eqref{eq:imC}. If $\lambda_i\ne\lambda_{i+1}$, the two halves of $M_i$ shrink at different rates. Conjugating the flow by the pure decay then weights the fields of the two layers differently. If all coefficients are distinct, a law must therefore respect each off-diagonal block separately. For unrestricted $G_i$ the separate blocks generate every matrix of trace zero. Multiplication by matrices of determinant one preserves the column space $S_i$ and, when $n_i\ge k_i$, the volume $\mathrm{vol}_i$. A full-rank stack has no other local invariants under this larger group. The decay shrinks this volume at a rate that does not depend on the loss, so a single volume yields no law, while suitable ratios of powers of two volumes do. Finite steps change the volumes themselves by~\eqref{eq:volume} and leave only $S_i$. In narrow chains the rank of $G_i$ is limited, and the proof must also move along a balance level. Appendix~\ref{app:beyond} gives the proof and the complete generic list whenever layers with the same coefficient are consecutive.

\paragraph{A ReLU layer.}
Consider the network $f(x)=\sum_{j=1}^r v_j\max(u_j\T x,0)$ with $x,u_j\in\R^p$ and $v_j\in\R^q$. The rows of its stack are the pairs $(u_j,v_j)$, and an example moves only the rows with $u_j\T x>0$. Different inputs select different rows, so at generic weights each row is moved by its own copy of the group. Under the group of the flow a single nonzero row has just one invariant, the conserved quantity
\[
 D_j=\|u_j\|^2-\|v_j\|^2
\]
of \citet{dhl}. Under the two larger groups it has none. For this network we test laws on single examples whose input satisfies $u_j\T x\ne0$ for all $j$. The losses are arbitrary under flow, and the bound on the step size is a common bound on $\|x\|\|a\|$, where $-a$ is the learning rate times the gradient of the loss in the output.

\begin{theorem}[One ReLU layer]\label{thm:relu}
Let $p\ge2$ and $q,r\ge1$.
\begin{itemize}
\item \emph{Flow.} Near every point at which no pair $(u_j,v_j)$ vanishes, the flow laws are precisely the continuous functions of $D_1,\ldots,D_r$.
\item \emph{Steps.} For every hidden width $r$, with or without weight decay, every step law is locally constant.
\end{itemize}
With one decay coefficient $\lambda>0$ the flow laws near such a point with $D\ne0$ are the continuous functions of $D$ that are unchanged under $D\mapsto sD$ for $s$ near one. With different coefficients for the $u_j$ and the $v_j$, every flow law is locally constant.
\end{theorem}

For $C^1$ laws at weights with nonzero $u_j,v_j$ and distinct hyperplanes $u_j^\perp$, the first item is due to \citet[Example~3.5 and Theorem~C.5]{mgp}. The second item contrasts with linear networks. A linear layer wider than $p+q$ keeps its subspace $S_1$ because every example moves all its rows together. A ReLU layer keeps nothing at any width.

Now fix a list of inputs with arbitrary targets and consider weights at which $u_j\T x\ne0$ for every unit and every input in the list. Both items remain true there if every unit is active on inputs that span $\R^p$ and no two units are active on the same inputs. Under flow this condition is also necessary (Proposition~\ref{prop:inputs}).

\paragraph{ReLU networks of any depth.}
Now let $f_W(x)=W_L\sigma(W_{L-1}\cdots\sigma(W_1x))$, where $\sigma(t)=\max(t,0)$ acts on each coordinate. An input is \emph{regular} if no hidden unit receives the value zero. Laws are again tested on single examples with regular inputs. Such an example moves only weights between active units, and these weights form a linear chain. If each hidden layer has at least two active units, Theorem~\ref{thm:main} describes what this chain conserves. A law of the network must be a law of every chain that some input selects.

A unit is \emph{used} if some regular input activates it and \emph{always active} if every regular input does. A weight is \emph{unused} if no regular input activates both of its ends, where input coordinates and outputs count as active. Let layer $i$ have $n_i^\circ$ used and $s_i$ always active units, with $n_0^\circ=n_0$ and $n_L^\circ=n_L$, and put $k_i^\circ=n_{i-1}^\circ+n_{i+1}^\circ$. Let $C_i^\circ$ be the balance $C_i$ after all unused weights have been set to zero. Let $M_i^\circ$ be the $s_i\times k_i^\circ$ part of the stack $M_i$ with the rows of the always active units and the columns of the used units.

\begin{theorem}[ReLU networks of any depth]\label{thm:deep}
Let $L\ge2$, $n_0\ge2$ and $n_L\ge1$. Outside a closed set of measure zero the following holds near every $W_*$ that has a regular input and satisfies
\begin{itemize}
\item[(a)] every regular input activates at least two units in each hidden layer.
\end{itemize}
\emph{Steps.} The step laws are precisely the continuous functions of the unused weights and of the column spaces $\im M_i^\circ$ at the hidden layers with $s_i>k_i^\circ$.

\emph{Flow.} Suppose also that for every hidden layer $i\ge2$
\begin{itemize}
\item[(b)] for every used unit $k$ of layer $i$, the units of layer $i-1$ that are active together with $k$ form a connected graph, where two of them are joined if one regular input activates both of them and $k$,
\item[(c)] layer $i$ has at most as many always active units as layer $i-1$ has used units.
\end{itemize}
Then the flow laws are precisely the continuous functions of the unused weights, of $(C_i^\circ)_{kk}$ for the used units $k$, and of $(C_i^\circ)_{kl}$ for pairs of always active units $k\ne l$ of one layer.
\end{theorem}

All listed quantities are independent, and under~(c) no column space is listed. \citet[Section~4]{mgp} left open whether deeper ReLU networks have laws besides the balances of single units. The theorem answers this near typical weights that satisfy its conditions. Further laws exist exactly when some layer has at least two always active units or some weight is unused. Always active units keep the balances between them, because no example moves one without the other, and unused weights never move at all. In all other cases the balances of single units determine every flow law, and finite steps keep nothing. The further laws have been noted before, the first for units that are active on the same inputs \citep[Lemma~2]{lejegelka} and the second as symmetries of ReLU networks \citep{rolnick,grigsby}. The theorem shows that the list is complete with them. Appendix~\ref{app:relu-depth} describes the changes under weight decay.

Condition~(b) holds whenever the inputs that activate $k$ form a connected set. All three conditions are typical in wide networks with equal hidden widths. At fixed depth and with independent Gaussian weights they hold with probability tending to one as this width grows, and for $L\ge3$ a positive fraction of all weights is then unused (Proposition~\ref{prop:wide}). For $n_0=2$ all sets of active units can be listed. In samples of 2000 networks with $L=4$, Gaussian weights and equal hidden widths, the conditions held for 33\% of the networks of width 8, for 98\% at width 16 and for every network at widths 32 and 64. For each condition Appendix~\ref{app:relu-depth} gives an example without it in which the list is incomplete or its entries are dependent. In narrow networks the conditions often fail although the lists are complete (Appendix~\ref{app:narrow}). Appendix~\ref{app:relu-passes} repeats the experiment of Figure~\ref{fig:geometry} with ReLU networks and finds the predicted ranks.

\paragraph{Trained biases.}
In practice layer $i$ also trains a bias $b_i\in\R^{n_i}$ and maps the output $z$ of the previous layer to $W_iz+b_i$. The bias acts as a further column of $W_i$ whose input is always one. The step size is now measured by $\|a\|(1+\|x\|)$.

\begin{theorem}[Trained biases]\label{thm:bias}
Let $n_0\ge2$ and $n_L\ge1$, and let every layer have a trained bias.
\begin{itemize}
\item \emph{Linear chains.} Suppose that every hidden width is at least two. At generic weights the flow laws are precisely the continuous functions of the balances $C_i+b_ib_i\T$. The step laws are precisely the continuous functions of the column spaces $\im[W_i,b_i,W_{i+1}\T]$ at the hidden layers with $n_i>k_i+1$.
\item \emph{ReLU networks.} Theorem~\ref{thm:deep} holds with $[W_i,b_i]$ in place of $W_i$ in $C_i^\circ$ and $M_i^\circ$, with $k_i^\circ=n_{i-1}^\circ+1+n_{i+1}^\circ$ and with the biases of units that are not used among the unused weights. Condition~(b) is not needed, and~(c) can be weakened to $s_i\le n_{i-1}^\circ+1$.
\end{itemize}
\end{theorem}

As the biases tend to zero, the weights move as in the chain without biases, while each $b_i$ moves with the backward signal of its layer. The proof in Appendix~\ref{app:bias} shows that the signals of all layers together span the largest possible space when the weights vary along a balance level. The constant input is common to all examples and links the sets of active units, which removes~(b). The two remaining conditions are again typical in wide networks with equal hidden widths and Gaussian weights and biases.

\section{Momentum and other architectures}\label{sec:symmetry}

By Theorem~\ref{thm:main} gradient steps lose almost every law of the flow. This is not a property of discretization as such. We now consider training with momentum. Let $\theta\in\R^N$ collect the weights and let $V\in\R^N$ be the momentum buffer. For $0<\mu<1$ and a learning rate $\eta>0$ the two common rules are
\begin{equation}\label{eq:rules}
\begin{aligned}
 \text{heavy ball}\quad&V^+=\mu V-\eta\nabla\ell(\theta),&&\theta^+=\theta+V^+,\\
 \text{Nesterov}\quad&V^+=\mu V-\eta\nabla\ell(\theta+\mu V),&&\theta^+=\theta+V^+ .
\end{aligned}
\end{equation}
With $\mu=1-\gamma\delta$, $\eta=\delta^2$ and $V$ measured in units of $\delta$, both converge as $\delta\to0$ to the same flow with momentum $\dot\theta=V$, $\dot V=-\gamma V-\nabla\ell(\theta)$, where $\gamma>0$. They differ in what they conserve. For the flow itself we also allow $\gamma=0$.

A law of a rule with momentum may depend on the number $k$ of steps taken so far. It consists of continuous functions $h_k$, $k\ge0$, on open sets $\Omega_k$ of states $(\theta,V)$. Every state in $\Omega_k$ has an $\eps>0$ such that a step from any state within distance $\eps$, with a gradient satisfying $\|\eta\nabla\ell\|<\eps$, leads into $\Omega_{k+1}$ and gives $h_{k+1}(\theta^+,V^+)=h_k(\theta,V)$. A law of the flow with momentum is a continuous function $h(t,\theta,V)$ on an open set that is constant along every trajectory segment, for every loss. Statements about the laws near a state refer to each $h_k$ and to each time $t$ separately, on a neighborhood that may depend on them.

\subsection{Two kinds of symmetry}\label{sec:halves}

Let $f_\theta(x)\in\R^q$ be the output of a network on an example $x$. Fix a set $\mathcal X$ of examples and an open set $\mathcal U\subset\R^N$ of weights such that $f_\theta(x)$ is smooth in $\theta\in\mathcal U$ for every $x\in\mathcal X$. For a ReLU network near given weights, $\mathcal X$ can be any finite set of examples that put no unit at its kink. A loss is a finite sum $\ell(\theta)=\sum_x\ell_x(f_\theta(x))$ over examples in $\mathcal X$ with arbitrary smooth functions $\ell_x$. Laws of flow and steps are defined as in Section~\ref{sec:main} with these losses, and $\|\eta\nabla\ell(\theta)\|$ measures the size of a step.

A \emph{symmetry} is a matrix $\xi\in\R^{N\times N}$ with
\begin{equation}\label{eq:sym}
 Df_\theta(x)[\xi\theta]=0\qquad\text{for all }x\in\mathcal X\text{ and }\theta\in\mathcal U .
\end{equation}
The change of weights $\theta\mapsto e^{t\xi}\theta$ then leaves every output unchanged. Let $\mathfrak g$ be a linear space of symmetries that contains the transpose of each of its elements. It is the direct sum of the space $\mathfrak s$ of its symmetric elements and the space $\mathfrak k$ of its skew elements. For instance, a change of basis in a hidden layer without activation function gives
\begin{equation}\label{eq:hidden-sym}
 \xi\theta=(XW_i,\,-W_{i+1}X),\qquad X\in\R^{n_i\times n_i},
\end{equation}
which is symmetric for symmetric $X$ and skew for skew $X$. The rescaling of a ReLU unit is symmetric and has no skew counterpart. Each half of $\mathfrak g$ gives laws for one rule. The gradient $\nabla\ell(\theta)$ is orthogonal to $\xi\theta$ by~\eqref{eq:sym}. Hence $\langle\theta,S\theta\rangle$ is constant along the flow for $S\in\mathfrak s$. The skew half has an exact counterpart in discrete time.

\begin{proposition}[Rotations under momentum]\label{prop:angular}
Every heavy ball step from a state with $\theta\in\mathcal U$ satisfies
\begin{equation}\label{eq:rotation}
 \langle V^+,\Omega\theta^+\rangle=\mu\,\langle V,\Omega\theta\rangle\qquad(\Omega\in\mathfrak k),
\end{equation}
for every loss and every learning rate, where $\eta$ and $\mu$ may change from step to step.
\end{proposition}
\begin{proof}
Since $\Omega$ is skew, $\langle V^+,\Omega\theta^+\rangle=\langle V^+,\Omega\theta\rangle+\langle V^+,\Omega V^+\rangle=\mu\langle V,\Omega\theta\rangle-\eta\langle\nabla\ell(\theta),\Omega\theta\rangle$. The last term vanishes by~\eqref{eq:sym}.
\end{proof}

This is an instance of Noether's theorem. A heavy ball step multiplies the symplectic form on the space of states by $\mu$, while a Nesterov step does not scale it by any constant \citep{conformal}. Since the heavy ball step commutes with the rotations $e^{t\Omega}$, it also multiplies their generating functions $\langle V,\Omega\theta\rangle$ by $\mu$.

Training that starts with $V=0$ keeps $\langle V,\Omega\theta\rangle=0$ at every step. The proof uses only that the gradient is orthogonal to $\Omega\theta$ and that the change of $\theta$ is orthogonal to $\Omega V^+$. Both hold as well for gradients clipped by their global norm. For the symmetries~\eqref{eq:hidden-sym} they also hold if every matrix has its own learning rate $\eta_j$ and weight decay $\lambda_j$ in
\[
 V_j^+=\mu V_j-\nabla_{W_j}\ell-\lambda_jW_j,\qquad W_j^+=W_j+\eta_jV_j^+ ,
\]
and for the optimizer Muon \citep{muon} without its Nesterov option. It replaces $V_j^+=U\Sigma U'{}\T$ in the second equation by $Uf(\Sigma)U'{}\T$ with a function $f$ of the singular values. This matrix is orthogonal to $XV_j^+$ and to $V_j^+X$ for every skew $X$.

\subsection{One count for every rule}\label{sec:criterion}

Fix weights $\theta_0\in\mathcal U$ and write $\mathcal G=(\mathfrak g\theta_0)^\perp$. By~\eqref{eq:sym} the gradient of every loss at $\theta_0$ lies in $\mathcal G$. The following two conditions concern the derivatives of the outputs at this single point.
\begin{itemize}
\item[(R)] The gradients $\nabla_\theta\langle c,f_\theta(x)\rangle$ at $\theta_0$ with $x\in\mathcal X$ and $c\in\R^q$ span $\mathcal G$.
\item[(N)] No nonzero $\xi\in\mathfrak g$ satisfies $\langle\xi X,X'\rangle=0$ for all $X,X'\in\mathcal G$.
\end{itemize}

\begin{theorem}[One count for every rule]\label{thm:criterion}
Suppose that (R) and~(N) hold at $\theta_0$. Then the laws are the following.
\begin{itemize}
\item \emph{Flow.} Near $\theta_0$ they are precisely the continuous functions of $\langle\theta,S\theta\rangle$, $S\in\mathfrak s$. Exactly $\dim\mathfrak s$ are independent.
\item \emph{Steps.} Near $\theta_0$ every law is locally constant.
\item \emph{Heavy ball.} Near $(\theta_0,0)$ they are precisely the continuous functions of $\mu^{-k}\langle V,\Omega\theta\rangle$, $\Omega\in\mathfrak k$, for the steps, and of $e^{\gamma t}\langle V,\Omega\theta\rangle$ for the flow with momentum. Exactly $\dim\mathfrak k$ are independent in both cases.
\item \emph{Nesterov.} Near $(\theta_0,0)$ every law is locally constant.
\end{itemize}
\end{theorem}

The rules differ in the part of a symmetry that their updates can see. Let $X(\theta)$ and $X'(\theta)$ be gradients of two losses. Differentiating $\langle\xi\theta,X'(\theta)\rangle=0$ shows that the derivative of $X'$ in the direction $X$ has the inner product $-\langle\xi X,X'\rangle$ with $\xi\theta$. A comparison of two finite steps isolates this derivative, and by~(N) it detects every $\xi$. The flow reaches only the bracket of $X$ and $X'$, which detects $\xi-\xi\T$ and misses the symmetric $\xi$. A kick of heavy ball does not move the point at which the gradient is taken. The brackets of these kicks detect $\xi+\xi\T$ and miss the skew $\xi$. Nesterov momentum moves this point and behaves like plain steps. Table~\ref{tab:rules} lists the result.

\begin{table}[t]
\caption{\textbf{What each training rule conserves.} The symmetries that give laws under the conditions of Theorem~\ref{thm:criterion}, and the number of independent laws at generic states of a deep linear network with $L$ factors of equal width $n\ge2$.}
\label{tab:rules}
\centering
\setlength{\tabcolsep}{4pt}
\begin{tabular}{@{}lcc@{}}
\toprule
Rule & Symmetries & Equal widths\\
\midrule
Gradient flow & symmetric & $(L-1)\,n(n+1)/2$\\
Gradient steps & none & $0$\\
Flow with momentum & skew & $(L-1)\,n(n-1)/2$\\
Heavy ball steps & skew & $(L-1)\,n(n-1)/2$\\
Nesterov steps & none & $0$\\
\bottomrule
\end{tabular}
\end{table}

Both conditions ask for the largest possible rank of a matrix at a single point. For analytic networks one point decides about all others.

\begin{corollary}[One point suffices]\label{cor:one-point}
Let $f_\theta(x)$ be real analytic in $\theta\in\R^N$ for every $x\in\mathcal X$, let~\eqref{eq:sym} hold with $\mathcal U=\R^N$ and suppose that (R) and~(N) hold at one point. Then the following holds.
\begin{itemize}
\item The list for the flow is complete near every $\theta$ with $S\theta\ne0$ for all nonzero $S\in\mathfrak s$.
\item Every law of the steps and every law of Nesterov momentum is constant on every ball in its domain.
\item The lists for heavy ball are complete near every state $(\theta,V)$ at which no nonzero $\Omega\in\mathfrak k$ satisfies $\Omega\theta=\Omega V=0$.
\end{itemize}
\end{corollary}

A computer can therefore certify the complete lists of a given architecture by one evaluation of the Jacobian of its outputs.

\paragraph{Directions that no output sees.}
Some networks also have fixed vectors $b$ with $Df_\theta(x)[b]=0$ for all $\theta$ and $x$. If a token embedding and a position embedding are added, then moving all token vectors by $a$ and all position vectors by $-a$ changes no output. Gradients are orthogonal to every such $b$, so $\langle b,\theta\rangle$ is constant under flow and steps. With momentum $\langle b,V\rangle$ is multiplied by $\mu$ in each step and $\langle b,(1-\mu)\theta+\mu V\rangle$ is constant. These coordinates can be split off, and the theorem applies to the orthogonal complement if (R) and~(N) hold there.

\subsection{Deep linear networks with momentum}\label{sec:momentum-linear}

At equal widths the two conditions give a short proof of all entries of Table~\ref{tab:rules} for networks that are not extremely deep.

\begin{proposition}[Equal widths]\label{prop:equal}
Let all widths of the linear network $F(W)x$ be equal to $n\ge2$ and let $\mathfrak g$ consist of the symmetries~\eqref{eq:hidden-sym} of its hidden layers. Then (R) holds whenever all factors are invertible. Condition~(N) holds at generic weights if and only if $L-1\le n(n+1)/2$.
\end{proposition}

For width $n=100$ this covers up to $5051$ layers. In particular Theorem~\ref{thm:criterion} gives a second proof that gradient steps lose every balance law of these networks. In deeper networks condition~(N) fails, and for general widths either condition can fail. The proofs of Theorem~\ref{thm:main} and of the next theorem therefore use brackets of all orders. Write $W$ for $\theta$, let the buffer $V$ have the blocks $V_i$ and put
\begin{equation}\label{eq:angular}
\begin{aligned}
 A_i&=V_iW_i\T-W_iV_i\T+V_{i+1}\T W_{i+1}-W_{i+1}\T V_{i+1},\\
 B_i&=[W_i,\,W_{i+1}\T,\,V_i,\,V_{i+1}\T]\qquad(1\le i<L).
\end{aligned}
\end{equation}

\begin{theorem}[Momentum in deep linear networks]\label{thm:momentum}
Let all widths be at least two.
\begin{itemize}
\item \emph{Heavy ball.} The maximal rank of the differential of $A=(A_1,\ldots,A_{L-1})$ on the space of states is
\begin{equation}\label{eq:momentum-count}
 \sum_{i=1}^{L-1}\left[\binom{n_i}2-\binom{(n_i-2k_i)_+}2\right].
\end{equation}
Near every state attaining it, the laws of the steps are precisely the continuous functions of $\mu^{-k}A$, and the laws of the flow with momentum are precisely the continuous functions of $e^{\gamma t}A$. If $n_i\le k_i+1$ at every hidden layer, these states include $(W,0)$ for generic $W$.
\item \emph{Nesterov.} At generic states the laws are precisely the continuous functions of the spaces $\im B_i$ at the hidden layers with $n_i>2k_i$. If $n_i\le2k_i$ at every hidden layer, every law is constant on every ball in its domain.
\end{itemize}
\end{theorem}

\citet[Theorem~4.1]{momentum} found the quantities $e^{\gamma t}A_i$ for the flow with momentum and proved that the list is complete for two factors. In discrete time the identity is exact, because a heavy ball step multiplies every $A_i$ by $\mu$ for any learning rate. Heavy ball steps thus keep everything that their flow keeps. Nesterov steps discretize the same flow and keep nothing at these widths.

\begin{figure}[t]
\centering
\includegraphics[width=.99\columnwidth]{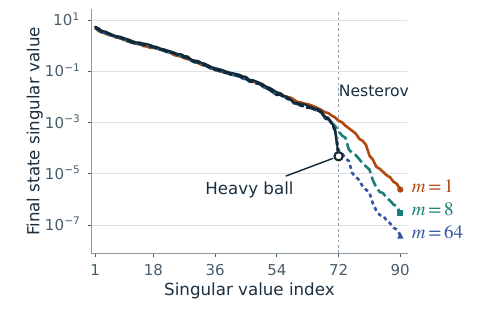}
\caption{\textbf{Two discretizations of one flow.} Singular values of the derivative of the final state $(W,V)$ with respect to the time moved between the two presentations of each image, for the network and the data of Figure~\ref{fig:geometry}. Curves show medians over five samples. Heavy ball reaches $72$ directions for every number $m$ of steps per presentation. Nesterov momentum reaches $90$, and the last $18$ values decay as $1/m$.}
\label{fig:momentum}
\end{figure}

\paragraph{Two passes with momentum.}
Figure~\ref{fig:momentum} repeats the experiment of Figure~\ref{fig:geometry} with momentum, starting from $V=0$. A presentation of duration $\tau$ consists of $m$ steps of duration $\delta=\tau/m$ with $\mu=e^{-\gamma\delta}$ and $\eta=\delta^2$. We take $\gamma=1$ and the time $h=1/16$ per presentation, and we measure the buffer in units of $\delta$. The hidden layer of width $7$ is wider than its two neighbors together, so all updates stay in the plane $S_1$ of the start and the network trains like a $3\to6\to3\to3$ network with $45$ weights. Theorem~\ref{thm:momentum} then leaves $2\cdot45-15-3=72$ directions for heavy ball and $90$ for Nesterov. These are the measured ranks for every number $m$ of steps per image. The $18$ extra singular values of Nesterov decay as $1/m$.

\subsection{Transformers}\label{sec:transformer}

A transformer maps vectors $p_1,\ldots,p_n\in\R^p$, for example image patches, to outputs in $\R^q$. It starts from the states $x_i=Ep_i+P_i\in\R^d$ and applies $L$ layers. Each layer has its own weights and replaces the states first by
\begin{equation}\label{eq:attention}
\begin{aligned}
 x_i^+&=x_i+\sum_{h=1}^HO_hV_h\sum_{j}a^h_{ij}\,\nu(x_j),\\
 a^h_{ij}&=\frac{\exp(\nu(x_i)\T Q_h\T K_h\nu(x_j))}{\sum_{l}\exp(\nu(x_i)\T Q_h\T K_h\nu(x_l))},
\end{aligned}
\end{equation}
and then by
\begin{equation}\label{eq:mlp}
 x_i^{++}=x_i^++D\,\varphi\big(A\,\nu(x_i^+)+b\big).
\end{equation}
The output at position $i$ is $U\nu(x_i)$ with the final state $x_i$. All tuples $(p_1,\ldots,p_n)$ are allowed as examples, and a loss can depend on the outputs at all positions. The sums over $j$ and $l$ run over all positions, or over the positions up to $i$ if the model is causal. The map $\nu(x)=x/\sqrt{\|x\|^2/d+\eps}$ with a fixed $\eps>0$ is a normalization layer (RMSNorm) without trained gain. The weights are $E\in\R^{d\times p}$, $P=[P_1,\ldots,P_n]\in\R^{d\times n}$, $U\in\R^{q\times d}$ and in every layer $Q_h,K_h\in\R^{m\times d}$, $V_h\in\R^{m'\times d}$, $O_h\in\R^{d\times m'}$, $A\in\R^{w\times d}$, $b\in\R^w$ and $D\in\R^{d\times w}$.

The products $Q_h\T K_h$ and $O_hV_h$ of every head have the symmetries~\eqref{eq:hidden-sym} of a hidden layer. In addition the states can be rotated. For a skew matrix $\Omega\in\R^{d\times d}$ every matrix $W\in\{E,P,O_h,D\}$ that writes to the states changes by $\Omega W$ and every matrix $W\in\{Q_h,K_h,V_h,A,U\}$ that reads from them by $-W\Omega$. This symmetry is skew and has no symmetric counterpart, because $\nu$ commutes with rotations only.

\begin{theorem}[Transformers]\label{thm:transformer}
Let $L,H,w\ge1$, $n,d\ge2$, $1\le m,m'\le d$ and $p,q\ge d$, and let $\varphi$ be GELU, SiLU, softplus, the logistic function or $\tanh$. For all weights $\theta$ outside the zeros of a nonzero analytic function the laws are the following.
\begin{itemize}
\item \emph{Flow.} Near $\theta$ the continuous functions of $Q_hQ_h\T-K_hK_h\T$ and $V_hV_h\T-O_h\T O_h$ for all heads of all layers. Exactly $LH\,(b(m)+b(m'))$ are independent.
\item \emph{Steps and Nesterov.} None. Every law is constant on every ball in its domain.
\item \emph{Heavy ball.} Near $(\theta,0)$ the continuous functions of $\mu^{-k}$ times the skew parts of $\dot Q_hQ_h\T+\dot K_hK_h\T$ and $\dot V_hV_h\T+\dot O_h\T O_h$ for all heads of all layers and of
\begin{equation}\label{eq:stream}
 \sum_{W\in\{E,P,O_h,D\}}\dot WW\T+\sum_{W\in\{Q_h,K_h,V_h,A,U\}}\dot W\T W ,
\end{equation}
where a dot denotes the buffer of a matrix and the sums run over all heads and layers. For the flow with momentum the factor is $e^{\gamma t}$. Exactly $LH\big(\binom m2+\binom{m'}2\big)+\binom d2$ are independent.
\end{itemize}
\end{theorem}

For $L=H=12$, $d=768$ and $m=m'=64$ the flow keeps $599\,040$ independent functions, heavy ball keeps $875\,136$ and gradient steps keep none. For the flow of a single attention layer the complete list was found by \citet{res} for one head and by \citet{modern} for several heads. We are not aware of an earlier complete list for a whole transformer, for the flow or for any discrete rule. Lean~4 verifies Theorem~\ref{thm:transformer} (Appendix~\ref{app:formal}). In the training of a small language model the skew matrices stay zero up to rounding under heavy ball and Muon, but not under Nesterov momentum or AdamW (Appendix~\ref{app:lm-training}).

The proof looks at weights with small $O_h$ and $D$. To leading order the final state is then $x_i=Ep_i+P_i$ plus the sum of the updates of all layers, each evaluated at the first states. All heads and all hidden units of all layers thus act in parallel on the same unrestricted inputs. The heads are independent because their softmax functions approach their limits at different rates, and the hidden units are independent because no two of them read the same direction. By Corollary~\ref{cor:one-point} these special weights decide about generic ones.

\paragraph{Trained gains.}
In most transformers the normalization layers have trained gains. The network above has $2L+1$ normalization layers, two in every layer and one before the output. Let the $j$-th of them map $x$ to $g_j\odot\nu(x)$ with its own vector $g_j\in\R^d$ of gains, where $\odot$ is the product by coordinates. A matrix \emph{reads from} the normalization layer to whose output it is applied. The matrices $Q_h$, $K_h$ and $V_h$ of a layer read from its first normalization layer, $A$ reads from the second, and $U$ reads from the last. Multiplying the gain $g_{j,e}$ by a number and dividing column $e$ of every matrix that reads from $j$ by the same number changes no output. This is a symmetric symmetry. The rotation of the states remains a symmetry of the outputs, but it is no longer linear. It changes a matrix $W$ that reads from $j$ by $-WG_j\Omega G_j^{-1}$ with $G_j=\operatorname{diag}(g_j)$. Theorem~\ref{thm:criterion} does not apply to it. Its proof, however, uses the symmetries only through the second derivatives of the outputs, and in this form it decides about every symmetry (Proposition~\ref{prop:second}).

\begin{theorem}[Trained gains]\label{thm:gains}
Let every normalization layer of the transformer have a trained gain. Under the assumptions of Theorem~\ref{thm:transformer}, for all weights and gains $\theta$ outside the zeros of a nonzero analytic function the laws are the following.
\begin{itemize}
\item \emph{Flow.} Near $\theta$ the continuous functions of $Q_hQ_h\T-K_hK_h\T$ and $V_hV_h\T-O_h\T O_h$ for all heads of all layers and of the numbers
\begin{equation}\label{eq:gain-law}
 g_{j,e}^2-\sum_W\|W_{\cdot e}\|^2\qquad(1\le j\le 2L+1,\ 1\le e\le d),
\end{equation}
where $W_{\cdot e}$ is column $e$ of $W$ and the sum runs over the matrices that read from $j$. Exactly $LH\,(b(m)+b(m'))+(2L+1)\,d$ are independent.
\item \emph{Steps and Nesterov.} None. Every law is constant on every ball in its domain.
\item \emph{Heavy ball.} Near $(\theta,0)$ the continuous functions of $\mu^{-k}$ times the skew parts of $\dot Q_hQ_h\T+\dot K_hK_h\T$ and $\dot V_hV_h\T+\dot O_h\T O_h$ for all heads of all layers. For the flow with momentum the factor is $e^{\gamma t}$. Exactly $LH\big(\binom m2+\binom{m'}2\big)$ are independent.
\end{itemize}
\end{theorem}

The gains change both lists. The flow keeps one further quantity for every gain, and heavy ball loses the matrix~\eqref{eq:stream}. For $L=H=12$, $d=768$ and $m=m'=64$ the flow now keeps $618\,240$ independent functions and heavy ball keeps $580\,608$. The reason is visible in the second derivatives. A symmetry that is not linear is a vector field $\zeta$ on the weights. The first brackets of the flow miss the direction $\zeta(\theta)$ precisely if the derivative of $\zeta$ is a symmetric form on the gradients, and those of heavy ball miss it precisely if this form is skew. For the rotation with gains it is neither. Lean~4 verifies Theorem~\ref{thm:gains} as well.

\paragraph{Language models.}
Theorem~\ref{thm:transformer} also holds for tokens, where $x_i=E_{t_i}+P_i$ with a vector $E_t$ for every token $t$, provided that the vocabulary is large enough in terms of the other sizes. The matrix $U$ can be trained separately or be tied to the embedding by $U=E\T$. If $U$ is separate, there are the $d$ constant directions of Section~\ref{sec:criterion}. This is Proposition~\ref{prop:tokens}. For tokens together with trained gains we certify small models only.

\paragraph{Other designs.}
For the many variants in use, Corollary~\ref{cor:one-point} and Proposition~\ref{prop:second} replace a proof by one evaluation. Table~\ref{tab:certified} lists small networks for which ball arithmetic proves the required ranks at a rational point (Appendix~\ref{app:certified}). Their lists are therefore complete for generic weights. The second part of the table contains language models in the designs of GPT-2 and of Llama with all their trained gains, shifts and biases. In each of them the gains of every normalization layer of the states add $d$ laws of the flow, except those of the last one if the output matrix is tied to the embedding. No skew matrix of the states remains.

\begin{table}[t]
\caption{\textbf{Certified complete lists.} Number $N$ of weights and numbers of independent laws that come from symmetric symmetries, from skew symmetries and from constant directions. They give the laws of the flow, of heavy ball and of both. The language models have $d=4$, $L=H=2$, $m=m'=2$ and $n=3$, and their matrices $E$ and $U$ are separate unless the model is tied. Appendix~\ref{app:certified} lists the other sizes. LayerNorm also subtracts the mean, and QK norm normalizes queries and keys.}
\label{tab:certified}
\centering
\setlength{\tabcolsep}{4pt}
\begin{tabular}{@{}lrrrr@{}}
\toprule
Network&$N$&sym.&skew&const.\\
\midrule
\multicolumn{5}{@{}l}{\emph{Without trained gains}}\\
Language model, GELU&252&24&14&4\\
\quad tied, $U=E\T$&232&24&14&0\\
\quad LayerNorm&252&24&11&64\\
\quad rotary, SwiGLU&264&24&14&0\\
\quad rotary, SwiGLU, QK norm&288&20&14&0\\
\quad $d=8$, $L=3$, $H=4$&1360&72&52&8\\
Residual network&74&6&3&0\\
SwiGLU layer&55&5&0&0\\
Low-rank adapters&18&3&1&0\\
\midrule
\multicolumn{5}{@{}l}{\emph{With trained gains}}\\
RMSNorm, GELU&296&44&8&4\\
\quad tied&264&40&8&0\\
LayerNorm, shifts, biases&356&44&8&42\\
\quad tied&324&40&8&31\\
RMSNorm, rotary, SwiGLU&308&44&8&0\\
\quad tied&276&40&8&0\\
\quad shared $K_h$ and $V_h$&276&36&4&0\\
\quad QK norm with gains&324&44&4&0\\
\bottomrule
\end{tabular}
\end{table}

\section{Conservation from sample order}\label{sec:order}

We return to linear chains without weight decay. Theorem~\ref{thm:main} lets the loss vary freely. In practice the data may be fixed before training, and even a large dataset can have symmetries that constrain the available motions \citep{galley}. We now fix the labels, the learning rate within an epoch and the number of times each example appears.

Let $(x_i,y_i)_{i=1}^s$ be a list of examples and write
\begin{equation}\label{eq:singleton}
 f_i(W)=J_W^*\big((y_i-F(W)x_i)x_i\T\big),
 \quad Q_i=C(f_i).
\end{equation}
Here $C$ is the same quadratic map as in~\eqref{eq:model}, evaluated on a tuple of velocities. Present each example once for duration $h$. A presentation is either the exact flow of $f_i$ or $m$ simultaneous gradient steps of size $h/m$ on that example. Write $E_\pi$ for the epoch map in order $\pi$.

For two orders $\pi,\pi'$ differing by one adjacent exchange, the equality
\begin{equation}\label{eq:blind}
              g(E_\pi(W))=g(E_{\pi'}(W))
\end{equation}
allows both values to differ from $g(W)$. A priori it is far weaker than conservation.

\begin{theorem}[An epoch test for conservation]\label{thm:order}
Suppose the widths are at least two, $L\ge2$, and the data are generic with $s\ge n_0 n_L+1$. Let $g$ be continuous on an open set. Suppose there is a sequence $h_j\downarrow0$ such that on each compact ball in the open set,~\eqref{eq:blind} holds for all sufficiently large $j$ and every adjacent exchange.
\begin{itemize}
\item For exact flow, $g$ locally factors through $C$ at every regular point.
\item For finite steps, $g$ locally factors through the planes of Theorem~\ref{thm:main} at every point. This holds even if $m$ varies along the sequence.
\end{itemize}
Conversely, these local factorizations imply~\eqref{eq:blind} for sufficiently short epochs in their neighborhoods.
\end{theorem}

Genericity of a \emph{single list} of input--target pairs is sufficient. Appendix~\ref{app:data-conditions} states the two rank conditions that genericity guarantees. The digit study in Section~\ref{sec:example} verifies the needed ranks for the actual examples, without assuming that their one-hot targets are generic.

\paragraph{Why two scales appear.}
Consider orders starting with $i,j$ and $j,i$ and having the same suffix. For small $h$ their maps are locally invertible. The comparison map $P=E_{ij}\circ E_{ji}^{-1}$ preserves $g$ by~\eqref{eq:blind}. Expanding in $h$ gives
\begin{equation}\label{eq:swap-horizontal}
 P(W)-W=h^2[f_i,f_j](W)+O(h^3).
\end{equation}
Iterating $P$ approximately $t/h^2$ times and passing to the limit makes $g$ invariant along the bracket flow. For suitable data these brackets and their iterates span the tangent to a balance level, so $g$ is a function of $C$ locally.

For finite steps we can continue on the space of balances. Once $g$ factors through $C$, the $h^2$ bracket term no longer affects it, since that term is tangent to the balance level. The order of the two examples still changes the point at which each quadratic change is evaluated. The result is
\begin{align}
 C(P(W))-C(W)&=\frac{h^3}{m}A_{ij}(W)
                          +O(h^4/m),\label{eq:swap-normal}\\
 A_{ij}&=DQ_j f_i-DQ_i f_j.\nonumber
\end{align}
We can now vary the point on the same balance level without changing $g$. With this freedom the $A_{ij}$ span the reduced balance space. A second iteration argument, this time on the scale $m/h^3$, removes the remaining dependence on the balances within each fixed support. Appendix~\ref{app:order} proves both span assertions and treats exceptional points.

\paragraph{How sensitive is a statistic to order?}
On the regular locus, where all excess stacks $M_i$ ($i\in\mcI$) have full column rank, take a \emph{regular coordinate box}, meaning a product of open balls in local coordinates splitting into the excess-width planes $S=(S_i)_{i\in\mcI}$, the remaining independent balance coordinates, and coordinates within balance levels, with compact closure in a larger chart (Appendix~\ref{app:sensitivity}). Fix a statistic $g$ locally Lipschitz on a neighborhood of the closure. Let $\omega_m(h)$ be the largest absolute discrepancy in~\eqref{eq:blind}, taking a supremum over exchanges and starts for which the start and endpoints are in the box. For the data in Theorem~\ref{thm:order}, finite $m$ and $h\downarrow0$, its order depends on how $g$ factors locally,
\begin{equation}\label{eq:three-scales}
\omega_m(h)=
\begin{cases}
 \Theta(h^2) & \text{not through }C,\\
 \Theta(h^3/m) & \text{through }C\text{ only},\\
 0 & \text{through }S .
\end{cases}
\end{equation}
The middle line excludes functions of $S$, and in the last line the discrepancy is exactly zero for all sufficiently small $h$. For fixed $g$ and box the constants are uniform in finite $m$. Under exact flow both lower lines give zero. The two expansions give the upper bounds. Any sequence violating a lower bound would have vanishing cumulative error in the corresponding iteration argument. This would force the next factorization (Appendix~\ref{app:sensitivity}). These are worst-case local statements. An individual exchange can have a much smaller effect.

\section{How fast the extra directions disappear}\label{sec:refine}

In the epoch test we changed the order. To measure a dimension we instead fix the order and vary the time assigned to each occurrence of an example. The durations of all occurrences of the same example must sum to a prescribed total. We call this total its \emph{exposure}.

Use any finite schedule with positive nominal durations and Euclidean coordinates $u$ for the allowed variations. Let $W_m(u)$ be the endpoint and $T_m=D_u W_m(0)$, with $m=\infty$ for flow. Work on the fixed support slice $\mcV(P)$ of Section~\ref{sec:compression} in orthonormal reduced coordinates. For $i\in\mcI$, choose a $k_i$-plane $P_i$ containing $S_i(W_{\rm start})$. If the stack has full column rank, this choice is unique. The slice has dimension $\ds=D+D'$, where $D=N-R$ and $D'=R-\rs$, and the reduced balance target $\mathcal B_{\rm red}=\bigoplus_{i=1}^{L-1}\Sym(r_i)$ has dimension $D'$ by~\eqref{eq:loss}.

Consider one presentation $a$ of example $i_a$ for time $t_a$. Let $w_a(v)$ be the state after $v$ units of this presentation along the exact concatenated flow. Define $\mathcal Q$, mapping schedule variations $u$ into $\mathcal B_{\rm red}$, by
\begin{equation}\label{eq:accum}
 \mathcal Q(u)=\sum_a t_a\int_0^{t_a}
             Q_{i_a}(w_a(v))\,\dd v .
\end{equation}
Every term is computed on the continuous path. The prefactor $t_a$ comes from dividing that presentation into $m$ equal steps.

\begin{theorem}[The additional singular values]\label{thm:refine}
Suppose the schedule has at least $\ds$ free coordinates. At $W_\infty(0)$ let $L_C=DC(W_\infty(0))$ map the reduced space $\mcV(P)$ onto $\mathcal B_{\rm red}$, and suppose $\im T_\infty=\ker L_C$. Write $\sigma_j$ for the $j$th largest singular value. For $1\le j\le D'$,
\begin{align}
 \sigma_{D+j}(T_m)&=\frac{\beta_j}{m}+O(m^{-2}),\label{eq:beta}\\
 \beta_j&=\sigma_j\big(L_C^\dagger D_u\mathcal Q(0)|_{\ker T_\infty}\big),\nonumber
\end{align}
where $L_C^\dagger\colon \mathcal B_{\rm red}\to\mcV(P)$ is the right inverse with image $(\ker L_C)^\perp$ and $D_u\mathcal Q(0)$ maps schedule variations into $\mathcal B_{\rm red}$. All $\beta_j$ are positive exactly when the derivative of $u\mapsto(W_\infty(u),\mathcal Q(u))$ at zero has rank $\ds$. If $DF$ has locally constant rank $r_F$, restricting the schedules to preserve each rule's own nominal endpoint product removes $r_F$ leading directions and leaves the same $\beta_j$.
\end{theorem}

The right side of~\eqref{eq:beta} asks which timing changes have no first-order effect on the flow endpoint but change the accumulated drift. The pseudoinverse converts that change into a minimum-norm weight displacement. This displacement already preserves the product to first order, since $DF\,DC^*=0$. When all $\beta_j$ are positive, the locally attainable volume scales as $m^{-D'}$, including on a fixed-product level with intrinsic volume. Appendix~\ref{app:refine} gives the perturbation and volume arguments.

A separate question is whether a sequence of complete epochs can attain this rank. Under the bracket condition of Appendix~\ref{app:order}, if one example has nonzero input and target, a single finite list of permutations works at generic starts for every finite $m$ and all sufficiently small common durations $h$. The corresponding ranks are $\ds$ for steps and $D$ for flow. The proof in Appendix~\ref{app:epochs} combines exchanges within an epoch with two consecutive presentations of the same example across an epoch boundary. The list can be long. Section~\ref{sec:observe} first asks which of these directions future predictions can distinguish, and Section~\ref{sec:example} then shows what two passes already achieve.

\section{What future predictions can reveal}\label{sec:observe}

The change from 18 to 45 dimensions in Figure~\ref{fig:geometry} concerns weights. Some of these directions have no effect on any future prediction. For instance, changing orthonormal bases at hidden layers preserves the product and commutes with every update. Even the planes that survive as step laws can be moved by these basis changes.

There is a second ambiguity with a different consequence. Write $U,V$ for an adjacent pair, $M=[U,V\T]$, and
\[
 J_0=\diag(I_p,-I_q),\qquad \Gamma=M\T M ,
\]
where $p,q$ are the widths on either side of the pair. The lower left block of $\Gamma$ is $VU$. Call this interface \emph{saturated} when $M$ has full column rank. This requires hidden width at least $p+q$.

\begin{theorem}[A change invisible for one update]\label{thm:shift}
At a saturated interface replace $\Gamma$ by $\Gamma+cJ_0$ for a sufficiently small scalar $c$, keeping the other factors fixed. The replacement can be made within the same column space of $M$. It preserves the current product, all products under common product-loss gradient flows on their shared existence interval, and the product after any single common simultaneous step.

For two successive simultaneous steps of sizes $s,t$, let $G_1,G_2$ be the controls acting on the pair as in~\eqref{eq:support}, evaluated just before the respective steps, without the step sizes. The difference in $VU$ after the second step is exactly
\begin{equation}\label{eq:cubic}
 c s^2t\,\big(G_1G_1\T G_2-G_2G_1\T G_1\big).
\end{equation}
If the widths are as in Theorem~\ref{thm:main}, then at generic weights a suitable pair of single-example updates distinguishes every sufficiently small nonzero $c$.
\end{theorem}

\begin{proof}
Take $M'=M\Gamma^{-1/2}(\Gamma+cJ_0)^{1/2}$. Define
\[
 X(G)=\begin{pmatrix}0&G\T\\G&0\end{pmatrix},\quad
 D(G)=\diag(-G\T G,GG\T).
\]
The outside factors see the pair only through $VU$. Under flow, $\dot M=MX(G)$ and
$\dot \Gamma=X(G)\Gamma+\Gamma X(G)$. Since $X(G)J_0+J_0X(G)=0$, a constant difference $cJ_0$ solves the coupled equations with identical outer factors. Uniqueness gives agreement throughout the common interval of existence.

A simultaneous step replaces $M$ by $M(I+sX(G_1))$. The new Gram difference is $c(J_0+s^2D(G_1))$, which is still block diagonal. The next multiplication produces~\eqref{eq:cubic} in the lower left block, because the term quadratic in $t$ is again block diagonal. All exterior factors coincide through both updates.

Now let the widths be as in Theorem~\ref{thm:main}, and first take zero first-step size. Generically both exterior products are nonzero, and at least one of them has rank at least two. If this is the product of the later factors, choose rank-one product gradients with a common input, a nonzero effective input vector on the pair, and two nonzero orthogonal effective output vectors. Then $G_1G_1\T G_2=0$ and $G_2G_1\T G_1\ne0$. Otherwise exchange the roles of inputs and outputs, and the first term alone is nonzero. The cubic coefficient remains nonzero after multiplication by the exterior products. It stays nonzero for sufficiently small positive steps by continuity. The two examples can be chosen in common since the predictions agree before the second step.
\end{proof}

The assumption on the widths is needed. For $p=q=1$ every step keeps the difference in $\Gamma$ a multiple of $J_0$, and no sequence of updates reveals it. For a standalone pair $VU$ the calculation has a converse. The smallest hidden width reproducing every product under common rank-one updates is $\rk[U,V\T]$, and two updates already force this width (Appendix~\ref{app:block-width}).

\subsection{A complete count for three factors}\label{sec:observe-three}

The instantaneous product response to a control $H$ is
\[
 K_W(H)=J_W J_W^* H .
\]
This is the neural tangent kernel on the standard input basis \citep{jacot}. Every observation below includes the current product $F$. The local dimension of an observation counts how many independent coordinates of the weights it can distinguish. All comparisons use common future controls, which may be specified independently in separate tests.

\begin{theorem}[Observable dimensions]\label{thm:observed}
Consider widths $(p,r,p,p)$ with $r\ge p\ge2$. Set $a=\min(r,2p)$, $e=\mathbf1_{\{r\ge 2p\}}$, and
\[
 d_{\rm rot}=\tfrac12\big(a(a-1)+p(p-1)\big).
\]
At generic weights the observation $(F,K)$ has rank $\ds-d_{\rm rot}-e$, where $\ds=2pa+p^2$. Its local equivalence classes are exactly those for all future gradient flows, and also those for all single-step products. Jointly, $F$ and products after at most two steps distinguish $\ds-d_{\rm rot}$ coordinates and locally determine every later product. Fixing $F$ subtracts $p^2$ from each count.
\end{theorem}

Here $d_{\rm rot}$ counts the rotations in the reduced network. The extra scalar $e$ appears exactly when the first hidden layer saturates. Appendix~\ref{app:observable} shows that the rotations and the shift in Theorem~\ref{thm:shift} exhaust the ambiguity. The shift changes the eigenvalues of the balances. It is therefore possible to alter a flow invariant without altering any prediction along any subsequent flow. Appendix~\ref{sec:training} studies the analogous flow-only response count under continuous reweighting with prescribed cumulative weights.

\section{Two passes over handwritten digits}\label{sec:example}

We can realize the distinction between one and two updates using two histories from a \emph{common} initialization. We use digits 0, 1 and 2 from the UCI optical recognition of handwritten digits data \citep{digits,sklearn}. For each of five stratified samples of 136 images, we compute three uncentered whitened principal components and the least-squares map to scaled one-hot targets. We initialize an imbalanced factorization of that map with widths $(3,r,3,3)$ for $r=3,\ldots,9$. Appendix~\ref{sec:protocol} specifies preprocessing, initial weights and the exact arithmetic conventions.

\paragraph{A continuous family of histories.}
Present the images in a fixed shuffled order and then in reverse. Assign durations $h+u_i$ and $h-u_i$ to image $i$, with $h=1/256$ and $|u_i|<h$. We differentiate at $u=0$. Every member of the family uses the same labels and order, with exposure $2h$ per image.

\begin{table}[t]
\caption{\textbf{Ranks at matched exposure.} Rows below the line hold each method's own terminal product fixed. The last two rows count directions detectable by single-example updates from fresh copies of the step-trained endpoint. The one-step count also holds for $K$. All five samples give the same counts.}
\label{tab:width}
\centering
\begin{tabular}{@{}lrrrr@{}}
\toprule
Hidden width $r$ & 3 & 4 & 5 & 6--9\\
\midrule
Flow, weights & 15 & 17 & 18 & 18\\
Steps, weights ($m=1$) & 27 & 33 & 39 & 45\\
\midrule
Flow, weights at fixed $F$ & 6 & 8 & 9 & 9\\
Steps, weights at fixed $F$ & 18 & 24 & 30 & 36\\
One future step & 12 & 15 & 17 & 17\\
Two future steps & 12 & 15 & 17 & 18\\
\bottomrule
\end{tabular}
\end{table}

\paragraph{Exact ranks and the flow limit.}
All 35 cases attain the ranks in Table~\ref{tab:width} (Appendices~\ref{app:measured-obs} and~\ref{app:paired}). We use nonzero finite-field minors for steps and validated integration for flow. The first 24 examples alone also certify the data conditions in Theorem~\ref{thm:order} (Appendix~\ref{app:refine-cert}). The derivative of $u\mapsto(W_\infty(u),\mathcal Q(u))$ in Theorem~\ref{thm:refine} has rank $\ds$ in all 35 cases. At $m=32$, the median ratios $m\sigma_{D+j}/\beta_j$ are 1.002 and 1.003 for the first and last new directions, respectively. These ratios are numerical. The strict positivity of the coefficients follows from the interval certificates (Appendix~\ref{app:refine-cert}).

For $r\ge6$ the step endpoint fills a neighborhood in its 45-dimensional support. In particular every small shift in Theorem~\ref{thm:shift} can be realized by changing the durations from the same start. These shifted states agree on every single-step forecast. In all 20 such cases the first two recorded examples, used once more in sequence, distinguish the shift at the second step. Measuring even every possible single-step prediction would still miss one observable coordinate of the trained weights.

\begin{figure}[t]
\centering
\includegraphics[width=.99\columnwidth]{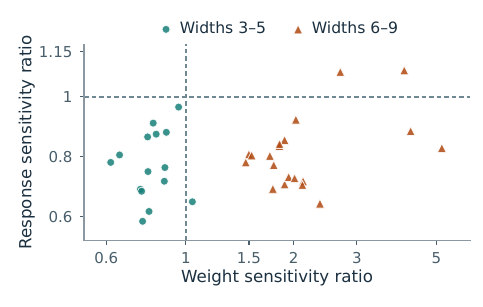}
\caption{\textbf{Weight and response sensitivities can move in opposite directions.} Each point represents one sample and width. We divide the smallest positive singular value for each of 32 new second-pass orders by its value in reverse order and take the median. We do this separately for the derivatives of the weights and of $K$, holding the product fixed. Dashed lines mark equal sensitivity.}
\label{fig:reorder}
\end{figure}

\paragraph{Reversing or reshuffling.}
Because our baseline schedule reverses the first pass, we next compare reversal with other second-pass orders to see how pass order affects the weakest singular values of the weights and of the response. The exchange in~\eqref{eq:swap-normal} compares two entire presentations. Here we differentiate in an absolute duration, so the first balance term has order $h^2/m$ (Appendix~\ref{app:parity}). Below width six the new parameter directions have order $h^2/m$ in the derivative with respect to $u$. At width six and above all but one still do. In the baseline schedule, because the second pass reverses the first, the last direction is delayed to order $h^4/m$. A trace functional of the first balance block, taken in the initial frame of its stack, annihilates the leading $h^2/m$ derivative. After a linear correction, reversal makes its next term even in $u$, so its $h^3/m$ derivative vanishes as well (Appendix~\ref{app:parity}). Exchanging just the first two images of the second pass breaks this symmetry and brings the direction forward to order $h^3/m$ in these data, as certified by exact leading-rank tests in Appendix~\ref{app:parity}.

The change of exponent alone predicts little about the magnitude at $h=1/256$. For that single exchange at $m=1$, the median ratio of the smallest positive weight singular values across the 20 saturated cases (widths 6--9 across the five samples) is only 1.002.

We next used the same 32 second-pass permutations at every start. Figure~\ref{fig:reorder} compares the sensitivity of weights with that of the instantaneous response, using Frobenius norms. At widths 6--9 the weakest weight direction became more sensitive in all 640 comparisons, by a median factor of 2.00. The weakest response direction became more sensitive in just 69, with median ratio 0.80. Below width six the corresponding median ratios were 0.81 and 0.77. These are paired numerical comparisons on shared data. They do not estimate independent success probabilities.

Because this frame-weighted balance trace changes under a hidden rotation, projecting out rotations eliminates the $h^4/m$ delay in the observable derivative (Appendix~\ref{app:observable-scale}). The scalar shift in Theorem~\ref{thm:shift} is a separate ambiguity, distinguished by the length of the \emph{future} experiment.

\section{Related work}\label{sec:prior}

\paragraph{Conservation and completeness.}
The balance identity for flow follows from \citet[Appendix~A.1, Eq.~17]{ach} at zero weight decay and from \citet[Theorem~2.2]{dhl}. \citet[Theorem~3.3]{mgp} reduce the local count of laws to a Lie rank where that rank is locally constant. For two factors with hidden width $r$ and endpoints $p,q$, their Propositions~4.2 and~4.3 and Corollary~4.4 give a complete list of $b(r)-b((r-p-q)_+)$ laws where the matrix $[W_1,W_2\T]$ has full rank. They sampled 50 linear architectures of varying depths and widths \citep[Appendix~J]{mgp}. \citet[Section~2.2]{intrinsic} distinguish these computations from the two-factor proof.

Momentum changes the list even in continuous time. For two factors at full rank with $(p,q)\ne(1,1)$, \citet[Proposition~4.4]{momentum} find fewer laws than under gradient flow when $r\le p+q$ and at least as many otherwise. They check deeper chains numerically, and in their Section~4.2 they find no law for one ReLU layer without biases. For linear chains with all widths at least two, Theorem~\ref{thm:momentum} gives the complete list at generic states, at any depth and for the discrete rules. For finite gradient steps with $p,q,r\ge2$, every law is locally constant when $r\le p+q$ (Theorem~\ref{thm:main}).

\citet[Theorem~4.6]{res} consider restrictions on the blocks a law may involve. We allow joint dependence on every factor. For invertible square products, \citet[Proposition~20]{nguyen} give an upper bound of $(L-1)n^2$ under a prediction-separation assumption. Unrestricted squared loss satisfies this assumption. In this setting the exact count is $(L-1)b(n)$ for $n\ge2$.

For flows whose decay coefficient is common to all weights, \citet[Theorem~2.1]{res} derive the laws from those without decay. The one-coefficient case of Theorem~\ref{thm:decay} is an instance of this. We are not aware of an earlier classification for coefficients that differ between layers. For one ReLU layer, \citet[Example~3.5 and Theorem~C.5]{mgp} show that the $C^1$ flow laws are the functions of the unit balances at weights with nonzero $u_j,v_j$ and distinct hyperplanes. Theorem~\ref{thm:relu} extends this to continuous laws at all weights without zero pairs and settles finite steps. For deeper ReLU networks, \citet[Lemma~2]{lejegelka} found balances between units that are active on the same inputs, and \citet{gegenfurtner} derived local laws from symmetries of three-layer bottleneck networks. Theorems~\ref{thm:deep} and~\ref{thm:bias} give complete lists at any depth near generic weights that satisfy their conditions.

\paragraph{Attention and residual networks.}
\citet[Corollary~3.9]{res} give the complete list for the flow of one attention head and leave several heads open. \citet[Theorem~4.3]{modern} settle several heads and give complete lists for other single blocks, among them SwiGLU layers, rotary attention and mixtures of experts. They name stacked layers and layer normalization as open. Theorems~\ref{thm:transformer} and~\ref{thm:gains} treat whole networks with RMS normalization, without and with trained gains. For layer normalization, which also subtracts the mean, Table~\ref{tab:certified} certifies small models. For finite steps \citet[Proposition~5.1]{res} bound the drift of the laws of the flow. We are not aware of an earlier complete list for a discrete rule.

\paragraph{Finite steps.}
Modified gradient flow explains how finite learning rates and weight decay break conservation, and exact discrete identities are known for quantities attached to symmetries \citep[Appendix~I]{kunin}. The exact quadratic identity~\eqref{eq:drift} is due to \citet[Proposition~7]{das} for deep products. \citet[Supplementary Proposition~2.19]{liu} gives a related identity for quadratic invariants whose gradients are orthogonal to the gradient of every single-example loss. Our argument uses the span of these changes on a level to find every continuous quantity that remains exactly invariant.

\paragraph{Attainable sets.}
\citet[Section~5.2]{menon} parameterizes square balance levels with negative definite differences. Geometric control has also been used to identify structural invariant manifolds \citep{zhao} and to test accessibility in analytic discrete systems \citep{sarafrazi}. Low-dimensional dynamics arising from data or initialization can enable compression \citep{yaras23,kwon,yaras24}. Our reduction uses the actual incident subspaces and applies at arbitrary initialization.

\paragraph{Product dynamics.}
The product follows a closed equation at balanced starts \citep{ach,bah}. \citet[Theorem~3.11]{intrinsic} extend closure to scalar matrix balances for square chains. Their Theorem~3.9 varies the response at fixed product and balance in a two-factor setting. \citet[Theorem~3.1]{tao} classifies closure for wide two-factor models with individually full-rank factors. Our three-factor count distinguishes the information in one step from that in two. Completeness for the ReLU path lifting \citep[Corollary~3.4]{intrinsic} concerns laws common to all losses in the separate path products. Losses in the network output form a smaller family and can have more laws, which Theorem~\ref{thm:deep} determines.

\paragraph{Order.}
\citet{sweeney} predicts transfer order with gradient brackets. \citet{leetoner} study commuting updates. Theorem~\ref{thm:order} classifies invariant statistics even for noncommuting updates. Reversing successive epochs \citep{rajput} cancels a leading balance variation at saturation in our examples.

\section{Conclusion}\label{sec:conclusion}
For real linear chains with hidden widths at least two and at most one scalar end, the balances exhaust the continuous local laws of gradient flow at regular points. For simultaneous steps, only incident subspaces at excess-width layers with full-column-rank stacks can supply nonconstant local laws. For squared loss, when all widths are at least two and the stated data conditions hold, comparing the outcomes of adjacent exchanges for all nearby starts along a common sequence of vanishing durations recovers both classifications. Pairwise distinct decay coefficients can reduce the flow list to the step list. Heavy ball keeps the skew-symmetric counterparts of the balances exactly up to a constant factor per step. When all widths are at least two, Nesterov momentum loses them at generic states and keeps only column spaces at hidden layers with $n_i>2k_i$. For transformers with RMS normalization, with or without trained gains, the lists for flow, steps and both rules with momentum are complete at generic weights. In random ReLU networks of any depth with large equal hidden widths, finite steps conserve with high probability only the weights and biases that no input uses.

The continuous trajectory determines the leading size of the extra directions available to discrete training. Their visibility depends on the next experiment. Even the entire future flow can miss a change revealed by two discrete updates.

We study linear chains, fully connected ReLU networks and transformers under Euclidean gradient flow, simultaneous gradient steps and momentum. Adaptive rules such as Adam are not covered. For transformers we assume generic weights and RMS normalization. Without trained gains the inputs are unrestricted vectors of dimension at least $d$ or tokens from a large vocabulary. With trained gains the theorem concerns unrestricted inputs. For tokens with trained gains, for tied output matrices with gains and for layer normalization we certify small models only. We also do not know a complete list for transformers with weight decay. For ReLU networks of any depth they concern generic weights under the stated conditions and laws shared by all inputs. The order test and the observation counts are proved for unregularized linear chains, and the exact count of Theorem~\ref{thm:observed} concerns widths $(p,r,p,p)$ with $r\ge p\ge2$. The classification at singular flow levels, linear chains with two scalar ends or a scalar hidden layer, different decay coefficients when one end is scalar or when nonconsecutive layers share a coefficient, and the order test at a single fixed learning rate remain open.

\section*{Impact Statement}\label{sec:impact}
The results clarify which aspects of the initialization of linear networks, ReLU networks and transformers constrain all later updates. The subspace reduction is exact in real arithmetic for the stated training rule. Its practical value depends on widths, arithmetic precision and implementation cost. The experiments measure changes in weights and responses to short continuations. They do not establish improved accuracy or the ability to reconstruct an actual training history.

\section*{AI Disclosure Statement}\label{sec:disclosure}
The authors directed the research and made the final decisions on the mathematical content, experimental design and presentation.
Generative AI agents were used to draft and revise all sections of the paper and its appendices.
The agents assisted with the literature review, proof development and verification, experimental design, and figure preparation.
The agents also assisted with the numerical experiments, exact rank calculations and interval enclosures.
AI agents completed the Lean~4 proofs of selected results (Appendix~\ref{app:formal}).
Every AI output was verified by the authors personally or by Lean~4.
The authors take full responsibility for the paper and its supplementary material.

\phantomsection\label{sec:refs}
\phantomsection\label{nav:bibliography}
\bibliography{refs}
\bibliographystyle{icml2027}

\onecolumn
\appendix
\begin{table}[ht]
\centering
\caption{\textbf{Guide to the appendices.} Each row maps a main-text result, table or figure to its proofs and certificates.}
\label{tab:roadmap}
\begin{tabular}{@{}ll@{}}
\toprule
Main-text item & Appendices \\
\midrule
Theorem~\ref{thm:main} (flow) and Proposition~\ref{prop:generic} & Appendices~\ref{sec:rank}--\ref{app:blocks} and~\ref{app:scalar-end}, finite checks in Appendix~\ref{app:checks} \\
Theorem~\ref{thm:main} (steps), Theorem~\ref{thm:step-rank} and Lemma~\ref{lem:drift} & Appendices~\ref{app:drift}--\ref{app:step-proofs} \\
Theorems~\ref{thm:decay}--\ref{thm:bias} and Table~\ref{tab:laws} & Appendix~\ref{app:beyond}, exact and formal checks in Appendix~\ref{app:checks} \\
Theorems~\ref{thm:criterion}--\ref{thm:gains} and Tables~\ref{tab:rules}--\ref{tab:certified} & Appendix~\ref{app:symmetry}, formal checks in Appendix~\ref{app:formal} \\
Theorem~\ref{thm:order} and~\eqref{eq:three-scales} & Appendix~\ref{app:order} and fixed-data checks in Appendix~\ref{app:refine-cert} \\
Theorem~\ref{thm:refine} and complete-epoch existence & Appendices~\ref{app:refine}--\ref{app:epochs} \\
Theorems~\ref{thm:shift} and~\ref{thm:observed} and standalone pair width & Appendices~\ref{sec:inj}--\ref{app:observable} and~\ref{app:block-width} \\
Figure~\ref{fig:geometry} and Table~\ref{tab:width} & Appendices~\ref{app:measured-obs}, \ref{sec:protocol}, \ref{app:paired} and~\ref{app:refine-cert} \\
Figure~\ref{fig:reorder} and short-duration scaling & Appendix~\ref{app:parity} \\
Continuous reweighting on a fixed sample & Appendices~\ref{sec:training}, \ref{sec:inj} and~\ref{app:auxdata} \\
\bottomrule
\end{tabular}
\end{table}
\section{From Lie rank to continuous laws}\label{sec:rank}
The generic construction is algebraic, whereas a law is only assumed continuous. We first give the rank of the balance map and the argument that extends the local classification to every regular point. We then describe the induction used to prove Proposition~\ref{prop:generic}.
\begin{lemma}[Joint rank of the balances]\label{lem:rank}
For any positive widths, the maximum rank of $DC$ is $R$ in~\eqref{eq:R}.
\end{lemma}
\begin{proof}
The annihilator of $\im DC$ in the trace pairing consists of symmetric $A_i$ satisfying
\begin{equation}\label{eq:ann}
 A_i W_i=W_i A_{i-1}\quad (1\le i\le L),\quad A_0=A_L=0.
\end{equation}
Indeed $\sum_j\tr(A_j\delta C_j)$ has coefficient $2(A_iW_i-W_iA_{i-1})$ on the variation $\delta W_i$. At each hidden layer let
\[
 K_i=S_i^\perp=(\im W_i+\im W_{i+1}\T)^\perp .
\]
Any symmetric matrix supported on $K_i$ solves~\eqref{eq:ann} independently of the other blocks. These give at least $b(h_i)$ dependencies per hidden layer, proving the upper bound. In particular, a deficient stack ($\rk M_i<k_i$) at any $i\in\mcI$ forces the rank strictly below $R$.

For equality, choose each factor of maximal possible rank. At each hidden vertex choose the active right singular vectors of $W_{i+1}$, those with positive singular values, in general position relative to $\im W_i$. Specifically, each has nonzero projection onto that image and together they span with it a space of dimension $n_i-h_i$. These full-rank and nonorthogonality conditions hold on open dense sets of frames. Make the choices successively from the input and use distinct positive singular values.

Equation~\eqref{eq:ann} and its transpose imply that $A_i$ commutes with $W_{i+1}\T W_{i+1}$. Suppose $A_i W_i=0$. Each active right singular vector is then an eigenvector of $A_i$ with nonzero projection onto its kernel. By symmetry its eigenvalue must be zero. Thus $W_{i+1}A_i=0$ and $A_{i+1}W_{i+1}=0$. Starting at $i=1$ leaves only the blocks on $K_i$, each of dimension $b(h_i)$ as a space of matrices.
\end{proof}

\paragraph{A single witness suffices.}
Suppose the Lie rank reaches at least $D=N-R$ at a single point. A finite list of brackets witnesses this by a nonzero minor. The fields in~\eqref{eq:grad} and their brackets are polynomial, so the minor stays nonzero on a Zariski open set meeting the maximal-rank set of $DC$. The inclusion $\LL\subseteq\ker DC$ proves equality there. The same reasoning rules out any Lie rank above $D$ anywhere.

We can use smooth linear combinations of generators to find such a witness. The identity
\[
 [fX,gY]=fg[X,Y]+f(Xg)Y-g(Yf)X
\]
expands each resulting word into a smooth combination of ordinary words. We can also change coordinates for $\eps>0$ and exhibit a nonzero minor at $\eps=0$ if the transformed fields extend smoothly. A finite minor uses only finitely many spatial derivatives and persists for small positive $\eps$. The metric defining the original gradients stays fixed.

\subsection{From generic motion to continuous laws}\label{nav:from-generic-motion-to-continuous-laws}

\begin{lemma}[Local motion on a level]\label{lem:move}
At a regular point where~\eqref{eq:main} holds, finite concatenations of flows of $Y_H$ with rank-one $H$ reach a neighborhood in the balance level. The controls can obey any positive norm bound, with any positive upper bound on total duration.
\end{lemma}
\begin{proof}
Use signed matrix units scaled to the control bound. They generate $\LL$ by linearity. Let $\phi$ range over compositions of their flows of arbitrarily small total duration \citep[Chapters~5 and~8]{agrachev}. As $H$ ranges over those controls, the vectors
\[
 [D\phi(W)]^{-1}Y_H(\phi(W))
\]
span the tangent space of the balance level. Indeed, mixed derivatives at zero flow times of these pullbacks give the iterated adjoints of the basis fields. They lie in the span by finite differences and finite dimensionality. The Jacobi identity then gives all Lie words, and~\eqref{eq:main} gives the tangent space.

Choose $D$ such vectors forming a basis, each composition of duration less than $T/(4D)$ for a prescribed $T>0$. Each vector is the derivative at $s=0$ of
\[
 \phi^{-1}\circ\exp(sY_H)\circ\phi
\]
applied to $W$. Concatenate these excursions with independent $s$ values. At zero the excursions are identities and the endpoint differential is onto the tangent space. The inverse function theorem gives a neighborhood within the level for total time below $T$. All paths can be kept in a prescribed open set around $W$ by using sufficiently short times.
\end{proof}

\begin{lemma}[Extension to regular points]\label{lem:laws}
Proposition~\ref{prop:generic} implies the flow classification in Theorem~\ref{thm:main}, even for continuous laws.
\end{lemma}
\begin{proof}
Choose a nonzero polynomial minor $P$ of $D$ evaluated Lie words witnessing~\eqref{eq:main}. On the regular locus where $P\ne0$, a flow law is locally constant on the balance level by Lemma~\ref{lem:move}.

Near any regular point, complete $R$ independent balance entries $C_{\mathcal J}$ by free weight entries to real analytic coordinates $(c,z)$ on a product of open balls. The analytic inverse exists by the inverse function theorem. The other balances are constant on each $z$-slice with $c$ fixed, since $\ker DC=\ker DC_{\mathcal J}$. In these coordinates $P$ is analytic.

On a slice containing a point with $P\ne0$, join that point by a segment in $z$ to any other point of the slice. The restriction of $P$ has at most finitely many zeros on this closed segment. Local constancy off the zeros and continuity across them give constancy on the entire slice. Such slices are dense since $P\ne0$ is dense in the chart. Continuity in $c$ gives the same conclusion on every slice. Restriction to a transverse section gives the claimed function of $c$ with the regularity of the law. The converse follows from $Y_H C=0$. The chosen entries give $R$ independent laws, and the chain rule excludes a larger number.

For the singleton losses of Section~\ref{sec:tests}, choose examples whose product gradients form a basis at the given point, hence also nearby. Their fields and the $Y_H$ are smooth combinations of each other, with the same Lie span. A law constant under a forward flow is constant under its local inverse, by starting at the earlier point. Thus the pullback proof applies to these fields too.
\end{proof}

\paragraph{A regular point with zero Lie rank.}
In input order, take five $2\times2$ factors
\[
 (E_{11},\ I+E_{12},\ E_{12}+E_{22},\ E_{11},\ E_{22}),
\]
with $E_{ij}$ the matrix units. Both $W_3W_2W_1$ and $W_5W_4$ vanish. Every term of~\eqref{eq:grad} therefore vanishes, as does every bracket. Yet in~\eqref{eq:ann}, $A_1$ is diagonal with first entry zero and $W_2 A_1 W_2^{-1}$ is symmetric, forcing $A_1=A_2=0$. Then $A_3$ kills $(1,1)\T$ and $W_4 A_3=A_4 W_4$ forces $(A_3)_{12}=0$. Thus $A_3=0$, and the last two equations give $A_4=0$. Here $\rk DC=12$ and $\dim\ker DC=8$. The neighborhood in the definition of a law is essential.

\subsection{Rectangular chains by induction}\label{sec:overview}

A common set of axes can miss entire subspaces in a wider layer. We build a longer chain from a shorter one and count the new independent motions. Appendices~\ref{sec:reduction}--\ref{app:blocks} give the full proof. Appendix~\ref{app:checks} adds exact finite checks. The key difficulty already appears when we insert just one square layer.

\paragraph{Insert a factor.}
Write the shorter chain as $\theta=(Z,V,\ldots)$ with $Z\in\R^{d\times p}$. Insert an invertible $p\times p$ factor $U$ before $Z$. Replacing the product control $H$ by $HU\mT$ cancels the new factor in all shorter-layer velocities. If $X$ is the velocity of $Z$, the new equation is
\[
 \dot U=Z\T X U\mT,\qquad UU\T=\lambda I_p+Z\T Z
\]
on the indicated balance level. Once the shorter factors are specified, the remaining freedom in $U$ is orthogonal. An arbitrary change of $U$ along this freedom must be generated while returning the shorter factors to first order. It cannot simply be chosen as an additional control.

\paragraph{Separate the rotations.}
Widening both layers adds several linear matrix equations driven by the same $H$. Proposition~\ref{prop:rotation} computes their joint Lie algebra at zero velocity of the shorter chain. We first show that each individual projection contains all rotations allowed by its metric. Varying $\lambda$ separates two tasks. A pole of the equations exhibits a rotation in each projection. As $\lambda\to+\infty$, the projections retain their dimensions. Their differentials vanish along the shorter balance levels at generic points. Sign changes in a suitable basis then force all coordinate rotations. At an internal layer, obtaining these sign changes requires continuing through a repeated eigenvalue of a balance matrix.

Full projections could still force two rotations to move together. The rotations found at the pole have unequal speeds. We show that this precludes any shared nonabelian quotient. Two planar rotation groups require a separate argument based on their relative speeds as the shorter chain moves. A polynomial in an additional parameter separates the remaining copies.

\paragraph{An example.}
Consider the profile $(2,5,5,2)$ in Figure~\ref{fig:blocks}. Starting from $(2,4,2)$, square insertion adds one rotation and a pair of new coordinates adds three directions. The two leftover columns share a rotation in four dimensions, contributing $a(4)-a(2)=5$ more. The rank increases from six to $6+1+3+5=15$, exactly $N-R$. Appendix~\ref{sec:network} proves the count for every profile.

\paragraph{Local and global information.}
A flow law may take different values on separate components of a balance level. In a square chain of depth at least two, take a nonzero smooth bump $\psi$ compactly supported inside the positive definite cone. Then
\[
 \operatorname{sgn}(\det W_1)\,\psi(C_1)
\]
is a smooth law when extended by zero at singular $W_1$. The support condition forces $W_1$ to be invertible wherever the bump is nonzero. Right multiplication of $W_1$ by a reflection fixes every balance and reverses the sign. Thus there need not be one global function of $C$ representing a law.

\section{The induction on depth}\label{sec:reduction}

\begin{figure}[ht]
\centering
\includegraphics[width=\textwidth]{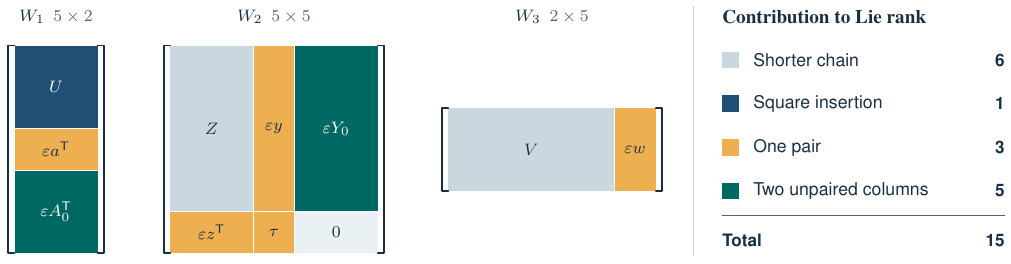}
\caption{\textbf{Building $(2,5,5,2)$ from $(2,4,2)$.} The shorter factors are $Z,V$. Inserting a square factor $U$ adds one independent angular direction. Of the three extra rows of $W_1$, the row $\eps a\T$ pairs with the last row of $W_2$ through the fixed entry $\tau$. Its coordinates $(a,y,z,w)$ supply three directions. The remaining two rows $\eps A_0\T$ and corresponding columns $\eps Y_0$ supply five under a common rotation. This is the slice $T_1=T_0=0$ in~\eqref{eq:blocks}. Counts refer to the limiting system in Appendix~\ref{sec:wide}.}
\label{fig:blocks}
\end{figure}

We prove Proposition~\ref{prop:generic} by induction on the number of factors. All widths are at least two here, and Appendix~\ref{app:scalar-end} lists the changes for one scalar end. The shorter chain supplies the base directions. We must generate enough additional directions while its velocity vanishes. We call these additional directions \emph{vertical}. Picture the shorter factors $Z,V$ in Figure~\ref{fig:blocks} as fixed for a moment. The new block $U$ and the added rows and columns must move independently to the extent permitted by the balances.

Proposition~\ref{prop:rotation} states the required independence for a family of linear equations. Appendix~\ref{sec:network} derives these equations from the rectangular network and proves the induction step conditional on the proposition. Appendices~\ref{sec:transport}--\ref{sec:copies} prove it using only the assertion for a shorter chain.

\subsection{The shorter chain and a square insertion}\label{sec:shorter}
Depth one is immediate, since the gradients are all constant matrix fields.
Assume generic Lie equality for every chain of depth $L-1$ with widths at least
two. Write a shorter tuple as $\theta=(Z,V,\ldots)$ with input width $p$ and
output width $q$. Let
\[
 Z\in\R^{d\times p},\qquad V\in\R^{c\times d}\ \text{if present},
 \qquad d\le p+c\ \text{when $V$ is present}.
\]
The width restriction on $d$ will follow by a reduction in the next section.
Use $Y_H$ for the shorter generators, $H\in\R^{q\times p}$, and $X=Y_H Z$.
If $Q$ is the product after $V$, possibly the identity, then
\begin{equation}\label{eq:short}
 P=Q\T H,\qquad X=V\T P,\qquad Y_H V=P Z\T .
\end{equation}
With $Z$ alone put $X=H$. Thus $X=D_0H$ where $D_0$ is the transpose of the
product following $Z$. We can prescribe the columns of $X$ independently in
$E=\im D_0\subseteq\R^d$. The space $E$ is independent of $Z$ and has dimension
at least two generically, since the subsequent matrices can preserve two
coordinate directions.

Insert an invertible $p\times p$ layer $U$ before $Z$. Use the control $HU\mT$
in the enlarged chain, a smooth combination of its generators. In every layer
following $U$ the extra $U\T$ cancels $U\mT$, so the velocity of $\theta$ is
exactly $Y_H$. In the new layer one gets
\begin{equation}\label{eq:ins}
 \dot U=Z\T X U\mT,\qquad
 \frac{\dd}{\dd t}(UU\T-Z\T Z)=0 .
\end{equation}
Select $UU\T-Z\T Z=\lambda I_p$ with $\lambda>0$, and write
\begin{equation}\label{eq:metrics}
 B=\lambda I_p+Z\T Z,\qquad S=\lambda I_d+ZZ\T .
\end{equation}
On this invariant level, $U\mT=B^{-1}U$. The plus equation in~\eqref{eq:two}
therefore gives the exact dynamics of $U$. The minus equation will describe
extra columns created by widening the new hidden layer.

\subsection{Frame equations and the vertical algebra}\label{sec:frame}
A \emph{frame} of size $n$ is an invertible real matrix $\Phi\in\GL(n,\R)$.
Attach to each base field $Y_H$ a finite list of linear equations
$\dot\Phi_\ell=M_{\ell,H}(\theta)\Phi_\ell$, using the same $H$ throughout.
A Lie word in the resulting fields again has base independent of the frames and
frame velocities of this form. For fields over base fields $A,B_0$ with one
matrix coefficient each, the coefficient in their bracket is
\begin{equation}\label{eq:bracket}
 A M_{B_0}-B_0 M_A-[M_A,M_{B_0}],\qquad [M,N]=MN-NM .
\end{equation}
The minus sign follows by differentiating left multiplication of a frame.

At fixed $\theta$, take all finite real linear combinations of the lifted words
whose base value is zero. Their tuples of matrices $\dot\Phi_\ell\Phi_\ell^{-1}$
form the \emph{vertical algebra} $\vv(\theta)$.
They are independent of the actual invertible frames. In~\eqref{eq:bracket},
two such combinations with coefficients frozen at the point have zero base
derivative terms there, proving closure under matrix commutators.
A change $\Phi\mapsto T(\theta)^{-1}\Phi$ conjugates vertical values by $T^{-1}$
because the base velocity vanishes. If a moving symmetric form $G(\theta)$
makes $\Phi\T G\Phi$ invariant, all vertical matrices for $\Phi$ lie in
\[
 \so(G)=\{A:A\T G+GA=0\}.
\]
For definite $G$ this is conjugate to the ordinary skew matrices $\so(n)$.

\begin{proposition}[Independent rotations]\label{prop:rotation}
Under the shorter-chain hypothesis above, attach two frames of sizes $p,d$ by
\begin{equation}\label{eq:two}
 \dot\Phi_+=M_+\Phi_+,\qquad \dot\Phi_-=M_-\Phi_-,\qquad
 M_+=Z\T X B^{-1},\qquad M_-=X Z\T S^{-1}.
\end{equation}
For generic $\theta$ and all but finitely many $\lambda>0$,
\begin{equation}\label{eq:vertical}
 \vv=\so(B^{-1})\oplus\so(S^{-1}).
\end{equation}
If $V$ is present and $d=p+c$, one may also attach any finite number $j$ of
frames on $\R^p\oplus\R^c$, each evolving columnwise by
\begin{equation}\label{eq:pair}
 \dot z=P\T w,\qquad
 \dot w=P B^{-1}\bigl((\lambda+\mu)z+Z\T V\T w\bigr).
\end{equation}
At a generic $(\theta,\lambda)$ with $\lambda>0$ and $[-Z,V\T]$ invertible, one can choose arbitrarily small
positive parameters $\mu_1,\ldots,\mu_j$, one per frame, so that the enlarged
vertical algebra is the direct sum in~\eqref{eq:vertical} plus one independent
$\so(G_{\mu_i})$ per frame. Each $G_{\mu_i}$ is a definite symmetric form, specified in~\eqref{eq:q}.
\end{proposition}

The inclusions for the first two frames follow immediately from
$\dot B=M_+B+BM_+\T$ and $\dot S=M_-S+SM_-\T$.
For instance $\Phi_+\T B^{-1}\Phi_+$ is invariant. The work in the proposition
is to produce all allowed rotations and to separate their actions.
Surjectivity onto each factor alone would still allow two frames to rotate
in synchrony.

\paragraph{How the frames enter.}
The first frame represents the inserted square layer. When the next layer also widens,
pair each new coordinate there with one at the first layer and use a separate
copy of~\eqref{eq:pair} for each pair. The second frame acts on one vector for
each unpaired extra coordinate at the first layer.

\section{Realizing the rotations in a rectangular network}\label{sec:network}
Write the target widths as $(p,r,s,\ldots)$, with next width $c$ if $s$ is hidden.
Here $p$ is the target input width. We will use Proposition~\ref{prop:rotation}
with shorter input $\min(p,r)$. Write $D_{\rm sh}$ for $N-R$ in the shorter chain.
In Appendices~\ref{sec:network} and~\ref{app:drift}, $m$ counts unpaired coordinates, distinct from the number $m$ of steps per presentation in Sections~\ref{sec:order}--\ref{sec:refine}.

\paragraph{Removing excess width.}
At a hidden vertex of width $u+v$ between neighbors of widths $u,v$, append
$\ell$ zero incoming rows and $\ell$ zero outgoing columns.
Formula~\eqref{eq:grad} preserves this subspace, since the velocity of each added
row or column contains its zero counterpart. The restricted system is the
original one. In the enlarged profile $N$ and $R$ both increase by
\[
 \ell(u+v)=b(u+v+\ell)-b(u+v)-b(\ell).
\]
Neither neighbor can have positive excess before or after the change.
Thus $D$ is unchanged. For a lower bound we may reduce any vertex wider than
its neighbors combined to their sum, then restore the extra coordinates this way.

\subsection{The first hidden layer is no wider than the input}\label{sec:narrow}
Let $r\le p$. If $s$ is hidden set $d=\min(s,r+c)$ and reduce $s$ to $d$ as
above. If it is the output set $d=s$. Take the shorter chain $(r,d,\ldots)$.
Insert $U$ of size $r$ by~\eqref{eq:ins}, using $r$ as the input width
in~\eqref{eq:metrics}--\eqref{eq:two}. Fix a shorter tuple $\theta$ and a positive
$\lambda$ satisfying both the induction hypothesis at $\theta$ and the generic
conditions of Proposition~\ref{prop:rotation}. Initialize $U=B^{1/2}$.
The lifted fields project onto the shorter fields, and the first vertical
projection adds $a(r)$ independent velocities in $U$. On $UU\T=B$ all these
brackets are brackets of the restricted network fields.

For $p>r$ write $W_1=[U,L_0]$ and evaluate at $L_0=0$.
The controls $[HU\mT,0]$ and all their brackets are independent of $L_0$ and
leave it fixed. At $L_0=0$ the controls $[0,K]$ have only the velocity
$\dot L_0=F_{\rm sh}\T K$, where $F_{\rm sh}$ is the shorter product.
Bracketing with a lifted word combination differentiates this velocity along the
shorter component. All other components still vanish there, since they vanish
on the entire slice for $[0,K]$ and the first subsystem is independent of $L_0$.

Input rotations leave the shorter balances fixed. By induction, for every
$\Omega\T=-\Omega$ the shorter velocity $(Z\Omega,0,\ldots)$ has a lift
in the Lie span. The differentiated velocity is then $-\Omega F_{\rm sh}\T K$.
As $F_{\rm sh}\ne0$ generically, each extra column can attain a nonzero vector
and all of its skew multiples, which span $\R^r$. This adds $r(p-r)$ directions.
The total increase $a(r)+r(p-r)=rp-b(r)$ equals $D-D_{\rm sh}$ for the
reduced target, as desired.

\subsection{The first hidden layer is wider than the input}\label{sec:wide}
Let $r=p+k$ with $k>0$. If $s$ is hidden, first reduce it to at most $r+c$.
Use $s$ for this reduced width. Put
\begin{equation}\label{eq:split}
 d=\begin{cases}\min(s,p+c)&\text{if $s$ is hidden},\\ s&\text{if $s$ is output},
 \end{cases}
 \qquad j=s-d,\qquad m=k-j.
\end{equation}
Then $0\le j\le k$ and $j>0$ requires $d=p+c$. The shorter chain is
$(p,d,\ldots)$. Relative to the square insertion it needs $k$ more first
coordinates and $j$ more second coordinates. Pair each new second coordinate
with one new first coordinate. This leaves $m$ unpaired first coordinates.

In Figure~\ref{fig:blocks} the split is $k=3$, $d=4$, $j=1$, $m=2$. In general $m$ can exceed $d$. The stabilizer calculation below covers that case as well.

\paragraph{Coordinates for the limit.}
Choose a shorter point $\theta$ and $\lambda>0$ satisfying the shorter generic
rank and Proposition~\ref{prop:rotation}. For $j>0$ fix the parameters of that
proposition and let $\Delta=\diag(\tau_1,\ldots,\tau_j)$, $\tau_i=\sqrt{\mu_i}$.
For $\eps>0$ use the invertible affine coordinates
\begin{equation}\label{eq:blocks}
 W_1=\begin{pmatrix} U\\ \eps A_1\T\\ \eps A_0\T\end{pmatrix},\qquad
 W_2=\begin{pmatrix}
 Z&\eps Y_1&\eps Y_0\\
 \eps Z_1\T&\Delta+\eps T_1&\eps T_0
 \end{pmatrix},\qquad
 W_3=[V,\eps W'] .
\end{equation}
Here $A_1,Y_1,Z_1,T_1,W'$ have $j$ columns and respectively $p,d,p,j,c$ rows.
The matrices $A_0,Y_0,T_0$ have $m$ columns and $p,d,j$ rows.
Omit empty blocks and omit $W_3$ when $s$ is output.
All later factors are unchanged. The parameter $\eps$ scales only the indicated blocks, leaving
the core factors and the diagonal coupling $\Delta$ at order one.

Use the output control $HU\mT$ near an invertible $U$.
For $V$ present the first three unscaled velocities from~\eqref{eq:grad} are
\[
 W_2\T W_3\T P U\mT,\qquad W_3\T P U\mT W_1\T,\qquad
 P U\mT W_1\T W_2\T .
\]
The factors $W_3\T P=\binom{X}{\eps (W')\T P}$ and
$U\mT W_1\T=[I,\eps U\mT A_1,\eps U\mT A_0]$ show why the lower right blocks
of $\dot W_2$ are $O(\eps^2)$. Every other scaled block velocity has at least
one factor of $\eps$ before division. Appendix~\ref{app:blocks} gives the full
expansions. All transformed fields extend smoothly to $\eps=0$, where the base is
the shorter chain with the square insertion, and $\dot T_1=\dot T_0=0$.

\paragraph{Unpaired columns.}
At $\eps=0$, corresponding columns $(a,y)$ of $(A_0,Y_0)$ satisfy
\begin{equation}\label{eq:unpaired}
 \dot a=U^{-1}X\T y,\qquad \dot y=XU\mT a.
\end{equation}
In view of~\eqref{eq:ins}, $\dd(Ua-Z\T y)/\dd t=0$.
On the level $Ua=Z\T y$ with $UU\T=B$, one has
$\dot y=XB^{-1}Z\T y=X Z\T S^{-1}y$ since $SZ=ZB$.
This is precisely the minus frame acting on $m$ columns.

\paragraph{Paired columns.}
For columns $(a,y,z,w)$ of $(A_1,Y_1,Z_1,W')$ and corresponding $\tau>0$,
the limiting equations are
\begin{equation}\label{eq:columns}
 \begin{aligned}
 \dot a&=U^{-1}P\T(Vy+\tau w), & \dot y&=XU\mT a,\\
 \dot z&=P\T w, & \dot w&=P(z+\tau U\mT a).
 \end{aligned}
\end{equation}
We may impose the two linear constraints
\begin{equation}\label{eq:constraints}
 Ua=Z\T y+\tau z,\qquad Zz+\tau y=V\T w .
\end{equation}
In the derivative of the first difference, $Z\T XU\mT a$ cancels and $P\T V=X\T$.
In the second, $ZP\T w$ cancels $\dot V\T w$, and
$X(z+\tau U\mT a)=V\T\dot w$. Put
\begin{equation}\label{eq:ab}
 \alpha=V\T w-Zz,\qquad \beta=Z\T\alpha+\mu z,\qquad \mu=\tau^2.
\end{equation}
The constraints give $y=\alpha/\tau$ and $a=U^{-1}\beta/\tau$.
Consequently $\dot w=P(z+B^{-1}\beta)$, exactly~\eqref{eq:pair}.

\paragraph{Counting independent velocities.}
Together with $UU\T=B$ and $T_1=T_0=0$, the unpaired relation $Ua=Z\T y$ and paired constraints~\eqref{eq:constraints} define a smooth
invariant submanifold of the limit system. Indeed $U=B^{1/2}O$ with $O$ orthogonal,
and the eliminated columns depend smoothly on the shorter point, $U$, the
unpaired $y$'s and the paired $(z,w)$'s. Passing from a frame to specified
columns by $\Phi\mapsto\Phi A$ for a fixed matrix $A$ intertwines the fields and
therefore their brackets. This works for any number of columns, even more
than the size of the frame. We initialize $U=B^{1/2}$ and may choose each
other frame initially equal to the identity.

Projection onto $\theta$ has rank $D_{\rm sh}$ by induction. Over zero shorter
velocity, Proposition~\ref{prop:rotation} gives the following independent actions.
\begin{itemize}
 \item The action on the invertible $U$ contributes $a(p)$ directions, since only the zero matrix annihilates $U$.
 \item Each paired $(z,w)$ can be chosen nonzero. Rotation for its definite
 metric contributes $d-1$ directions, the orthogonal complement of the vector.
 \item Choose the $m$ unpaired columns to span dimension $\min(d,m)$.
 Their stabilizer in $\so(S^{-1})$ consists of rotations on the metric
 complement of their span. Thus the contribution is
 \[
 a(d)-a((d-m)_+)=md-b(m)+b((m-d)_+).
 \]
\end{itemize}
The resulting increase over $D_{\rm sh}$ is at least
\begin{equation}\label{eq:increase}
 a(p)+j(d-1)+md-b(m)+b((m-d)_+).
\end{equation}
For comparison the parameter and balance counts change by
\begin{align*}
 \Delta N&=p(p+k)+(d+j)(p+k)-dp+jc,\\
 \Delta R&=b(p+k)-b((m-d)_+)+b(d+j)-b(d).
\end{align*}
If $s$ is the output, omit $jc$ and the zero second-balance difference.
Otherwise the second vertex has zero excess in both profiles.
The excess at $c$, if hidden, stays fixed since $j=0$ or $c<d$.
Subtracting gives~\eqref{eq:increase} plus $j(p+c-d)$, which vanishes whenever
$c$ occurs. Hence the limiting rank is at least $D$. This calculation uses only the rank of the projected motion in the independent coordinates. It does not assume that the balance map stays regular in the limit.

A finite witnessing minor persists at some $\eps>0$ by smooth extension.
There the coordinate change is invertible and the chosen fields are smooth
combinations of the true network gradients. Restoring any removed zero rows and
columns preserves the lower bound. This completes the induction step conditional
on Proposition~\ref{prop:rotation}.

\section{Transport and a singular parameter}\label{sec:transport}
We turn to the two frames in~\eqref{eq:two}. Varying $\lambda$ serves two
purposes. As $\lambda$ approaches $-\|Z\|_{\rm op}^2$ from below, we can see
a concrete rotation in each frame, with different speeds. At positive infinity the moving
metrics become scalar after rescaling and the limit algebras acquire useful
symmetries. We transfer dimensions between these regimes using rationality.

\subsection{Finite elimination and transport}\label{sec:rational}
We give the details for a finite family of frame equations over the shorter
fields with coefficients rational in the base and scalar parameters. A word
is represented by its base value together with its frame matrices, using
$\dot\Phi\,\Phi^{-1}$. The resulting column has finitely many entries,
regardless of word length. The base part does not depend on the scalar parameters.

\begin{lemma}[Vertical spaces in a rational family]\label{lem:transport}
Generically, the vertical algebra and each of its projections are subspaces of
constant dimension depending rationally on the base and parameters.
Along a generating flow they are transported by conjugation on any such
constant-rank neighborhood.
For a single parameter $\lambda$, each projection has a limit as
$\lambda\to+\infty$ at generic fixed base, of the same dimension and rational in
the base. If its generator matrices tend to zero, the differential of the limit
subspace vanishes along the base generators.
\end{lemma}
\begin{proof}
Take a finite maximal independent list of joint columns over the rational
function field. All larger minors with further words vanish identically.
Take the controls $H$ from a fixed matrix-unit basis. There are then finitely many initial denominators. By~\eqref{eq:bracket}, all words can have poles only at zeros of those denominators. Where these denominators and a witnessing minor are nonzero,
the list spans the actual evaluation. Eliminate its base rows, project and take
independent columns, shrinking the open set by finitely many more minors.
This gives rational bases. At a generic fixed base each required nonzero
polynomial in $\lambda$ excludes only finitely many scalars. Indeed it suffices
that one nonzero coefficient in each polynomial remain nonzero.

On the resulting open set the joint evaluation is a smooth involutive
distribution. A local basis consists of ordinary words and the product rule
keeps brackets of sections within it. The local Frobenius theorem implies that
each generator flow preserves the distribution. Its base component is independent
of the frames. A frame evolves by left multiplication by a propagator $G(t)$,
so a vertical matrix $A$ is carried to $G(t)AG(t)^{-1}$. Projecting gives the
same statement on each factor.

For the limit, represent an $h$-dimensional subspace by the line of its exterior
product $v_1\wedge\cdots\wedge v_h$ for a basis $v_i$.
The coordinates of this product are the $h$-row minors of the basis matrix,
called Pl\"ucker coordinates. Clear denominators to get a polynomial vector
$k(\theta,\lambda)$. Divide by the highest power of $\lambda$ appearing.
Where the leading coefficient vector is nonzero this gives a smooth extension
in $1/\lambda$ down to zero. A nonzero coordinate supplies a chart in which
basis entries are ratios of minors, by row elimination. Hence the limit is a
rational subspace of dimension $h$, and convergence in that chart is locally
smooth in the base. The zero-dimensional case is immediate.

Differentiate conjugation transport at time zero. If $\mathfrak k_\lambda$ denotes the
projected subspace, its derivative along $Y_H$, viewed as a linear map from
$\mathfrak k_\lambda$ to the ambient matrix space modulo $\mathfrak k_\lambda$, sends
$A\in \mathfrak k_\lambda$ to $[M_H,A]\bmod \mathfrak k_\lambda$.
To see this description directly, write the transported basis vectors as
$G(t)A_iG(t)^{-1}$ with $G(0)=I$ and $\dot G(0)=M_H$. Their derivatives represent the change of the basis modulo motion inside the span. These derivatives tend to zero on convergent bases if $M_H$ does. Smooth extension proves the assertion.
\end{proof}

For~\eqref{eq:two}, $M_\pm=O(\lambda^{-1})$ at positive infinity.
Let $\mathfrak k(\theta)$ denote either limiting projection.
Bracket closure passes to the limit by taking convergent local bases, and
$\lambda B^{-1},\lambda S^{-1}$ tend to identity matrices.
Thus $\mathfrak k$ is a Lie subalgebra of ordinary skew matrices.
In any subspace chart its coordinate functions have zero derivatives along
all shorter fields, hence also along their brackets. By induction on depth,
\begin{equation}\label{eq:tangent}
 \dd \mathfrak k(\ker DC_{\rm sh})=0
 \quad\text{generically,}
\end{equation}
where $C_{\rm sh}$ is the shorter balance map. Our next step proves that each of these limiting algebras is nonzero.

\subsection{A pair of simple rotations at the pole}\label{sec:pole}
A \emph{simple rotation} is a skew matrix supported on a two-plane, acting
there with speed $\ell>0$ and vanishing on its orthogonal complement.
It is orthogonally conjugate to $\ell(E_{12}-E_{21})$.
We allow $\lambda<-\|Z\|_{\rm op}^2$ in the rational frame equations.
Both moving forms are then negative definite. We use only the ranks and speeds obtained from these equations. A negative definite value of $B$ cannot equal $UU\T$ for a real invertible $U$.

\begin{lemma}[Rotations with different speeds]\label{lem:pole}
Choose a shorter point from the dense ordinary open set specified below.
Let $\sigma>0$ be the largest singular value of $Z$. Normalize the frames by
$T_+^{-1},T_-^{-1}$ on the left, where $T_+=(-B)^{1/2}$ and $T_-=(-S)^{1/2}$.
As $\lambda$ tends to $-\sigma^2$ from below, there exist vertical pairs in the
normalized frames tending to two simple rotations of speeds $0<\ell_+<\ell_-$.
In particular both projections have positive generic dimension.
\end{lemma}
\begin{proof}
Choose $Z$ with simple positive top singular value and unit singular vectors
$u,v$ on the left and right. Write $t=\sqrt{-\lambda-\sigma^2}$.
A normalized coefficient is
$\mathcal N=T^{-1}MT-T^{-1}(Y_H T)$ with $T=T_+$ or $T_-$.
It is skew because the preserved form has become $-I$.
Set $A=Z\T X$ or $XZ\T$, respectively. At the evaluation point work in an
orthonormal eigenbasis for $T$ with eigenvalues $t_1=t,t_2,\ldots$.
Differentiating $T^2$ at fixed $\lambda$ gives
$(t_i+t_j)(Y_H T)_{ij}=-(A_{ij}+A_{ji})$, so
\begin{equation}\label{eq:normalized}
 \mathcal N_{ij}=\frac{-A_{ij}/t_j+A_{ji}/t_i}{t_i+t_j}.
\end{equation}
All other $t_i$ stay bounded away from zero. Thus
$\mathcal N=t^{-1}L_H+O(1)$ with a remainder smooth in $(\theta,t)$ down to zero.
For this smoothness one may separate the simple top spectral projector and use
a smooth orthonormal frame on its complement. The positive definite square root
there is smooth even if lower singular values repeat, as also follows by
inverting the linear map $D\mapsto TD+DT$ on that complement.

The leading matrices connect only the top vector to its complement.
For $s=Xv$, let $\Pi_{v^\perp},\Pi_{u^\perp}$ be orthogonal projections.
The top columns in~\eqref{eq:normalized} give
\begin{equation}\label{eq:L}
 \begin{aligned}
 L_{+,H}v&=-(\sigma^2 I-Z\T Z)^{-1/2}_{v^\perp}\Pi_{v^\perp} Z\T s,\\
 L_{-,H}u&=-\sigma(\sigma^2 I-ZZ\T)^{-1/2}_{u^\perp}\Pi_{u^\perp}s ,
 \end{aligned}
\end{equation}
with each inverse square root taken only on the indicated complement.

Choose two \emph{constant} controls giving base fields $A_0,Y$ whose $Z$
velocities at this point are $rv\T,sv\T$, where
\[
 r,s\in E,\qquad u\T r\ne0,\qquad u\T s=0,\qquad Z\T s\ne0.
\]
Indeed $\dim E\ge2$ and $Z$ varies independently of $E$.
Take the two largest singular values positive and simple and the first
two left singular covectors independent on $E$. This holds on a dense ordinary open set
of singular frames, so we may impose any finite list of nonempty Zariski
open conditions at the same time. Choose $s$ killed by the first covector and seen by the
second. Both leading matrices for $Y$ are simple rotations.
Write $s_i$ for the components of $s$ on the other active left singular vectors
and $s_0$ for its projection onto $\ker Z\T$. Their squared speeds are
\begin{equation}\label{eq:speeds}
 \ell_+^2=\sum_{i\ge2}\frac{\sigma_i^2s_i^2}{\sigma^2-\sigma_i^2},
 \qquad
 \ell_-^2=\sum_{i\ge2}\frac{\sigma^2s_i^2}{\sigma^2-\sigma_i^2}+\|s_0\|^2 .
\end{equation}
In particular $\ell_-^2-\ell_+^2=\|s\|^2>0$.

We still have to cancel the base velocity. In variables $(\theta,t)$ the base
derivative at fixed $\lambda$ is
\[
 Y_H\big|_t-\frac{c_H}{t}\partial_t,\qquad c_H=\sigma u\T Xv ,
\]
because the simple singular value has derivative $u\T Xv$.
For $t^{-k}g(\theta,t)$ with $g$ smooth, the coefficient at order $t^{-k-2}$
is $k c_H g(\theta,0)$. Formula~\eqref{eq:bracket} now bounds the pole order
for a word of length $b$ by $2b-1$, with a smooth remainder after clearing this
power. Indeed a base derivative increases the bound by two, and a commutator
adds the two bounds. Each base word is independent of $\lambda$.

Write $L_H=(L_{+,H},L_{-,H})$.
The coefficient of $t^{-3}$ in the lifted $[A_0,Y]$ is $c_{A_0}L_Y-c_Y L_{A_0}$.
For $\ad_{A_0}^{m}Y$ with $m\ge1$, the coefficient of $t^{-(2m+1)}$ is
\begin{equation}\label{eq:pole-order}
 (2m-1)!!\,c_{A_0}^{m-1}(c_{A_0}L_Y-c_Y L_{A_0}).
\end{equation}
Indeed, when passing from $m$ to $m+1$, the derivative of the preceding leading power contributes a factor $(2m+1)c_{A_0}$. The opposite base derivative acts on the coefficient
of $A_0$, so has order at most three. The matrix commutator is at least one
power lower than the target order. Only differentiation of the preceding
leading power contributes. This proves~\eqref{eq:pole-order} by induction.
At the chosen point $c_Y=0$ and $c_{A_0}\ne0$.

Take $m$ larger than all lengths in a finite list of words forming a basis of
the evaluated shorter span. Subtract their lifts with constant coefficients
chosen to kill the entire base value of $\ad_{A_0}^mY$.
The coefficients are independent of $\lambda$, so the leading pair survives.
Multiplying this vertical combination by
$t^{2m+1}/((2m-1)!!\,c_{A_0}^{m})$ gives the asserted limit.
The conjugations are invertible for $t>0$, and the generic rank conditions
exclude only finitely many $\lambda$ at the selected base. In particular neither projection can be generically zero, because both limits are nonzero on this sequence of generic parameters.
\end{proof}

\section{Why each projection is full}\label{sec:projections}
The limiting subalgebra $\mathfrak k$ is now nonzero.
In addition to~\eqref{eq:tangent} it is equivariant under orthogonal changes of
basis at its vertex, including reflections. For the plus frame the input change
$Z\mapsto ZO\T$ relabels $H\mapsto HO\T$ and conjugates $M_+$ by $O$.
For the minus frame at a hidden vertex, $Z\mapsto OZ$, $V\mapsto VO\T$
conjugate $M_-$ by $O$ and preserve the base family. When $Z$ is the last
layer, use $H\mapsto OH$. The same equivariance holds for the vertical
projections, hence for their rational limits.

At an endpoint vertex all shorter balances are unchanged by the rotations.
Differentiating equivariance and using~\eqref{eq:tangent} gives
$[\so(n),\mathfrak k]\subseteq \mathfrak k$ there, with $n$ the frame size. Thus $\mathfrak k$ is invariant
under conjugation by the determinant-one orthogonal group $\SO(n)$, generated by plane rotations.
At a hidden vertex a general rotation conjugates $C_1$ and can move the
balance value. Our next step obtains enough symmetries in an eigenbasis of
$C_1$ by passing through a repeated eigenvalue.

\subsection{Continuation along a regular path}\label{sec:continuation}
We record why zeros of a rational representative cause no problem.
For a polynomial vector $k$, write $[k]$ for the line it spans where $k\ne0$.
In this subsection $k(x)\wedge k(y)$ is the exterior product of two
\emph{vectors of coordinates}. It vanishes exactly when the two vectors are
dependent. For Pl\"ucker vectors this exterior product is taken in the space
of Pl\"ucker coordinates itself.

\begin{lemma}[Nearby endpoints with equal values]\label{lem:continuation}
Let $F_0$ be a real polynomial map of maximal differential rank $b$ and let
$k$ be a nonzero polynomial vector, possibly complex-valued.
Suppose $\dd[k]$ kills $\ker DF_0$ generically. Consider a path $x(s)$,
$0\le s\le1$, of regular points with $F_0$ constant and $\im DF_0$ a fixed
subspace along the path. For $x',y'$ sufficiently close to $x(0),x(1)$,
respectively, with $F_0(x')=F_0(y')$ and $k(x'),k(y')\ne0$,
one has $[k(x')]=[k(y')]$.
\end{lemma}
\begin{proof}
Each coordinate of $k\wedge\dd k$ is a one-form. Appending its row to $DF_0$
gives vanishing $(b+1)$-minors generically, hence identically by polynomiality.
At every regular point with $k\ne0$ this recovers the derivative assertion.

Choose a linear map $\pi$ to $\R^b$ that is an isomorphism on the common
differential image. Put $b_0=\pi F_0$ and let $U$ be the open set where
$Db_0$ is onto. It contains the path and $\ker Db_0=\ker DF_0$ on $U$.
The set
\begin{equation}\label{eq:pairs}
 \mathcal M=\{(x,y)\in U\times U:b_0(x)=b_0(y)\}
\end{equation}
is a real analytic manifold because the defining equation is a submersion
in the first variable. Its connected component containing $(x(0),x(s))$
contains diagonal points $(x,x)$ arbitrarily close to $(x(0),x(0))$ with
$k(x)\ne0$. This follows from density and openness of the component in
$\mathcal M$.

Near one such diagonal point, choose submersion coordinates for $b_0$ with
connected local fiber slices and $k\ne0$. The derivative assertion makes
$[k]$ constant on each slice. Consequently $k(x)\wedge k(y)=0$ on a relative
open set of the component. The real analytic identity theorem extends this
identity throughout the component, including a relative neighborhood of
$(x(0),x(1))$. All sufficiently close equal-$F_0$ pairs belong to it.
The argument allows $k$ to vanish along the entire original path.
\end{proof}

\subsection{Sign changes at the first hidden vertex}\label{sec:hidden}
Suppose $V$ is present and consider the minus projection of size $d$.
Let $k$ be a cleared polynomial Pl\"ucker vector for $\mathfrak k$.
Our aim is to find an oriented frame in which the generic subalgebra is
invariant under changing the signs of any pair of coordinate axes.
To obtain a real family with a convenient spectrum, substitute
$V=\ii W$ with $W$ real in the polynomial identities, using ordinary transpose.
The resulting real balance map $C'$ begins with
\begin{equation}\label{eq:substitution}
 C'_1=ZZ\T+W\T W,\qquad C'_2=-WW\T-W_3\T W_3
 \quad\text{if the second balance occurs}.
\end{equation}
Here $W_3$ denotes the third \emph{shorter} factor.
The maximal rank is unchanged. The complex linear substitution is invertible,
the Jacobian obeys the chain rule, and a nonzero complex polynomial cannot
vanish on all real tuples. The derivative minors from
Lemma~\ref{lem:continuation} remain identities for the substituted $k$ and $C'$.
We can thus use the real domain of~\eqref{eq:substitution}, allowing complex
subspaces of the same dimension wherever the Pl\"ucker vector is nonzero. Skew symmetry and bracket closure hold generically after
substitution, since in a Pl\"ucker chart they are rational identities.
For each fixed real orthogonal change of basis, equivariance also holds wherever
both Pl\"ucker vectors are nonzero, by clearing the proportionality identity.

Use the connected real analytic parameter space
\begin{equation}\label{eq:svd}
 [Z,W\T]=O\,\diag(t_1,\ldots,t_d)\,T,\qquad
 O\in\SO(d),\quad t_i>0,\quad
 T=[I_d\ \ 0]R_0 ,
\end{equation}
where $R_0\in\SO(p+c)$ and the later matrices are arbitrary and real. This is where $d\le p+c$ enters.
The image contains a real open set by singular value decomposition. For
$d=p+c$ the open set of positive determinant suffices, and for $d<p+c$
one can adjust the orientation of an unused row. We allow all permutations
and coincidences of the $t_i$. Polynomial identities on the image of any
open parameter neighborhood extend to the entire parameter space by
real analyticity.

Fix two indices, make their $t_i$ equal, and take all other $t_i$ distinct
from each other and from that pair. We verify three facts.
\begin{enumerate}
\item \emph{There is a regular point of $C'$ on this locus.}
The adjoint equations are still~\eqref{eq:ann} with $W$ in place of $V$,
since both contributions involving its variation change sign.
The first unknown $A_1$ kills $Z$ and commutes with $C'_1$. Indeed $A_1ZZ\T=ZZ\T A_1=0$, and $A_2W=WA_1$ and its transpose give $[A_1,W\T W]=0$ (with $A_2=0$ when $W$ is the last factor).
Choose $T$ so the projection of $Z$ to the repeated plane has rank two
and the projection to each remaining eigenline has rank one. Each condition is a
nonempty open minor condition on $\SO(p+c)$ because $p\ge2$.
For the plane one can assign two rows to the first two columns, and for
any one eigenline one can assign its row to the first column.
The two column blocks can also each have full possible rank. These finitely
many open dense conditions hold simultaneously by connectedness and analyticity.
Thus $A_1=0$ on every eigenspace, as $A_1$ kills the projected images of $Z$.
Now $A_2 W=0$ if $A_2$ occurs. Choose the subsequent factors successively
as in Lemma~\ref{lem:rank}. Exactly the forced blocks remain in the annihilator,
since $h_1=0$. This is maximal differential rank.

\item \emph{A half turn supplies a regular path with fixed differential image.}
Rotate the repeated plane from angle zero to $\pi$, acting on $Z$ from the left
and on $W$ from the right by the inverse.
This fixes all balances and preserves regularity by equivariance.
On the target only the first component is conjugated. Every element of the
annihilator of the initial differential image has first component zero, so the
orthogonal target action fixes the annihilator pointwise. The differential
image is therefore the same throughout the path.

\item \emph{The sign symmetry persists after splitting the eigenvalues.}
The endpoints of this path are given in~\eqref{eq:svd} by $O$ and $O\Sigma$,
where $\Sigma$ changes the two chosen signs.
Perturb all the parameters, keeping the two endpoints related in this way.
Their balances stay equal. Each endpoint map has an image containing a real open set when its parameters vary over the whole connected parameter space. Neither substituted Pl\"ucker vector can vanish identically. Real analyticity therefore makes both nonzero on a dense open subset of the perturbations. Lemma~\ref{lem:continuation} gives equality of their lines.
Equivariance under $O\Sigma O\T$ now implies
\[
 \Sigma(O\T \mathfrak k O)\Sigma=O\T \mathfrak k O .
\]
Clearing the proportionality identity extends it over the connected
parameter space wherever the line is defined.
\end{enumerate}
Repeat for every pair. In the moving frame $O$ we have invariance under
all diagonal signs with product one. The conclusion used only a local path,
without assuming connectedness of the full balance fibers.

\subsection{Coordinate rotations and the exceptional dimension four}\label{sec:signs}
Let $n$ be the size of the projection. At an endpoint use a fixed oriented
frame, and at the hidden vertex use~\eqref{eq:svd}.
In either case the available sign changes act on
$J_{ij}=E_{ij}-E_{ji}$ by the characters $\epsilon_i\epsilon_j$.
Their product for two pairs is trivial on all even signs precisely when
the symmetric difference of the pairs is empty or is the whole index set.
Averaging the sign actions with these characters projects onto the corresponding
character spaces, so our invariant subspace is the sum of its intersections
with them.

All coordinate lines $\langle J_{ij}\rangle$ have the same generic intersection
dimension with the algebra. At an endpoint signed permutations in $\SO(n)$
already preserve it. At the hidden vertex an oriented signed permutation $P_0$
relabels the same tuple by
\[
 (O,\diag(t),T)\longmapsto
 (OP_0,P_0\T\diag(t)P_0,P_0\T T).
\]
The minimum intersection dimension with a fixed subspace occurs on the open
dense set where an appropriate concatenated matrix has maximal rank.
This follows from analytic minors after clearing a chart denominator.
All these finitely many minima hold simultaneously on a dense open parameter set
and are permuted transitively by relabeling. The same argument applies to
the character spaces themselves.

For $n\ne4$ each character space is a single line, including the one line
when $n=2$. Nonzero dimension therefore implies fullness. For $n=4$ the
three character spaces are the planes of complementary wedges.
If the algebra is nonzero and proper, its generic intersection with each plane
must be one line, and no coordinate line can be contained in it.
Use the oriented Hodge star on two-forms, identifying $J_{ij}$ with
$e_i\wedge e_j$. Explicitly, set
\[
 P_i=J_{1i}\quad (i=2,3,4),\qquad
 (Q_2,Q_3,Q_4)=(J_{34},J_{42},J_{23}),\qquad Q_i=*P_i .
\]
The three lines have generators $P_i+z_i Q_i$, where the $z_i$ are finite
and nonzero, possibly complex. For cyclic $(i,j,k)$ in $(2,3,4)$,
matrix multiplication gives
\begin{equation}\label{eq:hodge}
 [P_i+z_iQ_i,P_j+z_jQ_j]
 =-(z_i+z_j)P_k-(1+z_i z_j)Q_k .
\end{equation}
Closure requires $1+z_i z_j=(z_i+z_j)z_k$.
Subtracting the next cyclic equation gives $2z_j(z_i-z_k)=0$.
All three $z_i$ coincide and their square is one. Thus the only two candidates
are the fixed eigenspaces of $*$, since the moving frame is oriented.

A rational map on affine space taking values in a fixed two-point set
on a dense open subset must be constant there. Proportionality of the polynomial Pl\"ucker vector
to either fixed vector is a closed algebraic condition, and affine space is
irreducible. For the hidden vertex the union of the two conditions holds on
a Zariski dense set after the invertible complex substitution, hence on the
original tuples as well. A reflection at the vertex exchanges the two eigenspaces
of $*$, contradicting equivariance at a generic tuple and its reflected copy.
This proves that both limiting projections are full.

By Lemma~\ref{lem:transport} their dimensions are the generic dimensions at
finite $\lambda$. The two projections of~\eqref{eq:two} are therefore onto
the full metric skew algebras generically, in particular in both definite
ranges used in the argument.

\section{Separating the two frame actions}\label{sec:separate}
We now prove that the surjections just obtained are independent.
A proper Lie subalgebra projecting onto both factors would identify
quotients of them. For nonabelian rotations, a single pair of incompatible
speeds will exclude such an identification.

\subsection{A test for a common quotient}\label{sec:quotient}
Let $\mathfrak h\subseteq\mathfrak g_1\oplus\mathfrak g_2$ project onto
both factors. Put $I_1=\{x:(x,0)\in\mathfrak h\}$ and define $I_2$ similarly.
These are ideals, by bracketing with lifts of arbitrary elements.
Each $(x,y)\in\mathfrak h$ matches $x+I_1$ to $y+I_2$, giving a well-defined
isomorphism
\begin{equation}\label{eq:quotient}
 \mathfrak g_1/I_1\simeq \mathfrak g_2/I_2.
\end{equation}
If $\mathfrak h$ is proper this common quotient is nonzero.
If either factor is perfect, meaning equal to its commutator algebra,
so is the quotient. Dividing by a maximal proper ideal then gives a nonabelian
simple quotient. For a direct sum of simple and abelian algebras a surjection
to a nonabelian simple algebra uses a single simple summand. Indeed the summand
images are commuting ideals, and a nonzero image must be the whole algebra.

Here are the facts needed to apply this test to definite skew algebras.
\begin{itemize}
\item For $n=3$ or $n\ge5$, the algebra $\so(n)$ is simple. An ideal is
invariant under plane rotations and the even signs, so the coordinate-line
argument of Appendix~\ref{sec:signs} gives the entire algebra for every nonzero
ideal. For $n=4$, the two triples $\tfrac12(P_i\pm Q_i)$ in~\eqref{eq:hodge}
span commuting simple ideals, each isomorphic to $\so(3)$ by the cyclic
brackets. Thus all these algebras are perfect. The algebra $\so(2)$ is
one-dimensional and abelian.
\item A Lie isomorphism preserves the Killing form
$\kappa(A,B)=\tr(\ad_A\ad_B)$ by conjugation of the adjoint actions.
On $\so(n)$ it equals $(n-2)\tr(AB)$.
Indeed all orthogonal sign changes preserve the form and separate the
coordinate wedges, making them pairwise orthogonal. The action of
$\ad_{J_{12}}$ rotates each plane spanned by $J_{1j},J_{2j}$ for $j>2$
with unit speed and vanishes on the remaining wedges.
This computes every diagonal value by permutation.
\item For a simple rotation of speed $\ell$ the squared norm
$-\kappa(A,A)$ is $2(n-2)\ell^2$.
In dimension four the two ideals are orthogonal for $\kappa$ and its restriction
to either is its own Killing form. Each receives $2\ell^2$ because a reflection
fixing the active plane pointwise exchanges the ideals.
This is also the value in dimension three. The other simple dimensions
$a(n)$ for $n\ge5$ can agree only at equal $n$.
\end{itemize}
In particular, if two simple summands are identified by~\eqref{eq:quotient},
the corresponding components of every pair in $\mathfrak h$ have equal
negative Killing values.

\subsection{The nonabelian cases}\label{sec:nonabelian}
Suppose first that $p,d\ge3$ and that the generic vertical algebra of
the two frames is proper in the product. Choose a fixed shorter point
as in Lemma~\ref{lem:pole} satisfying the rational rank conditions.
Along a sequence of generic $\lambda<-\sigma^2$ approaching the pole,
properness and both surjections persist by finite elimination.
Normalize both frames as in that lemma. By~\eqref{eq:quotient} a simple
summand on each side must be linked by an isomorphism. There are only
finitely many pairs of summands, so on a subsequence we can keep the
two summands fixed in the normalized frames.

The vertical pairs converging in Lemma~\ref{lem:pole} have equal negative
Killing values on the linked components throughout this subsequence.
Taking the limit and using the preceding calculation forces
$\ell_+=\ell_-$, contradicting~\eqref{eq:speeds}. The argument also covers a
link from a three-dimensional rotation algebra to an ideal in dimension four.
If exactly one of $p,d$ is two, the perfect factor and the abelian factor have
no common nonzero quotient. This leaves only $p=d=2$.

\subsection{Two one-dimensional rotation algebras}\label{sec:two}
A generically proper vertical algebra would be a line projecting nontrivially
to each factor. For any nonzero vertical pair $(A_+,A_-)$ on that line put
\begin{equation}\label{eq:rho}
 \rho(\theta,\lambda)=
 \frac{-\tr(A_+^2)}{-\tr(A_-^2)} .
\end{equation}
This is the squared slope in ordinary orthonormal frames. It is independent of
the chosen nonzero pair and rational by elimination. Conjugation transport
in Lemma~\ref{lem:transport} makes $\rho$ constant along every shorter
generator at fixed $\lambda$.

At a generic shorter point, the matrix $D_0$ of Appendix~\ref{sec:shorter} has full row
rank two. Fix the initial second left and right singular vectors $u_2,v_2$ of
$Z$, with singular values $\sigma>\sigma_2>0$. Use the smooth base control
\[
 H(\theta)=D_0\T(D_0D_0\T)^{-1}u_2v_2\T .
\]
Along its local integral curve $\theta(s)$ one has
$Z(s)=Z(0)+s u_2v_2\T$ because $X=D_0H$.
The singular frames and $\sigma$ remain fixed while $\sigma_2$ becomes
$\sigma_2+s$. Shrink the time interval and choose a common open interval
of positive $\lambda$ around a generic parameter on which the line and
its rational slope are regular. This is possible by the finite nonvanishing
conditions at the starting pair. On this product neighborhood the derivative
of $\rho$ along the curve is zero, by linearity in the control.
Thus $\rho(\theta(s),\cdot)$ is the same rational function of $\lambda$ for
all these $s$, since it agrees on an interval.

At each such base point the rank conditions exclude only finitely many
$\lambda$. The pairs of Lemma~\ref{lem:pole} can be used in~\eqref{eq:rho}
because normalization preserves the traces. Formula~\eqref{eq:speeds}
has only one term per sum, hence
\[
 \lim_{\lambda\uparrow-\sigma^2}\rho(\theta(s),\lambda)
   =\frac{(\sigma_2+s)^2}{\sigma^2}.
\]
Identical rational functions cannot have different limits at this common
pole of the frame equations. This excludes the line and finishes the proof of
the two-frame assertion~\eqref{eq:vertical}.

\section{Independent rotations for additional pairs}\label{sec:copies}
Assume $V$ is present and $d=p+c$. Fix a shorter point and $\lambda>0$
with~\eqref{eq:vertical} and with $[-Z,V\T]$ invertible.
We can impose these conditions together with the shorter generic equality,
since the determinant is a nonzero polynomial in the independently varying
blocks. The base and $\lambda$ stay fixed while we select the parameters of
all copies of~\eqref{eq:pair}.

\subsection{A definite form for one copy}\label{sec:metric}
Use $\alpha,\beta$ from~\eqref{eq:ab} and put $g=B^{-1}\beta$.
Along~\eqref{eq:pair},
\[
 \dot w=P(z+g),\qquad \dot\alpha=Xg,\qquad
 \dot\beta=X\T\alpha+Z\T Xg+\mu P\T w .
\]
The evolution preserves the quadratic form
\begin{equation}\label{eq:q}
 q_\mu=\beta\T B^{-1}\beta-\alpha\T\alpha+\mu(z\T z-w\T w).
\end{equation}
In fact, since $\dot B=X\T Z+Z\T X$, half its derivative is
\begin{align*}
 &g\T X\T\alpha-\alpha\T Xg+
 g\T Z\T Xg-\tfrac12 g\T(X\T Z+Z\T X)g\\
 &\hspace{2cm}+\mu\bigl(g\T P\T w+z\T P\T w-w\T P(z+g)\bigr)=0 .
\end{align*}
By polarization this gives the moving form $G_\mu$ for a frame of solutions.

At $\mu=0$ the identities $I-ZB^{-1}Z\T=\lambda S^{-1}$ and
$B^{-1}Z\T=Z\T S^{-1}$ give
\[
 q_0=-\lambda\alpha\T S^{-1}\alpha,\qquad
 \dot\alpha=X Z\T S^{-1}\alpha .
\]
Thus $q_0$ is negative definite and the invertible base-dependent change
$(z,w)\mapsto\alpha$ identifies the equation with the minus frame.
The projected vertical algebra of one copy is full at zero. The same
finite combinations witnessing its rank have zero base value for every $\mu$,
since the base fields are unchanged. Their nonzero minor persists on a small
positive interval, as does definiteness. This proves full projection for each
copy. It uses the equation at zero directly, before the elimination involving
$1/\tau$ in Appendix~\ref{sec:wide}.

\subsection{One bracket distinguishes the copies}\label{sec:word}
We will choose each new $\mu$ so that a single vertical word combination has
different negative Killing values on the new and old simple summands.
At our fixed point choose constant controls whose values in~\eqref{eq:short}
are $P=h x\T$ and $P'=h y\T$, where $h$ is a unit vector in $\im Q\T$
and $x,y$ are orthonormal for $B^{-1}$. This is possible because $p\ge2$
and $Q$ has positive rank at our generic point. Denote their base fields by $A_0,Y$.
Choose an even integer $\ell$ larger than all word lengths in an evaluated
shorter basis. As in Lemma~\ref{lem:pole}, make $\ad_{A_0}^{\ell-1}Y$ vertical
by subtracting basis lifts with fixed coefficients.
The resulting combination works simultaneously on all frames.
Its matrix $J(\mu)$ on one copy of~\eqref{eq:pair} is polynomial in $\mu$,
by~\eqref{eq:bracket}.

To find a leading coefficient take $t=\sqrt{\mu}$ and
$D_t=\diag(I_p,tI_c)$. The coefficient matrix $M$ in~\eqref{eq:pair} obeys
\begin{equation}\label{eq:laurent}
 D_t^{-1}M D_t=
 t\begin{pmatrix}0&P\T\\ PB^{-1}&0\end{pmatrix}
 +\begin{pmatrix}0&0\\0&PB^{-1}Z\T V\T\end{pmatrix}
 +t^{-1}\begin{pmatrix}0&0\\\lambda PB^{-1}&0\end{pmatrix}.
\end{equation}
The similarity is constant in the base. In a bracket of lengths $a,b$ the base
derivatives have Laurent degree at most $\max(a,b)<a+b$. Only the iterated
matrix commutator contributes at degree $\ell$. The shorter corrections have
lower degree.

At the evaluation point further conjugate by $C_0=\diag(B^{1/2},I_c)$, using
$C_0^{-1}$ on the left. The degree-one matrices in~\eqref{eq:laurent} for the
two controls become
\[
 E_0=f h_0\T+h_0f\T,\qquad E_1=g_0 h_0\T+h_0g_0\T,
\]
where $f=(B^{-1/2}x,0)$, $g_0=(B^{-1/2}y,0)$, $h_0=(0,h)$ are orthonormal.
Then $[E_0,E_1]=fg_0\T-g_0f\T$ and $[E_0,[E_0,E_1]]=E_1$.
Since $\ell$ is even and~\eqref{eq:bracket} has a minus sign,
\[
 \lim_{t\to+\infty}t^{-\ell} C_0^{-1}D_t^{-1}J(t^2)D_t C_0=-[E_0,E_1].
\]
The limit is a rank-two rotation of unit speed. By similarity and polynomiality,
\begin{equation}\label{eq:poly}
 \tr(J(\mu)^2)=-2\mu^\ell+O(\mu^{\ell-1}),\qquad
 \det J(\mu)=O(\mu^{2\ell-1})\quad(d=4).
\end{equation}
In the second estimate the coefficient of $\mu^{2\ell}$ is zero because the
limiting rotation has rank two. These polynomial calculations use no
definiteness assumption at large $\mu$.

\subsection{Choosing the small positive parameters}\label{sec:parameters}
For $d>4$ the algebra of a copy is simple on the small interval.
Its negative Killing value for the selected element,
$-(d-2)\tr(J(\mu)^2)$, avoids any prescribed finite set except at finitely many
parameters by~\eqref{eq:poly}. For $d=4$ normalize using the definite metric
and let $a_1,a_2$ be signed frequencies in two orthogonal rotation planes.
The two Hodge components have negative Killing values $2(a_1\pm a_2)^2$,
by projection onto $\tfrac12(P_i\pm Q_i)$.
As $\tr(J^2)=-2(a_1^2+a_2^2)$ and $\det J=a_1^2a_2^2$, equality of either
component value to a prescribed $N_0$ implies
\begin{equation}\label{eq:poly4}
 \bigl(N_0+\tr(J(\mu)^2)\bigr)^2-16\det J(\mu)=0 .
\end{equation}
By~\eqref{eq:poly} the polynomial has leading term $4\mu^{2\ell}$.
Thus both component values can avoid a given finite set, regardless of how
the two ideals are labeled.

Start with the two independent frames of~\eqref{eq:vertical}.
Choose each new $\mu$ in the interval of definiteness and full projection,
avoiding all negative Killing values on the previously present simple
summands for this same word combination. The enlarged vertical algebra
projects onto the entire previous product, since every old combination still
has the same base value, and onto the full new factor. A proper relation
would link simple summands by Appendix~\ref{sec:quotient}, because the new
factor is perfect for $d=p+c\ge4$. The selected values rule this out.
This argument imposes no comparison between two ideals of a single new
copy, whose own projection is already full. Induction supplies every finite
number of copies and proves Proposition~\ref{prop:rotation}.

\begin{proof}[Conclusion of the flow part of Theorem~\ref{thm:main}]
The proposition supplies exactly the vertical actions used in
Appendix~\ref{sec:network}, with the block-multiplication identities verified in
Appendix~\ref{app:blocks}. Starting with depth one, the resulting lower bound
therefore holds for every depth when all widths are at least two, and by
Appendix~\ref{app:scalar-end} also with one scalar end.
The polynomial-minor argument of Appendix~\ref{sec:rank} (see the paragraph `A single witness suffices') and
Lemma~\ref{lem:rank} prove Proposition~\ref{prop:generic}. Lemma~\ref{lem:laws} then gives the
claimed local classification at every regular point.
\end{proof}

\paragraph{Order of choices.}
The negative $\lambda$ and $V=\ii W$ certify rational identities and ranks.
The network uses a real shorter point and a positive $\lambda$.
For that pair, the values $\mu=0$ and $\mu\to\infty$ justify selecting
finitely many fixed small positive $\mu_i$.
Only then do we send $\eps$ to zero in~\eqref{eq:blocks} to find a minor
that persists at some $\eps>0$. No joint limit or uniform choice across
shorter tuples is required.

\section{Block multiplication for the widening step}\label{app:blocks}
We give the exact unscaled velocities underlying
Appendix~\ref{sec:wide}. Write $D_\eps=\Delta+\eps T_1$ and
$A_* = A_1Y_1\T+A_0Y_0\T$. From~\eqref{eq:grad}, using the control
$HU\mT$ in the coordinates~\eqref{eq:blocks}, one obtains
\begin{align*}
 \dot W_1
 &=\begin{pmatrix}
 Z\T X+\eps^2 Z_1 (W')\T P\\
 \eps\bigl(Y_1\T X+D_\eps\T (W')\T P\bigr)\\
 \eps\bigl(Y_0\T X+\eps T_0\T (W')\T P\bigr)
 \end{pmatrix}U\mT,\\[4pt]
 \dot W_2
 &=\begin{pmatrix}
 X&\eps XU\mT A_1&\eps XU\mT A_0\\
 \eps (W')\T P&\eps^2 (W')\T P U\mT A_1&\eps^2 (W')\T P U\mT A_0
 \end{pmatrix},\\[4pt]
 \dot W_3
 &=\bigl[
 PZ\T+\eps^2 P U\mT A_*,
 \quad \eps P\bigl(Z_1+U\mT(A_1D_\eps\T+\eps A_0T_0\T)\bigr)
 \bigr].
\end{align*}
In a later layer the relevant prefix satisfies
\[
 HU\mT W_1\T W_2\T W_3\T=H Z\T V\T+O(\eps^2).
\]
It follows directly that the later fields reduce to the shorter generators
at $\eps=0$. Dividing by $\eps$ in precisely the scaled blocks gives smooth
functions of all variables on $\det U\ne0$ down to zero, with the limiting
column equations~\eqref{eq:unpaired} and~\eqref{eq:columns}.
If $s$ is output then $j=0$, $X=H$, and $W_3$ is absent.
In this case the two velocities reduce to
\[
 \dot W_1=\binom{Z\T H}{\eps Y_0\T H}U\mT,\qquad
 \dot W_2=[H,\eps H U\mT A_0].
\]

\section{Proof of the span of the balance changes}\label{app:drift}

We prove Lemma~\ref{lem:drift} for reduced profiles of arbitrary depth with all widths at least two. Appendix~\ref{app:scalar-end} covers one scalar end. The task is to vary the point of evaluation while keeping every balance fixed. There are two separate rank questions. The balance map must be a submersion at the points we construct, and the vectors $Q_H$ at those points must jointly span its target. A change of coordinates suited to one question will not in general work for the other.

\subsection{One connected set of witnesses suffices}\label{app:jet}

Let $\mathcal B=\bigoplus_{i=1}^{L-1}\Sym(n_i)$. On a reduced profile $R=\dim\mathcal B$, so regularity means that $DC$ is onto. Suppose there is a connected subset of the regular locus of \emph{one} level of $C$ on which the values of $Q_H$ for rank-one $H$ span $\mathcal B$. We claim that this suffices for the assertion in every neighborhood of a generic point.

Choose a point in the component of the regular part of this level containing the witnesses. Split the weight entries into dependent coordinates $t$ and free coordinates $z$ such that the square partial Jacobian $C_t$ is invertible. In the local coordinates $(C,z)$ the derivatives along the level are the rational vector fields
\begin{equation}\label{eq:jet}
 D_j=\partial_{z_j}-\sum_i(C_t^{-1} C_{z_j})_i\partial_{t_i}.
\end{equation}
At the chosen point, the values of $Q_H$ and all their iterated derivatives under~\eqref{eq:jet} span $\mathcal B$. Otherwise some fixed nonzero functional annihilates all of them. For any \emph{fixed} $H$, real analyticity gives vanishing of the resulting scalar function in a neighborhood within the level, hence throughout that connected component. This contradicts the witness property.

Select a finite basis from the derivative columns and keep the corresponding controls fixed. The determinant is rational in the weights. Requiring its numerator and $\det C_t$ to be nonzero gives a nonempty Zariski open set. At each such point a functional annihilating all drift values on any neighborhood within the level must annihilate the same derivative columns. This proves the claim. The initial witnesses need not all belong to the chart used for the determinant.

\subsection{The shorter profile and its balance level}\label{app:shorter-drift}

We induct on depth. At depth one the target is zero. For the longer chain write the widths as $(p,r,s,c,\ldots)$, omitting $c$ and the tail when $s$ is the output. First handle $r\ge p$. As in~\eqref{eq:split}, let
\[
 d=\begin{cases}
    \min(s,p+c)&\text{if $s$ is hidden},\\
    s&\text{if $s$ is the output},
 \end{cases}
 \qquad k=r-p,\qquad j=s-d,\qquad m=k-j .
\]
Reduction gives $0\le j\le k$ and $0\le m\le d$, since $s\le r+c$ if hidden and $r\le p+s$. If $j>0$ then $d=p+c$. The shorter profile $(p,d,c,\ldots)$ is reduced. Indeed $d$ satisfies its own inequality when hidden, and if $d<s$, then $d=p+c>c$ prevents an excess at the next vertex.

For $r<p$, use the case $r\ge p$ with the first two widths both equal to $r$ and append $p-r$ zero columns to the first factor and the control. The profile with equal first two widths is reduced. This embedding preserves the values of $C$ and $Q_H$, connectedness, and surjectivity of $DC$ because variations in the original columns remain available. Thus we need only prove the construction for $r\ge p$.

Let $Z\in\R^{d\times p}$ be the first shorter factor, followed by $V\in\R^{c\times d}$ when present and then by a tail with product $R_0$. Take $H=ax\T$ and set
\begin{equation}\label{eq:dr-symbols}
 g=R_0\T a,\qquad v=V\T g,\qquad u=Z\T v,\qquad b_x=Zx,\qquad
 \gamma=\|v\|^2,\quad \xi=\|x\|^2,\quad \nu=\|g\|^2.
\end{equation}
If $Z$ is the only factor put $v=a$ and omit $g,\nu$. The first shorter gradient is $vx\T$ and the second, when present, is $g b_x\T$. Denote the shorter drift by $Q_H^{\sh}$.

Choose a small connected regular patch $\mcP$ of a shorter balance level through a generic shorter tuple. By induction the $Q_H^{\sh}$ on this patch span the shorter target. We can make the following choices simultaneously, including the extra nonvanishing condition in Appendix~\ref{app:forms} below, by choosing the shorter tuple before restricting to its level.

\paragraph{Input rotations and varying scale.}
Small changes $Z\mapsto ZO$, $O\in\SO(p)$, preserve all shorter balances. At a generic tuple the possible $v$ form a subspace $\mathcal E$ of dimension at least two, independent of the choice of $Z$. Indeed, the subsequent factors can transmit two coordinate directions. Choose $Z$ of maximal rank with simple positive top singular value $\sigma$ and unit singular vectors $l_1,r_1$ such that $l_1$ has nonzero projection onto $\mathcal E$. Also require that $\|Z\T v\|^2/\|v\|^2$ is nonconstant for nonzero $v\in\mathcal E$. These are open dense conditions for a fixed $\mathcal E$. For the last one, two unequal positive singular values on two of its axes suffice to witness a nonscalar quadratic form. The derivative of $\sigma$ in the direction $vx\T$ is $(l_1\T v)(x\T r_1)$, nonzero for a suitable control. Since this shorter gradient is tangent to the balance level, $\sigma$ takes an interval of values on $\mcP$. We can shrink $\mcP$ so the open conditions continue to hold.

\paragraph{The column spaces of $Z$ when $j>0$.}
In this case $d=p+c$. We claim that the columns of $Z$, as the point moves on any smaller open patch, collectively span $\R^d$. The claim must also hold when the tail transmits only two directions.

First, the projection of the shorter balance tangent space onto the $Z$ block contains all matrices with columns in $\im V\T$. To see this, take a covector on $Z$ annihilating that projected space. Extend it by zeros to the later factors. It lies in the image of the adjoint balance differential. Thus its $Z$ component is $2A_1Z$ for symmetric multipliers, and all equations in~\eqref{eq:ann} after the first hold in the shorter indexing.

Work backwards from the zero final multiplier. Whenever $W_{i+1}A_i=0$, the matrix $A_i$ kills $\im W_{i+1}\T$. For $i\ge2$ the intertwining equation and its transpose give $[A_i,W_iW_i\T]=0$. Generically the positive eigenvalues of $W_iW_i\T$ are simple and each corresponding eigenvector has nonzero projection onto $\im W_{i+1}\T$. These conditions follow by choosing successive singular frames in general position as in Lemma~\ref{lem:rank}. Hence $A_i W_i=0$ and $W_iA_{i-1}=0$. This gives $VA_1=0$, also immediate when $V$ is last. The covector therefore has columns in $\ker V$, proving the inclusion by duality.

A fixed vector orthogonal to the columns of $Z$ throughout an open patch must, by differentiation, also belong to $\ker V$. But the square matrix $[-Z,V\T]$ is generically invertible. Its determinant is a nonzero polynomial in the two independently varying blocks. We impose invertibility throughout $\mcP$. It follows that $\ker Z\T\cap\ker V=0$, as required.

\subsection{Square insertion and an extra scalar}\label{app:drift-square}

Fix $\lambda>0$ and put $B=\lambda I_p+Z\T Z$, $S=\lambda I_d+ZZ\T$ as in~\eqref{eq:metrics}. Insert $U=B^{1/2}$ before $Z$ and use $HU\mT$ as the control. It has rank one, the shorter gradients remain unchanged and the new first gradient is $ux\T U\mT$. The first balance is $\lambda I_p$ and the remaining balances are the shorter ones. The combined level is regular because free variations in the invertible $U$ supply arbitrary first symmetric variations. Write
\[
 E=x\T B^{-1}x,\qquad D_1=Euu\T-\gamma xx\T .
\]
Here $D_1$ is the new first drift. We show that for all but finitely many positive $\lambda$, the columns
\begin{equation}\label{eq:augmented}
 \bigl(Q_H^{\sh},D_1,\gamma E\bigr)
 \quad\text{over }\mcP\text{ and all rank-one }H
\end{equation}
span the shorter target, $\Sym(p)$ and one extra scalar jointly. The scalar will be needed when $m=d$.

For a fixed shorter tuple and control each column is rational in $\lambda$. If they fail to span over $\R(\lambda)$, clearing denominators gives polynomial coefficients $A,M,\kappa$, not all zero, with $M$ symmetric and
\[
 \langle A(\lambda),Q_H^{\sh}\rangle+
 \langle M(\lambda),D_1\rangle+\kappa(\lambda)\gamma E=0 .
\]
At any point of $\mcP$, choose $x=r_1$. Then $E=(\lambda+\sigma^2)^{-1}$. Multiply the identity by $\lambda+\sigma^2$ and set $\lambda=-\sigma^2$. We obtain
\begin{equation}\label{eq:residue}
 u\T M(-\sigma^2)u+\kappa(-\sigma^2)\gamma=0 .
\end{equation}
This uses only the rational expression for the column. No square root is evaluated at a negative parameter.

Rotate $Z$ to $ZO$ and $x$ to $O\T x$. For any nonzero $u$ the rotated $u$ sweeps an open patch of a sphere, with $\sigma$ and $\gamma$ fixed. Thus $M(-\sigma^2)$ is scalar, since a quadratic form constant on a spherical patch is a scalar multiple of the squared norm. Varying $v$ gives two distinct values of $\|u\|^2/\gamma$, forcing that scalar and $\kappa(-\sigma^2)$ to be zero. An interval of values of $\sigma$ forces $M=0$ and $\kappa=0$ identically. The induction hypothesis now forces $A=0$.

A finite basis over $\R(\lambda)$ has nonzero determinant except at finitely many positive parameters. At any allowed value, the span persists after restriction to a smaller open patch, by analyticity on the connected shorter patch. This proves~\eqref{eq:augmented}. Dropping the extra scalar solves the case $k=0$. We henceforth assume $k>0$.

\subsection{Widening on the regular part of one level}\label{app:drift-level}

Combine columns in the coordinates of~\eqref{eq:blocks} by writing $A=[A_1,A_0]$, $Y=[Y_1,Y_0]$, $T=[T_1,T_0]$, $\Delta_*=[\Delta,0]$, with $\Delta=\diag(\tau_1,\ldots,\tau_j)$. We choose small distinct $\tau_i>0$ below. The first factors are
\begin{equation}\label{eq:driftblocks}
 W_1=\binom U{\eps A\T},\qquad
 W_2=\begin{pmatrix}Z&\eps Y\\ \eps Z_1\T&\Delta_*+\eps T\end{pmatrix},
 \qquad W_3=[V,\eps W'] .
\end{equation}
Here $A,Y,T$ have $k$ columns and $p,d,j$ rows respectively. The matrices $Z_1,W'$ have $j$ columns and $p,c$ rows. The first $j$ columns are paired and the remaining $m$ unpaired. Denote the columns of $A,Y,Z_1,W'$ by $a_i,y_i,z_i,w_i$, respectively. For unpaired columns put $\tau_i=0$ and omit terms involving $z_i,w_i$. If $s$ is the output then $j=0$ and $W_3$ and $C_2$ are absent. These conventions apply throughout the proof.

For $\eps>0$,~\eqref{eq:driftblocks} is an invertible affine parameterization of the first factors, with $U$ still free. We need a regular limiting family whose members can all be continued to a \emph{common} level of the balances at positive $\eps$. We first normalize the balance map itself.

\paragraph{Normalized balance coordinates.}
Keep the leading blocks of $C_1,C_2$ and all later balances. Divide their two off-diagonal rectangular blocks (the upper-right blocks of $C_1,C_2$) by $\eps$. The resulting blocks are
\[
 UA-Z\T Y-Z_1\Delta_*-\eps Z_1T,\qquad
 ZZ_1+Y\Delta_*\T-V\T W'+\eps YT\T .
\]
The bottom diagonal blocks of $C_1,C_2$, of sizes $k,j$, respectively, are
\begin{align}
 P&=-\Delta_*\T\Delta_*-\eps(\Delta_*\T T+T\T\Delta_*)
      +\eps^2(A\T A-Y\T Y-T\T T),\label{eq:physicalP}\\
 P'&=\Delta_*\Delta_*\T+\eps(\Delta_* T\T+T\Delta_*\T)
      +\eps^2(Z_1\T Z_1-(W')\T W'+TT\T).\label{eq:physicalPprime}
\end{align}
Use the following independent coordinates on these last two blocks.
\begin{itemize}
 \item Divide by $\eps$ the paired square of $P$ shifted by $\Delta^2$, the paired-to-unpaired rectangle of $P$, and the strictly upper triangular entries of $P'$.
 \item Divide by $\eps^2$ the unpaired square of $P$ and the $j$ sums $P_{ii}+P'_{ii}$ for $1\le i\le j$.
\end{itemize}
For positive $\eps$ these are invertible affine changes of target coordinates. Equations~\eqref{eq:physicalP}--\eqref{eq:physicalPprime} show that the new map extends polynomially to $\eps=0$. In particular the linear terms in the paired diagonal sums cancel for \emph{all} $T$. Denote the resulting map of the block variables $\zeta$ by $\mathcal C(\eps,\zeta)$.

\paragraph{A regular family at zero.}
In the leading blocks require the shorter balances to have their common values on $\mcP$ and $UU\T-Z\T Z=\lambda I$. These conditions are regular by the shorter submersion and variations in $U$. We select $U=B^{1/2}$. Set the first group of bottom coordinates to zero. At $\eps=0$ this sets $T=0$ regularly. Indeed the paired diagonal and mixed entries have coefficients $-2\tau_i$ and $-\tau_i$. For $i<l\le j$ the coefficient matrix on $(T_{il},T_{li})$ is
\[
 \begin{pmatrix}-\tau_i&-\tau_l\\ \tau_l&\tau_i\end{pmatrix}
\]
with nonzero determinant $\tau_l^2-\tau_i^2$. In total these are $b(j)+jm+j(j-1)/2=jk$ equations for the $jk$ entries of $T$.

Next require the normalized upper-right blocks to vanish. The equations become
\begin{equation}\label{eq:dr-constraints}
 Ua_i=Z\T y_i+\tau_i z_i\quad(1\le i\le k),\qquad
 V\T w_i-Zz_i=\tau_i y_i\quad(1\le i\le j).
\end{equation}
For fixed $y_i$ the second equation determines $(z_i,w_i)$ using $[-Z,V\T]^{-1}$ when $j>0$. The first then determines $a_i$ using $U^{-1}$. The final $j+b(m)$ constraints, from the second group of bottom coordinates, are
\begin{equation}\label{eq:ellipsoids}
 \|a_i\|^2-\|y_i\|^2+\|z_i\|^2-\|w_i\|^2=-\lambda\quad(1\le i\le j),
 \qquad Y_0\T S^{-1}Y_0=I_m .
\end{equation}
For the unpaired block we used $I-Z B^{-1}Z\T=\lambda S^{-1}$, so the prescribed block value is $-\lambda I_m$. For a paired column the left side of~\eqref{eq:ellipsoids}, viewed as a quadratic form in $y_i$, reduces at $\tau_i=0$ to $-\lambda y_i\T S^{-1}y_i$. It remains negative definite for sufficiently small $\tau_i$ and a sufficiently small shorter patch. Thus the paired $y_i$ independently fill centered ellipsoids of nonzero radius. Each has nonzero radial derivative in its defining equation. For $Y_0$, the variation $Y_0 H_0/2$ realizes every symmetric variation $H_0$ of $Y_0\T S^{-1}Y_0$.

This triangular solution proves that $D_\zeta\mathcal C$ is onto at every chosen limiting point. For the unpaired columns write
\[
 Y_0=S^{1/2}O J_m,\qquad O\in\SO(d),\qquad J_m=[e_1,\ldots,e_m]\in\R^{d\times m}.
\]
When $m=d$ we use just one orientation. Taking a coordinate ball in the shorter regular patch and using smooth square roots to parameterize the ellipsoids by spheres gives a path-connected family. Empty groups of columns impose no conditions.

\paragraph{Returning to positive $\eps$.}
For any finite list of limiting witnesses, join them by a compact union of paths in this family. On a neighborhood of these paths solve
\begin{equation}\label{eq:transport-balance}
 \frac{\dd\zeta}{\dd\eps}
    =-\mathcal C_\zeta\T(\mathcal C_\zeta\mathcal C_\zeta\T)^{-1}\partial_\eps\mathcal C .
\end{equation}
The right side is smooth by the submersion just proved. Compactness gives a common small interval of existence. The chain rule shows that the normalized balance value is constant, and continuous dependence transports the connecting paths. At fixed small positive $\eps$, undoing the two affine coordinate changes gives one connected set of regular physical weights with the same physical balances.

\subsection{The limit of the physical drift}\label{app:drift-expansion}

To test independence of the physical $Q_H$ we use a different rescaling. Keep the leading blocks, divide every upper-right block by $\eps$ and every bottom block by $\eps^2$. This common invertible linear operation for $\eps>0$ applies to the drift vectors themselves.

With the \emph{current} block variables along~\eqref{eq:transport-balance}, use the control $HU\mT$ and define
\[
 \omega=(W')\T g,\qquad \beta=A\T U^{-1}x,\qquad
 \alpha=Y\T v+\Delta_*\T\omega,\qquad \delta=Z_1\T x+\Delta_*\beta.
\]
Writing $X_i=(Y_{HU\mT})_i$, multiplication gives the exact identities
\begin{equation}\label{eq:dr-grad}
 \begin{aligned}
 X_1&=\binom{u+\eps^2 Z_1\omega}{\eps\alpha+\eps^2 T\T\omega}\,x\T U\mT,\\
 X_2&=\binom{v}{\eps\omega}\binom{x}{\eps\beta}\T,\\
 X_3&=g\binom{b_x+\eps^2 Y\beta}{\eps\delta+\eps^2 T\beta}\T.
 \end{aligned}
\end{equation}
In particular at the limit
\[
 \alpha_i=v\T y_i+\tau_i g\T w_i,\qquad
 \beta_i=x\T B^{-1}(Z\T y_i+\tau_i z_i),\qquad
 \omega_i=g\T w_i,\qquad \delta_i=x\T z_i+\tau_i\beta_i,
\]
with the last two forms present only for paired columns. The later leading gradients are the shorter ones, as follows also from the prefix product in Appendix~\ref{app:blocks}. The leading drift blocks are therefore $D_1$ and $Q_H^{\sh}$. The scaled remaining blocks have limits
\begin{equation}\label{eq:dr-blocks}
 \begin{array}{c|cc}
  &\text{upper-right block}&\text{bottom block}\\ \hline
  C_1 & E u\alpha\T-\gamma x\beta\T & E\alpha\alpha\T-\gamma\beta\beta\T\\
  C_2 & \xi v\omega\T-\nu b_x\delta\T & \xi\omega\omega\T-\nu\delta\delta\T .
 \end{array}
\end{equation}
The second row has only the $j$ paired columns. All limits are continuous in the current block variables by~\eqref{eq:dr-grad}. The leading blocks themselves may have moved by order $\eps$ under transport.

\subsection{Independence of the column functionals}\label{app:forms}

For each paired column the four linear forms $\alpha_i,\beta_i,\omega_i,\delta_i$ on $y_i$ are independent on an open set of controls and shorter tuples, with the parameters selected as follows. For $\tau_i>0$ use the invertible change~\eqref{eq:dr-constraints} between $y_i$ and $(z_i,w_i)$. Replace $\delta_i$ by $x\T z_i=\delta_i-\tau_i\beta_i$. Modulo this form and $g\T w_i$, the other two forms after multiplication by $\tau_i$ are
\[
 v\T(V\T w_i-Zz_i),\qquad
 x\T B^{-1}\left(Z\T V\T w_i+(\tau_i^2 I-Z\T Z)z_i\right).
\]
These expressions extend to $\tau_i=0$.

To witness a nonzero minor at $\lambda=1$ and $\tau_i=0$, take $x,g$ to be first coordinate vectors and let the tail pass that coordinate. Choose $Z,V\T$ to have orthonormal columns separately, with $VZ$ zero except at positions $(1,2),(2,1)$, both equal to some $0<\rho<1$. The joint Gram matrix of the two frames is positive definite since $\|VZ\|_{\rm op}<1$, so such frames fit in $d=p+c$. The two displayed forms reduce modulo $(w_i)_1,(z_i)_1$ to $-\rho(z_i)_2$ and $\rho(w_i)_2/2$. Thus the rescaled minor is nonzero.

Choose the generic shorter point in Appendix~\ref{app:shorter-drift} to satisfy this minor condition at $\lambda=1$, $\tau_i=0$ when $j>0$. It is a nonempty polynomial nonvanishing condition after clearing denominators. Choose $\lambda>0$ outside the finite exceptions of~\eqref{eq:augmented} and the zeros of this minor at $\tau_i=0$. Then choose all $\tau_i$ small, positive and distinct so that independence persists along with definiteness in~\eqref{eq:ellipsoids}. For the unpaired columns, $v$ and $Z B^{-1}x$ can be taken independent since their ranges have dimension at least two and $a,x$ vary independently. This open dense condition is compatible with the others. We may shrink $\mcP$ and use an open set of controls on which these conditions hold simultaneously. We require $x,v$ nonzero, hence $\xi,\gamma,E>0$, and $\nu>0$ whenever it occurs.

\subsection{Eliminating linear relations among the limiting drifts}\label{app:drift-elimination}

Suppose a fixed linear functional annihilates every column comprising $Q_H^{\sh}$, $D_1$ and the blocks of~\eqref{eq:dr-blocks}. We first remove the coefficients of all blocks involving a paired column.

\paragraph{Mixed terms and linear terms.}
Each paired ellipsoid is centered and spans its ambient space. Taking the part of the relation odd under the sign change of each of two different paired columns isolates their bilinear terms. These are linear combinations of
\[
 E\alpha_i\alpha_l-\gamma\beta_i\beta_l,\qquad
 \xi\omega_i\omega_l-\nu\delta_i\delta_l .
\]
Both coefficients must vanish, since the bilinear identity extends by linearity from the two ellipsoids to the two full spaces and the four forms on either space are independent.

Next take the part odd in a single paired column. Besides its two upper-right columns this can involve mixed terms with the unpaired columns. A half turn in the plane spanned by $S^{1/2}v$ and $S^{1/2}ZB^{-1}x$ negates both covectors. Left multiplication of $O$ by this rotation negates all unpaired $\alpha,\beta$ simultaneously and leaves the paired variables fixed. Thus the mixed terms vanish separately. If $\mu\in\R^m$ is their coefficient vector, independence of the paired $\alpha_i,\beta_i$ forces
$\mu\T J_m\T O\T S^{1/2}v=0$ for every $O\in\SO(d)$. The rotations of a nonzero vector span $\R^d$, so $\mu=0$.

For the remaining linear terms let $L_i,N_i$ be the coefficient vectors of the two upper-right columns. Their relation is
\[
 E(u\T L_i)\alpha_i-\gamma(x\T L_i)\beta_i+
 \xi(v\T N_i)\omega_i-\nu(b_x\T N_i)\delta_i=0 .
\]
Independence gives $x\T L_i=0$ and $x\T Z\T N_i=0$ on an open set of $x$. Hence $L_i=0$ and $Z\T N_i=0$ throughout a shorter open patch. The moving column spaces in Appendix~\ref{app:shorter-drift} imply $N_i=0$.

\paragraph{Paired diagonal terms.}
The contribution of a single paired column must now be constant on its own ellipsoid. By homogeneity its quadratic form must vanish or be proportional to a definite form. Every nonzero linear combination of $E\alpha_i^2-\gamma\beta_i^2$ and $\xi\omega_i^2-\nu\delta_i^2$ takes both signs by independence of the four forms. Both coefficients must vanish.

\paragraph{Unpaired linear terms.}
When $m>0$, the same half turn separates the remaining linear terms. If $L_0\in\R^{p\times m}$ is the matrix of their coefficient vectors, the identity reads
\begin{equation}\label{eq:unpaired-linear}
 E v\T Z L_0Y_0\T v=\gamma x\T L_0Y_0\T Z B^{-1}x .
\end{equation}
For $d\ge3$, $\SO(d)$ spans the entire matrix space. Indeed averaging the diagonal sign matrices of determinant one against any one coordinate sign gives the corresponding diagonal unit. The sign characters are distinct since a third axis is available. Left multiplication by rotations then supplies every matrix unit. Since~\eqref{eq:unpaired-linear} is linear in $Y_0=S^{1/2}O J_m$, it holds for arbitrary $Y_0$. Taking $Y_0\T v=0$ leaves $Y_0\T ZB^{-1}x$ arbitrary by independence, giving $x\T L_0=0$ and hence $L_0=0$.

When $d=2$, necessarily $j=0$ and the possible $v$ fill the plane. Put $J_0=L_0Y_0\T$ at fixed $Y_0$. Divide~\eqref{eq:unpaired-linear} by $E\gamma$ and vary $x,v$ independently. The two separate Rayleigh quotients must be equal to one scalar $c_0$. Therefore, with $\operatorname{sym}(A)=(A+A\T)/2$,
\begin{equation}\label{eq:two-linear}
 \operatorname{sym}(ZJ_0)=c_0 I_2,\qquad
 \operatorname{sym}(J_0 ZB^{-1})=c_0 B^{-1}.
\end{equation}
Multiplying the second equation by $B$ and taking traces gives $2c_0=pc_0$. In singular coordinates write $Z=[D_0,0]$ with $D_0=\diag(s_1,s_2)$ distinct positive. The rectangular off-diagonal block of the second equation makes the lower rows of $J_0$ zero. Its first two rows are $D_0^{-1}(c_0 I_2+tJ_{12})$, with $J_{12}=E_{12}-E_{21}$. The off-diagonal equality on this block gives
\[
 t\left(\frac{s_1^2}{\lambda+s_1^2}-\frac{s_2^2}{\lambda+s_2^2}\right)=0 .
\]
Thus $t=0$. If $p>2$ we already have $c_0=0$. For $p=2$, $J_0$ must be proportional to $Z^{-1}$. For $m=1$ its rank rules out a nonzero multiple. For $m=2$ a nonzero value would make $L_0$ invertible and every rotated $Y_0$ proportional, contradicted by a quarter turn. Hence $J_0=0$ and full column rank of $Y_0$ implies $L_0=0$.

\paragraph{Unpaired quadratic terms.}
Let $N_0\in\Sym(m)$ be their coefficient matrix and pad it by zeros to $\bar N=J_m N_0 J_m\T$. The only remaining dependence on $O$ is
\[
 \tr(\bar N O\T T_* O),\qquad
 T_*=S^{1/2}\bigl(Evv\T-\gamma ZB^{-1}xx\T B^{-1}Z\T\bigr)S^{1/2}.
\]
For independent $v,ZB^{-1}x$, the matrix $T_*$ is indefinite. Constancy over $\SO(d)$ forces $\bar N$ scalar. Indeed diagonalize the two symmetric matrices and compare permutations of the eigenvalues, adjusting a column sign for orientation. Swapping two distinct eigenvalues of $T_*$ into any pair of positions forces equality of the corresponding eigenvalues of $\bar N$.

When $m<d$, zero padding gives $N_0=0$. When $m=d$, the remaining scalar multiplies
\[
 \tr T_*=E\|u\|^2-\gamma\xi+2\lambda\gamma E
             =\tr D_1+2\lambda\gamma E ,
\]
by $SZ=ZB$. In either case the joint span~\eqref{eq:augmented} forces every remaining coefficient to vanish, including the scalar when $m=d$ since $2\lambda\ne0$. The same conclusion follows directly from~\eqref{eq:augmented} if $m=0$. The identities in the controls extend from open sets by polynomiality.

We can now select finitely many independent limiting drift columns. The common-level transport~\eqref{eq:transport-balance} and continuity of the scaled drift preserve independence at the same sufficiently small $\eps>0$. Undoing the common invertible drift scaling gives a connected set of witnesses in the regular locus of one physical balance level. Appendix~\ref{app:jet} gives the generic statement. This closes the induction and proves Lemma~\ref{lem:drift} when all widths are at least two.

\section{One scalar end}\label{app:scalar-end}

Theorem~\ref{thm:main} allows a scalar input or a scalar output. The two inductions above assume that all widths are at least two. They also apply to chains with one scalar end after the changes listed here.

\paragraph{Orientation.}
Reverse the order of the factors and transpose each of them. This isometry of the weight space carries $F$ to $F\T$ and $H$ to $H\T$. It sends each balance to the negative of the balance at the mirrored layer, exchanges the two blocks of each stack, and preserves flows and steps. We may therefore assume that the input is scalar. In both inductions we then have $p=1$, and only the case $r>p$ occurs. The shorter chain $(1,d,\ldots)$ again has a scalar input, and its other widths are at least two, because $d$ is either $s$ or $1+c$ with $c\ge2$. The space $E$ in Appendix~\ref{sec:shorter} and the space $\mathcal E$ in Appendix~\ref{app:shorter-drift} still have dimension at least two. The first shorter factor $Z$ is a vector in $\R^d$, and at generic points it is not orthogonal to these spaces.

\subsection{Generic motion}\label{app:scalar-flow}

\paragraph{One frame.}
For $p=1$ the matrix $B$ is a number and $\so(B^{-1})=0$. Proposition~\ref{prop:rotation} then concerns only the minus frame and the paired frames. In Lemma~\ref{lem:pole} we have $\sigma=\|Z\|$, $u=Z/\sigma$ and $v=1$. Choose the two controls with $r,s\in E$ such that $u\T r\ne0$, $u\T s=0$ and $s\ne0$. Since $ZZ\T$ vanishes on $u^\perp$, the second line of~\eqref{eq:L} gives $L_{-,H}u=-s$ for the second control. The rest of that proof shows that the normalized minus frame has vertical matrices that tend to a simple rotation of positive speed. The projection to the minus frame is therefore nonzero at generic points. The comparison of the two speeds and Appendices~\ref{sec:nonabelian} and~\ref{sec:two} are not needed.

\paragraph{A repeated eigenvalue.}
The first fact in Appendix~\ref{sec:hidden} was proved for $p\ge2$. For $p=1$ we construct the regular point as follows. Let $a$ and $b$ be the two chosen indices, let $t_a=t_b=t$, and prescribe $C'_1=\diag(t_1^2,\ldots,t_d^2)$. Put $Z=\alpha e_a$. If $d=1+c$ let $\alpha=t$. If $d\le c$ choose $0<\alpha<t$ such that $t^2-\alpha^2$ differs from every $t_i^2$. Then $C'_1-ZZ\T$ is a diagonal matrix of rank $\min(c,d)$ with simple positive eigenvalues. It equals $W\T W$ for some $W\in\R^{c\times d}$, and for $d=1+c$ we can give $[Z,W\T]$ a positive determinant. Choose the later factors successively with simple positive singular values and in general position as in Lemma~\ref{lem:rank}. Every left singular vector of $W$ or of a later factor that belongs to a positive singular value then has a nonzero projection onto the row space of the next factor, and all later stacks have maximal rank.

Let $(A_i)$ solve~\eqref{eq:ann} for this tuple, whose second factor $W_2$ is $W$. We work backwards. The last equation gives $W_{i+1}A_i=0$ at the last hidden layer $i$. Suppose that $W_{i+1}A_i=0$ for some $i\ge2$. By~\eqref{eq:ann} and its transpose $A_i$ commutes with $W_iW_i\T$, and it annihilates the row space of $W_{i+1}$. Each left singular vector of $W_i$ with a positive singular value is thus an eigenvector of $A_i$ with nonzero projection onto the kernel of $A_i$, so its eigenvalue is zero. Hence $A_iW_i=0$ and $W_iA_{i-1}=0$. At the end we obtain $WA_1=0$. The first equation gives $A_1Z=0$, and the columns of $[Z,W\T]$ span $\R^d$. Therefore $A_1=0$. The other $A_i$ are supported on the spaces $K_i$ of Lemma~\ref{lem:rank}, so the differential of $C'$ has maximal rank. The other two facts in Appendix~\ref{sec:hidden} and the argument of Appendix~\ref{sec:signs} do not change, and the projection to the minus frame is full.

\paragraph{Paired frames.}
These occur for $d=1+c$, hence $d\ge3$. In Appendix~\ref{sec:word} take $P=\sqrt B\,h$ and $P'=\sqrt B\,h'$ with orthonormal vectors $h,h'\in\im Q\T$. This space has dimension at least two at generic points. With $e_0=(1,0)$, $h_0=(0,h)$ and $h_1=(0,h')$ the normalized matrices become
\[
 E_0=e_0h_0\T+h_0e_0\T,\qquad E_1=e_0h_1\T+h_1e_0\T .
\]
Now $[E_0,E_1]=h_0h_1\T-h_1h_0\T$ and again $[E_0,[E_0,E_1]]=E_1$, so~\eqref{eq:poly} holds. The argument for $d>4$ in Appendix~\ref{sec:parameters} also covers $d=3$, since $\so(3)$ is simple. This proves Proposition~\ref{prop:rotation} for $p=1$. The count in Appendix~\ref{sec:wide} then proves Proposition~\ref{prop:generic} for one scalar end.

\subsection{Changes of the balances}\label{app:scalar-drift}

We follow Appendix~\ref{app:drift} and use its notation, in particular $u=Z\T v$. The control $H=ax\T$ depends only on the product of $a$ with the number $x$, so we take $x=1$.

\paragraph{The extra scalar.}
In Appendix~\ref{app:drift-square} the matrix $M$ is a number. As $v$ ranges over $\mathcal E$, the quotient $u^2/\gamma=(Z\T v)^2/\|v\|^2$ takes different values, because $\mathcal E$ has dimension at least two and $Z$ is not orthogonal to it. Hence~\eqref{eq:residue} gives $M(-\sigma^2)=\kappa(-\sigma^2)=0$ without any rotation of the input. The rest of the argument is unchanged.

\paragraph{Unpaired columns.}
We can choose $v\in\mathcal E$ independent of $ZB^{-1}x$, which is parallel to $Z$. For $d\ge3$ equation~\eqref{eq:unpaired-linear} is treated as before. For $d=2$ we test the first equation in~\eqref{eq:two-linear} on a vector orthogonal to $Z$ and obtain $c_0=0$. Then $ZJ_0$ is skew and has rank at most one, so $ZJ_0=0$ and $J_0=0$.

\paragraph{Paired columns.}
The four linear forms in Appendix~\ref{app:forms} can be dependent. Write $(z_i,w_i)=\tau_i(t,w)$ with $t\in\R$ and $w\in\R^c$. By~\eqref{eq:dr-constraints} we have $y_i=V\T w-Zt$, and $(t,w)$ are linear coordinates for $y_i$. In these coordinates the forms
\[
 \alpha_i=v\T y_i+\tau_i^2g\T w,\qquad
 \beta_i=B^{-1}(Z\T y_i+\tau_i^2t),\qquad
 \bar\omega_i=\omega_i/\tau_i=g\T w,\qquad
 \bar\delta_i=\delta_i/\tau_i=t+\beta_i
\]
extend to $\tau_i=0$. We require three conditions instead of the independence of the four forms.
\begin{itemize}
\item[(1)] The forms $\alpha_i,\beta_i$ are independent, and so are $Eu\alpha_i-\gamma\beta_i,\ \bar\omega_i,\ \bar\delta_i$.
\item[(2)] For $i\ne l$ the bilinear forms $E\alpha_i\alpha_l-\gamma\beta_i\beta_l$ and $\bar\omega_i\bar\omega_l-\nu\bar\delta_i\bar\delta_l$ are independent.
\item[(3)] The quadratic forms $E\alpha_i^2-\gamma\beta_i^2$ and $\bar\omega_i^2-\nu\bar\delta_i^2$ and the left side of the first equation in~\eqref{eq:ellipsoids} are independent.
\end{itemize}
They suffice in Appendix~\ref{app:drift-elimination}. Condition~(2) removes the mixed terms of two paired columns. By the first part of~(1) the terms that mix a paired column with the unpaired columns vanish as before. The remaining linear terms satisfy
\[
 L_i\,(Eu\alpha_i-\gamma\beta_i)+\tau_i(v\T N_i)\,\bar\omega_i-\nu\tau_i(Z\T N_i)\,\bar\delta_i=0 .
\]
The second part of~(1) gives $L_i=0$ and $Z\T N_i=0$, and $N_i=0$ follows from the moving columns of $Z$. The paired diagonal terms of one column are constant on its ellipsoid. By homogeneity this is a linear relation among the three forms in~(3), so their coefficients vanish.

Each condition is the nonvanishing of some minor, which is a polynomial in the shorter tuple, the control, $\lambda$ and the $\tau_i^2$ after denominators are cleared. One example in which all of them hold therefore suffices, and the parameters are then chosen as in Appendix~\ref{app:forms}. Let $d=1+c$, $\lambda=1$, $\tau_i=0$, $V=[I_c,0]$ and $Z=e_2+e_d$, and let the tail transmit the first coordinate so that $g=e_1$ is possible. Then $[-Z,V\T]$ is invertible, $v=e_1$, $u=0$, $B=3$, $E=\frac13$ and $\gamma=\nu=1$. We get
\[
 \alpha_i=\bar\omega_i=w_1,\qquad \beta_i=\tfrac13(w_2-2t),\qquad \bar\delta_i=\tfrac13(w_2+t) .
\]
Conditions~(1) and~(2) follow at once. For~(3) note that $w_1,\beta_i,\bar\delta_i$ are independent. Every nonzero combination of $\frac13w_1^2-\beta_i^2$ and $w_1^2-\bar\delta_i^2$ takes both signs, whereas the form of the ellipsoid is definite.

This proves Lemma~\ref{lem:drift} for one scalar end. Appendix~\ref{sec:steps} uses only this lemma and Proposition~\ref{prop:generic} for reduced profiles. Reducing the widths keeps every hidden width at least two, since $k_i\ge3$.

\section{Proofs for simultaneous gradient steps}\label{sec:steps}
This appendix proves Theorem~\ref{thm:step-rank} and the step half of Theorem~\ref{thm:main}, and records the minimal step counts for $(3,r,3,3)$.
\subsection{Rank of the endpoint map}\label{nav:rank-of-the-endpoint-map}
\begin{proof}[Proof of Theorem~\ref{thm:step-rank}]
First suppose the profile is reduced. Work on a small open set where Proposition~\ref{prop:generic} and Lemma~\ref{lem:drift} hold and $DC$ is onto. Its target has dimension $R$. Fix a start there and let $\rho_j$ be the maximum rank of $\Phi_j^W$ over control pairs in a small open ball about zero with all intermediate states in this set. Appending the zero pair gives $\rho_{j+1}\ge\rho_j$.

\emph{Equality of successive ranks forces tangency.}
Suppose $\rho_{j+1}=\rho_j=\rho$. Take a maximizing string and append a zero pair. The enlarged map has rank $\rho$ there and hence constant rank nearby by maximality. Its local image is an embedded manifold $M$ of dimension $\rho$. The old $j$-step map is a submersion onto a patch of $M$ through the endpoint $w_0$. Take a local section and append one step to each of its strings. For every $w$ in a smaller patch and each $H=ax\T$,
\[
 w+tY_H(w)\in M\quad\text{for all sufficiently small }t .
\]
The extra pair can be $(\sqrt{|t|}\,a,\operatorname{sgn}(t)\sqrt{|t|}\,x)$. Only the straight line in weight space needs to be differentiable in $t$.

\emph{Tangency gives a patch of one balance level.}
All $Y_H$ with rank-one $H$ and all their brackets are tangent to $M$. By Proposition~\ref{prop:generic},
$\ker DC(w)\subseteq T_w M$ throughout this patch. Consequently $C|_M$ has constant rank $\rho-D$ with $D=N-R$. Shrink the patch so its balance image lies in an embedded manifold $B_0$ of that dimension. The level through $w_0$ inside $M$ has dimension $D$. The ambient regular level has that same dimension, so the inclusion is a local diffeomorphism onto a relatively open part of the ambient level.

\emph{Quadratic drift forces full rank.}
For each $w$ on this part and each rank-one $H$,
\[
 C(w_0)+t^2 Q_H(w)=C(w+tY_H(w))\in B_0 .
\]
Twice differentiating local defining equations for $B_0$ at $t=0$ shows $Q_H(w)\in T_{C(w_0)}B_0$, even though this is a one-sided ray. By Lemma~\ref{lem:drift}, $\dim B_0=R$. Thus $\rho=D+R=N$. The rank must increase strictly until it reaches the full dimension.

\emph{Step count and transfer.}
Each pair contributes at most $d_1$ dimensions since opposite rescalings of $a,x$ leave $ax\T$ fixed. This bound holds also at the zero pair, where the derivative is zero. The first step generically attains $d_1$. For $L>1$ its outermost increments are $(Aa)x\T$ and $a(Bx)\T$, where
\[
 A=(W_L\cdots W_2)\T,\qquad B=W_{L-1}\cdots W_1 .
\]
Generically $Aa$ and $Bx$ are nonzero. A zero variation of both increments forces $\delta x=cx$, $\delta a=-ca$. Depth one follows directly from $ax\T$. Strict rank increase gives the stated sufficient length in the reduced space.

For general widths, embed a reduced witness using the isometries in Section~\ref{sec:compression}. Its control differential retains rank $\ds$. A nonzero minor is a polynomial in the initial weights and controls. Requiring one of its nonzero coefficients in the control variables to stay nonzero gives a Zariski open set of starts. For each such start the minor is nonzero on a dense open set of strings, including strings arbitrarily close to zero with no zero controls. Continuity at the zero string keeps all intermediate states in the prescribed neighborhood. At starts with full excess stacks the submersion theorem in~\eqref{eq:slice} gives the relative interior assertion.
\end{proof}

\subsection{Continuous laws at all starts}\label{sec:step-laws}

\begin{proof}[Proof of Theorem~\ref{thm:main} for steps]
First take a reduced profile. At a generic start, Theorem~\ref{thm:step-rank} supplies a control string ending at a submersion. Choose it small enough to use the local law identity throughout. By the implicit function theorem, every nearby start can reach that same endpoint by a small change of the controls. Thus the law is locally constant at that start.

The generic starts here include the nonvanishing locus of one polynomial. In any open ball in the domain, choose an anchor where that polynomial is nonzero and join it to any other point by a segment. The polynomial has only finitely many zeros along the segment. Continuity across them proves constancy on the ball. This requires no pointwise accessibility at exceptional starts.

Now take a general profile and a small open ball $B$ centered at $W_*$. By compression the law is constant on every nonempty $B\cap\mcV(P)$, since each such intersection is a ball in a reduced space. Keep $B$ small enough that the stacks with indices in $\mcI_*$ retain full column rank.

\emph{Removing a deficient stack.}
Fix $i\in\mcI\setminus\mcI_*$ and choose an orthonormal basis $q_1,\ldots,q_{k_i}$ of the column domain with $q_1\in\ker M_i(W_*)$. Starting at $W\in B$, replace $M_i q_1$ by zero. Then replace $M_i q_j$ by $M_i(W_*)q_j$ one at a time for $j\ge2$. Each move decreases or preserves the distance to $W_*$.

At the first move the new image lies in the old one. At each later move the two images together are spanned by at most $k_i-2$ unchanged nonzero columns and the two versions of the changed column. Hence consecutive tuples lie in a common slice~\eqref{eq:slice} and have equal law values. The disjointness of the affected stacks lets us repeat this for every deficient index.

\emph{A section for the remaining planes.}
Reset all weights outside the excess stacks to their values at $W_*$. At each $i\in\mcI_*$ replace the stack by
\[
 \Pi_{S_i(W)} M_i(W_*),
\]
where $\Pi$ is orthogonal projection. This is its closest value to the original stack at $W_*$ among matrices with image in $S_i(W)$. These final replacements stay in the ball and in one slice. The law therefore factors through the listed planes. The construction is a smooth section for planes close to those at $W_*$, since the projected stacks retain full column rank. In particular a $C^1$ law factors with a $C^1$ function, and the plane coordinates have independent differentials.

The converse follows from~\eqref{eq:support}. At generic weights all excess stacks have full column rank, giving the count $\rs$. Finally each entire slice is connected and contains the zero tuple. A step law defined on the whole weight space must have its value at zero on every slice. Every tuple lies in some slice, so such a law is constant.
\end{proof}

\subsection{Six updates for three square factors}\label{sec:six}

For $(3,r,3,3)$ with $r\ge3$, put $d=\min(r,6)$. The generic endpoint rank reaches $\ds=6d+9$. Since each pair of control vectors contributes at most five dimensions, the minimum number of steps for this rank is at least $\lceil\ds/5\rceil$. In this family the bound is sharp. We have
\begin{equation}\label{eq:six}
 j_{\min}=\left\lceil\frac{6d+9}{5}\right\rceil=d+3 .
\end{equation}
Appendix~\ref{app:witness} gives four explicit determinants, using successive matrix units in row order. For $r=3$ the witness starts at $(I_3,2I_3,3I_3)$ from Section~\ref{sec:generate}. At these same weights, switching the flow among losses gives local dimension $15$, and six small steps yield endpoint rank $27$.

\section{Finite updates in two and three factors}\label{app:step-proofs}
This appendix gives a direct two-factor drift-span proof, the minimum hidden width of a standalone pair referenced after Theorem~\ref{thm:shift}, and explicit integer minors for $(3,r,3,3)$.

\subsection{A direct calculation of the drift span for two factors}\label{app:pair-drift}

Take $U\in\R^{r\times p}$, $V\in\R^{q\times r}$ with $p,q\ge2$ and $M=[U,V\T]$ of full row rank, so $r\le p+q$. Put $J_0=\diag(I_p,-I_q)$. The balance is $MJ_0M\T$ and the drift is
\[
 Q_H=M D_H M\T,\qquad D_H=\diag(-H\T H,HH\T).
\]
For rank-one $H$, the matrices $D_H$ span all block diagonal symmetric matrices of total trace zero. Indeed for unit $a,x$, take $H=ax\T$. Varying one vector while fixing the other supplies the trace-zero symmetric matrices in each block separately, by differences of rank-one projectors. A single $D_H$ with nonzero block traces completes that subspace.

For arbitrary $A\in\R^{q\times p}$ define
\[
 X=\begin{pmatrix}0&A\T\\ A&0\end{pmatrix}.
\]
Since $XJ_0+J_0X\T=0$, the curve $M\exp(tX)$ lies on the same balance level. For any matrix $D_0$ in the block diagonal span, the linear span over a neighborhood within that level includes the derivatives at zero of
$M\exp(tX)D_0\exp(tX)M\T$. These derivatives are limits of linear combinations of drift values. We can first work inside the two outer factors $M,M\T$.

The first derivative $XD_0+D_0X$ supplies every symmetric off-diagonal block. For a desired cross entry, take $A$ to be its matrix unit and choose $D_0$ diagonal with $1$ at the associated input coordinate and $-1$ at a different input coordinate, zero elsewhere. This produces just the chosen entry and its transpose. We now have the entire trace-zero symmetric space.

To obtain the missing trace, use this same $D_0,X$ and cyclicity of the trace. Then
\[
 \left.\frac{\dd^2}{\dd t^2}\tr\bigl(\exp(tX)D_0\exp(tX)\bigr)\right|_{t=0}
 =\left.\frac{\dd^2}{\dd t^2}\tr\bigl(D_0\exp(2tX)\bigr)\right|_{t=0}
 =4\tr(D_0 X^2)=4 .
\]
This completes the symmetric space of size $p+q$. Finally $D\mapsto MDM\T$ is onto $\Sym(r)$ by full row rank. In $(2,4,2)$ the stack is invertible, so this last operation preserves all dimensions. The values at a single point span five dimensions. The first derivatives just constructed add four and the second derivative adds the tenth.

\subsection{The smallest width preserving future products}\label{app:block-width}

\begin{proposition}[Exact width of a trainable pair]\label{prop:width}
For a standalone product $P=VU$ with input and output dimensions $p,q\ge2$, among ordinary two-factor realizations with the same current product and all subsequent products under common rank-one controls, the minimum hidden width is $\rk[U,V\T]$. It suffices to ask for agreement after every sequence of at most two arbitrarily small controls. If both factors vanish, we allow width zero, or use a zero pair of width one when positive widths are required.
\end{proposition}
\begin{proof}
Section~\ref{sec:compression} proves sufficiency. For necessity write $A=U\T U$ and $B=VV\T$. The simultaneous updates $U^+=U+V\T H$ and $V^+=V+HU\T$ give
\begin{align*}
 P^+&=P+BH+HA+HP\T H,\\
 A^+&=A+P\T H+H\T P+H\T B H,\\
 B^+&=B+PH\T+HP\T+HAH\T .
\end{align*}
For two realizations with the same $P$, agreement after every first control gives $\Delta B\,H+H\,\Delta A=0$. Testing small multiples of the matrix units shows all off-diagonal entries of the two differences vanish and all diagonal entries within each difference are equal. Hence $\Delta A=\delta I_p$, $\Delta B=-\delta I_q$ for some $\delta$.

After the first control $H$ the product difference at the second control $H_2$ is therefore
\[
 \delta(HH\T H_2-H_2H\T H).
\]
Take $H=ax\T\ne0$ and $H_2=az\T\ne0$ with $z\perp x$. The first term in parentheses is nonzero and the second vanishes. Thus $\delta=0$, and the Gram matrices
\[
 [U,V\T]\T[U,V\T]=\begin{pmatrix} A & P\T\\ P & B\end{pmatrix}
\]
agree. The rank of this Gram is a lower bound on the width of either realization.
\end{proof}

A single update need not determine this width. If the Gram is positive definite, add $\diag(\delta I_p,-\delta I_q)$ and vary $\delta$ to a boundary point of the interval of positive semidefiniteness. This interval contains zero in its interior and is bounded by the two diagonal blocks. At its boundary the Gram is singular. Factoring it gives a narrower pair preserving the current product and every first response. With two updates required, the worst-case minimum is $p+q$, attained by any positive definite joint Gram.

\subsection{Explicit minors for the sharp three-factor example}\label{app:witness}

For $3\le d\le6$, write $N_d=6d+9$ and $l_d=\lceil N_d/5\rceil$. Let $I_{3,s}$ be the first $s$ columns of $I_3$, with $I_{3,0}$ empty. Use the initial triple
\begin{equation}\label{eq:initial-special}
 W_1=\begin{pmatrix}I_3\\0_{(d-3)\times3}\end{pmatrix},
 \qquad W_2=[2I_3,I_{3,d-3}],\qquad W_3=3I_3.
\end{equation}
Use the first $l_d$ controls $H_t=E_{ij}=e_i e_j\T$ in row-major order, from $E_{11}$ through $E_{33}$. At each control, vary the three coordinates of $a_t=e_i$ in increasing order, then the two coordinates of $x_t=e_j$ other than $j$, also in increasing order. These give the five matrix variations
\[
 E_{1j},E_{2j},E_{3j},\quad (E_{ib})_{b\ne j}.
\]
Concatenate the lists in time order and keep the first $N_d$ columns. Order the endpoint entries by layer from input to output and in row-major order within a layer. The determinants of the resulting square minors are
\begin{equation}\label{eq:minor-residues}
 \begin{array}{c|rrrr}
 d&3&4&5&6\\ \hline
 N_d&27&33&39&45\\
 l_d&6&7&8&9\\
 \det\bmod 1009&250&1004&997&476 .
 \end{array}
\end{equation}

For reproducibility, the following recurrence gives every entry of the four integer matrices using only multiplication and addition. For a triple of matrices $(A,B,C_0)$ put
\[
 \mathcal T((A,B,C_0),H)
   =(A+B\T C_0\T H,\ B+C_0\T H A\T,\ C_0+H A\T B\T).
\]
For each selected control variation, set $V_0=0$, let $h_t$ equal the given variation at its chosen time and zero otherwise, and begin at the tuple $W^{(0)}$ in~\eqref{eq:initial-special}. For $t=1,\ldots,l_d$ take
\[
 W^{(t)}=\mathcal T(W^{(t-1)},H_t),\qquad
 V_t=[z]\,\mathcal T(W^{(t-1)}+zV_{t-1},H_t+z h_t).
\]
Here $[z]$ selects the linear coefficient. The flattened $V_{l_d}$ is the desired column. For example, the determinants in~\eqref{eq:minor-residues} can be evaluated entirely modulo $1009$. At each elimination stage move the first available nonzero pivot into position, recording its sign change for a row swap, and subtract multiples of that row to clear the column below. The signed product of the pivots gives the displayed residue. A second check extracts the same linear coefficients from evaluations at $z=-2,-1,1,2$ with weights $(1,-8,8,-1)/12$, exact since each polynomial in this recursion has degree at most three in $z$.

Each nonzero residue certifies a nonzero integer determinant. At the same start, replace every pair $(e_i,e_j)$ by $(t e_i,t e_j)$. The same minor of the control Jacobian is a polynomial in $t$, nonzero at $1$, hence nonzero for every sufficiently small $t>0$. The controls have norm $t^2$ and all intermediate states approach the start. The same argument with a polynomial in the start and controls proves genericity. For $r>6$ embed the $d=6$ witness by zero padding as in Section~\ref{sec:compression}. This gives the full attainable rank $45$ in the larger space. Since the rank contribution of each control is at most five, all four lengths given by~\eqref{eq:six} are minimal for the corresponding generic ranks.

\section{Proofs for weight decay and ReLU networks}\label{app:beyond}

This appendix proves Theorems~\ref{thm:decay}--\ref{thm:bias}. Three elementary facts are used throughout.
\begin{itemize}
\item[(i)] If a continuous function is constant along the flows of finitely many smooth fields, it is constant along the flow of every linear combination of them and of every bracket. These flows are limits of alternating short flows of the given fields.
\item[(ii)] Suppose a continuous function on an open set is locally constant off the zero set of a nonzero polynomial. Then it is constant on every ball in its domain, by the segment argument in Appendix~\ref{sec:step-laws}.
\item[(iii)] Let $g=\gamma\circ q$ near $W_*$ for a submersion $q$ and a continuous $\gamma$. Let $\Psi$ be a map of weights with $g\circ\Psi=g$. If $q(V)=q(V')$, then $\gamma$ takes the same value at $q(\Psi(V))$ and at $q(\Psi(V'))$.
\end{itemize}

\subsection{Removing the decay}\label{app:remove-decay}

The widths are as in Theorem~\ref{thm:main}. Write $\phi_s(W)=(e^{-s\lambda_i}W_i)_i$ for the flow of the decay alone.

\begin{lemma}[Laws with and without decay]\label{lem:decay}
A law of the flow with decay is constant along the flow of $Y_H$ for every constant $H$ and along $\phi_s$. Near a regular point it is a continuous function of $C$.
\end{lemma}
\begin{proof}
A constant loss gives $\phi_s$. The linear loss $-n\langle H,\cdot\rangle$ gives the field $nY_H(W)-(\lambda_iW_i)_i$. Following it for time $t/n$ is the same as following $Y_H(W)-\frac1n(\lambda_iW_i)_i$ for time $t$. As $n\to\infty$ this converges to the flow of $Y_H$, uniformly on each trajectory segment in the domain. The proof of the flow classification in Lemmas~\ref{lem:move} and~\ref{lem:laws} uses only these flows.
\end{proof}

\begin{proof}[Proof of Theorem~\ref{thm:decay} for steps]
Let $g$ be a law of the steps~\eqref{eq:decay-step} and let $W$ and $T_H(W)$ lie in its domain with $H$ within the bound. As $\eta\to0$ the step with decay tends to $T_H(W)$. By continuity $g(T_H(W))=g(W)$, so $g$ is a step law of Theorem~\ref{thm:main}. Conversely, the step with decay multiplies $M_i$ on the right by
\[
 \begin{pmatrix}(1-\eta\lambda_i)I&G_i\T\\G_i&(1-\eta\lambda_{i+1})I\end{pmatrix},
\]
which is invertible for small $\eta$ and $H$. It preserves every $S_i$.
\end{proof}

\begin{proof}[Proof of Theorem~\ref{thm:decay} for one coefficient]
Since $DC(W)Y_H(W)=0$ and $C$ is quadratic, $\dot C=-2\lambda C$ along every trajectory. The functions in the statement are therefore laws. For the converse let $g$ be a law near a regular point $W_*$. By Lemma~\ref{lem:decay}, $g=\gamma(c)$ for a tuple $c$ of $R$ balance entries with independent differentials at $W_*$. Since $\phi_s$ multiplies $c$ by $e^{-2\lambda s}$, we get $\gamma(e^{-2\lambda s}c)=\gamma(c)$, which is the stated invariance.

Suppose $C(W_*)\ne0$. If $c(W_*)$ were zero, $c$ would vanish along $\phi_s(W_*)$. The remaining entries are locally functions of $c$, so $C$ would be constant along this curve, although it is multiplied by $e^{-2\lambda s}$. Thus $c(W_*)\ne0$, and the invariant functions of $c$ are those of $c/\|c\|$. Exactly $R-1$ of them are independent. If $C(W_*)=0$, the values $c$ near zero contract to zero and every law is locally constant.
\end{proof}

\subsection{Different coefficients on the two sides of a layer}\label{app:unequal-decay}

In this part all widths are at least two.

\begin{proposition}[A local rule]\label{prop:local-rule}
Assume all widths are at least two and layers with the same coefficient are consecutive. At generic weights the laws of the flow with decay are precisely the continuous functions, unchanged under $\phi_s$ for small $s$, of the following quantities at the hidden layers $i$.
\begin{itemize}
\item If $\lambda_i=\lambda_{i+1}$, the balance $C_i$.
\item If $\lambda_i\ne\lambda_{i+1}$, the plane $S_i$ when $n_i>k_i$ and the volume $\mathrm{vol}_i$ when $n_i\ge k_i$.
\end{itemize}
The number of independent laws is
\[
 \sum_{\lambda_i=\lambda_{i+1}}\big(b(n_i)-b(h_i)\big)+\sum_{\lambda_i\ne\lambda_{i+1}}\big(k_ih_i+\mathbf 1_{\{n_i\ge k_i\}}\big),
\]
minus one unless $\phi_s$ fixes every listed quantity.
\end{proposition}

Along every trajectory
\begin{equation}\label{eq:decay-stack}
 \dot M_i=M_i\begin{pmatrix}-\lambda_iI&G_i\T\\G_i&-\lambda_{i+1}I\end{pmatrix}.
\end{equation}
Hence $S_i$ is constant and $\mathrm{vol}_i$ decays at the rate $\kappa_i=\lambda_in_{i-1}+\lambda_{i+1}n_{i+1}$, which is minus the trace of the last matrix. If $\lambda_i=\lambda_{i+1}$ then $\dot C_i=-2\lambda_iC_i$. All listed quantities move along any trajectory exactly as they do along $\phi_s$. The functions in the proposition are therefore laws. We now prove that there are no others.

\paragraph{Separating the layers.}
Write $E_jX$ for the tuple with $X$ at layer $j$ and zeros elsewhere. Conjugating the flow of $Y_H$ by $\phi_s$ gives, up to a constant change of speed, the flow of
\[
 \sum_{j=1}^L e^{-2s\lambda_j}E_j(Y_H)_j .
\]
A law is constant along all these flows by Lemma~\ref{lem:decay}. Exponentials with different exponents are linearly independent on every interval. By~(i) a law is therefore constant along the flow of $\sum_{\lambda_j=\rho}E_j(Y_H)_j$ for each value $\rho$. Let $i$ be a hidden layer with $\lambda_i\ne\lambda_{i+1}$. Layers with the same coefficient are consecutive, so by adding such fields we see that a law is constant along the flow of
\begin{equation}\label{eq:prefix}
 Y_H^{\le i}=\sum_{j\le i}E_j(Y_H)_j .
\end{equation}
Put $X_j(W)=(W_L\cdots W_{j+1})\T H(W_j\cdots W_1)\T$ and $\operatorname{sym}X=\frac12(X+X\T)$. Moving only layer $j$ with velocity $(Y_H)_j$ changes $C_j$ at the rate $2\operatorname{sym}X_j$ and $C_{j-1}$ at the rate $-2\operatorname{sym}X_{j-1}$, where terms without a hidden layer are omitted. The sum over $j\le i$ telescopes. The field $Y_H^{\le i}$ changes $C_i$ at the rate
\begin{equation}\label{eq:one-balance}
 2\operatorname{sym}X_i(W)
\end{equation}
and fixes every other balance. Under this field $\dot M_i=M_i\left(\begin{smallmatrix}0&0\\G_i&0\end{smallmatrix}\right)$. It therefore preserves $S_i$ and, when $n_i\ge k_i$, also $\mathrm{vol}_i$.

\begin{lemma}[Moving one balance]\label{lem:one-balance}
Suppose the profile is reduced. For generic $W$ let $U$ be any relative neighborhood of $W$ in its balance level. The matrices $\operatorname{sym}X_i(V)$, for $V\in U$ and arbitrary $H$, span $\Sym(n_i)$ if $n_i<k_i$ and the orthogonal complement of $C_i^{-1}$ if $n_i=k_i$.
\end{lemma}
\begin{proof}
\emph{Generic conditions.} We assume that $DC$ is onto and that, for every hidden $j$, the first column $u$ of $W_j$ and the first column of $W_{j+1}\T$ are both cyclic for $C_j$. For $u$ this means that $u,C_ju,\ldots,C_j^{n_j-1}u$ form a basis. Each condition is the nonvanishing of a polynomial, and each holds somewhere. For the first this is Lemma~\ref{lem:rank}. For the second let $e_1$ be the first column of $W_j$ and distribute $e_1+e_2,\ldots,e_{n_j-1}+e_{n_j}$ over the other columns of $M_j$, leaving any further columns zero. This is possible since $n_j\le k_j$. Then $C_j$ is tridiagonal with nonzero entries next to the diagonal, so $e_1$ is cyclic. The remaining condition is symmetric. We use two consequences.
\begin{itemize}
\item[(c1)] A matrix that commutes with $C_j$ and annihilates one of the two cyclic vectors is zero.
\item[(c2)] The stack $M_j$ is onto, because its image contains $u$ and is invariant under $C_j=M_j\diag(I,-I)M_j\T$.
\end{itemize}

\emph{The annihilator.} Shrink $U$ so that these conditions hold on it. A symmetric matrix $Q$ is orthogonal to all the matrices in question if and only if
\begin{equation}\label{eq:q-ann}
 V_L\cdots V_{i+1}\,Q\,V_i\cdots V_1=0\qquad(V\in U).
\end{equation}
We remove the outer factors one at a time. Let $1\le l\le i<h\le L$ and suppose that
\[
 T=V_h\cdots V_{i+1}\,Q\,V_i\cdots V_l
\]
vanishes on $U$. Fix a matrix $K$ and let $D_j$ be the gradient of $\langle K,T\rangle$ in $V_j$, so $D_j=0$ unless $l\le j\le h$. This function vanishes on $U$. Its gradient is therefore orthogonal to $\ker DC$ and lies in the image of $DC^*$. By~\eqref{eq:ann} there are symmetric matrices $\Gamma_j$, depending on $K$ and $V$, with
\begin{equation}\label{eq:multipliers}
 D_j=\Gamma_jV_j-V_j\Gamma_{j-1},\qquad\Gamma_0=\Gamma_L=0 .
\end{equation}
At every hidden $j\ne i$ we have $D_jV_j\T=V_{j+1}\T D_{j+1}$. Inside the product both sides are the same matrix. At the ends $j=l-1$ and $j=h$ one side has a zero gradient and the other contains the factor $T=0$. Elsewhere both sides vanish. Substituting~\eqref{eq:multipliers} gives
\[
 \Gamma_jV_jV_j\T+V_{j+1}\T V_{j+1}\Gamma_j
 =V_j\Gamma_{j-1}V_j\T+V_{j+1}\T\Gamma_{j+1}V_{j+1} .
\]
The right side is symmetric, hence so is the left. This says that $\Gamma_j$ commutes with $C_j$ for $j\ne i$. If in addition $\Gamma_jV_j=0$ or $V_{j+1}\Gamma_j=0$, then $\Gamma_j=0$ by~(c1). Starting from $\Gamma_0=0$ and $D_1=\cdots=D_{l-1}=0$ we get $\Gamma_1=\cdots=\Gamma_{l-1}=0$. In the same way $\Gamma_{L-1}=\cdots=\Gamma_h=0$.

Suppose $l<i$ and write $T=T'V_l$, so $(T')\T K=D_l=\Gamma_lV_l$. Since $n_{l-1}\ge2$, there is a nonzero $x$ whose first coordinate is zero. Take $K=ax\T$ for any $a$. The first column of $(T')\T ax\T$ vanishes, so $\Gamma_l$ annihilates the first column of $V_l$ and $\Gamma_l=0$ by~(c1). Hence $(T')\T a=0$ for every $a$, and $T'=0$ on $U$. If $h>i+1$, write $T=V_hT''$, so $K(T'')\T=D_h=-V_h\Gamma_{h-1}$. The choice $K=xa\T$ with $x\in\R^{n_h}$ of the same kind gives $T''=0$. Repeating this we reach $V_{i+1}QV_i=0$ on $U$.

\emph{The last two factors.} Apply~\eqref{eq:multipliers} once more with $l=i$ and $h=i+1$. All $\Gamma_j$ with $j\ne i$ vanish, and the two remaining equations combine to
\begin{equation}\label{eq:last-pair}
 \Gamma_iM_i=QM_i\Omega_K,\qquad\Omega_K=\begin{pmatrix}0&-K\T\\K&0\end{pmatrix},
\end{equation}
for every $K$. Put $S=M_i\T QM_i$. The matrix $M_i\T\Gamma_iM_i=S\Omega_K$ is symmetric and $\Omega_K$ is skew. Hence $S\Omega_K+\Omega_KS=0$ for every $K$. Write $S=\left(\begin{smallmatrix}A&B\\B\T&A'\end{smallmatrix}\right)$. The equation says that $BK$ is symmetric and $AK\T=-K\T A'$ for all $K$. The first forces $B=0$ because $n_{i-1}\ge2$, and the second forces $A=cI$ and $A'=-cI$. Thus $S=c\diag(I,-I)$. If $n_i<k_i$, the rank of $S$ is at most $n_i$, so $c=0$. Then $M_i\T QM_i=0$ and $Q=0$ since $M_i$ is onto. If $n_i=k_i$, then $M_i$ is invertible and $Q=cC_i^{-1}$ by~\eqref{eq:imC}.

Conversely $V_{i+1}C_i^{-1}V_i$ is an off-diagonal block of $M_i\T C_i^{-1}M_i=\diag(I,-I)$ and vanishes. Since $C_i$ is constant on $U$, the matrix $C_i^{-1}$ satisfies~\eqref{eq:q-ann}.
\end{proof}

\begin{proof}[Proof of Proposition~\ref{prop:local-rule}]
First let the profile be reduced and let $W_*$ be generic. By Lemma~\ref{lem:decay} a law has the form $g=\gamma\circ C$ near $W_*$. Let $\mathcal Q$ send a tuple of balances to the listed quantities, using $\log\mathrm{vol}_i=\frac12\log|\det C_i|$ in place of $\mathrm{vol}_i$. Since $2\,\dd\log\mathrm{vol}_i=\langle C_i^{-1},\dd C_i\rangle$, $\mathcal Q$ is a submersion. The kernel of its differential at $C(W_*)$ is the direct sum of the spans in Lemma~\ref{lem:one-balance} over the hidden layers with $\lambda_i\ne\lambda_{i+1}$.

Take $V$ near $W_*$ on the same balance level and a smooth local section of $C$ through $V$. Following the section by the flow of $Y_H^{\le i}$ for time $t$ and then by $C$ defines a local map $\theta_t$ of balance space with $\theta_0=\mathrm{id}$. It satisfies $\gamma\circ\theta_t=\gamma$ and $\mathcal Q\circ\theta_t=\mathcal Q$, and its velocity at $C(W_*)$ is~\eqref{eq:one-balance} at $V$. By Lemma~\ref{lem:one-balance} finitely many choices of $V$, $H$ and $i$ give a basis of $\ker D\mathcal Q$. Compose the corresponding maps with independent times. By the inverse function theorem the images of each $c$ near $C(W_*)$ contain a neighborhood of $c$ in its fiber of $\mathcal Q$, of locally uniform size. Thus $\gamma$ is constant on these fibers near $C(W_*)$, and $g$ is a continuous function of the listed quantities. It is unchanged under $\phi_s$ by Lemma~\ref{lem:decay}. The rescaling multiplies $C_i$ by $e^{-2\lambda_is}$ and shifts $\log\mathrm{vol}_i$ by $-\kappa_is$ with $\kappa_i>0$. At generic weights this motion is trivial or has nonzero velocity, which gives the count.

For a general profile let $\mcI$ be the set of layers with $n_i>k_i$. Near generic weights the planes $S_i$, $i\in\mcI$, and the reduced weights in smooth orthonormal frames $E_i$ of these planes are local coordinates. The frames can be chosen such that the reduced weights at the given point are generic. The weights for which this is impossible form a semialgebraic set without interior, since the reduced weights can be varied freely. The decay commutes with the frames. By Section~\ref{sec:compression} the flow with decay fixes the planes and moves the reduced weights by the flow with decay of the reduced chain. Each reduced width still exceeds either neighbor, so equality of width and neighbor sum holds in the reduced chain exactly at the layers with $n_i\ge k_i$. The previous paragraph applies in every slice, with neighborhoods of locally uniform size. A law is therefore a function of the planes and of the quantities listed for the reduced chain. The reduced stack has the same volume. If $\lambda_i=\lambda_{i+1}$ at a layer $i\in\mcI$, the plane $S_i$ and the reduced balance $\bar C_i$ are equivalent to $C_i=E_i\bar C_iE_i\T$, and $k_ih_i+b(k_i)=b(n_i)-b(h_i)$.
\end{proof}

\begin{proof}[Proof of Theorem~\ref{thm:decay} for distinct coefficients]
First let the profile be reduced. No balance is listed in Proposition~\ref{prop:local-rule} and at most one volume is. The rescaling shifts its logarithm at a nonzero rate. Laws are therefore locally constant at generic weights and by~(ii) on every ball in their domain. For a general profile, a law restricted to a slice $\mcV(P)$ is a law of the reduced chain. It is constant on the intersection of the slice with any ball in the domain. The proof for steps in Appendix~\ref{sec:step-laws} uses only this property, so near every point a law is a continuous function of the planes listed in Theorem~\ref{thm:main}. Conversely these planes are constant by~\eqref{eq:decay-stack}.
\end{proof}

\paragraph{The two hypotheses.}
With two layers $n_i\ge k_i$ an additional law can survive. In $(2,4,2,4,2)$ with distinct coefficients the generic list consists of $\kappa_3\log\mathrm{vol}_1-\kappa_1\log\mathrm{vol}_3$. Finite steps destroy it. If layers with the same coefficient are not consecutive, there can be laws outside the list. In $(2,4,2,2)$ with coefficients $(\alpha,\beta,\alpha)$ and $\alpha\ne\beta$, the difference $\|W_1\|_F^2-\|W_3\|_F^2$ decays at the rate $2\alpha$ for every loss. Its product with $\mathrm{vol}_1^{-\alpha/(\alpha+\beta)}$ is a law, whereas Proposition~\ref{prop:local-rule} would list none.

\subsection{A ReLU layer}\label{app:relu}

Put $z_j=(u_j,v_j)\in\R^{p+q}$ and $J=\diag(I_p,-I_q)$, so $D_j=z_j\T Jz_j$, and
\[
 B(x,a)=\begin{pmatrix}0&xa\T\\ax\T&0\end{pmatrix}.
\]
Let $x$ be the input of an example and $-a$ the gradient of the loss in the output. By the chain rule a unit with $u_j\T x>0$ has velocity $B(x,a)z_j$ under flow, and the other units are fixed. In a step the learning rate is absorbed in $a$ and $z_j$ becomes $(I+B(x,a))z_j$. A flow law is constant along trajectories on which no $u_j\T x$ vanishes. For a step law one bound on $\|x\|\|a\|$ works for all starts near a given point and all inputs with $u_j\T x\ne0$ for every $j$. Both endpoints lie in the domain.

\begin{proposition}[Fixed inputs]\label{prop:inputs}
Let $p\ge2$. Fix inputs $x_1,\ldots,x_m$ and an open set $O$ of weights on which every $u_j\T x_i$ has a constant nonzero sign. Test laws on $O$ with these inputs only. Near every point of $O$ at which no $z_j$ vanishes, the flow laws are precisely the continuous functions of $D_1,\ldots,D_r$ if and only if
\begin{itemize}
\item[(a)] for every unit the inputs on which it is active span $\R^p$, and
\item[(b)] no two units are active on the same set of inputs.
\end{itemize}
Under (a) and (b) every step law on $O$ is locally constant.
\end{proposition}
\begin{proof}
\emph{Flow.} For linear losses $a$ is constant, and on $O$ the fields are linear in $z=(z_1,\ldots,z_r)$. By~(i) a law is constant along the flows of the Lie algebra $\mathfrak g\subseteq\mathfrak k^r$ they generate, where $\mathfrak k=\{X:X\T J+JX=0\}$. For skew $A$,
\begin{align*}
 [B(x,a),B(y,b)]&=\diag\big((a\T b)(xy\T-yx\T),\,(x\T y)(ab\T-ba\T)\big),\\
 [\diag(A,0),B(x,a)]&=B(Ax,a).
\end{align*}
Since $p\ge2$, three statements follow. The matrices $B(x,a)$ with $x$ in a spanning set and all $a$ generate $\mathfrak k$. An ideal of $\mathfrak k$ containing $B(x,a)$ for one $x\ne0$ and all $a$ is $\mathfrak k$. Finally $[\mathfrak k,\mathfrak k]=\mathfrak k$.

Assume (a) and (b). By~(a) the projection of $\mathfrak g$ to each unit is $\mathfrak k$. Let $j\ne k$. By~(b) some input $x_i$ is active on exactly one of them, say on $j$. The elements of the projection of $\mathfrak g$ to these two units that vanish at $k$ form an ideal of $\mathfrak k$ at $j$, which contains $B(x_i,a)$ for all $a$ and hence is $\mathfrak k$. Since the projection to $k$ is also $\mathfrak k$, the projection to the pair is $\mathfrak k^2$. Thus for every ordered pair the elements of $\mathfrak g$ vanishing at one unit project onto $\mathfrak k$ at the other. A bracket of an element vanishing at $k$ with one vanishing at $k'$ vanishes at both, and $[\mathfrak k,\mathfrak k]=\mathfrak k$. By induction the elements vanishing at all units except $j$ project onto $\mathfrak k$ at $j$, so $\mathfrak g=\mathfrak k^r$. For $z_j\ne0$ we have $\{Xz_j:X\in\mathfrak k\}=(Jz_j)^\perp$, because $\mathfrak k=\{J\Omega:\Omega\text{ skew}\}$ and skew matrices map $z_j$ onto $z_j^\perp$. This is the tangent space of the level of $D_j$. Laws are therefore locally constant on the levels of $D$, which is a submersion where no $z_j$ vanishes, and they are locally functions of $D$. The converse holds because $\mathfrak k$ preserves $z_j\T Jz_j$.

If~(a) fails at unit $j$, some $w\ne0$ is orthogonal to all inputs on which it is active, and $w\T u_j$ is a law. If~(b) fails for $j\ne k$, then $z_j\T Jz_k$ is a law, since both units are moved by the same elements of $\mathfrak k$. Neither is a function of $D$ near any point.

\emph{Steps.} Let $g$ be a step law on $O$ and assume~(a) and~(b). Taking $n$ steps with $a/n$ and letting $n\to\infty$ shows that $g$ is constant along the flows of linear losses. The first part of the proof uses only these flows, so $g=\gamma(D)$ near each point where no $z_j$ vanishes. A step with input $x$ changes $D_j$ at an active unit by
\begin{equation}\label{eq:relu-drift}
 \|x\|^2(a\T v_j)^2-\|a\|^2(u_j\T x)^2,
\end{equation}
which is a case of the exact identity of \citet[Appendix~I, Eq.~41]{kunin}. Fix a unit $k$ and choose by~(a) an input $x_i$ on which it is active. Consider weights at which no $z_j$ vanishes and $u_k$ is not parallel to $x_i$. Rotate $u_k$ slightly in the plane of $u_k$ and $x_i$ and keep all other weights. This changes no $D_j$. After the step it changes only the value of $D_k$, which moves through an interval as $(u_k\T x_i)^2$ varies. By~(iii) $\gamma$ is constant along a short segment in the $k$th coordinate direction through the value of $D$ at the endpoint of the step. For small $a$ the step is a diffeomorphism close to the identity, so these endpoints cover a neighborhood of the given weights, with segments of locally uniform length. This holds for every $k$, so $g$ is locally constant there. The excluded weights are zeros of a nonzero polynomial, and~(ii) completes the proof.
\end{proof}

\begin{proof}[Proof of Theorem~\ref{thm:relu}]
Let $\mathcal P(z)$ be the product of all $\|u_j\|^2\|v_j\|^2$ and all $\|u_j\|^2\|u_k\|^2-(u_j\T u_k)^2$ with $j<k$. Suppose $\mathcal P(z)\ne0$. The inputs with $u_j\T x>0$ form a nonempty open set, so they contain a basis of $\R^p$. For $j\ne k$ there is an input with $u_j\T x>0>u_k\T x$. All these inputs can be chosen with $u_l\T x\ne0$ for every $l$. Near $z$ they satisfy the conditions of Proposition~\ref{prop:inputs}. Flow laws are therefore functions of $D$ near $z$, and step laws are locally constant.

For flow, the extension to all points where no $z_j$ vanishes is the argument of Lemma~\ref{lem:laws} with $D$ and $\mathcal P$ in place of $C$ and $P$. For steps, the extension to all weights is~(ii).

\emph{Weight decay.} The proof of Lemma~\ref{lem:decay} applies to the fields of single examples, and letting $\eta\to0$ again reduces steps with decay to steps without. With one coefficient, laws are functions $\gamma(D)$ with $\gamma(e^{-2\lambda s}D)=\gamma(D)$, and conversely $\dot D=-2\lambda D$. Now let $u_j$ and $v_j$ have coefficients $\lambda_u\ne\lambda_v$. At weights with $\mathcal P\ne0$ increase $\|u_k\|^2$ and $\|v_k\|^2$ by the same small amount $\tau$ without changing any direction. This changes no $D_j$. After the rescaling $\phi_s$ it changes only $D_k$, by $\tau(e^{-2\lambda_us}-e^{-2\lambda_vs})\ne0$. As in the proof of Proposition~\ref{prop:inputs}, $\gamma$ is locally constant in each coordinate direction. Laws are locally constant where $\mathcal P\ne0$ and everywhere by~(ii).
\end{proof}

\paragraph{The hypotheses.}
For $p=1$ the units with $u_j>0$ and those with $u_j<0$ form two linear networks. A group of more than $q+1$ units then keeps the subspace of its stack. At a zero pair with $q=1$ the flow has laws that are not functions of $D$, for example $\operatorname{sgn}(v_j)\max(-D_j,0)$.

\paragraph{Biases.}
Trained biases $b_j$ replace $x$ by $(x,1)$ and $u_j$ by $(u_j,b_j)$. When the $u_j$ are nonzero and the vectors $(u_j,b_j)$ are pairwise nonparallel, inputs of the form $(x,1)$ still satisfy~(a) and~(b). The theorem then holds for every $p\ge1$ with $D_j=\|u_j\|^2+b_j^2-\|v_j\|^2$.

\paragraph{Leaky ReLU and absolute value.}
The theorem also holds for $\sigma(t)=\alpha_+t$ for $t\ge0$ and $\sigma(t)=\alpha_-t$ for $t<0$ with $\alpha_+\ne\alpha_-$. Suppose $(y_j',y_j'')_j$ is orthogonal to the velocities of all examples at weights with $\mathcal P\ne0$. Then $\sum_j\sigma'(u_j\T x)A_jx=0$ off the kinks, with $A_j=v_j(y_j')\T+y_j''u_j\T$. Comparing the two sides of $u_k^\perp$ gives $A_kx=0$ on $u_k^\perp$, so $A_k=b_ku_k\T$ and $\sum_j\sigma(u_j\T x)b_j=0$ for all $x$. The derivative of this sum jumps by $(\alpha_+-\alpha_-)b_ku_k\T$ across $u_k^\perp$. Hence $b_k=0$, and $(y_k',y_k'')$ is a multiple of $Jz_k$. The velocities thus span the tangent spaces of the levels of $D$ without any brackets, which replaces the first part of the proof of Proposition~\ref{prop:inputs}. In~\eqref{eq:relu-drift} the change is multiplied by $\sigma'(u_j\T x)^2$, and the rest of the argument is unchanged for an input with $\sigma'(u_k\T x)\ne0$.

\subsection{ReLU networks of any depth}\label{app:relu-depth}

This part proves Theorem~\ref{thm:deep}. At a regular input the active units form a linear chain, and Theorem~\ref{thm:main} describes its laws. Patterns that differ in a single unit then show which of these laws belong to the network.

\paragraph{Patterns.}
Put $z_0=x$ and $z_i=\sigma(W_iz_{i-1})$ for $i<L$. Let $Q_i$ be the set of active units of layer $i$ at a regular input $x$. We call $Q=(Q_1,\ldots,Q_{L-1})$ the pattern of $x$, and $Q_i$ also denotes the diagonal projection onto these coordinates. The sets $Q_0$ and $Q_L$ contain all inputs and all outputs. The inputs with pattern $Q$ form an open polyhedral cone $K_Q(W)$, on which
\[
 f_W(x)=W_LQ_{L-1}W_{L-1}\cdots Q_1W_1x .
\]
For $a\in\R^{n_L}$ let $\beta_L=a$ and $\beta_i=Q_iW_{i+1}\T\beta_{i+1}$. If $-a$ is the gradient of the loss in the output, the example moves $W_i$ with velocity $\beta_iz_{i-1}\T$ under flow. In a step the learning rate is absorbed in $a$ and $W_i$ becomes $W_i+\beta_iz_{i-1}\T$. Only weights between active units can move. Laws are tested on single examples with regular inputs exactly as in Appendix~\ref{app:relu}.

\paragraph{Generic weights.}
Let $\mathcal Q(W)$ be the set of patterns of regular inputs. For each $Q$ the weights with $K_Q(W)\ne\varnothing$ form an open semialgebraic set, whose boundary is closed and has measure zero. Off these finitely many boundaries $\mathcal Q(W)$ is locally constant. We also exclude the zeros of finitely many nonzero polynomials. They express the conditions that are called generic below, one for each of the finitely many possible choices of sets of units, and do not depend on $W_*$. From now on $W_*$ is one of the remaining points, has a regular input and satisfies~(a). All weights lie in a small neighborhood of $W_*$ on which $\mathcal Q=\mathcal Q(W)$ is constant. The linear chains that occur below have at least two inputs and hidden widths at least two, so Theorem~\ref{thm:main} applies to them for every $n_L\ge1$.

\begin{lemma}[Single switches]\label{lem:switch}
Regular inputs are dense in $\R^{n_0}$. Any two patterns in $\mathcal Q$ are joined by a sequence in $\mathcal Q$ in which consecutive patterns differ in exactly one unit.
\end{lemma}
\begin{proof}
For $Q\in\mathcal Q$ let $\ell^Q_{i,k}$ be the linear form of $x$ given by row $k$ of $W_iQ_{i-1}W_{i-1}\cdots Q_1W_1$. At generic weights no such form vanishes, and no two different forms with the same $Q$ are proportional. Indeed all $Q_i$ have at least two elements by~(a), so the product to the right of $W_i$ generically has rank at least two. For two units of one layer the rows of $W_i$ vary independently. For units of different layers the row of the later unit varies while the earlier form is fixed.

Let $K$ be the union of the closures of the cones $K_Q(W)$. Let $E$ be the union of the common zero spaces of two different forms with the same $Q\in\mathcal Q$. These finitely many spaces have codimension two, so $\R^{n_0}\setminus E$ is connected. Let $x\in K\setminus E$ lie in the closure of $K_Q(W)$. At most one form $\ell^Q_{i,k}$ vanishes at $x$, and if there is none then $x\in K_Q(W)$. Otherwise all other units keep their signs in a ball around $x$, and unit $k$ of layer $i$ receives $\ell^Q_{i,k}$ on this ball. The two open halves of the ball then consist of regular inputs. One half has the pattern $Q$, and on the other half exactly this unit is switched. Hence $K\setminus E$ is open and closed in $\R^{n_0}\setminus E$, so the two sets are equal and regular inputs are dense.

Given two patterns, choose $x$ and $x'$ in their cones but outside $E$. The lines through $x$ that meet a given subspace in $E$ lie in a proper subspace, and the same holds for $x'$. We can therefore choose $y$ off the zero sets of all forms such that the segments from $x$ to $y$ and from $y$ to $x'$ avoid $E$. Each form vanishes at most once on each segment, so all but finitely many points of the segments are regular. By the previous paragraph exactly one unit switches at each of the exceptions.
\end{proof}

A used unit that is not always active therefore switches alone somewhere. There are two patterns in $\mathcal Q$ that differ only in this unit. Let $V_i$ and $A_i$ be the sets of used and of always active units of layer $i$, so that $|V_i|=n_i^\circ$ and $|A_i|=s_i$. Since $W_1(-x)=-W_1x$ and regular inputs are dense, all units of the first layer are used and none is always active. An always active unit of layer $i$ is active together with every unit in $V_{i-1}$ and $V_{i+1}$. All entries of $M_i^\circ$ are thus used weights.

Call a smooth field near $W_*$ \emph{admissible} for a continuous function if the function is constant along its trajectories. By~(i) admissible fields are closed under linear combinations and brackets, and multiplying one by a smooth function only changes its speed.

\begin{proof}[Proof of Theorem~\ref{thm:deep} for steps]
Let $g$ be a step law near $W_*$. For $Q\in\mathcal Q$ let $M_i^Q$ be the stack of the active chain at layer $i$, with rows $Q_i$ and columns $Q_{i-1}\cup Q_{i+1}$. Call layer $i$ \emph{wide for $Q$} if $|Q_i|>|Q_{i-1}|+|Q_{i+1}|$. Two neighboring layers cannot both be wide for $Q$.

\emph{One pattern.} We claim that a field is admissible for $g$ if it moves only weights between units active in $Q$ and preserves $\im M_i^Q$ for every layer $i$ that is wide for $Q$. In the proof of Theorem~\ref{thm:step-rank} the maximal endpoint rank is witnessed by a minor that is a polynomial in the start and the controls. At generic weights it is not the zero polynomial of the controls. It is therefore nonzero for some controls $(a_t,x_t)$ with $x_t$ in a compact subset of $K_Q(W_*)$ and arbitrarily small $a_t$. All intermediate weights then stay near $W_*$, and every $x_t$ keeps the pattern $Q$. As in Appendix~\ref{sec:step-laws}, $g$ is locally constant on the slices~\eqref{eq:slice} of the active chain. This is the claim.

Let $w_{ub}$ be the weight between unit $u$ of layer $i$ and unit $b$ of layer $i-1$ or $i+1$. For $b,c\in Q_{i-1}\cup Q_{i+1}$ the field
\[
 T^Q_{bc}=\sum_{u\in Q_i}w_{ub}\,\partial_{w_{uc}}
\]
adds a multiple of column $b$ of $M_i^Q$ to column $c$. It is admissible if layer $i$ is wide for $Q$, and also if none of the layers $i-1,i,i+1$ is. Call a used weight \emph{free} if its translation $\partial_{w_{ub}}$ is admissible. A weight between units active in $Q$ is free if neither of their layers is wide for $Q$.

\emph{Weights that are not free.} We use two brackets. Let layer $i$ be wide for $Q$ and let $u\in Q_i$. For $b\ne c$ we have $[\partial_{w_{ub}},T^Q_{bc}]=\partial_{w_{uc}}$. If one weight in row $u$ of $M_i^Q$ is free, then all of them are. Next let the weight between $u$ in layer $i$ and $v$ in layer $i+1$ join active units in $Q$ and in $Q'$, let layer $i$ be wide for $Q$, and let layer $i+1$ be wide for $Q'$. For $b\in Q_{i-1}$,
\[
 [T^Q_{bv},T^{Q'}_{uu}]=w_{ub}\,\partial_{w_{uv}},
\]
where the second field scales column $u$ of $M_{i+1}^{Q'}$. Since $w_{ub}\ne0$ at generic weights, this weight is free. A used weight that is not free thus has an end, which we call its \emph{center}, whose layer is wide for every pattern that activates both ends.

Let unit $u$ of layer $i$ be the center of a weight that is not free, and let $Q$ be a pattern that activates both ends. Then layer $i$ is wide for $Q$ and no weight in row $u$ of $M_i^Q$ is free. Let $Q'$ differ from $Q$ in one unit. Suppose first that $u\in Q'_i$. Since $Q_{i-1}$ and $Q'_{i-1}$ have a common element, some weight in row $u$ of $M_i^Q$ also joins active units in $Q'$. It is not free, and its center is $u$. The same two statements therefore hold for $Q'$. Suppose now that $Q'$ arises from $Q$ by switching $u$ off. Then $|Q'_i|=|Q_i|-1\ge|Q_{i-1}|+|Q_{i+1}|$, so the neighbors of layer $i$ are not wide for $Q'$. Both $T^Q_{bc}$ and $T^{Q'}_{bc}$ are admissible, and their difference is $w_{ub}\,\partial_{w_{uc}}$. This would make a weight in row $u$ free. By Lemma~\ref{lem:switch} it follows that $u$ is always active and that layer $i$ is wide for every pattern.

\emph{The surviving planes.} Let $N\subseteq A_i$ be the set of all centers in layer $i$ and suppose that it is not empty. The weights between $N$ and $V_{i-1}\cup V_{i+1}$ are not free, and all other weights in the rows of $M_i^Q$ are free for every $Q$. Subtracting translations of free weights from $T^Q_{bc}$ we see that
\[
 T_{bc}=\sum_{u\in N}w_{ub}\,\partial_{w_{uc}}
\]
is admissible if some pattern activates both $b$ and $c$. For different $b,c,d$ we have $[T_{bc},T_{cd}]=T_{bd}$. Consecutive patterns in Lemma~\ref{lem:switch} have a common unit in layer $i-1$, so $T_{bc}$ is admissible for all $b,c\in V_{i-1}\cup V_{i+1}$. Let $M$ be the matrix of the weights between $N$ and $V_{i-1}\cup V_{i+1}$. The function $g$ is thus invariant under $M\mapsto MX$ for all matrices $X$ near the identity. At generic weights $M$ has maximal rank. If $|N|\le k_i^\circ$, these motions reach all matrices near $M$, and the weights would be free. Hence $s_i\ge|N|>k_i^\circ$, and $g$ depends on $M$ only through $\im M$, which is the projection of $\im M_i^\circ$ to the coordinates in $N$. Layers with centers are wide for the same patterns and are not neighbors, so their stacks have no weights in common. Near $W_*$ the law $g$ is therefore a continuous function of the unused weights and of the planes $\im M_i^\circ$ with $s_i>k_i^\circ$.

\emph{Converse.} Unused weights never move. In a step with pattern $Q$ the columns of $M_i^\circ$ in $Q_{i-1}\cup Q_{i+1}$ are multiplied from the right by the matrix in~\eqref{eq:support} for the active chain, and the other columns are fixed. For small steps this matrix is invertible, so $\im M_i^\circ$ is constant. If $s_i>k_i^\circ$, then layer $i$ is wide for every pattern. The listed stacks have no weights in common and full column rank at generic weights. All listed quantities are independent, and their number is $U+\sum_ik_i^\circ(s_i-k_i^\circ)_+$.
\end{proof}

\paragraph{Classes.}
For the flow we also assume~(b) and~(c). Two used units of one layer belong to the same \emph{class} if the same patterns activate them. By Lemma~\ref{lem:switch} a class is a single unit or the set $A_i$. A class $B$ of layer $i$ is contained in $Q_i$ or disjoint from it. Let $N(B)$ be the set of units of layer $i-1$ that some pattern activates together with $B$. For $i=1$ this is $Q_0$, and for $B=A_i$ with $i\ge2$ it is $V_{i-1}$. By~(a) and~(c) every class satisfies $|N(B)|\ge2$ and $|B|\le|N(B)|$.

\paragraph{Coordinates.}
For a class $B$ of layer $i$ let $X_B$ be the block of $W_i$ with rows $B$ and columns $N(B)$. Let $Z_B$ be the block of $W_{i+1}$ with columns $B$ whose rows are the units that some pattern activates together with $B$. The entries of
\[
 D_B=X_BX_B\T-Z_B\T Z_B
\]
are the entries of $C_i^\circ$ in the theorem. Every used weight of the layers before the last is an entry of exactly one $X_B$. Let $\omega$ be the tuple of unused weights and $W_{>i}$ the tuple of used weights of the layers after $i$. Let $D^{\le i}$ collect the $D_B$ of the first $i$ layers and put $D=D^{\le L-1}$. At generic weights every $X_B$ has full row rank. Since $D_B$ depends only on $X_B$ and on later weights, $W\mapsto(D^{\le i},\omega,W_{>i})$ is then a submersion.

\begin{proof}[Proof of Theorem~\ref{thm:deep} for the flow]
Let $g$ be a flow law near $W_*$. We prove by induction for $0\le i\le L-1$ that near $W_*$
\[
 g=g_i(D^{\le i},\omega,W_{>i})
\]
with a continuous $g_i$ for which, at fixed $D^{\le i}$ and $\omega$, the fields
\begin{equation}\label{eq:deep-fields}
 \nabla_{W_{>i}}\langle a,\,W_LQ_{L-1}W_{L-1}\cdots Q_{i+1}W_{i+1}c\rangle
\end{equation}
are admissible for all $Q\in\mathcal Q$, all $a$ and all $c\in\R^{n_i}$ supported in $Q_i$. For $i=0$ we have $c=x$ and $g_0=g$. An example with a linear loss and $x\in K_Q(W_*)$ gives such a field. The fields are linear in $x$ and this open cone contains a basis.

Let $1\le i\le L-1$ and assume the statement for $i-1$. For $Q\in\mathcal Q$ let $A(Q)$ be the union of the sets $Q'_{i-1}$ over all $Q'\in\mathcal Q$ with $Q'_l=Q_l$ for $l\ge i$. The fields~\eqref{eq:deep-fields} for $i-1$ depend on $Q$ only through these $Q_l$. They are therefore admissible for all $c$ supported in $A(Q)$, and all weights between $A(Q)$ and $Q_i$ are used.

\emph{Rotating all active rows.} Write $w_{kj}$ for the entries of $W_i$. For units $j\ne j'$ of layer $i-1$ and a set $S$ of units of layer $i$ let $\rho_{jj'}^S$ be the field with $\dot w_{kj}=-w_{kj'}$ and $\dot w_{kj'}=w_{kj}$ for $k\in S$ that fixes all other weights. Take $j,j'\in A(Q)$. The admissible fields with $c$ supported in $A(Q)$ are the fields of the linear chain with factors
\[
 (W_i)_{Q_i,A(Q)},\quad(W_{i+1})_{Q_{i+1},Q_i},\quad\ldots,\quad(W_L)_{Q_L,Q_{L-1}} .
\]
At generic weights its balance map has maximal rank. The field $\rho_{jj'}^{Q_i}$ multiplies the first factor by orthogonal matrices from the right and preserves the balances of this chain. By Theorem~\ref{thm:main}, applied with all other variables fixed, $\rho_{jj'}^{Q_i}$ is admissible.

\emph{Isolating a class.} Fix $Q$ and $a$. Put $\gamma_k=\langle a,W_LQ_{L-1}\cdots Q_{i+1}W_{i+1}e_k\rangle$ for $k\in Q_i$. These functions keep this $Q$ and $a$ in the whole argument. For $S\subseteq Q_i$ and a unit $j$ whose weights to $S$ are all used let
\[
 F_j^S=\nabla_{W_{\ge i}}\sum_{k\in S}w_{kj}\gamma_k .
\]
The field $F_j^{Q_i}$ is admissible for $j\in A(Q)$. Rotations are isometries, so $[\rho,\nabla\varphi]=\nabla(\rho\varphi)$ for every smooth $\varphi$. For $Q'\in\mathcal Q$ and $j\ne j'$ in $A(Q')$ this gives
\[
 [\rho_{jj'}^{Q'_i},F_j^S]=-F_{j'}^{S\cap Q'_i},\qquad
 [\rho_{jj'}^{Q'_i},F_{j'}^{S\cap Q'_i}]=F_j^{S\cap Q'_i} .
\]
Suppose that $F_j^S$ is admissible and that $j\in A(Q')$. Since $A(Q')$ has at least two elements, $F_{j'}^{S\cap Q'_i}$ is admissible for every $j'\in A(Q')$, and so is the difference $F_j^{S\setminus Q'_i}$.

Let $B\subseteq Q_i$ be a class. We claim that $F_j^B$ is admissible for every $j\in N(B)$. Consider the admissible fields $F_j^S$ with $B\subseteq S$ and $j\in N(B)$, beginning with $S=Q_i$ and $j\in Q_{i-1}$. The set $N(B)$ is the union of the sets $A(Q')$ over the patterns with $B\subseteq Q'_i$. By~(b) these sets are linked through common elements. For $i=1$ they all equal $Q_0$. We can therefore move $j$ to any element of $N(B)$ while $S$ shrinks and still contains $B$. Suppose that $S$ contains a unit $l\notin B$. If some pattern has $B\subseteq Q'_i$ and $l\notin Q'_i$, move $j$ into $A(Q')$ and replace $S$ by $S\cap Q'_i$. Otherwise $l$ is active whenever $B$ is, and some pattern activates $l$ but not $B$. Then there are patterns $Q'$ and $Q''$ that both activate $l$, with $B\subseteq Q'_i$ and $B\cap Q''_i=\varnothing$, such that $Q'_{i-1}$ and $Q''_{i-1}$ have a common element $j$. For $i\ge2$ the two kinds of patterns would otherwise split the graph of $l$ in~(b). This $j$ lies in $N(B)$. Move to this $j$ and replace $S$ by $S\setminus Q''_i$. In both cases $l$ is removed. After finitely many steps $S=B$, and $j$ can again be moved to every element of $N(B)$.

\emph{Rotating one class.} Now $\rho_{jj'}^B$ is admissible for all $j\ne j'$ in $N(B)$. For $B=\{k\}$ take $a=e_1$. Then
\[
 [F_j^B,F_{j'}^B]=\|\nabla\gamma_k\|^2\rho_{jj'}^B .
\]
Here $\gamma_k$ is a nonzero homogeneous polynomial of positive degree, so its gradient does not vanish at generic weights. If $|B|\ge2$, the fields $F_j^B$ with $j\in N(B)$ and all $a$ are the fields of the linear chain with first factor $X_B$, second factor $(W_{i+1})_{Q_{i+1},B}$ and the same later factors, and Theorem~\ref{thm:main} applies as before.

\emph{Eliminating the layer.} Thus $g_{i-1}$ is locally constant on the orbits $X_BO$ with $O$ in the rotation group of $\R^{N(B)}$. Since $X_B$ has full row rank, the orbit contains a neighborhood of $X_B$ in its fiber of $X_B\mapsto X_BX_B\T$. Hence $g_{i-1}$ is locally a continuous function of $X_BX_B\T=D_B+Z_B\T Z_B$ and of the remaining variables, which defines $g_i$.

Let $c$ be supported in a class $B\subseteq Q_i$ and put $\tilde c=X_B\T(X_BX_B\T)^{-1}c$. The field $\sum_j\tilde c_jF_j^B$ is admissible for $g_{i-1}$. It fixes $D^{\le i-1}$ and $\omega$ by assumption and does not touch the $D_{B'}$ of the other classes of layer $i$. It also fixes $D_B$, because every $F_j^B$ is a gradient field of the linear chain with first factor $X_B$ and preserves its balances. It moves $W_{>i}$ with velocity $\sum_{k\in B}c_k\nabla\gamma_k$, which is~\eqref{eq:deep-fields}. In the coordinates $(D^{\le i},\omega,W_{>i})$ it therefore projects to the field~\eqref{eq:deep-fields} for $c$. Trajectories of the projected field lift to trajectories upstairs, so the projected field is admissible for $g_i$. By linearity in $c$ this completes the induction.

\emph{The last layer.} For $i=L-1$ the fields~\eqref{eq:deep-fields} are the constant translations of $W_L$ by $ac\T$ with $c$ supported in $Q_{L-1}$. Hence $g_{L-1}$ does not depend on the used entries of $W_L$, and $g$ is a continuous function of $D$ and $\omega$. Conversely, an example moves only weights between active units, so $\omega$ is constant. A class $B$ of layer $i$ with $B\subseteq Q_i$ keeps $D_B$ as a balance of the active chain, because the other entries of $X_B$ and $Z_B$ are fixed. The weights in $D_B$ do not move if $B\cap Q_i=\varnothing$. Since $W\mapsto(D,\omega)$ is a submersion, all listed quantities are independent.
\end{proof}

\paragraph{Weight decay.}
As for one layer, laws with decay are laws without decay that are unchanged under the decay alone. For steps with any coefficients they are the functions in Theorem~\ref{thm:deep} that are unchanged when the unused weights of each layer $i$ are multiplied by $1-\eta\lambda_i$ for small $\eta$, because decay does not move the planes. Under flow with one coefficient $\lambda$ for all layers they are the continuous functions of $D$ and $\omega$ that are unchanged under $(D,\omega)\mapsto(e^{-2\lambda s}D,e^{-\lambda s}\omega)$ for small $s$.

Now let $n_L\ge2$ and let the coefficients be pairwise distinct. Assume only~(a) and $s_i<k_i^\circ$ in every hidden layer, which is weaker than~(c). Then the flow laws are precisely the continuous functions of the unused weights that do not change when the unused weights of each layer $i$ are multiplied by $e^{-\lambda_is}$ for small $s$. These functions are laws. For the converse we show that every used weight is free. Call layer $i$ wide for $Q$ if $|Q_i|\ge|Q_{i-1}|+|Q_{i+1}|$. As in Appendix~\ref{app:unequal-decay} a law is constant along the part of each example field in a single layer. The proof of Proposition~\ref{prop:local-rule} for the active chain shows that a field is admissible if it moves only weights between active units and preserves $\im M_i^Q$ and the volume of $M_i^Q$ at every wide layer. This includes $T^Q_{bc}$ for $b\ne c$ and all differences $T^Q_{bb}-T^Q_{cc}$ if layer $i$ is wide for $Q$ or none of the layers $i-1,i,i+1$ is. The argument for steps applies with three changes. In the second bracket we use $T^{Q'}_{uu}-T^{Q'}_{tt}$ with $t\in Q'_{i+2}$, which gives the same result. When $u$ is switched off, $|Q'_i|\ge|Q_{i-1}|+|Q_{i+1}|-1$, and the neighbors of layer $i$ are still not wide for $Q'$. At the end $X$ runs through matrices of determinant one. For $|N|<k_i^\circ$ these motions still reach all matrices near $M$, so there are no centers and every used weight is free.

\paragraph{The conditions.}
Without~(a) or~(b) there can be further laws, and without~(c) the listed quantities can be dependent. We found the numbers in the following examples by exact rank computation.
\begin{itemize}
\item In a network with widths $(2,2,2,3,2)$ let $W_1=I$ and
\[
 W_2=\begin{pmatrix}1&-2\\-2&1\end{pmatrix},\qquad
 W_3=\begin{pmatrix}1&-1\\2&-3\\-4&3\end{pmatrix},\qquad
 W_4=\begin{pmatrix}1&3&2\\2&1&1\end{pmatrix}.
\]
No input activates both units of the second layer, so~(a) fails. The first two units of the third layer are active on the same inputs without being always active. Their entry of $C_3^\circ$ is a law outside the list. All this persists for weights nearby.
\item In a network with widths $(2,6,3,4,2)$ let
\[
 W_1\T=\begin{pmatrix}2&1&1&-2&-1&-1\\-1&1&-5&-1&1&-5\end{pmatrix},\qquad
 W_2=\begin{pmatrix}4&4&4&1&1&1\\1&1&1&4&4&4\\3&-4&-3&3&-4&-3\end{pmatrix},
\]
\[
 W_3\T=\begin{pmatrix}4&3&-2&-2\\-2&-2&4&3\\-1&-1&-1&-1\end{pmatrix},\qquad
 W_4=\begin{pmatrix}1&2&3&4\\4&2&1&3\end{pmatrix}.
\]
Only~(b) fails, at the third unit of the second layer. It is active on two separate cones. The first cone uses only the first three units of the first layer and the first two units of the third layer, and the second cone uses only the others. The squared weights between this unit and the units of the first cone, counted with a minus sign for the third layer, sum to a law outside the list. The list has $14$ entries, and there are $15$ independent flow laws. This also holds for weights nearby. In accordance with Theorem~\ref{thm:deep} no nonconstant law survives finite steps.
\item In a network with widths $(2,5,8,2)$ let the rows of $W_1$ be $(1,0),(1,3),(-3,2),(-3,-2),(1,-3)$ and let row $j$ of $[W_2,W_3\T]$ be $(1,j,\ldots,j^6)$. All units of the second layer are always active, and only~(c) fails. The $41$ listed flow quantities have rank $40$. Since $s_2=8$ exceeds $k_2^\circ=7$, finite steps keep a seven-dimensional plane in $\R^8$, which has seven local coordinates.
\end{itemize}
We do not know whether~(c) can be replaced by $s_i\le k_i^\circ$.

\subsection{Wide random networks}\label{app:wide}

\begin{proposition}[The conditions are typical]\label{prop:wide}
Fix $L\ge2$, $n_0\ge2$ and $n_L\ge1$. Let every hidden layer have $n$ units and let the entries of $W_*$ be independent centered Gaussian variables whose positive variance depends only on the layer. As $n\to\infty$, the probability that $W_*$ has a regular input and satisfies~(a), (b) and~(c) of Theorem~\ref{thm:deep} tends to one. If $L\ge3$, there is a constant $c>0$ that depends only on $n_0$ and $L$ such that the probability of more than $cn^2$ unused weights also tends to one.
\end{proposition}

Patterns do not change when a whole factor is multiplied by a positive number, so we may choose the variances. An event is called \emph{likely} if its probability tends to one. Put $p=n_0$. For $x\ne0$, regular or not, let $Q_i(x)$ be the set of units of layer $i$ that receive a positive value. The letters $C$ and $c$ denote positive constants that depend only on $p$ and $L$ and may change from line to line.

\paragraph{Common active units.}
We claim that it is likely that $|Q_1(x)|\ge n/4$ for all $x\ne0$ and that $|Q_i(x)\cap Q_i(x')|\ge n/8$ for all $i\ge2$ and all $x,x'\ne0$. For $i\ge2$ fix the earlier factors and assume the claim for the earlier layers. Then $z_{i-1}(x)\ne0$ for all $x\ne0$. The inputs split into at most $Cn^C$ cones on which $z_{i-1}$ is linear. For $x$ and $x'$ from two of these cones, the units active at both inputs are those whose row lies in $\{w:w\T z>0,\ w\T z'>0\}$, where $z$ and $z'$ range over two fixed subspaces of dimension at most $p$. Such sets cut $n$ given points in at most $Cn^C$ ways. By the inequality of \citet{vc} and a union bound over the pairs of cones, it is likely that the fraction of rows in each of these sets differs from its probability by at most $1/8$. The entries of $z$ and $z'$ are nonnegative, so their angle $\theta$ is at most $\pi/2$ and the probability is $(\pi-\theta)/2\pi\ge1/4$. For $i=1$ the same argument applies to the sets $\{w:w\T x>0\}$ of probability $1/2$.

In particular no layer is switched off by an input $x\ne0$. At generic weights almost every input is then regular. The claim gives~(a) for large $n$, and regular inputs are dense. It gives~(b) for $i\ge3$, because the sets of active units in layer $i-1$ have a common element for any two inputs that activate $k$.

\paragraph{Always active units.}
Fix $x\ne0$ and let $\theta_i$ be the angle between $z_i(x)$ and $z_i(-x)$. No unit of the first layer is active at both inputs, so $\theta_1=\pi/2$. By the law of large numbers $\cos\theta_i-\pi^{-1}\bigl(\sin\theta_{i-1}+(\pi-\theta_{i-1})\cos\theta_{i-1}\bigr)$ tends to zero in probability \citep{chosaul}. The subtracted function of $\theta_{i-1}$ is less than one on $(0,\pi/2]$. Hence each $\theta_i$ tends in probability to a constant in $(0,\pi/2]$. Given the earlier layers, a unit of layer $i\ge2$ is active at both inputs with probability $(\pi-\theta_{i-1})/2\pi$, which stays below $1/2$. It is thus likely that fewer than $n/2$ units of layer $i$ are always active. A unit of a layer $i\ge2$ is active at $x$ or at $-x$ with probability $(\pi+\theta_{i-1})/2\pi$, which stays above $1/2$. It is thus likely that more than $n/2$ units of every hidden layer are used, since all units of the first layer are. This is~(c).

\paragraph{Links in the first layer.}
It remains to prove~(b) for $i=2$. Let the entries of $W_1$ have variance one and those of $W_2$ variance $1/n$. Let $r_1,\ldots,r_n$ be the rows of $W_1$ and let $w$ be the row of a unit $k$ of the second layer. For unit vectors $x$ this unit receives
\[
 h(x)=\sum_jw_j\sigma(r_j\T x)=\tfrac12\ell\T x+e(x),\qquad \ell=\sum_jw_jr_j,\qquad e(x)=\tfrac12\sum_jw_j|r_j\T x| .
\]
We write $O_*(t)$ for a quantity bounded by $t(\log n)^C$, uniformly over all units $k$ and all vectors that occur. Put $\varepsilon=C_1\log n/n$ and $\delta=\varepsilon^{2/3}$. If $C_1$ is large enough, the following three statements are likely.
\begin{itemize}
\item[(1)] Any two unit vectors with angle at most $\pi-\varepsilon$ activate a common unit of the first layer.
\item[(2)] We have $\|\ell\|=O_*(1)$, and $e$ and $h$ are Lipschitz with constant $O_*(1)$.
\item[(3)] We have $e(y+\delta v)+e(y-\delta v)-2e(y)=O_*(\varepsilon)$ for all orthonormal $y,v$.
\end{itemize}
For~(1) let $y$ and $y'$ be unit vectors with angle at most $\pi-\varepsilon/2$. The probability that $r_j/\|r_j\|$ has inner products above $2n^{-2}$ with both is at least $\varepsilon/4\pi-Cn^{-2}$. The probability that no $j$ has this property is therefore at most $n^{-cC_1}$. If $C_1$ is large enough, it is likely that all such pairs from a net of mesh $n^{-2}$ have such a $j$, and~(1) follows. For~(2), the gradient of $e$ is $\frac12\sum_j\pm w_jr_j$ with at most $Cn^C$ sign patterns. Given the $r_j$, each of these vectors is Gaussian, and the covariances are likely to be bounded. For~(3), the left side equals $\sum_jw_j(\delta|r_j\T v|-|r_j\T y|)_+$. Given the $r_j$ it is Gaussian for fixed $y,v$. Only the $j$ with $|r_j\T y|<\delta|r_j\T v|$ contribute. All $\|r_j\|$ are likely to be $O_*(1)$, and then a union bound over a net of at most $n^C$ vectors $y$ shows that the number of these $j$ is $O_*(\delta n)$ for all $y,v$. The variance is therefore $O_*(\delta^3)=O_*(\varepsilon^2)$. A net of at most $n^C$ pairs $(y,v)$ and~(2) give a uniform bound.

Suppose that~(b) fails for $k$ and that (1)--(3) hold. Let $N'$ be one component of the graph. The first-layer units active at a regular input that activates $k$ are pairwise joined, so they lie either all in $N'$ or all outside. Both kinds of inputs occur, and by~(1) the angle between two unit inputs of different kinds exceeds $\pi-\varepsilon$. Fix unit inputs $y$ and $y'$ of the two kinds. All unit inputs that activate $k$ are then within angle $2\varepsilon$ of $y$ or $-y$. Regular inputs are dense, so $h\le0$ at all other unit vectors. Since $h(\pm x)=e(x)\pm\frac12\ell\T x$, we get
\begin{equation}\label{eq:outside-caps}
 e(x)\le-\tfrac12|\ell\T x|
\end{equation}
for every $x$ whose direction is not within $2\varepsilon$ of $y$ or $-y$. By~(2) this also holds at $y$ up to an error $O_*(\varepsilon)$. On the other hand $h(y)>0$, and $h(y')>0$ gives $h(-y)\ge-O_*(\varepsilon)$. Hence $e(y)\ge\frac12|\ell\T y|-O_*(\varepsilon)$. Together these bounds show that $e(y)$ and $\ell\T y$ are $O_*(\varepsilon)$, and so is the maximum of $e$ over all unit vectors. Let $v$ be a unit vector orthogonal to $y$. For large $n$ we can use~\eqref{eq:outside-caps} at $y\pm\delta v$. With~(3) this gives $\delta|\ell\T v|\le O_*(\varepsilon)$. Therefore
\begin{equation}\label{eq:rare}
 \max_{\|x\|=1}e(x)=O_*(1/n),\qquad \|\ell\|=O_*(\varepsilon/\delta)=O_*(n^{-1/3}).
\end{equation}

We bound the probability of~\eqref{eq:rare} for given $r_j$. Put $g=\sum_jw_j$ and $w_j=w_j^0+g/n$. Then $g$ is a standard Gaussian variable independent of $w^0$. The value $e(x)$ is affine in $g$ with slope $\frac1{2n}\sum_j|r_j\T x|$, and it is likely that all these slopes exceed $1/4$. For given $w^0$ the first bound in~\eqref{eq:rare} thus confines $g$ to an interval of length $O_*(1/n)$. Moreover $\ell=\ell^0+\frac gn\sum_jr_j$ with $\ell^0=\sum_jw_j^0r_j$, and it is likely that $\frac1n\sum_jr_j=O_*(n^{-1/2})$. If $|g|\le\log n$, the second bound gives $\|\ell^0\|=O_*(n^{-1/3})$. The vector $\ell^0$ is independent of $g$ and Gaussian, and its covariance is likely to be close to the identity. The probability of~\eqref{eq:rare} is therefore at most $O_*(n^{-1-p/3})$ plus the probability of $|g|>\log n$. The sum over the $n$ units of the second layer tends to zero, which proves~(b).

\paragraph{Unused weights.}
Let $L\ge3$. In the notation above write $h=h^0+g\,m$ with $m(x)=\frac1n\sum_j\sigma(r_j\T x)$. It is likely that $m\ge c$ on the unit sphere and that $\frac1n\sum_j\|r_j\|^2\le C$. Then the increments of the Gaussian process $h^0$ have standard deviation at most $C\|x-x'\|$, so its expected maximum over the sphere is at most $C$ \citep{dudley}. Given the $r_j$, the events $\max h^0\le2C$ and $g<-2C/c$ are independent and have probability bounded below. In their intersection $k$ is never active. The rows of $W_2$ are independent given $W_1$, so it is likely that at least $cn$ units of the second layer are never active. All weights at these units are unused.

\subsection{Narrow random networks}\label{app:narrow}

In a narrow network condition~(a) of Theorem~\ref{thm:deep} usually fails, because some input activates at most one unit of a hidden layer. The criterion of Theorem~\ref{thm:criterion} does not need this condition. Consider weights that have a regular input and near which the sets of active units of the regular inputs do not change. Let $\mathcal X$ consist of finitely many regular inputs that contain a basis of $\R^{n_0}$ for every such set. The symmetries are the rescalings of the used units and the changes of basis among the always active units of one layer, and every unused weight is a constant direction. If (R) and~(N) hold for the remaining weights, the laws of the flow are those of Theorem~\ref{thm:deep}. Every law of steps on the losses of Section~\ref{sec:halves}, which are sums over $\mathcal X$, is then a function of the unused weights. Theorem~\ref{thm:deep} concerns the larger class of laws of steps on single examples, and Theorem~\ref{thm:criterion} does not apply to this class directly.

\begin{table}[ht]
\centering
\caption{\textbf{How often the lists are complete in narrow ReLU networks.} Numbers of networks out of $100$ with independent Gaussian weights for every profile. The last column counts the networks in which both lists of Theorem~\ref{thm:deep} are complete.}
\label{tab:narrow}
\begin{tabular}{@{}lrrrr@{}}
\toprule
Profile & (a)--(c) & (R) and (N) & one of the two & complete\\
\midrule
$(2,3,3,3,1)$ & 0 & 45 & 45 & 78\\
$(2,4,4,2)$ & 0 & 94 & 94 & 100\\
$(2,4,4,4,2)$ & 0 & 70 & 70 & 92\\
$(2,6,6,2)$ & 6 & 59 & 61 & 100\\
$(2,8,8,2)$ & 44 & 10 & 51 & 100\\
$(2,8,8,8,2)$ & 27 & 10 & 34 & 98\\
\bottomrule
\end{tabular}
\end{table}

For Table~\ref{tab:narrow} we drew $100$ networks for each of six profiles with two inputs and listed all their sets of active units. We then tested (R) and~(N) and computed the numbers of laws at random weights with these sets by exact ranks as in Appendix~\ref{app:beyond-checks}. Theorem~\ref{thm:deep} or the criterion applies to $355$ of the $600$ networks. The lists are complete in $568$ networks, among them all of these $355$. In each of the other $32$ networks condition~(a) fails.

\subsection{Two passes with ReLU networks}\label{app:relu-passes}

We repeat the experiment of Section~\ref{sec:example} with ReLU networks of five profiles and ten random starts each. The inputs are the first three or four principal components of the digit images, whitened as in Appendix~\ref{sec:protocol}, and the targets are the same. Networks with fewer than $136$ weights use $136$ images as before. The others use $404$ images, three of the four parts of every class, so that there are always more images than weights. The initial weights of layer $i$ are independent Gaussian variables with variance $2/n_{i-1}$. We take $h=2^{-30}$. During these short runs no unit changes its state on any image. All derivatives are computed by the chain rule in quadruple precision, and the flow is integrated with one classical Runge--Kutta step of order four per presentation. For the figure we use the two-stage Gauss method of the same order instead, which preserves quadratic quantities exactly.

\begin{table}[ht]
\centering
\caption{\textbf{Ranks after two passes with ReLU networks.} Smallest and largest rank of the endpoint derivative over ten starts. The ranks for steps are the same for $m=1,2,4,8$. The last column counts the starts at which both ranks equal the number of weights minus the number of laws in Theorem~\ref{thm:deep}.}
\label{tab:relu-passes}
\begin{tabular}{@{}lrrrrr@{}}
\toprule
Profile & Weights & Images & Flow & Steps & Agreement\\
\midrule
$(3,12,3)$ & 72 & 136 & 49--60 & 59--72 & 9\\
$(3,8,8,3)$ & 112 & 136 & 50--90 & 63--107 & 10\\
$(3,10,10,3)$ & 160 & 404 & 96--134 & 116--154 & 8\\
$(4,8,8,8,3)$ & 184 & 404 & 119--158 & 139--182 & 9\\
$(3,16,16,3)$ & 352 & 404 & 181--295 & 205--334 & 7\\
\bottomrule
\end{tabular}
\end{table}

\begin{figure}[ht]
\centering
\includegraphics[width=.55\textwidth]{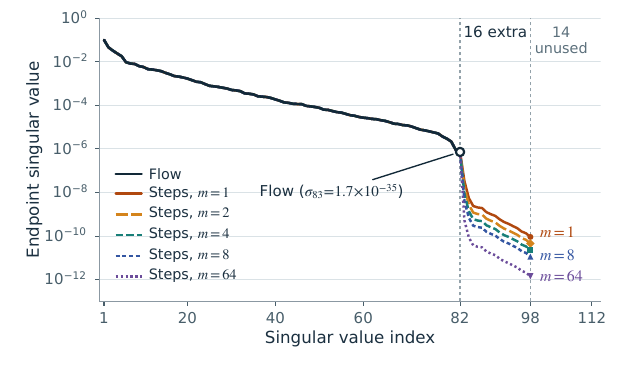}
\caption{\textbf{Two passes with a ReLU network.} Singular values of the endpoint derivative for one start of the profile $(3,8,8,3)$ with $h=2^{-23}$. The network has $112$ weights. No image uses $14$ of them, and the flow keeps $16$ further quantities. The spectra of the steps extend to $98$, and their last $16$ values decay as $1/m$.}
\label{fig:relu-passes}
\end{figure}

Table~\ref{tab:relu-passes} and Figure~\ref{fig:relu-passes} show the ranks. In $43$ of the $50$ runs they are those predicted by Theorem~\ref{thm:deep} when the used and the always active units are determined from the images. In one of these runs eleven images activate no unit of the first layer. They have zero gradients, and we leave them out of the count because they are not regular. In each of the other seven runs a unit of the first layer is active on only one or two images. The components of its incoming weights orthogonal to these images never change, as in Proposition~\ref{prop:inputs}, which lowers both ranks by the same number between one and three. With these additional laws both ranks agree in all $50$ runs. After the last counted singular value the values drop by a factor of at least $10^{18}$. From $m=4$ to $m=8$ every extra singular value is halved up to a relative error below $0.2\%$, in accordance with a decay as $1/m$.

\subsection{Trained biases}\label{app:bias}

This part proves Theorem~\ref{thm:bias}. We begin with linear chains. They compute $z_0=x$ and $z_i=W_iz_{i-1}+b_i$ for $1\le i\le L$, and $z_L$ is the output. For an example with input $x$ let $-a$ be the gradient of the loss in the output, and put $\beta_L=a$ and $\beta_i=W_{i+1}\T\beta_{i+1}$. The example moves $W_i$ with velocity $\beta_iz_{i-1}\T$ and $b_i$ with velocity $\beta_i$. We write $Y_{x,a}$ for this field. The bias $b_i$ is thus a further column of $W_i$ whose input is always one. Put
\[
 \hat C_i=C_i+b_ib_i\T,\qquad \hat M_i=[W_i,b_i,W_{i+1}\T],\qquad \hat k_i=k_i+1 .
\]
In a step the learning rate is absorbed in $a$, and the bound on the step size is a common bound on $\|a\|(1+\|x\|)$. A step multiplies $\hat M_i$ from the right by the matrix in~\eqref{eq:support} with $G_i=\beta_{i+1}(z_{i-1}\T,1)$. As without biases, the flow keeps $\hat C$, small steps keep $\im\hat M_i$, and one step changes $\hat C_i$ by
\begin{equation}\label{eq:bias-drift}
 (1+\|z_{i-1}\|^2)\beta_i\beta_i\T-\|\beta_{i+1}\|^2z_iz_i\T .
\end{equation}

\paragraph{Backward signals.}
Put $P_i(W)=W_L\cdots W_{i+1}$ and $P_L=I$. The vector $\beta_i=P_i(W)\T a$ depends neither on $x$ nor on the biases. The next lemma gives the span of the signals of all layers along a level of $C$.

\begin{lemma}[Backward signals]\label{lem:signals}
Let $n_0\ge2$ and let every hidden width be at least two. At generic $W$ and for every relative neighborhood $U$ of $W$ in its level of $C$, the tuples $(P_1(V)\T a,\ldots,P_L(V)\T a)$ with $V\in U$ and $a\in\R^{n_L}$ span $S_1\oplus\cdots\oplus S_{L-1}\oplus\R^{n_L}$.
\end{lemma}
\begin{proof}
Near $W$ every $S_i$ is constant on the level and contains $P_i(V)\T a$. Hence the tuples lie in this space. Conversely let $\nu_i\in\R^{n_i}$ satisfy
\begin{equation}\label{eq:signals}
 \sum_{i=1}^L\nu_i\T P_i(V)\T a=0\qquad\text{for all }V\in U\text{ and }a\in\R^{n_L}.
\end{equation}
We show that $\nu_L=0$ and that $\nu_i$ is orthogonal to $S_i$ for $i<L$. We may shrink $U$ so that the generic conditions below hold on all of $U$. They do not involve the vectors $\nu_i$. Let $V_1,\ldots,V_L$ be the factors of $V$ and write $\beta_i=P_i(V)\T a$ for $0\le i\le L$.

\emph{The first term.} If $\nu_i=0$ for all $i<L$, then~\eqref{eq:signals} gives $\nu_L=0$. Otherwise let $j<L$ be the smallest index with $\nu_j\ne0$ and put $q=V_j\T\nu_j$. We claim that $q=0$ on $U$. For fixed $a$ the left side of~\eqref{eq:signals} has the gradient $\beta_iy_{i-1}\T$ in $V_i$, where $y_0=0$ and $y_i=V_iy_{i-1}+\nu_i$. The left side is constant on the level, so its gradient lies in the image of the adjoint of $DC(V)$. By the computation in Lemma~\ref{lem:rank} there are symmetric matrices $A_i$ with $A_0=A_L=0$ and
\[
 \beta_iy_{i-1}\T=A_iV_i-V_iA_{i-1}\qquad(1\le i\le L).
\]
For $i\le j$ the left side is zero, and the proof of Lemma~\ref{lem:rank} then gives $A_jV_j=0$ at generic weights. For $i=j+1$ we have $y_j=\nu_j$. Multiplying this equation by $(V_{j+1}V_j)\T$ from the left and by $V_j$ from the right we obtain
\[
 \beta_{j-1}q\T=(V_{j+1}V_j)\T A_{j+1}V_{j+1}V_j .
\]
The right side is symmetric. Wherever $q\ne0$, the vector $\beta_{j-1}$ is therefore a multiple of $q$.

Suppose that $q\ne0$ at some point of $U$. Let $a$ be the first unit vector and write $\beta_{j-1}=\lambda q$ near this point. Generically $\beta_{j-1}\ne0$, so $\lambda\ne0$. We differentiate along the field $Y_{ax\T}$ of the chain without biases. Put $z=V_{j-1}\cdots V_1x$ and
\[
 K=\sum_{m>j}\|\beta_m\|^2(V_{m-1}\cdots V_{j+1})\T(V_{m-1}\cdots V_{j+1}) .
\]
By~\eqref{eq:grad} the derivatives of $\beta_{j-1}$ and of $q$ are $\|\beta_j\|^2z+V_j\T KV_jz$ and $(\nu_j\T\beta_j)z$. Hence $V_j\T KV_jz$ is a combination of $z$ and $\beta_{j-1}$ in which the coefficient of $z$ does not depend on $x$. It follows that
\begin{equation}\label{eq:signal-test}
 (V_jw)\T K\,V_jz=0
\end{equation}
for all $w$ and $z$ in the image of $V_{j-1}\cdots V_1$ such that $w$ is orthogonal to $\beta_{j-1}$ and to $z$.

This is false at generic weights. Let $g_1$ and $g_2$ be the images of the first two unit vectors under $V_{j-1}\cdots V_1$. The vectors
\[
 w=(\beta_{j-1}\T g_2)g_1-(\beta_{j-1}\T g_1)g_2,\qquad z=\|w\|^2g_1-(w\T g_1)w
\]
satisfy the conditions, and~\eqref{eq:signal-test} becomes a polynomial equation for $V$. Choose the first $j-1$ factors such that $g_1$ and $g_2$ are orthonormal, and the factors after $V_j$ such that $\beta_j$ and $\beta_{j+1}$ are not zero. Then $K$ is positive definite. Choose $V_j$ such that $V_jg_2$ is nonzero and orthogonal to $\beta_j$ and that $V_jg_1$ is orthogonal neither to $\beta_j$ nor to $KV_jg_2$. Since $\beta_{j-1}\T g_i=\beta_j\T V_jg_i$, the vectors $w$ and $z$ are nonzero multiples of $g_2$ and $g_1$, and~\eqref{eq:signal-test} fails. The polynomial is therefore not zero, and $q=0$ on $U$.

\emph{The other terms.} Differentiating $q=0$ along $Y_{ax\T}$ gives $(\nu_j\T\beta_j)z=0$ for all $x$ and $a$, so $\nu_j\T P_j(V)\T a=0$ on $U$. We can remove this term from~\eqref{eq:signals} and repeat the argument. Hence $\nu_L=0$, and for $i<L$ we have on $U$
\[
 V_i\T\nu_i=0,\qquad \nu_i\T P_i(V)\T a=0 .
\]
Let $\xi=V_{i+1}\nu_i$. Its velocity along $Y_{ax\T}$ is $\beta_{i+1}(V_{i-1}\cdots V_1x)\T V_i\T\nu_i=0$. By Proposition~\ref{prop:generic} the vector $\xi$ is constant near $W$ on the level. Since $\xi\T P_{i+1}(V)\T a=\nu_i\T P_i(V)\T a=0$, it satisfies~\eqref{eq:signals} with the single index $i+1$. If $i+1=L$ this gives $\xi=0$. If $i+1<L$ the first part of the proof gives $V_{i+1}\T\xi=0$, and $\|\xi\|^2=\nu_i\T V_{i+1}\T\xi=0$. Hence $\nu_i$ is orthogonal to the images of $W_i$ and $W_{i+1}\T$.
\end{proof}

\begin{proposition}[Linear chains with biases]\label{prop:bias}
Let $n_0\ge2$ and let every hidden width be at least two. The following holds at generic $(W,b)$, also if only inputs from a fixed nonempty open set are used.
\begin{itemize}
\item[(1)] The fields $Y_{x,a}$ and their iterated brackets span $\ker D\hat C$.
\item[(2)] If $n_i\le\hat k_i$ at every hidden layer, the changes~\eqref{eq:bias-drift} at the points of any relative neighborhood in the level of $\hat C$ span $\bigoplus_i\Sym(n_i)$.
\item[(3)] The laws near $(W,b)$ are those in Theorem~\ref{thm:bias}. The endpoints of finitely many arbitrarily small steps from $(W,b)$ contain a relatively open subset of the space of weights whose stack at each layer with $n_i>\hat k_i$ has its image in $\im\hat M_i(W,b)$.
\end{itemize}
\end{proposition}
\begin{proof}
The fields, the changes~\eqref{eq:bias-drift} and the minors of the endpoint maps are polynomials in the inputs. A polynomial that vanishes on an open set of inputs is zero, so the spans and ranks below do not change if we allow all inputs.

(1) The adjoint of $D\hat C$ sends symmetric matrices $A_i$ to the tuple with entries $2(A_iW_i-W_iA_{i-1})$ at $W_i$ and $2A_ib_i$ at $b_i$. By Lemma~\ref{lem:rank} its kernel at generic weights is given by the equations $A_i\hat M_i=0$. The rank of $D\hat C$ is therefore $\sum_i[b(n_i)-b((n_i-\hat k_i)_+)]$.

The field $Y_{x,a}-Y_{0,a}$ moves $W$ by the field $Y_{ax\T}$ of the chain without biases and fixes $b$. The field $Y_{0,a}$ moves $b_i$ with velocity $P_i(W)\T a$ and $W$ with a velocity that is linear in $b$. We put $b=\eps c$ and use the coordinates $(W,c)$. As $\eps\to0$, the field $\eps Y_{0,a}$ converges with all derivatives to the field that fixes $W$ and moves $c_i$ with velocity $P_i(W)\T a$. Its iterated brackets with the first kind of fields move $c$ by derivatives of these signals along the level of $C$. By analyticity and Lemma~\ref{lem:signals} their values at generic $W$ span $S_1\oplus\cdots\oplus S_{L-1}\oplus\R^{n_L}$. With Proposition~\ref{prop:generic} the limiting fields and their brackets span a space of dimension
\[
 N-R+\sum_{i<L}\min(n_i,k_i)+n_L=N+\sum_{i\le L}n_i-\sum_{i<L}\bigl[b(n_i)-b((n_i-\hat k_i)_+)\bigr] .
\]
The two sides agree because $b(h)-b(h-1)=h$ for $h\ge1$. The right side is the dimension of $\ker D\hat C$. A nonzero minor of the brackets persists for small $\eps>0$ and is a polynomial, so the brackets span at least this dimension at generic $(W,b)$. They lie in $\ker D\hat C$.

(2) Suppose that symmetric matrices $\Lambda_i$ annihilate all these changes in the trace pairing. The part of~\eqref{eq:bias-drift} of degree two in $x$ is the change of $C_i$ in the chain without biases for $H=ax\T$. We keep $b$ fixed and move $W$ on its level of $C$. At generic $W$ these changes span the tuples of symmetric matrices with images in the spaces $S_i$. For a reduced profile this is Lemma~\ref{lem:drift}. In general embed a generic reduced witness as in Section~\ref{sec:compression}. The planes $S_i$ are constant on its level, which is locally a level of the reduced chain, so the span has the right dimension there. By the argument of Appendix~\ref{app:jet} with independent entries of $C$ as coordinates, it also has this dimension at generic $W$. Hence the quadratic form of $\Lambda_i$ vanishes on $S_i$. If $n_i\le k_i$, then $S_i=\R^{n_i}$ and $\Lambda_i=0$. Now let $n_i=k_i+1$. Then $\hat M_i$ is an invertible square matrix, and so is
\[
 \hat C_i=\hat M_i\diag(I,1,-I)\hat M_i\T .
\]
It sends every vector orthogonal to $S_i$ to a multiple of $b_i$, so $S_i$ is the hyperplane orthogonal to $\hat C_i^{-1}b_i$. The same argument applies at all points nearby on the level of $\hat C$. Along $Y_{x,a}$ the matrix $\hat C_i$ is fixed and $b_i$ moves with the velocity $\beta_i\in S_i$, which is nonzero for a suitable $a$. Since $b_i\notin S_i$, its direction changes, and $S_i$ runs through infinitely many hyperplanes. A nonzero quadratic form vanishes on at most two. Hence $\Lambda_i=0$.

(3) By~(1) short flows reach a neighborhood on each level of $\hat C$ near $(W,b)$, which gives the flow laws. Layers with $n_i>\hat k_i$ are never neighbors. The compression in Section~\ref{sec:compression} applies to them with orthonormal bases $E_i$ of $\im\hat M_i$ and $b_i=E_i\bar b_i$, and the resulting profile satisfies the assumption of~(2). The proofs in Appendix~\ref{sec:steps} for the endpoints and the laws of steps then hold with $\hat C$, $\hat M$ and $\hat k$ in place of $C$, $M$ and $k$ and with~(1) and~(2) in place of Proposition~\ref{prop:generic} and Lemma~\ref{lem:drift}. Two controls change, because the inputs come from an open set and cannot be scaled. The appended pair is $(0,x_*)$ with an input $x_*$ from this set, and the steps along a line have the controls $(ta,x)$.
\end{proof}

\begin{proof}[Proof of Theorem~\ref{thm:bias} for ReLU networks]
We follow Appendix~\ref{app:relu-depth} and state what changes. Every layer below the last receives a further unit $0$ with constant activation one. It belongs to every pattern, its outgoing weights are the biases of the next layer, and it has no incoming weights and no balance. A bias is used if its unit is. The regions $K_Q(W)$ are now open polyhedra and the forms $\ell^Q_{i,k}$ are affine. By~(a) the linear parts of two different forms with the same $Q$ are generically not proportional, so Lemma~\ref{lem:switch} holds with the same proof. The units of the first layer receive nonconstant affine functions of $x$. All of them are used and none is always active.

\emph{Steps.} The stack $M_i^Q$ now has the columns $Q_{i-1}\cup\{0\}\cup Q_{i+1}$, and layer $i$ is wide for $Q$ if $|Q_i|>|Q_{i-1}|+1+|Q_{i+1}|$. Proposition~\ref{prop:bias} describes the chain of active units. The bias of a unit is a weight between this unit and the unit $0$, which has no stack. It can only have its own unit as a center. If a unit $u$ is switched off in a layer that is wide for $Q$, then $|Q_i|-1\ge|Q_{i-1}|+1+|Q_{i+1}|$, and the neighboring layers are still not wide. All patterns share the column $0$, which replaces the common units of layer $i-1$ in the argument. The rest of the proof is unchanged and gives $s_i>k_i^\circ=n_{i-1}^\circ+1+n_{i+1}^\circ$ at every layer whose plane survives.

\emph{Flow.} The activation of layer $i$ is now a pair $(c_0,c)$ with $c$ supported in $Q_i$. If all constants are multiplied by $c_0$, the output of the later layers is
\[
 W_LQ_{L-1}W_{L-1}\cdots Q_{i+1}W_{i+1}c+c_0r_i^Q,\qquad r_i^Q=\sum_{l>i}W_LQ_{L-1}\cdots W_{l+1}Q_lb_l .
\]
The induction shows that the gradients of the products of this vector with all $a$ are admissible for $g_i$, for all $Q\in\mathcal Q$ and all pairs $(c_0,c)$. For $i=0$ these are linear combinations of the fields of examples, because the inputs with pattern $Q$ form an open set.

Assume the statement for $i-1$. The active units from layer $i-1$ on form a linear chain with biases whose inputs are the units in $Q_{i-1}$. For $j\ne j'$ in $Q_{i-1}\cup\{0\}$ the field $\rho_{jj'}^{Q_i}$ preserves its balances and is admissible by Proposition~\ref{prop:bias}. The pair $(0,e_j)$ gives $F_j^{Q_i}$ for $j\in Q_{i-1}$, and the pair $(1,0)$ gives $F_0^{Q_i}+\nabla\langle a,r_i^Q\rangle$. A bracket of $F_j^{Q_i}$ with $\rho_{j0}^{Q_i}$ yields $F_0^{Q_i}$ alone, so $\nabla\langle a,r_i^Q\rangle$ is admissible as well. If $F_0^S$ is admissible and $Q'\in\mathcal Q$, then two brackets with $\rho_{0j'}^{Q'_i}$ for some $j'\in Q'_{i-1}$ yield $F_0^{S\cap Q'_i}$, and the difference is $F_0^{S\setminus Q'_i}$. The sets $Q'_i$ separate the classes. Hence $F_0^B$ is admissible for every class $B\subseteq Q_i$, and one more bracket gives $F_j^B$ for every $j\in N(B)$. This replaces the argument that used~(b).

The two remaining steps are as before with $N(B)\cup\{0\}$ in place of $N(B)$. The block $X_B$ has the biases of $B$ as a further column, and it has full row rank at generic weights because $|B|\le|N(B)|+1$. The fields for the pairs $(0,c)$ at level $i$ arise as before. The field for $(1,0)$ is $\nabla\langle a,r_i^Q\rangle$. It moves neither the first $i$ layers nor $W_{i+1}$ and therefore fixes $D^{\le i}$. This completes the induction, and the last layer and the converse are unchanged.
\end{proof}

\paragraph{Wide networks with biases.}
Let the biases in Proposition~\ref{prop:wide} also be independent centered Gaussian variables whose positive variance depends only on the layer. Then the two conditions in Theorem~\ref{thm:bias} hold with probability tending to one. For~(a) the first claim in Appendix~\ref{app:wide} has the same proof with $(z_{i-1},1)$ in place of $z_{i-1}$, after the last coordinate has been rescaled such that all entries of a row have the same variance. For the second condition let $x$ be a generic input. For large $t$ the units active at $tx$ are those active at $x$ in the network without biases. An always active unit is therefore active at $x$ and at $-x$ without biases, and a unit that is active at one of these inputs without biases is used. The bounds in Appendix~\ref{app:wide} on the numbers of such units give $s_i\le n_{i-1}^\circ$.

\section{Proofs for momentum and other architectures}\label{app:symmetry}

This appendix proves the results of Section~\ref{sec:symmetry}. We use fact~(i) of Appendix~\ref{app:beyond}. A continuous function that is constant along the flows of finitely many smooth fields is constant along the flow of every linear combination of them and of every bracket. It is also constant along the flow of a combination with smooth coefficients, because freezing the coefficients on short time intervals gives curves that converge to this flow.

\subsection{Undoing the free motion}\label{app:free}

A rule with momentum moves the state even without a gradient. We remove this motion first. Fix $k$ and a state $z_*$ in the domain of $h_k$, and put $s_j=\mu+\cdots+\mu^j$ with $s_0=0$. Without gradients the state $(\bar\theta,P)$ becomes $(\bar\theta+s_jP,\mu^jP)$ after $j$ steps of either rule. Suppose that these $j$ steps are followed by one step with a gradient, and let $X$ be $-\eta$ times this gradient. The state after the $j+1$ steps is
\[
 \big(\bar\theta+s_{j+1}P+X,\ \mu^{j+1}P+X\big).
\]
The same state is reached by $j+1$ steps without gradients from $(\bar\theta-s_jY,\,P+Y)$ with $Y=\mu^{-(j+1)}X$, since $s_{j+1}-s_j=\mu^{j+1}$. By the definition of a law, all states involved lie in the respective domains if $(\bar\theta,P)$ is close to $z_*$ and $X$ is small. Hence
\begin{equation}\label{eq:shift}
 h_k(\bar\theta-s_jY,\,P+Y)=h_k(\bar\theta,P)
\end{equation}
for every $j\ge0$, all $(\bar\theta,P)$ near $z_*$ and all small $Y$ that are multiples of a gradient of a loss at the point where the last gradient is taken. This point is $\bar\theta+s_jP$ for heavy ball and $\bar\theta+s_{j+1}P$ for Nesterov.

\emph{Heavy ball.} The point $\bar\theta+s_jP$ does not change under~\eqref{eq:shift}. For every loss $\varphi$ and every $j$, the function $h_k$ is therefore constant along the flow of the field
\begin{equation}\label{eq:kick}
 Z_{\varphi,s}(\bar\theta,P)=\big({-s}\nabla\varphi(\bar\theta+sP),\,\nabla\varphi(\bar\theta+sP)\big)
\end{equation}
with $s=s_j$ near $z_*$. For the flow with momentum fix a time $t_*$ and let $s(r)$ be $(1-e^{-\gamma r})/\gamma$ for $\gamma>0$ and $r$ for $\gamma=0$. We write the state at time $t_*+r$ as $\theta=\bar\theta+s(r)P$, $V=e^{-\gamma r}P$. Without a gradient $(\bar\theta,P)$ is constant, so in these coordinates a law does not depend on $r$. A loss moves $(\bar\theta,P)$ by the field $-e^{\gamma r}Z_{\ell,s(r)}$. Applying the loss $\pm n\varphi$ for a time proportional to $1/n$ and letting $n\to\infty$ freezes $r$. A law is therefore constant along the flow of~\eqref{eq:kick} for all $s$ in an interval that contains zero.

\begin{lemma}[A Nesterov step is a gradient step]\label{lem:nesterov}
Use $r=\bar\theta+s_jP$ and $w=\bar\theta+s_{j+1}P$ as coordinates of the state. For fixed $r$, a law $h_k$ of Nesterov momentum is near $z_*$ a law of plain gradient steps in $w$. Suppose that each of the two points $w$ given by $z_*$ and $j=0,1$ has a neighborhood in which every law of gradient steps is locally constant. Then $h_k$ is constant near $z_*$.
\end{lemma}
\begin{proof}
In~\eqref{eq:shift} the coordinate $r$ is fixed and $w$ changes by $(s_{j+1}-s_j)Y=X$, which is $-\eta$ times the gradient at $w$. This proves the first claim. Consider the states whose coordinates $(r,w)$ lie in a small product of two balls around those of $z_*$. For every fixed $r$ the law is locally constant on the ball of $w$ and hence constant there. For $j=0$ this says that $h_k$ is a function of $\bar\theta$ near $z_*$, and for $j=1$ that it is a function of $\bar\theta+\mu P$. A function with both properties is constant near $z_*$.
\end{proof}

\subsection{One rank and every rule}\label{app:criterion}

\begin{proof}[Proof of Theorem~\ref{thm:criterion}]
By~(R) finitely many functions $\varphi_\alpha(\theta)=\langle c_\alpha,f_\theta(x_\alpha)\rangle$ have gradients $X_\alpha=\nabla\varphi_\alpha$ that form a basis of $\mathcal G$ at $\theta_0$. Let $\xi\in\mathfrak g$. By~\eqref{eq:sym} we have $\langle\xi\theta,X_\beta(\theta)\rangle=0$ for all $\theta\in\mathcal U$. The derivative in the direction $X_\alpha$ is
\begin{equation}\label{eq:diff-sym}
 \langle\xi\theta,DX_\beta[X_\alpha]\rangle=-\langle\xi X_\alpha,X_\beta\rangle .
\end{equation}
If $\xi\theta_0=0$, then the right side vanishes at $\theta_0$ for all $\alpha,\beta$, and $\xi=0$ by~(N). Hence $\mathfrak g\theta$ has dimension $\dim\mathfrak g$ for all $\theta$ near $\theta_0$, and the $X_\alpha(\theta)$ form a basis of $\mathcal G_\theta=(\mathfrak g\theta)^\perp$. Sums of losses realize every vector of $\mathcal G_\theta$ as $-\eta\nabla\ell(\theta)$.

\emph{Steps.} Let $g$ be a law. For all $\theta$ near $\theta_0$ and all small $X\in\mathcal G_\theta$ we have $g(\theta+X)=g(\theta)$. Put $\theta'=\theta+X$. Every small $X'\in\mathcal G_\theta$ then satisfies $g(\theta'+X')=g(\theta')$. So one can move from $\theta'$ in the directions that belong to $\theta$. For small $t\ge0$ and $\theta'$ near $\theta_0$ let $u=u_t(\theta')$ be the solution of $u+tX_\alpha(u)=\theta'$. Then $g$ is constant along the flow of the field $\theta'\mapsto X_\beta(u_t(\theta'))$, since it does not change along the steps of an Euler polygon.

Let $\zeta$ be orthogonal to the values of these fields at $\theta_0$ for all $\alpha,\beta$ and all small $t$. For $t=0$ these are the vectors $X_\beta(\theta_0)$, so $\zeta=\xi\theta_0$ with $\xi\in\mathfrak g$. For $t>0$ and $u=u_t(\theta_0)$ we have $\theta_0=u+tX_\alpha(u)$ and $\langle\xi u,X_\beta(u)\rangle=0$, hence
\begin{equation}\label{eq:two-steps}
 0=\langle\xi\theta_0,X_\beta(u)\rangle=t\,\langle\xi X_\alpha(u),X_\beta(u)\rangle .
\end{equation}
We divide by $t$ and let $t\to0$. Then $u\to\theta_0$ and $\langle\xi X_\alpha,X_\beta\rangle=0$ at $\theta_0$ for all $\alpha,\beta$, so $\xi=0$ by~(N). Finitely many of these fields therefore span $\R^N$ at $\theta_0$ and at all nearby points, and $g$ is constant near $\theta_0$.

\emph{Nesterov.} At $z_*=(\theta_0,0)$ both points $w$ in Lemma~\ref{lem:nesterov} equal $\theta_0$. The previous item gives the claim.

\emph{Flow.} Linear losses are allowed. A law is therefore constant along the flows of the fields $X_\alpha$ and of their brackets $[X_\alpha,X_\beta]=DX_\beta[X_\alpha]-DX_\alpha[X_\beta]$. Suppose that a vector is orthogonal to all of them at $\theta_0$. Being orthogonal to $\mathcal G$, it equals $\xi\theta_0$ for some $\xi\in\mathfrak g$. By~\eqref{eq:diff-sym} it satisfies $\langle(\xi-\xi\T)X_\alpha,X_\beta\rangle=0$ for all $\alpha,\beta$. Since $\xi-\xi\T\in\mathfrak g$, condition~(N) gives $\xi=\xi\T$. The fields and their first brackets thus span at least the orthogonal complement of $\mathfrak s\theta_0$ at $\theta_0$, and a space of at least the same dimension at nearby points.

Let $S_1,\ldots,S_r$ be a basis of $\mathfrak s$ and put $q(\theta)=(\frac12\langle\theta,S_j\theta\rangle)_j$. The gradients $S_j\theta$ are orthogonal to $\mathcal G_\theta$, so $q$ is constant along the flows of all $X_\alpha$. They are linearly independent near $\theta_0$, so $q$ is a submersion there. The fields and brackets are tangent to the levels of $q$ and span their tangent spaces. The laws are therefore precisely the continuous functions of $q$.

\emph{Heavy ball.} We use the fields~\eqref{eq:kick} near $z_*=(\theta_0,0)$ for the functions $\varphi=\varphi_\alpha$ and three values of $s$, one of which is zero. For the steps these are $0,\mu,\mu+\mu^2$. Write $Z_{\alpha,s}$ for these fields. Let $(\zeta,\zeta')$ be orthogonal at $(\theta_0,0)$ to these fields and to their brackets. Orthogonality to $Z_{\alpha,s}$ for two values of $s$ gives $\zeta=\xi\theta_0$ and $\zeta'=\chi\theta_0$ with $\xi,\chi\in\mathfrak g$. At $(\theta_0,0)$ the derivative of $Z_{\beta,s'}$ along $Z_{\alpha,s}$ is $(s'-s)\,(-s'DX_\beta[X_\alpha],DX_\beta[X_\alpha])$. With~\eqref{eq:diff-sym} the orthogonality to the bracket of $Z_{\alpha,s}$ and $Z_{\beta,s'}$ becomes
\begin{equation}\label{eq:kick-bracket}
 (s'-s)\,\big\langle(\chi+\chi\T-s'\xi-s\xi\T)X_\alpha,X_\beta\big\rangle=0 .
\end{equation}
By~(N) the matrix in this formula vanishes for all $s\ne s'$ among the three values. Taking $s=0$ and the two other values as $s'$ gives $\xi=0$ and $\chi+\chi\T=0$. The fields and first brackets therefore span at least the orthogonal complement of $\{(0,\Omega\theta_0):\Omega\in\mathfrak k\}$ at $(\theta_0,0)$.

For $\Omega\in\mathfrak k$ put $A_\Omega(\bar\theta,P)=\langle P,\Omega\bar\theta\rangle$. Its derivative along $Z_{\alpha,s}$ is $\langle X_\alpha,\Omega(\bar\theta+sP)\rangle=0$. Its gradient at $(\theta_0,0)$ is $(0,\Omega\theta_0)$, so the functions $A_\Omega$ for a basis of $\mathfrak k$ have independent differentials near $(\theta_0,0)$. As for the flow, a law is near $(\theta_0,0)$ a continuous function of them, and every such function is constant along all fields. In the original variables $A_\Omega$ is $\mu^{-j}\langle V,\Omega\theta\rangle$ after $j$ further steps without gradients and $e^{\gamma(t-t_*)}\langle V,\Omega\theta\rangle$ for the flow with momentum, because $\Omega$ is skew. Conversely these functions are laws by Proposition~\ref{prop:angular} and by the same computation for the flow with momentum.
\end{proof}

\begin{proof}[Proof of Corollary~\ref{cor:one-point}]
By the proof of Theorem~\ref{thm:criterion} some fields $X_\alpha$ and first brackets span a space of dimension $N-\dim\mathfrak s$ at the given point. A nonzero minor expresses this and is an analytic function on $\R^N$, so it is nonzero on a dense open set. The gradients of $q$ are independent at every $\theta$ in the first item. The segment argument in the proof of Lemma~\ref{lem:laws} therefore applies with $q$ in place of the balances. For heavy ball it applies on $\R^{2N}$ to the functions $A_\Omega$ and to a nonzero minor of the fields $Z_{\alpha,s}$ and their first brackets. The gradient of $A_\Omega$ at $(\bar\theta,P)$ is $(-\Omega P,\Omega\bar\theta)$, so these functions have independent differentials at the states in the third item. Conditions~(R) and~(N) themselves say that certain minors formed from the $X_\alpha(\theta)$ and from a basis of $\mathfrak g$ do not vanish. They hold outside the zero set of a nonzero analytic function. The laws of the steps are locally constant there, and the segment argument makes them constant on every ball in their domain. By Lemma~\ref{lem:nesterov} the laws of Nesterov momentum are then locally constant on their domain.
\end{proof}

The proof of Theorem~\ref{thm:criterion} uses the symmetries only through second derivatives of the outputs. We state this form, because it also decides about symmetries that are not linear. For weights $\theta$ let $\mathcal G_\theta$ be the span of the gradients $X=\nabla_\theta\langle c,f_\theta(x)\rangle$ with $x\in\mathcal X$ and $c\in\R^q$. For two of these functions put $H(X,X')=DX'(\theta_0)[X(\theta_0)]$.

\begin{proposition}[Second derivatives]\label{prop:second}
Let $\mathfrak g$ be a linear space of symmetries that contains the transpose of each of its elements, and let $\xi\theta_0\ne0$ for every nonzero $\xi\in\mathfrak g$. Suppose that every vector $\zeta$ orthogonal to $\mathcal G_{\theta_0}$ has the following two properties.
\begin{itemize}
\item[(S)] If $\langle\zeta,H(X,X')\rangle=\langle\zeta,H(X',X)\rangle$ for all $X$ and $X'$, then $\zeta\in\mathfrak s\theta_0$.
\item[(K)] If $\langle\zeta,H(X,X')\rangle=-\langle\zeta,H(X',X)\rangle$ for all $X$ and $X'$, then $\zeta\in\mathfrak k\theta_0$.
\end{itemize}
Then all statements of Theorem~\ref{thm:criterion} hold at $\theta_0$. Conditions (R) and~(N) imply these assumptions. If the outputs are analytic on $\R^N$ and the assumptions hold outside the zeros of a nonzero analytic function, then every law of the steps and every law of Nesterov momentum is constant on every ball in its domain.
\end{proposition}
\begin{proof}
Let $\zeta$ be orthogonal to $\mathcal G_{\theta_0}$ and to all vectors $H(X,X')$. By (S) and~(K) we have $\zeta=S\theta_0=\Omega\theta_0$ with $S\in\mathfrak s$ and $\Omega\in\mathfrak k$. Then $(S-\Omega)\theta_0=0$ and hence $S=\Omega$. A matrix that is symmetric and skew vanishes, so $\zeta=0$. We now go through the proof of Theorem~\ref{thm:criterion}. Sums of losses realize every vector of $\mathcal G_\theta$ as $-\eta\nabla\ell(\theta)$, and finitely many functions $\varphi_\alpha$ suffice in all conditions.

\emph{Steps and Nesterov.} A law is constant along the flows of the fields $\theta'\mapsto X_\beta(u_t(\theta'))$. Since $u_t(\theta_0)=\theta_0-tX_\alpha(\theta_0)+O(t^2)$, their values at $\theta_0$ are $X_\beta(\theta_0)-tH(X_\alpha,X_\beta)+O(t^2)$. A vector orthogonal to these values for all $\alpha$, $\beta$ and all small $t$ is orthogonal to $\mathcal G_{\theta_0}$ and to all $H(X_\alpha,X_\beta)$, so it vanishes. The fields therefore span $\R^N$ near $\theta_0$. Lemma~\ref{lem:nesterov} gives the statement for Nesterov momentum.

\emph{Flow.} A vector orthogonal at $\theta_0$ to all $X_\alpha$ and to all brackets $[X_\alpha,X_\beta]=H(X_\alpha,X_\beta)-H(X_\beta,X_\alpha)$ lies in $\mathfrak s\theta_0$ by~(S). The gradients $S_j\theta$ of $q$ are independent near $\theta_0$, and the rest of the argument is unchanged.

\emph{Heavy ball.} Let $(\zeta,\zeta')$ be orthogonal at $(\theta_0,0)$ to the fields $Z_{\alpha,s}$ and to their brackets. Two values of $s$ show that $\zeta$ and $\zeta'$ are orthogonal to $\mathcal G_{\theta_0}$. With $H_{\alpha\beta}=H(X_\alpha,X_\beta)$ the bracket of $Z_{\alpha,s}$ and $Z_{\beta,s'}$ at $(\theta_0,0)$ is
\[
 (s'-s)\,\big({-s'}H_{\alpha\beta}-sH_{\beta\alpha},\ H_{\alpha\beta}+H_{\beta\alpha}\big).
\]
For $s=0$ and the two other values of $s'$ we get $\langle\zeta,H_{\alpha\beta}\rangle=0$ and $\langle\zeta',H_{\alpha\beta}+H_{\beta\alpha}\rangle=0$ for all $\alpha,\beta$. Hence $\zeta=0$, and $\zeta'\in\mathfrak k\theta_0$ by~(K). The rest is unchanged.

\emph{Conditions} (R) \emph{and} (N). The first paragraph of the proof of Theorem~\ref{thm:criterion} shows $\xi\theta_0\ne0$. By~(R) a vector orthogonal to $\mathcal G_{\theta_0}$ is $\xi\theta_0$ with $\xi\in\mathfrak g$, and $\langle\xi\theta_0,H(X,X')\rangle=-\langle\xi X,X'\rangle$ by~\eqref{eq:diff-sym}. The assumption in~(S) then says that $\langle(\xi-\xi\T)X,X'\rangle=0$ for all gradients, so $\xi=\xi\T$ by~(N). In the same way the assumption in~(K) gives $\xi=-\xi\T$.

\emph{Analytic outputs.} The laws of the steps are locally constant outside the zeros, and the segment argument in the proof of Corollary~\ref{cor:one-point} applies.
\end{proof}

If there are constant directions, the proposition applies to the orthogonal complement of their space $\mathcal B$ as in Section~\ref{sec:criterion}.

\subsection{Equal widths}\label{app:equal}

\begin{proof}[Proof of Proposition~\ref{prop:equal}]
Let all factors be invertible. Put $W_{\le i}=W_i\cdots W_1$, $F=F(W)$, $K_i=W_{\le i}\T W_{\le i}$ and $K_0=I$, and write $b(n)=n(n+1)/2$.

\emph{Condition} (R). The gradient of $\langle G,F(W)\rangle$ is $X_G=(W_{>j}\T GW_{<j}\T)_j$ with $W_{>j}=W_L\cdots W_{j+1}$ and $W_{<j}=W_{j-1}\cdots W_1$. For $G\in\R^{n\times n}$ these gradients form a space of dimension $n^2$. The symmetries are tuples $\xi=(\xi_1,\ldots,\xi_{L-1})$ of matrices in $\R^{n\times n}$ and act by $\xi\theta=(\xi_jW_j-W_j\xi_{j-1})_j$ with $\xi_0=\xi_L=0$. If $\xi\theta=0$, then $\xi_1=0$ and successively all $\xi_j$ vanish. Hence $\dim\mathfrak g\theta=(L-1)n^2$. The two orthogonal spaces have total dimension $Ln^2=N$, which is~(R).

\emph{Condition} (N). Write $\xi_i=W_{\le i}Z_iW_{\le i}\T$. Since $W_{>i}=FW_{\le i}^{-1}$, a direct computation gives
\[
 \langle\xi X_G,X_{G'}\rangle=\sum_{i=1}^{L-1}\tr\,(F\T G')\T\big(Z_i\,(F\T G)\,K_{i-1}-K_{i+1}^{-1}\,(F\T G)\,K_iZ_iK_i\big).
\]
As $G$ and $G'$ are arbitrary, a tuple $\xi$ violates~(N) if and only if $\xi\ne0$ and
\begin{equation}\label{eq:equal}
 \sum_{i=1}^{L-1}Z_i\,G\,K_{i-1}=\sum_{i=1}^{L-1}K_{i+1}^{-1}\,G\,K_iZ_iK_i\qquad\text{for all }G\in\R^{n\times n}.
\end{equation}
Let $Z_1,\ldots,Z_{L-1}$ be symmetric. Both sides of~\eqref{eq:equal} are then given by elements of $\Sym(n)\otimes\Sym(n)$, a space of dimension $b(n)^2$. If $L-1>b(n)$, the $(L-1)b(n)$ entries of $Z$ satisfy fewer equations than unknowns. So~(N) fails at all these weights.

Now let $L-1\le b(n)$. For a given tuple of factors,~\eqref{eq:equal} is a system of linear equations for $Z$. It suffices to find one tuple for which $Z=0$ is the only solution, since the same is then true for generic weights. The matrices $K_1,\ldots,K_L$ can be any positive definite matrices. We take $K_i=T^{i^2}H_i$ with $T>0$, $H_0=I$ and positive definite $H_1,\ldots,H_L$ such that $H_0,\ldots,H_{L-2}$ are linearly independent. Put $Z_i=T^{-(i-1)^2}Y_i$. Since $2i^2-(i+1)^2=(i-1)^2-2$, equation~\eqref{eq:equal} becomes
\[
 \sum_{i=1}^{L-1}Y_i\,G\,H_{i-1}=T^{-2}\sum_{i=1}^{L-1}H_{i+1}^{-1}\,G\,H_iY_iH_i\qquad\text{for all }G\in\R^{n\times n}.
\]
As $T\to\infty$ this system for $Y$ converges to $\sum_iY_iGH_{i-1}=0$ for all $G$. The limit has only the solution $Y=0$ because $H_0,\ldots,H_{L-2}$ are linearly independent. The same therefore holds for large $T$.
\end{proof}

\subsection{Pairs of factors, heads and hidden units}\label{app:attention}

The outputs of a transformer depend on $Q_h,K_h$ and on $V_h,O_h$ only through the products $Q_h\T K_h$ and $O_hV_h$. We write such a pair as $A\in\R^{a\times r}$, $B\in\R^{r\times c}$ with the product $AB$.

\begin{lemma}[Two factors]\label{lem:pair}
Let $A\in\R^{a\times r}$ and $B\in\R^{r\times c}$ have rank $r\ge1$, and let $A\T A\ne BB\T$.
\begin{itemize}
\item[(i)] The directions with $\delta A\,B+A\,\delta B=0$ are $(\delta A,\delta B)=(-AX,XB)$ with $X\in\R^{r\times r}$, and $X$ is unique.
\item[(ii)] If $X\in\R^{r\times r}$ satisfies
\[
 \big\langle(-GB\T X,\,XA\T G),\,(G'B\T,\,A\T G')\big\rangle=0
\]
for all $G,G'\in\R^{a\times c}$, then $X=0$.
\end{itemize}
\end{lemma}
\begin{proof}
Let $A^+A=I$ and $BB^+=I$. In~(i) put $X=-A^+\delta A$. Then $XB=A^+A\,\delta B=\delta B$, and $\delta A=\delta A\,BB^+=-A\,\delta B\,B^+=-AXBB^+=-AX$. If $XB=0$, then $X=0$. For~(ii) take $G=uv\T$ and $G'=u'v'{}\T$. The condition becomes
\[
 (u\cdot u')\;v'{}\T(B\T X\T B)v=(v\cdot v')\;u\T(AX\T A\T)u'
\]
for all vectors. Hence there is a number $c$ with $B\T X\T B=cI$ and $AX\T A\T=cI$. If $c\ne0$, then $A$ and $B$ are invertible and $X\T=c(BB\T)^{-1}=c(A\T A)^{-1}$, against the assumption. So $c=0$, and the one-sided inverses give $X=0$.
\end{proof}

\begin{lemma}[Independent heads]\label{lem:heads}
Let $S_1,\ldots,S_M\in\R^{d\times d}$ and $T_1,\ldots,T_M\in\R^{d'\times d}$ be nonzero, let $S_h\ne\pm S_{h'}$ for $h\ne h'$ and let $n\ge2$. Consider the function
\[
 F(z_1,\ldots,z_n)=\sum_{h=1}^MT_h\sum_{j=1}^n\frac{\exp(z_n\T S_hz_j)}{\sum_l\exp(z_n\T S_hz_l)}\,z_j .
\]
If its derivative in a direction $(\delta S_h,\delta T_h)_h$ depends only on $z_n$ as long as all $z_j$ lie in some ball around zero, then $\delta S_h=0$ and $\delta T_h=0$ for all $h$.
\end{lemma}
\begin{proof}
Take $z_1=x+y$ and $z_2=\cdots=z_n=x$. Put $\tau_h=x\T S_hy$ and $\sigma(\tau)=(1+(n-1)e^{-\tau})^{-1}$. Head $h$ gives the weight $\sigma(\tau_h)$ to the first position, so $F=\sum_hT_h(x+\sigma(\tau_h)y)$ and the derivative is
\[
 \sum_h\Big(\delta T_hx+\sigma(\tau_h)\,\delta T_hy+\sigma'(\tau_h)\,(x\T\delta S_hy)\,T_hy\Big).
\]
It does not depend on $y$, and for $y=0$ it equals $\sum_h\delta T_hx$. Hence
\begin{equation}\label{eq:heads}
 \sum_h\Big(\sigma(\tau_h)\,\delta T_hy+\sigma'(\tau_h)\,(x\T\delta S_hy)\,T_hy\Big)=0
\end{equation}
for small $x,y$ and, since the left side is analytic, for all $x,y\in\R^d$. For generic $x,y$ the numbers $\tau_h$ are nonzero and have distinct absolute values, since $\tau_h^2-\tau_{h'}^2$ is a nonzero polynomial in $(x,y)$. Replace $x$ by $tx$ and let $t\to\infty$. Then $\sigma(t\tau_h)$ tends to its limit $0$ or $1$ with a difference that is a nonzero multiple of $e^{-t|\tau_h|}$ up to $O(e^{-2t|\tau_h|})$, and $\sigma'(t\tau_h)$ is a nonzero multiple of $e^{-t|\tau_h|}$ up to the same error. The limit of the left side of~\eqref{eq:heads} vanishes, and we subtract it. Let $h$ be the head with the smallest $|\tau_h|$. After multiplication by $e^{t|\tau_h|}$ the terms of all other heads and all errors tend to zero. The remaining terms are nonzero multiples of $\delta T_hy$ and of $t\,(x\T\delta S_hy)\,T_hy$. Both vanish. Remove this head and repeat the argument with the next one. For every $h$ we get $\delta T_hy=0$ and $(x\T\delta S_hy)\,T_hy=0$ for generic $x,y$. Since $T_h\ne0$, both $\delta T_h$ and $\delta S_h$ vanish.
\end{proof}

\begin{lemma}[Independent hidden units]\label{lem:units}
Let $\varphi:\R\to\R$ be real analytic with a finite limit at $-\infty$ and with $s\varphi'(s)\to0$ as $s\to-\infty$. Suppose that $c_1\varphi(s)+(c_2+c_3s)\varphi'(s)$ is constant only for $c_1=c_2=c_3=0$. Let $d\ge2$, let $a_1,\ldots,a_M\in\R^d$ be nonzero and pairwise linearly independent, let $b_u\in\R$, and let $d_1,\ldots,d_M\in\R^{d'}$ be nonzero. Put $s_u=a_u\T z+b_u$. If
\[
 \sum_{u=1}^M\Big(\delta d_u\,\varphi(s_u)+d_u\,\varphi'(s_u)\,(\delta a_u\T z+\delta b_u)\Big)
\]
is constant on a nonempty open set of $z\in\R^d$, then $\delta d_u=0$, $\delta a_u=0$ and $\delta b_u=0$ for all $u$.
\end{lemma}
\begin{proof}
By analyticity the sum is constant on $\R^d$. Let $f_u$ be its terms and fix a unit $w$. For every $u\ne w$ choose $v_u$ with $a_u\T v_u=0$ and $a_w\T v_u=-1$, and put $(\Delta_uf)(z)=f(z+v_u)-f(z)$. Along $v_u$ the function $f_u$ is affine, so $\Delta_u^2f_u=0$. If there are several units, the product of the commuting operators $\Delta_u^2$ over all $u\ne w$ therefore annihilates $f_w$. We remove these operators one after the other. Suppose that $\Delta_u^2g=0$, where $g$ is $f_w$ or the image of $f_w$ under some of these operators. Then $g(z+kv_u)$ is an affine function of $k=0,1,2,\ldots$. It also converges, because $f_w(z+kv_u)$ tends to $\delta d_w\lim_{s\to-\infty}\varphi(s)$ for every $z$ by the assumptions on $\varphi$. An affine sequence that converges is constant. So $g$ is constant, and it is zero if $g\ne f_w$. At the end $f_w$ is constant.

Write $\delta a_w=\alpha a_w+a'$ with $a'\perp a_w$. Moving $z$ by $a'$ changes $f_w$ by $\|a'\|^2\varphi'(s_w)d_w$, and $\varphi'$ is not identically zero. Hence $a'=0$ and $f_w=\delta d_w\,\varphi(s_w)+d_w\,(\alpha s_w+\beta)\varphi'(s_w)$ with $\beta=\delta b_w-\alpha b_w$. The assumption on $\varphi$, applied to every coordinate, gives $\delta d_w=0$ and $\alpha=\beta=0$.
\end{proof}

The functions in Theorem~\ref{thm:transformer} satisfy the assumptions. Each of them has a finite limit at $-\infty$ and satisfies $s\varphi'(s)\to0$ there. Suppose that $c_1\varphi+(c_2+c_3s)\varphi'$ is constant. For GELU, SiLU and softplus the constant is zero, since all terms vanish at $-\infty$. As $s\to\infty$ we have $\varphi(s)=s+o(1)$ and $\varphi'(s)=1+o(1/s)$, so $c_3=-c_1$ and $c_2=0$. The remaining function $\varphi-s\varphi'$ is $-s^2$ times the normal density for GELU and $-s^2$ times the derivative of the logistic function for SiLU, and at $s=0$ it equals $\log2$ for softplus. So $c_1=0$. For the logistic function and $\tanh$ the terms with $\varphi'$ vanish at $\pm\infty$ while $\varphi$ has two different limits. This gives $c_1=0$, and then $c_2+c_3s$ vanishes because $\varphi'$ has no zero.

\subsection{Transformers}\label{app:transformer}

\begin{proof}[Proof of Theorem~\ref{thm:transformer}]
There are $2LH$ pairs of factors, namely $(Q_h\T,K_h)$ and $(O_h,V_h)$ for every head of every layer. In all of them $A\in\R^{d\times r}$ and $B\in\R^{r\times d}$ with $r\in\{m,m'\}$. The space $\mathfrak g$ consists of the maps $\xi=(X,\Omega)$, where $X$ is a tuple of $r\times r$ matrices that acts on the pairs as in Lemma~\ref{lem:pair}(i) and $\Omega\in\R^{d\times d}$ is skew and acts on all matrices. The softmax weights and $\nu$ depend on inner products and norms only, so~\eqref{eq:sym} holds. The transpose of $(X,\Omega)$ is $(X\T,-\Omega)$. The symmetric elements are those with $\Omega=0$ and symmetric $X$, and the skew ones are those with skew $X$. We show that (R), (N) and $\dim\mathfrak g\theta=\dim\mathfrak g=LH(m^2+m'^2)+\binom d2$ hold at one point. The last equation says that $\xi\theta\ne0$ for every nonzero $\xi\in\mathfrak g$, and it holds outside the zeros of a nonzero analytic function. Corollary~\ref{cor:one-point} then gives all claims.

We only use weights with the following properties. The matrices $E$ and $U$ have rank $d$, and all pairs satisfy the assumptions of Lemma~\ref{lem:pair}. The matrices $S_h=Q_h\T K_h$ of all $LH$ heads are nonzero and distinct up to sign, and the matrices $T_h=O_hV_h$ are nonzero. The rows of the $L$ matrices $A$ in~\eqref{eq:mlp} are nonzero and pairwise linearly independent, and the columns of the matrices $D$ are nonzero. Generic weights have these properties. They persist if all matrices $O_h$ and $D$ are multiplied by a small number $\eta>0$, because $\eta^2O_h\T O_h\ne V_hV_h\T$ for small $\eta$. If $(X,\Omega)\theta=0$, then $\Omega E=0$ gives $\Omega=0$, and $X=0$ by Lemma~\ref{lem:pair}(i). So $\dim\mathfrak g\theta=\dim\mathfrak g$.

\emph{Condition} (N) holds at all these weights. Let $\xi=(X,\Omega)$ satisfy $\langle\xi Y,Y'\rangle=0$ for all $Y,Y'\in\mathcal G$. The matrices $E$, $P$ and all $D$ together have $p+n+Lw>d$ columns, so some vector $e\ne0$ satisfies $[E,P,D,\ldots,D]\,e=0$. For $a\in\R^d$ let $Y_a$ have the block $ae\T$ in these matrices and zeros elsewhere. A rotation $\Omega'$ changes these matrices by $\Omega'[E,P,D,\ldots,D]$, which is orthogonal to $ae\T$. So $Y_a\in\mathcal G$ and $0=\langle\xi Y_a,Y_{a'}\rangle=\|e\|^2\,(\Omega a)\cdot a'$ for all $a,a'$. Hence $\Omega=0$. Now consider one pair $(A,B)$ and let $G\in\R^{d\times d}$. Let $Y_G$ have the blocks $(GB\T,A\T G)$ in this pair and a block $C$ in $E$, with zeros elsewhere. It is orthogonal to the directions of all $X$. Since $\Omega'\mapsto\Omega'E$ is injective, $C$ can be chosen such that $Y_G$ is also orthogonal to the directions of all rotations. Then $Y_G\in\mathcal G$. Because $\Omega=0$, the matrix $\xi$ does not act on $E$, and $\langle\xi Y_G,Y_{G'}\rangle=0$ is the condition in Lemma~\ref{lem:pair}(ii) for the component of $X$ at this pair. So $X=0$.

\emph{Condition} (R). It says that every direction in which the derivatives of all outputs vanish belongs to $\mathfrak g\theta$. Multiply all matrices $O_h$ and $D$ by a number $\eta\in(0,1]$. We show~(R) for small $\eta$. Put $x_i=Ep_i+P_i$. By~\eqref{eq:attention} and~\eqref{eq:mlp} the final state is $x_i+\eta R_i$, where $R_i$ depends analytically on $\eta$ and on the weights before the multiplication. At $\eta=0$
\begin{equation}\label{eq:parallel}
 R_i=\sum_hO_hV_h\sum_ja^h_{ij}\,\nu(x_j)+\sum D\,\varphi(A\nu(x_i)+b),
\end{equation}
where the sums run over all layers and the numbers $a^h_{ij}$ are evaluated at the first states. The output is $U\nu(x_i+\eta R_i)$. All derivatives are now taken with respect to the weights before the multiplication. For a direction $v$ take the derivative of the output with respect to $(E,P,U)$ along the corresponding blocks of $v$ and add $\eta^{-1}$ times its derivative with respect to all other weights along the other blocks of $v$. As $\eta\to0$ this converges to
\begin{equation}\label{eq:leading}
 \Lambda_i(v)=\delta U\,\nu(x_i)+U\,D\nu(x_i)\big[\delta E\,p_i+\delta P_i+\delta R_i\big],
\end{equation}
where $\delta R_i$ is the derivative of~\eqref{eq:parallel} with respect to the other weights. Let $\mathcal K$ be the space of all $v$ with $\Lambda_i(v)=0$ for all inputs and all $i$. Finitely many inputs suffice to define it. The rank of finitely many linear functionals does not exceed their rank after a small change. As both rescalings are invertible, the common kernel of the derivatives of the outputs has at most the dimension of $\mathcal K$ for small $\eta>0$. It contains $\mathfrak g\theta$. So it is enough to prove $\dim\mathcal K\le\dim\mathfrak g$.

Let $v\in\mathcal K$. The inputs are unrestricted and $E$ has rank $d$, so the states $x_1,\ldots,x_n$ take all values in $\R^d$ independently. The vectors $\nu(x_i)$ fill the open ball $\mathbb B$ of radius $\sqrt d$. By~\eqref{eq:leading} the columns of $\delta U$ lie in the image of $U$, so $\delta U=UZ$ with $Z\in\R^{d\times d}$ and
\begin{equation}\label{eq:leading2}
 D\nu(x_i)^{-1}Z\,\nu(x_i)+\delta E\,p_i+\delta P_i+\delta R_i=0 .
\end{equation}

\emph{Heads.} Let $i=n$. All terms in~\eqref{eq:leading2} except those of the heads in $\delta R_n$ depend only on $p_n$. The heads in~\eqref{eq:parallel} form the function in Lemma~\ref{lem:heads} with $z_j=\nu(x_j)$ and $M=LH$. For every $x_n$ the other states are unrestricted, so the assumption of the lemma holds. It gives $\delta S_h=0$ and $\delta T_h=0$ for all heads. By Lemma~\ref{lem:pair}(i) the blocks of $v$ at the pairs are given by a tuple $X$ of matrices. The heads now contribute nothing to $\delta R_i$ for any $i$.

\emph{Embedding and output.} Adding an element of the kernel of $E$ to $p_i$ does not change $x_i$. By~\eqref{eq:leading2} the matrix $\delta E$ vanishes on this kernel, so $\delta E=YE$ with $Y\in\R^{d\times d}$ and $\delta E\,p_i=Y(x_i-P_i)$. A direct computation gives
\[
 D\nu(x)^{-1}Z\,\nu(x)=Zx+\frac{x\T Zx}{d\,\eps}\,x .
\]
Let $M(z)$ be the derivative of $\sum D\varphi(Az+b)$ in the direction $v$. Then~\eqref{eq:leading2} says that
\[
 \frac{x\T Zx}{d\,\eps}\,x+(Z+Y)x+\delta P_i-YP_i+M(\nu(x))=0\qquad(x\in\R^d).
\]
Replace $x$ by $tx$ and let $t\to\infty$. The last three terms stay bounded, so $x\T Zx=0$ and $(Z+Y)x=0$ for all $x$. Hence $Z$ is skew and $Y=-Z$, and $M$ is constant on $\mathbb B$ with the value $-\delta P_i-ZP_i$.

\emph{Hidden units.} Lemma~\ref{lem:units} applies to $M$ with the $Lw$ rows of all matrices $A$ and gives $\delta A=0$, $\delta b=0$ and $\delta D=0$ in every layer. So $\delta P_i=-ZP_i$. The direction $v$ is determined by the tuple $X$ and the skew matrix $Z$, and $\dim\mathcal K\le LH(m^2+m'^2)+\binom d2$.
\end{proof}

\begin{proposition}[Tokens]\label{prop:tokens}
Let the inputs be all sequences of $n$ tokens from a vocabulary of size $v$ and let $x_i=E_{t_i}+P_i$ with $E=[E_1,\ldots,E_v]\in\R^{d\times v}$. For all other sizes as in Theorem~\ref{thm:transformer} there is a number $v_0$ such that its lists are complete for every $v\ge v_0$. If $U\in\R^{q\times d}$ is trained separately, they apply after the $d$ constant directions $(\delta E_t,\delta P_i)=(a,-a)$, $a\in\R^d$, are split off. If $q=v$ and $U=E\T$, then there are no constant directions, and $E$ is counted in the first sum of~\eqref{eq:stream} only.
\end{proposition}
\begin{proof}
We follow the previous proof and list the changes. Let $\mathcal B$ be the space of the constant directions, with $\mathcal B=0$ for $U=E\T$. In the tied case $\Omega E$ and $-U\Omega$ are compatible because $\Omega$ is skew. For generic weights and $v>d$ the vectors $E_t-E_{t'}$ span $\R^d$. So $\Omega E_t=a$ for all $t$ implies $\Omega=0$, and $\mathfrak g\theta\cap\mathcal B=0$ with $\dim\mathfrak g\theta=\dim\mathfrak g$.

For (N) the vectors $Y$ must also be orthogonal to $\mathcal B$. The vector $e$ then has to satisfy one more linear equation, and $v+n+Lw>d+1$ leaves a nonzero solution. The block $C$ is replaced by blocks in $E$ and $P$. They exist because $\Omega\mapsto(\Omega E,\Omega P)$ is injective modulo $\mathcal B$.

For (R) let $v\in\mathcal K$. Since the vectors $\nu(E_t+P_i)$ span $\R^d$, again $\delta U=UZ$, which means $\delta E=Z\T E$ if $U=E\T$. In both cases
\begin{equation}\label{eq:tokens}
 D\nu(x)^{-1}Z\,\nu(x)+\delta E_{t_i}+\delta P_i+\delta R_i=0,\qquad x=E_{t_i}+P_i .
\end{equation}
We now derive two systems of linear equations from~\eqref{eq:tokens}. Their coefficients are analytic functions of the weights. If the space of solutions has the smallest possible dimension at one point, it has this dimension outside the zeros of a nonzero analytic function. We can therefore choose a different matrix $E$ for each system. Neither system contains $U$, so the number of tokens that they need does not depend on $q$, which equals $v$ if $U=E\T$.

\emph{Heads.} Compare~\eqref{eq:tokens} at $i=n$ for two sequences with the same last token. All terms cancel except those of the heads. This is a system for the unknowns $\delta S_h$ and $\delta T_h$. In the proof of Lemma~\ref{lem:heads} equation~\eqref{eq:heads} for all small $x,y$ forces $\delta S_h=0$ and $\delta T_h=0$, and finitely many pairs $(x,y)$ suffice because the unknowns are finitely many. The equation for $(x,y)$ compares the vectors $z_1=x+y$, $z_2=\cdots=z_n=x$ with $z_1=\cdots=z_n=x$. If the vocabulary is large enough, we can choose $E$ such that all these vectors have the form $z_j=\nu(E_{t_j}+P_j)$ for sequences with a common last token. So the only solution is zero.

\emph{Hidden units.} Put $\Gamma(x)=Zx+(x\T Zx)\,x/(d\eps)+M(\nu(x))$. Equation~\eqref{eq:tokens} says that $\Gamma(E_t+P_i)=-\delta E_t-\delta P_i$ for all $t$ and $i$. With $a=P_1-P_2\ne0$ it follows that $\Gamma(x+a)-\Gamma(x)=c$ with $c=\delta P_2-\delta P_1$ for all $x=E_t+P_2$. This is a system for $Z$, $c$ and the direction in $M$. It is solved by $c=Za$ with every skew $Z$ and the direction zero. We show that there are no other solutions if the vocabulary is large enough. Suppose first that it holds for all $x\in\R^d$. We insert $x=ty$ and let $t\to\infty$. The terms of order $t^2$ give $(y\T(Z+Z\T)a)\,y+(y\T Zy)\,a=0$ for all $y$. For $y$ not parallel to $a$ both coefficients vanish, so $Z$ is skew. What remains is $M(\nu(x+a))-M(\nu(x))=c-Za$. For $x=ty$ the left side tends to zero, so $c=Za$ and $M(\nu(x))=M(\nu(x+ka))$ for all $k\in\mathbb N$. As $k\to\infty$ the right side tends to $M(\sqrt d\,a/\|a\|)$. So $M$ is constant on $\mathbb B$, and Lemma~\ref{lem:units} shows that the direction in $M$ is zero. Finitely many $x$ already give this conclusion, and for a suitable $E$ they have the form $E_t+P_2$.

Now $\Gamma(x)=Zx$ and $\delta E_t+ZE_t=-\delta P_i-ZP_i$ for all $t$ and $i$. Both sides are equal to one vector $a_0$, and $a_0=0$ if $U=E\T$, because then $\delta E_t=Z\T E_t=-ZE_t$. Hence $\dim\mathcal K\le\dim\mathfrak g+\dim\mathcal B$ at all weights outside the zeros of a nonzero analytic function, and some of them have the properties listed in the previous proof.
\end{proof}

The proof of Theorem~\ref{thm:transformer} contains the case of one attention layer without residual connection, normalization and embedding. Consider $n\ge2$ unrestricted tokens in $\R^d$, any number $H$ of heads, $1\le m\le d$, $1\le m'\le\min(d,d')$ and outputs in $\R^{d'}$. Here $\mathfrak g$ consists of the tuples $X$ only. At generic weights Lemmas~\ref{lem:pair}(i) and~\ref{lem:heads} give~(R), and Lemma~\ref{lem:pair}(ii) gives~(N). The lists are those of Theorem~\ref{thm:transformer} for one layer without the rotation of the states. Exactly $H(b(m)+b(m'))$ laws of the flow and $H\big(\binom m2+\binom{m'}2\big)$ laws of heavy ball are independent. For the flow they were found by \citet{res} for one head and by \citet{modern} for several heads.

\subsection{Trained gains}\label{app:gains}

\begin{proof}[Proof of Theorem~\ref{thm:gains}]
Write $z=(\theta,g)$ for the weights and the gains and $G_j=\operatorname{diag}(g_j)$. Let $\Psi(z)$ be the weights in which every matrix $W$ that reads from $j$ is replaced by $WG_j$. The network with gains is $z\mapsto f_{\Psi(z)}$, where $f$ is the network of Theorem~\ref{thm:transformer}. Let $\mathfrak g$ be the space of its symmetries $(X,\Omega)$ from the proof of that theorem. We consider points $z$ with the following properties. All gains are nonzero, condition~(R) holds for $f$ and $\mathfrak g$ at $\Psi(z)$, the matrix $E$ has rank $d$, and the pairs $(Q_h\T,K_h)$ and $(O_h,V_h)$ of $\theta$ satisfy the assumptions of Lemma~\ref{lem:pair}. Three further properties are stated where they are used. Each property excludes the zeros of a nonzero analytic function. For~(R) this holds because $\Psi$ is analytic and maps onto all weights.

\emph{The symmetries.} The derivative $D\Psi(z)$ maps $(\delta\theta,\delta g)$ to the weights with $\delta W\,G_j+W\operatorname{diag}(\delta g_j)$ in the place of every $W$ that reads from $j$. It is onto. For $\xi\in\mathfrak g$ and $\lambda=(\lambda_j)\in(\R^d)^{2L+1}$ let $\zeta_{\xi,\lambda}(z)$ be the vector with
\[
 \delta g_j=\lambda_j\odot g_j,\qquad \delta W=(\xi\Psi(z))_W\,G_j^{-1}-W\operatorname{diag}(\lambda_j)
\]
for every $W$ that reads from $j$, and with $\delta W=(\xi\Psi(z))_W$ for every other matrix. Then $D\Psi(z)\,\zeta_{\xi,\lambda}(z)=\xi\Psi(z)$, and the vectors $\zeta_{0,\lambda}(z)$ form the kernel of $D\Psi(z)$. By~(R) the derivatives of all outputs of $f$ at $\Psi(z)$ vanish exactly in the directions of $\mathfrak g\Psi(z)$. The derivatives of all outputs of the network with gains therefore vanish exactly in the directions $\zeta_{\xi,\lambda}(z)$. For $\xi=(X,0)$ the field $\zeta_{\xi,\lambda}$ is linear in $z$, because a change of basis in a pair commutes with the multiplication of columns by gains. Let $\mathfrak g'$ be the space of these linear maps. It consists of the changes of basis in the pairs and of the scalings in Section~\ref{sec:transformer}. The map for $(X,\lambda)$ has the transpose for $(X\T,\lambda)$. So the symmetric elements are those with symmetric $X$, and the skew ones are those with skew $X$ and $\lambda=0$. They give the functions in the theorem. If $\zeta_{(X,0),\lambda}(z)=0$, then $\lambda=0$ because the gains are nonzero, and $X=0$ by Lemma~\ref{lem:pair}(i). We verify (S) and~(K) of Proposition~\ref{prop:second} for $\mathfrak g'$ at $z$.

\emph{The forms.} Let $\zeta=\zeta_{\xi,\lambda}$ with $\xi=(X,\Omega)$. Every gradient $Y'$ of an output satisfies $\langle\zeta,Y'\rangle=0$ wherever all gains are nonzero. The derivative along another gradient $Y$ is $\langle\zeta,H(Y,Y')\rangle=-\langle D\zeta[Y],Y'\rangle$. The gradients at $z$ are the vectors $D\Psi(z)\T w$, where $w$ runs through the gradients of the outputs of $f$ at $\Psi(z)$. By~(R) these span $\mathcal G=(\mathfrak g\Psi(z))^\perp$. Put
\[
 \beta_\zeta(w,w')=\big\langle D\zeta(z)\big[D\Psi(z)\T w\big],\,D\Psi(z)\T w'\big\rangle\qquad(w,w'\in\mathcal G).
\]
Conditions (S) and~(K) now read as follows. If $\beta_\zeta$ is symmetric, then $\Omega=0$ and $X$ is symmetric. If $\beta_\zeta$ is skew, then $\Omega=0$, $\lambda=0$ and $X$ is skew. For a vector $w$ of weights, $D\Psi(z)\T w$ consists of the blocks of $w$, with $w_WG_j$ in the place of $w_W$ for every $W$ that reads from $j$, and of the gain components $\gamma_{j,e}(w)=\sum_W\langle W_{\cdot e},(w_W)_{\cdot e}\rangle$, where the sum runs over these matrices.

\emph{Rotations.} Let $u\T$ be a row of $A$ in some layer or of $U$, and let $j$ be the normalization layer from which this matrix reads. Put $M=[E,P,D,\ldots,D]$ with the matrices $D$ of all layers. Since $E$ has rank $d$, some vector $n$ satisfies $Mn=-G_ju$. For $a\in\R^d$ let $w_a$ have the block $an\T$ in $M$, the row $a\T$ in the place of $u\T$ and zeros elsewhere. As in the proof of Theorem~\ref{thm:transformer} it is orthogonal to the directions of all rotations and of all $X$, so $w_a\in\mathcal G$. The vector $D\Psi(z)\T w_a$ has the block $an\T$, the row $(g_j\odot a)\T$ and the gain components $a\odot u$ at $j$. The field $\zeta$ has the block $\Omega M$ and, written as a column, the component $G_j^{-1}\Omega G_ju-\lambda_j\odot u$ at the row $u\T$. Differentiating these expressions gives, for the unit vectors $e_e$ and $e_f$ with $e\ne f$,
\begin{equation}\label{eq:gain-forms}
 \beta_\zeta(w_{e_e},w_{e_f})=\Omega_{fe}\,\big(g_{j,e}^2+u_e^2+\|n\|^2\big),\qquad
 \beta_\zeta(w_{e_e},w_{e_e})=\lambda_{j,e}\,\big(u_e^2-g_{j,e}^2\big)\ \text{ if }\Omega=0 .
\end{equation}
Let $\beta_\zeta$ be symmetric. Since $\Omega_{ef}=-\Omega_{fe}$, the first formula gives $\Omega_{fe}$ times a sum of two positive numbers equal to zero, so $\Omega=0$. Let $\beta_\zeta$ be skew. Then $\Omega_{fe}\,(g_{j,e}^2+u_e^2-g_{j,f}^2-u_f^2)=0$. We require that the numbers $g_{j,e}^2+u_e^2$, $1\le e\le d$, are distinct for the first row of $U$. Then $\Omega=0$ again.

\emph{Gains.} Let $\beta_\zeta$ be skew, so that $\Omega=0$ and $\zeta$ is the linear map in $\mathfrak g'$ for $(X,\lambda)$. For the second normalization layer of a layer and for the last one, the second formula in~\eqref{eq:gain-forms} gives $\lambda_{j,e}=0$, if we require $u_e^2\ne g_{j,e}^2$ for all $e$ and the first row $u\T$ of $A$ or $U$. Now let $j$ be the first normalization layer of a layer. Consider its first head and put $S=G_jQ_h\T K_hG_j$ and $T=O_hV_hG_j$. These are the products of the two pairs at $\Psi(z)$. For a pair with the factors $(A,B)$ at $\Psi(z)$ and $\Gamma\in\R^{d\times d}$ let $w_\Gamma$ have the blocks $(\Gamma B\T,A\T\Gamma)$ in this pair and a block in $E$ that makes it orthogonal to the directions of all rotations, as in the proof of Theorem~\ref{thm:transformer}. Then $w_\Gamma\in\mathcal G$. Take $w=w_\Gamma$ in the pair $(Q_h\T,K_h)$ with $\Gamma=Se_ee_e\T$ and $w'=w_{\Gamma'}$ in the pair $(O_h,V_h)$ with $\Gamma'=Te_ee_e\T$. Their gain components are
\[
 \gamma_{j,x}(w)=g_{j,x}^{-1}\big(S_{xe}^2+\delta_{xe}\,(S\T S)_{ee}\big),\qquad\gamma_{j,x}(w')=g_{j,x}^{-1}\,\delta_{xe}\,(T\T T)_{ee}.
\]
The two vectors have no common nonzero block of weights with gains, and $X$ acts inside each pair. Only the gains contribute to $\beta_\zeta(w,w')=\langle\zeta(D\Psi(z)\T w),D\Psi(z)\T w'\rangle$, and
\[
 \beta_\zeta(w,w')=\beta_\zeta(w',w)=\lambda_{j,e}\,g_{j,e}^{-2}\,\big(S_{ee}^2+(S\T S)_{ee}\big)\,(T\T T)_{ee}.
\]
This vanishes because $\beta_\zeta$ is skew. We require that column $e$ of $S$ and of $T$ is nonzero for every $e$. Then $\lambda_{j,e}=0$.

\emph{Changes of basis.} Let $\Omega=0$, and let $\beta_\zeta$ be symmetric, or skew with $\lambda=0$. Let $\chi\in\mathfrak g'$ be the map for $(X-X\T,0)$ in the first case and for $(X+X\T,0)$ in the second. Then $\langle\chi\,D\Psi(z)\T w,D\Psi(z)\T w'\rangle=0$ for all $w,w'\in\mathcal G$. Consider a pair with the factors $(A,B)$ in $\theta$ and take $w=w_\Gamma$ and $w'=w_{\Gamma'}$ in this pair. The blocks of $D\Psi(z)\T w_\Gamma$ in the pair are $(\tilde\Gamma B\T,A\T\tilde\Gamma)$, where $\tilde\Gamma$ is $\Gamma$ multiplied from the left and from the right by the matrices $G_j$ of the gains that act on $A$ and on $B$. It runs through all matrices. The condition is therefore that of Lemma~\ref{lem:pair}(ii) for the component of $X\mp X\T$ at this pair, which vanishes. This proves (S) and~(K).

All properties that we required hold at some point, since $H,w,q\ge1$. Proposition~\ref{prop:second} gives the lists near every $z$ with these properties, and it gives the statement on steps and Nesterov momentum. The dimension of the symmetric part of $\mathfrak g'$ is $LH(b(m)+b(m'))+(2L+1)d$, and that of the skew part is $LH\big(\binom m2+\binom{m'}2\big)$.
\end{proof}

\subsection{Certified lists}\label{app:certified}

Table~\ref{tab:certified} rests on ball arithmetic, in which every number is an interval that contains the exact value. Every network is evaluated at one point. Its coordinates are nonzero multiples of $1/8$ between $-2$ and $2$. A square matrix $M$ is proved to be invertible by the bound $\|I-BM\|_\infty<1$ for an approximate inverse $B$. The gradients of the outputs come from reverse differentiation. A nonzero minor of analytic functions stays nonzero outside the zeros of a nonzero analytic function, so the ranks below also hold at generic weights.

\emph{Without trained gains.} The symmetries are integer matrices. Integer arithmetic checks that each is symmetric or skew and maps the space $\mathcal B$ of constant directions into itself. With $256$ bits we then prove (R) and~(N) on the orthogonal complement of $\mathcal B$. A minor of size $N-\dim\mathfrak g-\dim\mathcal B$ of the gradients of the outputs and a minor of size $\dim\mathfrak g$ of the pairings $\langle\xi X,X'\rangle$ are nonzero. The language models are causal and have $w=4$, a vocabulary of $v=5$ tokens and $\eps=2^{-10}$. The model with QK norm has $v=8$, and the model with $d=8$ has $w=8$ and $v=10$. The residual network has two layers with $p=d=q=3$, $w=4$ and GELU and no normalization. The SwiGLU layer maps $x\in\R^4$ to $D\,(\operatorname{SiLU}(Gx)\odot Ax)\in\R^3$ with $w=5$. The adapters are the matrices $B\in\R^{5\times2}$ and $A\in\R^{2\times4}$ in $x\mapsto U_0\operatorname{GELU}((W_0+BA)x)$ with fixed matrices $W_0$ and $U_0\in\R^{3\times5}$.

\emph{With trained gains.} Here we use Proposition~\ref{prop:second} on the orthogonal complement of $\mathcal B$. The models are causal with $w=4$, $v=8$ and $\eps=2^{-6}$, and the balls have $384$ bits. Let $\mathfrak s'$ and $\mathfrak k'$ be the spaces of the known symmetric and skew linear symmetries. Nonzero minors show three facts. The gradients and the vectors $H(X,X')$ span a space of dimension $N-\dim\mathcal B$. The gradients and their brackets span a space of dimension $N-\dim\mathfrak s'-\dim\mathcal B$. The gradients and the vectors $H(X,X')+H(X',X)$ span a space of dimension $N-\dim\mathfrak k'-\dim\mathcal B$. Two further minors show that $\mathfrak s'\theta_0+\mathcal B$ and $\mathfrak k'\theta_0+\mathcal B$ have the dimensions $\dim\mathfrak s'+\dim\mathcal B$ and $\dim\mathfrak k'+\dim\mathcal B$. These spaces are orthogonal to the respective spans. The proof of Proposition~\ref{prop:second} uses its assumptions only through these facts. In the two models with LayerNorm the first brackets do not reach the dimension in the second fact. There we add twelve brackets of second order, along which every law of the flow is constant as well. The models with LayerNorm use GELU and learned positions. Every coordinate has a gain and a shift, which are scaled together. The matrices $Q_h$, $K_h$, $V_h$, $A$ and $D$ have bias vectors, the sum of the head outputs of a layer has one more, and $U$ has none. The model with shared $K_h$ and $V_h$ uses the same two matrices in all heads of a layer.
\subsection{Conserved quantities in the training of a language model}\label{app:lm-training}

The identities for heavy ball are exact, so they should hold in ordinary training up to rounding. We train the causal language model of Proposition~\ref{prop:tokens} with a separate matrix $U$, GELU, $L=2$, $H=4$, $d=64$, $m=m'=16$, $w=128$ and $n=64$ positions. The text consists of the first four million bytes of WikiText-103 \citep{wikitext}, and the vocabulary consists of the $173$ byte values that occur in it. The model has $92\,032$ weights. Each of the $3000$ steps uses $24$ random windows of the text. The learning rate grows linearly for $100$ steps and then follows a cosine to zero. Its largest value is $3$ for gradient steps, $0.5$ for heavy ball and Nesterov momentum, $0.01$ for Muon and $0.003$ for AdamW. All momentum parameters are $0.9$. For gradient steps, heavy ball and Nesterov momentum we clip the gradient at global norm one. Muon collects the gradients in the buffers by $V_j^+=\mu V_j-\nabla_{W_j}\ell$ and moves every matrix by the learning rate times the orthogonal polar factor of its buffer, where the heads of a layer form one matrix. It moves the vectors $b$ by the learning rate times their buffers. AdamW \citep{adamw} has the weight decay coefficient $0.01$. We calculate in double precision and repeat every run with three random starts.

\begin{table}[ht]
\centering
\caption{\textbf{Quantities during the training of a language model.} The first two columns give the largest value during training of the norm of a skew matrix in Theorem~\ref{thm:transformer}, divided by the norm of the buffers times the norm of the weights that occur in it. They refer to the worst head and to the sum~\eqref{eq:stream} over all layers, which is divided by the norms of all buffers and of all weights. The values are recorded after each of the first five steps and after every twentieth step. The third column gives the change of all balances at the end of training relative to their initial norm. The loss is a running average at the end. Each entry is the largest value over three starts, except that the change of the balances is the smallest.}
\label{tab:lm-training}
\begin{tabular}{@{}lcccc@{}}
\toprule
Rule & Heads & States & Balances & Loss\\
\midrule
Gradient steps & -- & -- & $0.88$ & $1.86$\\
Heavy ball & $5.6\cdot10^{-17}$ & $9.3\cdot10^{-18}$ & $1.43$ & $1.83$\\
Nesterov & $2.8\cdot10^{-3\phantom{1}}$ & $4.8\cdot10^{-4\phantom{1}}$ & $1.38$ & $1.79$\\
Muon & $4.9\cdot10^{-17}$ & $7.2\cdot10^{-18}$ & $1.05$ & $1.73$\\
AdamW & $2.0\cdot10^{-2\phantom{1}}$ & $1.8\cdot10^{-3\phantom{1}}$ & $0.70$ & $1.85$\\
\bottomrule
\end{tabular}
\end{table}

Table~\ref{tab:lm-training} confirms the picture of Theorem~\ref{thm:transformer}. With heavy ball and with Muon the skew matrices of all heads and of the residual stream stay zero up to rounding during the whole training, as Proposition~\ref{prop:angular} and the remarks after it predict. With Nesterov momentum and AdamW they do not. No rule keeps the balances, which change by at least $69\%$ of their initial norm.
\subsection{Heavy ball in deep linear networks}\label{app:momentum}

All widths are at least two. We write $(Q,P)$ for the coordinates $(\bar\theta,P)$ of Appendix~\ref{app:free}, so that the weights are $W=Q+sP$. Put $z=(Q,P)$. For $u\in\R^2$ put $Z(u)=u_1Q+u_2P$, and for a tuple $W$ of factors put
\[
 \varphi_{a,x}(W)=a\T F(W)x,\qquad W_{>j}=W_L\cdots W_{j+1},\qquad W_{<j}=W_{j-1}\cdots W_1 .
\]

\paragraph{The algebra of a law.}
We use the bracket $\{f,g\}=\sum_j\langle\partial_{Q_j}f,\partial_{P_j}g\rangle-\langle\partial_{P_j}f,\partial_{Q_j}g\rangle$ of functions of $z$. The derivative of $f$ along the field $Z_{\varphi,s}$ in~\eqref{eq:kick} is $\{\varphi(Q+sP),f\}$. A law is thus constant along the Hamiltonian fields of the functions $\varphi_{a,x}(Q+s_jP)$ with $0\le j\le L$. Since $\varphi_{a,x}(Q+sP)$ is a polynomial in $s$ of degree at most $L$, the linear combinations of these functions contain
\begin{equation}\label{eq:poisson}
 \varphi_{a,x}(Z(u))\qquad(a\in\R^{n_L},\ x\in\R^{n_0},\ u\in\R^2).
\end{equation}
For $L=2$ three values of $s$ suffice. The same holds for the flow with momentum. Let $\mcP$ be the smallest linear space of polynomials in $z$ that contains~\eqref{eq:poisson} and is closed under the bracket. By fact~(i) a law is constant along the Hamiltonian field of every $H\in\mcP$.

For a tuple $\xi=(\xi_1,\ldots,\xi_{L-1})$ of skew matrices $\xi_i\in\R^{n_i\times n_i}$ put $\xi_0=0$, $\xi_L=0$ and write $\xi\cdot W=(\xi_jW_j-W_j\xi_{j-1})_j$ and $\xi\cdot z=(\xi\cdot Q,\xi\cdot P)$. These are the directions of the rotations of the hidden layers. Every $H\in\mcP$ is unchanged by these rotations. Let $\mathcal T(z)$ be the space of all directions $w$ at $z$ with $\dd H(z)[w]=0$ for every $H\in\mcP$. It contains all $\xi\cdot z$.

\begin{proposition}[Only rotations are invisible]\label{prop:rotations-only}
At generic $z$ the space $\mathcal T(z)$ consists of the directions $\xi\cdot z$, and its dimension is the number~\eqref{eq:momentum-count}.
\end{proposition}

\begin{proof}[Proof of Theorem~\ref{thm:momentum} for heavy ball]
Write $r$ for the number~\eqref{eq:momentum-count} and put $A_\xi(z)=\sum_j\langle P_j,\xi_jQ_j-Q_j\xi_{j-1}\rangle$. A direct computation gives $A_\xi=\frac12\sum_i\langle\xi_i,A_i\rangle$ with $(Q,P)$ in place of $(W,V)$ in~\eqref{eq:angular}. At time $j$ the matrix~\eqref{eq:angular} is $\mu^j$ times its value at $(Q,P)$. The Hamiltonian field of $A_\xi$ is $\pm\,\xi\cdot z$. Hence $\{H,A_\xi\}=0$ for all $H\in\mcP$, and $A$ is constant along the Hamiltonian fields of $\mcP$. Moreover $\dd A_\xi(z)=0$ if and only if $\xi\cdot z=0$, so the rank of $\dd A(z)$ is the dimension of the space of all $\xi\cdot z$. By Proposition~\ref{prop:rotations-only} it equals $r$ at generic $z$, and $r$ is the maximal rank.

At generic $z$ the Hamiltonian fields of $\mcP$ span a space of dimension $2N-\dim\mathcal T(z)=2N-r$, which is therefore the kernel of $\dd A(z)$. Near a state where $\dd A$ has rank $r$, the segment argument in the proof of Lemma~\ref{lem:laws} applies with $r$ entries of $A$ with independent differentials in place of the balances. It shows that a law is a continuous function of these entries. Conversely such functions are laws by Proposition~\ref{prop:angular} and its analogue for the flow with momentum.

At $(W,0)$ the rank of $\dd A$ is the dimension of the space of all $\xi\cdot W$. By Lemma~\ref{lem:partial} below it equals $\sum_i[\binom{n_i}2-\binom{(n_i-k_i)_+}2]$ for generic $W$. This is $r$ if $n_i\le k_i+1$ for every $i$.
\end{proof}

It remains to prove Proposition~\ref{prop:rotations-only}. We first show that the outputs and their repeated derivatives along simple fields determine the weights up to rotations. Then we use states at which $P_j$ is a multiple of $Q_j$.

\paragraph{Words.}
Consider walks on the layers $0,1,\ldots,L$ that move one layer at a time. A step from $j-1$ to $j$ stands for the factor $W_j$ and a step from $j$ to $j-1$ for $W_j\T$. A \emph{partial word} is the vector obtained by applying the factors of a walk to a vector at its first layer, where the walk starts at layer $0$ or $L$ and does not return to these two layers. A \emph{word} is the product of the factors along a walk that starts and ends at layers $0$ or $L$ and does not visit them in between. The layers where a walk changes its direction are its turning points. For example $W_{<L}\T W_{<L}$ has the single turning point $L-1$, and $F(W)$ has none.

\begin{lemma}[Spans of partial words]\label{lem:partial}
For generic $W$ the partial words ending at a hidden layer $i$ span $\im M_i$, which is $\R^{n_i}$ if $n_i\le k_i$. A tuple $\xi$ satisfies $\xi\cdot W=0$ if and only if $\xi_iM_i=0$ for all $i$.
\end{lemma}
\begin{proof}
Let $\mcV_i$ be this span, with $\mcV_0=\R^{n_0}$ and $\mcV_L=\R^{n_L}$. Then $\mcV_i=W_i\mcV_{i-1}+W_{i+1}\T\mcV_{i+1}$ for hidden $i$. Let $v_i$ and $u_i$ be the dimensions of $\mcV_i$ and of its orthogonal complement. Then $1\le v_i\le v_{i-1}+v_{i+1}$ and $u_0=u_L=0$. Every $W_j$ maps $\mcV_{j-1}$ into $\mcV_j$ and, since the same holds for $W_j\T$ in the other direction, it maps $\mcV_{j-1}^\perp$ into $\mcV_j^\perp$. The tuples $W$ that respect some orthogonal decomposition with given dimensions are the image of a smooth map from a manifold of dimension $\sum_iu_iv_i+\sum_j(v_jv_{j-1}+u_ju_{j-1})$. This is less than the dimension $\sum_j(u_j+v_j)(u_{j-1}+v_{j-1})$ of the space of all $W$ by
\[
 \sum_{0<i<L}u_i\,(v_{i-1}+v_{i+1}-v_i).
\]
All terms are nonnegative. For generic $W$ they vanish, so $u_i=0$ or $v_i=v_{i-1}+v_{i+1}$ at each hidden layer. The second equation cannot hold at two adjacent layers, since $v_{i-1}+v_{i+2}>0$. Thus if $u_i>0$, the neighbors have $u_{i\pm1}=0$ and $v_i=k_i<n_i$. In both cases $\mcV_i=\im M_i$, and $u_i=0$ if $n_i\le k_i$.

If $\xi\cdot W=0$, then $\xi_jW_j=W_j\xi_{j-1}$ and, since $\xi$ is skew, $W_j\T\xi_j=\xi_{j-1}W_j\T$. Moving $\xi$ through a partial word gives $\xi_i\mcV_i=0$. The converse is immediate.
\end{proof}

For $y\in\R^{n_0}$, $b\in\R^{n_L}$ and $1\le j\le L$ let $X_j(b,y)$ be the field on the space of weights that moves only $W_j$, with velocity $(W_{>j}\T b)(W_{<j}y)\T$.

\begin{lemma}[Outputs and their derivatives see all but rotations]\label{lem:words}
Let $W$ be generic. Let $\mathcal R$ be a set of smooth functions near $W$ that contains all $\varphi_{a,x}$, all smooth functions of finitely many of its elements and all derivatives of its elements along the fields $X_j(b,y)$. If a direction $w$ satisfies $\dd H(W)[w]=0$ for all $H\in\mathcal R$, then $w=\xi\cdot W$ for a skew tuple $\xi$.
\end{lemma}
\begin{proof}
\emph{All words.} We show by induction on the number of turning points that $\mathcal R$ contains the entries of all words, that is, the numbers $x'{}\T wx$ for a word $w$ and vectors $x$, $x'$ at its two ends. Reversing a walk transposes the word. We use the following rule. The derivative of an entry along $X_j(b,y)$ is a sum over the factors $W_j$ and $W_j\T$ of the word. Each such factor cuts the walk into two parts, and its term is a product of entries of two words. If the factor is $W_j$, the first word follows the first part up to layer $j-1$ and then goes down to layer $0$, where it is paired with $y$. The second word starts at layer $L$ with $b$, goes down to layer $j$ and then follows the second part. If the factor is $W_j\T$, the first word follows the first part up to layer $j$, continues up to layer $L$ and is paired with $b$, and the second one starts at layer $0$ with $y$, goes up to layer $j-1$ and follows the second part. If the word has $m$ turning points and $k$ of them lie before the cut, the two words have at most $k+1$ and at most $m-k+1$ turning points.

One turning point. Put $K_j=(W_j\cdots W_1)\T(W_j\cdots W_1)$ with $K_0=I$, and $R_j=W_{>j}W_{>j}\T$ with $R_L=I$. The derivative of $\varphi_{a,x}$ along $X_L(b,y)$ is $\langle a,b\rangle\,x\T K_{L-1}y$. Hence the entries of $K_{L-1}$ belong to $\mathcal R$. If those of $K_j$ do, the derivative of $x\T K_jx$ along $X_j(b,x)$ is $2\varphi_{b,x}(W)\,x\T K_{j-1}x$, and we can divide by $\varphi_{b,x}(W)$ for all $x$ with $F(W)x\ne0$ and suitable $b$. Such $x$ determine $K_{j-1}$. Therefore $\mathcal R$ contains the entries of all $K_j$ and, by symmetry, those of all $R_j$.

Suppose that $\mathcal R$ contains the entries of all words with at most $m\ge1$ turning points. Let $m$ be even. A word with $m+1$ turning points $t_1,\ldots,t_{m+1}$ starts and ends at the same layer. By symmetry let this be layer $0$, and reversing the walk if necessary let $t_1\le t_{m+1}$. Consider the word from $0$ to $L$ with the turning points $t_1,\ldots,t_m$ and its derivative along $X_j(b,y)$ with $j=t_{m+1}+1$. The last part of the walk goes up from $t_m$ to $L$ and contains the factor $W_j$. The corresponding term is the product of an entry of the desired word and an entry of $R_j$. The first part goes up from $0$ to $t_1<j$ and does not contain $W_j$. For all other cuts $1\le k\le m-1$, so their terms belong to $\mathcal R$. After division by a nonzero diagonal entry of $R_j$ we see that $\mathcal R$ contains the entries of the desired word.

Let $m$ be odd. A word with $m+1$ turning points $t_1,\ldots,t_{m+1}$ joins the layers $0$ and $L$, and we let it start at $0$. Consider the word from $0$ to $0$ with the turning points $t_1,\ldots,t_m$, its entry at $(x,x')$ and the derivative along $X_j(b,y)$ with $j=t_{m+1}$. The cut in the last part of the walk, which goes down from $t_m$ to $0$, gives $U(x)\,y\T K_{j-1}x'$, where $U(x)$ is the entry at $(x,b)$ of the desired word. A cut in the first part gives a term $x\T K_{j-1}y\;U'(x')$ with a linear form $U'$. All other terms belong to $\mathcal R$ as before. Hence $\mathcal R$ contains
\begin{equation}\label{eq:two-unknown}
 U(x)\,y\T K_{j-1}x'+x\T K_{j-1}y\;U'(x')\qquad(x,x',y\in\R^{n_0}).
\end{equation}
For generic $W$ the rank of $K_{j-1}$ is at least two. The expression~\eqref{eq:two-unknown} then determines $U$. Indeed, if it vanishes identically, then $U$ is a multiple of $x\mapsto x\T K_{j-1}y$ for every $y$ with $K_{j-1}y\ne0$, so $U=0$. Thus $U$ is obtained from entries in $\mathcal R$ by solving linear equations with coefficients in $\mathcal R$, and it belongs to $\mathcal R$.

\emph{The direction $w$.} For a partial word $p$ let $\dot p$ be its derivative in the direction $w$. The inner product of two partial words $p$, $p'$ that end at the same layer is an entry of a word, so
\begin{equation}\label{eq:skew-words}
 \langle\dot p,p'\rangle+\langle p,\dot p'\rangle=0 .
\end{equation}
Let $n_i\le k_i$. The partial words at layer $i$ span $\R^{n_i}$ by Lemma~\ref{lem:partial}. By~\eqref{eq:skew-words} a linear relation between them also holds between their derivatives. Hence $\Omega_ip=\dot p$ defines a matrix, which is skew. At the two ends put $\Omega_0=0$ and $\Omega_L=0$. If $n_i>k_i$, then both neighbors of layer $i$ are of the first kind or ends. The stack $M_i$ has rank $k_i$, so there is a linear map $\Omega_i$ on $\im M_i$ with
\[
 \Omega_iW_i=w_i+W_i\Omega_{i-1},\qquad\Omega_iW_{i+1}\T=w_{i+1}\T+W_{i+1}\T\Omega_{i+1} .
\]
It satisfies $\Omega_ip=\dot p$ for all partial words $p$. By~\eqref{eq:skew-words} the form $\langle\Omega_ip,p'\rangle$ is skew on $\im M_i$, and $\Omega_i$ extends to a skew matrix. For every $j$ one of the layers $j-1$ and $j$ is of the first kind or an end. If it is $j-1$, then $\dot p$ for $p=W_jp'$ gives $\Omega_jW_j=w_j+W_j\Omega_{j-1}$. If it is $j$, then $p=W_j\T p'$ gives $\Omega_{j-1}W_j\T=w_j\T+W_j\T\Omega_j$, which is the same equation after transposition. Hence $w=\Omega\cdot W$.
\end{proof}

\paragraph{Reduced coordinates for wide layers.}
Let $\mathcal J$ be the set of hidden layers with $n_i\ge k_i$. It contains no two adjacent layers. For $i\in\mathcal J$ put $B_i=[Q_i,Q_{i+1}\T,P_i,P_{i+1}\T]$ and $\Sigma_i=B_i\T B_i\in\Sym(2k_i)$. Call a factor \emph{free} if neither of its two layers belongs to $\mathcal J$. The products $Z_{i+1}(u)Z_i(u)$ with $i\in\mathcal J$ are linear in $\Sigma_i$. Hence the functions~\eqref{eq:poisson} are polynomials in
\[
 \pi(z)=\big((\Sigma_i)_{i\in\mathcal J},\ (Q_j,P_j)_{j\text{ free}}\big)\in\mathcal Z=\prod_{i\in\mathcal J}\Sym(2k_i)\times\prod_{j\text{ free}}(\R^{n_j\times n_{j-1}})^2 .
\]
The bracket of two entries of $\Sigma_i$ is a linear combination of entries of $\Sigma_i$ with coefficients that do not depend on $n_i$. We use these coefficients to define a bracket of polynomials on all of $\mathcal Z$. Let $\mcP_{\rm red}$ be the smallest linear space of polynomials on $\mathcal Z$ that contains the expressions of~\eqref{eq:poisson} in these coordinates and is closed under this bracket. It does not depend on the widths $n_i\ge k_i$, $i\in\mathcal J$, and $\mcP$ consists of the functions $H\circ\pi$ with $H\in\mcP_{\rm red}$. If $n_i\ge2k_i$ for $i\in\mathcal J$, the image of $\pi$ has interior points. Polynomial identities between the elements of $\mcP$ that hold for these widths therefore hold on $\mathcal Z$ for $\mcP_{\rm red}$, as does the invariance under rotations of the layers outside $\mathcal J$. For $\zeta\in\mathcal Z$ let $\mathcal T_{\rm red}(\zeta)$ be the space of directions at $\zeta$ that no element of $\mcP_{\rm red}$ sees.

\begin{lemma}[One state suffices]\label{lem:one-state}
Suppose that for the widths $n_i=k_i$, $i\in\mathcal J$, there is a state $z_0$ such that every direction in $\mathcal T_{\rm red}(\pi(z_0))$ comes from a rotation of the layers outside $\mathcal J$, and no nonzero tuple of skew matrices at these layers fixes $\pi(z_0)$. Then Proposition~\ref{prop:rotations-only} holds for all widths $n_i\ge k_i$, $i\in\mathcal J$.
\end{lemma}
\begin{proof}
The layers outside $\mathcal J$ still satisfy $n_j<k_j$ after the change of widths. The dimension of $\mathcal T_{\rm red}$ is upper semicontinuous, and $\mathcal T_{\rm red}(\zeta)$ always contains the directions of these rotations, whose dimension is maximal at $\pi(z_0)$. The first assumption therefore holds at all $\zeta\in\mathcal Z$ near $\pi(z_0)$. For the given widths multiply the matrices $B_i$ of $z_0$, $i\in\mathcal J$, from the left by isometric embeddings $\R^{k_i}\to\R^{n_i}$. This gives a state $z_1$ with $\pi(z_1)=\pi(z_0)$. Let $z$ be near $z_1$ with all $B_i$ of maximal rank, and let $w\in\mathcal T(z)$. Then $\dd\pi(z)[w]\in\mathcal T_{\rm red}(\pi(z))$. After subtracting a direction $\xi\cdot z$ we may assume $\dd\pi(z)[w]=0$. The free factors then do not move, and the variation $\delta B_i$ satisfies $\delta B_i\T B_i+B_i\T\delta B_i=0$. If $B_iv=0$, this gives $B_i\T\delta B_iv=0$, and $\delta B_iv=0$ because $B_i$ is onto or $v=0$. Hence $\delta B_i=\xi_iB_i$ on $\im B_i$ with a linear map $\xi_i$ whose bilinear form is skew there, and $\xi_i$ extends to a skew matrix. Thus $w$ is a direction $\xi\cdot z$. The two dimensions agree at all these $z$, hence at generic $z$.

By Lemma~\ref{lem:partial} applied to $Q$, $\xi\cdot z=0$ implies $\xi_i=0$ whenever $n_i\le k_i$. At a layer with $n_i>k_i$ the neighboring matrices vanish, and $\xi\cdot z=0$ says $\xi_iB_i=0$. Since $B_i$ has rank $\min(n_i,2k_i)$ for generic $z$, the space of these $\xi$ has dimension $\sum_i\binom{(n_i-2k_i)_+}2$, which gives the count~\eqref{eq:momentum-count}.
\end{proof}

\paragraph{Special states.}
From now on $n_i=k_i$ for $i\in\mathcal J$. Fix distinct nonzero numbers $\gamma_1,\ldots,\gamma_L$ and put $p_j=P_j-\gamma_jQ_j$. The coordinates $(Q,p)$ have the same brackets as $(Q,P)$. For generic $W$ we use the state $z_0$ with $Q=W$ and $p=0$. The second assumption of Lemma~\ref{lem:one-state} holds. Suppose that skew matrices $\xi_j$, $j\notin\mathcal J$, fix $\pi(z_0)$. They fix the free factors, and their action on the state changes $B_i$, $i\in\mathcal J$, by $\delta B_i$ with $\delta B_i\T B_i+B_i\T\delta B_i=0$. Since $M_i(W)$ is invertible, $B_i$ is onto, and as in the proof of Lemma~\ref{lem:one-state} we have $\delta B_i=\xi_i'B_i$ with a skew matrix $\xi_i'$. The tuple with the entries $\xi_j$ outside $\mathcal J$ and $-\xi_i'$ in $\mathcal J$ then fixes $z_0$ and in particular $W$. It vanishes by Lemma~\ref{lem:partial}. For $i\in\mathcal J$ put $m_i=[p_i,p_{i+1}\T]$, now with $M_i=[Q_i,Q_{i+1}\T]$, and replace $\Sigma_i$ by the coordinates
\[
 a_i=M_i\T M_i,\qquad c_i=M_i\T m_i,\qquad d_i=m_i\T m_i ,
\]
which are linear in $\Sigma_i$. On $\mathcal Z$ these are independent coordinates. We give $a_i$ and the free $Q_j$ the weight $0$, $c_i$ and the free $p_j$ the weight $1$, and $d_i$ the weight $2$. A smooth function has weight at least $r$ if this holds for all monomials of its expansion in $(c,p,d)$ at zero. For $X\in\R^{k_i\times k_i}$ and symmetric $Y$ one computes, omitting the index $i$,
\begin{equation}\label{eq:acd}
\begin{aligned}
 \{a,\langle X,c\rangle\}&=aX+X\T a,&\{c,\langle X,c\rangle\}&=X\T c-cX\T,&\{d,\langle X,c\rangle\}&=-Xd-dX\T,\\
 \{a,\langle Y,d\rangle\}&=2(cY+Yc\T),&\{c,\langle Y,d\rangle\}&=2Yd,
\end{aligned}
\end{equation}
while $\{a,a\}=\{d,d\}=0$. Thus the bracket of functions of weights at least $r$ and $s$ has weight at least $r+s-1$.

Let $\widehat{\mcP}$ be the set of functions on $\mathcal Z$ near $\pi(z_0)$ obtained from $\mcP_{\rm red}$ by brackets and by smooth functions of finitely many elements. By the Leibniz rule its differentials at a point span the same space as those of $\mcP_{\rm red}$. Put $u_j=(1,-1/\gamma_j)$. Then
\begin{equation}\label{eq:zero-factor}
 Z_j(u_j)=-p_j/\gamma_j,\qquad Z_l(u_j)=(1-\gamma_l/\gamma_j)Q_l-p_l/\gamma_j\quad(l\ne j).
\end{equation}
The function $E_j(b,y)=\varphi_{b,y}(Z(u_j))$ has weight at least one. Up to a nonzero constant its part of weight one is $\langle X_j(b,y),p\rangle$, where the field $X_j(b,y)$ is evaluated at $Q$. For a function $g$ of weight zero, the restriction of $\{g,E_j(b,y)\}$ to $p=0$ is a nonzero multiple of the derivative of $g|_{p=0}$ along $X_j(b,y)$. Therefore the restrictions of $\widehat{\mcP}$ to $p=0$ satisfy the assumptions on $\mathcal R$ in Lemma~\ref{lem:words}, and they contain the entries of all words.

We also use the fields generated by the $X_j(b,y)$. The proof of Proposition~\ref{prop:local-rule} for pairwise distinct coefficients uses the decay only to separate the layers. It shows that a continuous function near a generic $W$ that is constant along all $X_j(b,y)$ is a function of $\det M_i$, $i\in\mathcal J$. Near a generic $W$ the values of the generated fields have constant dimension. By the theorem of Frobenius they are the tangent spaces of the common levels of all functions that are constant along the fields. Hence the values at $W$ are exactly the directions that keep $\det M_i$ for all $i\in\mathcal J$.

\begin{lemma}[Weight two]\label{lem:weight-two}
For generic $W$, every $i\in\mathcal J$ and every $Y\in\Sym(k_i)$ there is an $f\in\widehat{\mcP}$ of weight at least two with $\dd f(\pi(z_0))=\langle Y,\dd d_i\rangle$.
\end{lemma}
\begin{proof}
\emph{One function.} Letting $v\to u$ in the bracket of $\varphi_{a,x}(Z(u))$ and $\varphi_{b,y}(Z(v))$, divided by $u_1v_2-u_2v_1$, shows that $\mcP_{\rm red}$ contains the tangent kernel
\[
 G_{ab,xy}(u)=\sum_{l=1}^L\big(a\T R_l(u)b\big)\big(x\T K_{l-1}(u)y\big),
\]
where $R_l(u)$ and $K_l(u)$ are formed from $Z(u)$. Take $u=u_i$. By~\eqref{eq:zero-factor} the term $l=i$ does not contain $p_i$ as a factor of the product, and as a matrix with row index $ab$ and column index $xy$ it has rank one. The term $l=i+1$ contains $x\T K_i(u_i)y=\gamma_i^{-2}\,(Z_{<i}(u_i)x)\T(p_i\T p_i)(Z_{<i}(u_i)y)$, and $p_i\T p_i$ is the first diagonal block of $d_i$. Every other term contains the product $Z_{i+1}(u_i)Z_i(u_i)$ twice. Its part of weight one is a multiple of $Q_{i+1}p_i$, which is an off-diagonal block of $c_i$. Hence the $2\times2$ minor
\[
 f=G_{ab,xx}(u_i)\,G_{a'b',x'x'}(u_i)-G_{ab,x'x'}(u_i)\,G_{a'b',xx}(u_i)
\]
has weight at least two. Fix $x,x'$ such that $e=Z_{<i}(u_i)x$ and $e'=Z_{<i}(u_i)x'$ are linearly independent at $z_0$. This is possible since $W_{<i}$ has rank at least two. In weight two $f$ is the sum of a quadratic form in the entries of $Q_{i+1}p_i$ and of $\langle\delta_i,d_i\rangle$, where at $z_0$
\begin{equation}\label{eq:delta}
 \delta_i=\tau\begin{pmatrix}|e|^2e'e'{}\T-|e'|^2ee\T&0\\0&0\end{pmatrix},\qquad \tau=\gamma_i^{-2}\big[(a\T R_ib)(a'{}\T R_{i+1}b')-(a'{}\T R_ib')(a\T R_{i+1}b)\big].
\end{equation}
Here $R_i$ and $R_{i+1}$ are nonzero multiples of $W_{>i}W_{>i}\T$ and $W_{>i+1}W_{>i+1}\T$. For generic $W$ they are not proportional, since $W_{>i+1}$ has rank at least two and $W_{i+1}W_{i+1}\T$ can be any positive definite matrix. We choose $a,b,a',b'$ with $\tau\ne0$.

\emph{All functions.} Every $f\in\widehat{\mcP}$ of weight at least two has the form $\sum_{i\in\mathcal J}\langle\delta_i(f),d_i\rangle$ plus a quadratic form in the coordinates of weight one plus terms of weight at least three, with coefficients that depend on the coordinates of weight zero. Put $\delta_i'(f)=M_i\mT\delta_i(f)M_i^{-1}$ and let $\Delta(W)\subset\bigoplus_{i\in\mathcal J}\Sym(k_i)$ be the space of all values $(\delta_i'(f))_i$ at $W$. The bracket $\{f,E\}$ with a function $E=E_j(b,y)$ has again weight at least two. Let the part of $E$ of weight one be $\sum_i\langle X_i,c_i\rangle$ plus terms with free $p_j$. The corresponding motion of $W$ along $X_j(b,y)$ satisfies $\dot M_i=M_iX_i$, up to a common constant factor. By~\eqref{eq:acd} only the terms $\langle\delta_i(f),d_i\rangle$ of $f$ contribute to the terms of $\{f,E\}$ that are linear in $d_i$ and of weight two, and
\[
 \delta_i(\{f,E\})=\dot\delta_i-X_i\T\delta_i-\delta_iX_i,\qquad\text{hence}\qquad\delta_i'(\{f,E\})=\dot\delta_i' .
\]
The derivative of $\delta'(f)$ along $X_j(b,y)$ is thus a multiple of $\delta'(\{f,E\})$ for all weights near $W$. By iteration the derivative of $\delta'(f)$ along every field generated by the $X_j(b,y)$ is of the form $\delta'(\tilde f)$ with $\tilde f\in\widehat{\mcP}$ of weight at least two. The infinitesimal rotations $M_i\mapsto\Omega_iM_i$, $i\in\mathcal J$, with skew $\Omega_i$ keep all $\det M_i$. At $W$ they are therefore values of such fields. The coefficients $\delta_i(f)$ depend on $M_i$ only through $M_i\T M_i$, so they do not change under these rotations, and $\delta_i'(f)$ changes by $\Omega_i\delta_i'-\delta_i'\Omega_i$. We conclude that $\Delta(W)$ is invariant under conjugation by $\prod_{i\in\mathcal J}\SO(k_i)$. The function above has a single nonzero component $\delta_i'$. It has rank two and is no multiple of the identity because $k_i\ge4$. Since the traceless symmetric matrices form an irreducible representation of $\SO(k_i)$, the space $\Delta(W)$ contains them all in this component. The trace of this $\delta_i'$ is
\[
 \tr(\delta_ia_i^{-1})=\tau\big(|e|^2\,e'{}\T\hat a\,e'-|e'|^2\,e\T\hat a\,e\big),\qquad \hat a=\big(W_i\T\Pi_iW_i\big)^{-1},
\]
where $\Pi_i$ is the orthogonal projection onto $\ker W_{i+1}$ and $\hat a$ is the first diagonal block of $a_i^{-1}$. The kernel has dimension $n_{i-1}$. When $W_i$ varies and the other factors are fixed, $\hat a$ takes all positive definite values while $e$, $e'$ and $\tau$ do not change. The trace is therefore nonzero for generic $W$, and $\Delta(W)=\bigoplus_{i\in\mathcal J}\Sym(k_i)$. A function $f$ with $\delta(f)=Y$ at layer $i$ and zero at the other layers has the required differential, because quadratic forms in the coordinates of weight one have zero differential at $p=0$.
\end{proof}

\begin{proof}[Proof of Proposition~\ref{prop:rotations-only}]
By Lemma~\ref{lem:one-state} it suffices to consider the state $z_0$ for generic $W$. Let $D$ be the span of the differentials of $\widehat{\mcP}$ at $\pi(z_0)$. By Lemma~\ref{lem:weight-two} it contains all $\langle Y,\dd d_i\rangle$.

\emph{Weight one.} Brackets of the functions $E_j(b,y)$ have weight at least one. Their parts of weight one are the functions $\langle\mathcal X(Q),p\rangle$ for the fields $\mathcal X$ generated by the $X_j(b,y)$. The values of these fields at $W$ are the directions that keep all $\det M_i$, $i\in\mathcal J$. In reduced coordinates such a direction is given by arbitrary velocities of the free factors and by $\dot M_i=M_iX_i$ with $\tr X_i=0$. The differentials of the brackets at $\pi(z_0)$ are those of their parts of weight one plus combinations of the $\dd d_i$, which lie in $D$. So $D$ contains all entries of $\dd p_j$ for the free factors and $\langle X,\dd c_i\rangle$ for all $X$ with $\tr X=0$. It remains to reach the trace. Let $f$ be the first function in the proof of Lemma~\ref{lem:weight-two}, and let $g\in\widehat{\mcP}$ have the restriction $x'{}\T K_ix'$ to $p=0$. At $z_0$ the vector $W_{<i}x'$ is a multiple of $e'$, so the derivative of this restriction in $a_i$ is a positive multiple of the matrix $\Pi$ with the first diagonal block $e'e'{}\T$ and zeros elsewhere. By~\eqref{eq:acd} the part of $\{g,f\}$ of weight one is a positive multiple of $\langle\Pi\delta_i,c_i\rangle$ plus a linear form in the entries of $Q_{i+1}p_i$. The second term is $\langle X,c_i\rangle$ for a matrix $X$ with zero diagonal blocks. The trace of $\Pi\delta_i$ is $\tau|e'|^2\big(|e|^2|e'|^2-(e\T e')^2\big)\ne0$ by~\eqref{eq:delta}. Hence $D$ contains all $\langle X,\dd c_i\rangle$.

\emph{Weight zero.} A direction in $\mathcal T_{\rm red}(\pi(z_0))$ is annihilated by $D$. All its components $\delta d_i$, $\delta c_i$ and $\delta p_j$ vanish. The remaining components $\delta a_i$ and $\delta Q_j$ are the image of a direction $w$ at $W$, since $M_i$ is invertible for $i\in\mathcal J$. All restrictions of $\widehat{\mcP}$ to $p=0$ have zero derivative along $w$. By Lemma~\ref{lem:words} $w=\xi\cdot W$. Rotations of the layers in $\mathcal J$ do not change $a_i$. The given direction therefore comes from a rotation of the other layers, as required in Lemma~\ref{lem:one-state}.
\end{proof}

\subsection{Nesterov momentum in deep linear networks}\label{app:nesterov}

\begin{proof}[Proof of Theorem~\ref{thm:momentum} for Nesterov]
Let $\mathcal J$ be the set of hidden layers with $n_i>k_i$. It contains no two adjacent layers. Let $z=(Q,P)$ be generic and let $h$ be a law near $z$. Write $M_i(\cdot)$ for the stack of a tuple of weights, so that $B_i=[M_i(Q),M_i(P)]$. We fix $j\in\{0,1,2\}$ and use the coordinates $r=Q+s_jP$ and $w=Q+s_{j+1}P$ of Lemma~\ref{lem:nesterov}. By Theorem~\ref{thm:main} the law depends for fixed $r$ only on the spaces $\im M_i(w)$ with $i\in\mathcal J$. It is therefore constant along every motion that fixes $r$, moves the factors without a layer in $\mathcal J$ arbitrarily in $w$ and changes $M_i(w)$ for $i\in\mathcal J$ by $\dot M_i(w)=M_i(w)g$ with an arbitrary $g\in\R^{k_i\times k_i}$. Using $j=0$ and $j=1$ we see that $h$ does not depend on the factors without a layer in $\mathcal J$. For $i\in\mathcal J$ the motion is
\[
 \dot B_i=\mu^{-(j+1)}B_i\,(a_j\otimes g),\qquad
 a_j=\begin{pmatrix}1\\s_{j+1}\end{pmatrix}\begin{pmatrix}-s_j&1\end{pmatrix}.
\]
These are linear fields. By fact~(i) $h$ is constant along the flows $B_i\mapsto B_ie^{tG}$ for all $G$ in the Lie algebra $\mathfrak l$ generated by the matrices $a_j\otimes g$ with $j=0,1,2$.

We show that $\mathfrak l=\R^{2k_i\times2k_i}$. The product $a_ja_l$ is $(s_{l+1}-s_j)$ times the matrix with the column of $a_j$ and the row of $a_l$. The factor vanishes only for $l=j-1$. Since $a_1a_2a_0\ne0$, the associative algebra generated by $a_0,a_1,a_2$ contains the products of the columns of $a_0,a_1$ with the rows of $a_0,a_1$, so it consists of all $2\times2$ matrices. The widths give $k_i\ge3$. For distinct indices $p,q,r$ the matrix units satisfy $[m\otimes E_{pr},a_j\otimes E_{rq}]=ma_j\otimes E_{pq}$. By induction $\mathfrak l$ contains $m\otimes E_{pq}$ for all $2\times2$ matrices $m$ and $p\ne q$. The brackets $[m\otimes E_{pq},m'\otimes E_{qp}]=mm'\otimes E_{pp}-m'm\otimes E_{qq}$ then give $m\otimes(E_{pp}-E_{qq})$ and $[m,m']\otimes E_{qq}$. Together with $a_0\otimes I$, whose trace is not zero, these matrices span the whole space.

Generic stacks $B_i$ have the maximal rank $\min(n_i,2k_i)$. The orbit of such a $B_i$ under right multiplication by invertible matrices near the identity is a neighborhood of $B_i$ in the set of matrices with the same column space. Hence $h$ is near $z$ a continuous function of the spaces $\im B_i$ with $n_i>2k_i$. Conversely let $n_i>2k_i$ and let $B_i$ have rank $2k_i$. The gradient changes $M_i$ by a matrix whose columns lie in $\im M_i(w)\subset\im B_i$. A step therefore replaces $B_i$ by $B_iG$ with a matrix $G$ that is invertible for small gradients, and $\im B_i$ is conserved.

If $n_i\le2k_i$ at every hidden layer, then every law is locally constant at generic states. The other states are the zeros of a nonzero polynomial, and the segment argument makes the law constant on every ball in its domain.
\end{proof}

\section{Order invariance on a fixed sample}\label{app:order}

This appendix states the rank conditions behind Theorem~\ref{thm:order} (Appendix~\ref{app:data-conditions}), proves Theorem~\ref{thm:order}, and establishes the sharp rates in~\eqref{eq:three-scales} (Appendix~\ref{app:sensitivity}). All statements here are local. A common suffix of an epoch is allowed in the comparisons, so it suffices that each pair under consideration can occupy the first two slots in either order. We can also compare the two presentations alone.

\subsection{Two rank conditions}\label{app:data-conditions}

Use the reduced widths of Section~\ref{sec:compression}, keeping the input and output spaces unchanged. In these coordinates $C$ has $D'$ independent entries at a generic point and its regular levels have dimension $D$. The precise data conditions used in Theorem~\ref{thm:order} are the following.
\begin{enumerate}
\item At generic reduced weights the fields $[f_i,f_j]$ and their iterated brackets span $\ker DC$.
\item For steps, on \emph{every} relative neighborhood within the level of a generic reduced point, the union of values of the $A_{ij}$ in~\eqref{eq:swap-normal} spans the reduced balance target.
\end{enumerate}
Neither condition requires that individual gradients point in all tangent directions. The second allows the evaluation point to vary on the level.

\begin{lemma}[A stationary linear combination]\label{lem:bracket-data}
Write $H_i(W)=(y_i-F(W)x_i)x_i\T$. Suppose at some reduced tuple the matrices $H_i$ span the product space and there are real numbers $\lambda_i$ with $\sum_i\lambda_i H_i=0$ and $\Sigma=\sum_i\lambda_i x_i x_i\T\succ0$. Then the first condition holds.
\end{lemma}

\begin{proof}
These properties persist on an open patch with smoothly varying coefficients. Keep the coefficients outside a fixed invertible minor constant and solve for the others. Within this patch take a point of locally maximal rank of $J_W$. Freeze the coefficients at this point when forming the bracket. The field $Z=\sum_i\lambda_i f_i$ vanishes there, so for a constant linear combination $X$ of $f_i$,
\[
 [X,Z]=-J_W^*((J_W X)\Sigma).
\]
As $X$ varies, its values exhaust $\im J_W^*$. The displayed linear operator maps this image bijectively onto itself, since its negative quadratic form is $\|(J_W X)\Sigma^{1/2}\|_F^2$, strictly positive for nonzero $X$ in the image. Thus the values of the primary brackets span at least $\im J_W^*$. Using a local right inverse gives every $Y_H$ as a smooth combination of the primary brackets. Here the smooth coefficients are taken \emph{after} expanding the frozen bracket at each evaluation point. The product rule for Lie brackets and Proposition~\ref{prop:generic} give the first condition on a nonempty open patch. A nonzero polynomial minor gives it generically.
\end{proof}

\begin{lemma}[One example suffices for the drift derivatives]\label{lem:one-drift}
Fix a single example with $x_i\ne0$ and $y_i\ne0$. Within every sufficiently small relative neighborhood of a generic reduced point on its balance level, both the values of $Q_i$ and the values of $DQ_i f_i$ span the reduced balance target.
\end{lemma}

\begin{proof}
Suppose a linear functional annihilates $Q_i$ on such a neighborhood. At any point in it, rotate the first matrix on the right and the last on the left by independent small rotations. These preserve all balances. Equivariance with respect to the endpoint rotations means the functional annihilates
$C(Y_{(v-Fu)u\T})$ at the original point, with $u,v$ varying on open patches of spheres of radii $\|x_i\|$ and $\|y_i\|$. Both spheres are connected because both endpoint widths exceed one. Analyticity extends the identity to the entire product of spheres.

For each $u$, the resulting scalar equation has the form $(v-Fu)\T A(u)(v-Fu)=0$ with $A(u)$ symmetric. Subtracting the equations for $v$ and $-v$ shows that $A(u)Fu=0$. Thus $v\T A(u)v=0$ for every $v$ on the sphere and $A(u)=0$. Homogeneity in the input now gives vanishing for every rank-one product control, at every point in the neighborhood. Lemma~\ref{lem:drift} proves the claim for $Q_i$.

If the functional annihilates $DQ_i f_i$, its value on $Q_i$ is constant on each short forward arc of $f_i$ starting in the patch. Such a single-example flow exists for all positive time. Indeed, for the loss $\ell_i$ the energy identity gives $\int_0^t\|f_i(W(s))\|^2\,\dd s\le\ell_i(W(0))$. Cauchy--Schwarz bounds the length on finite intervals, so a solution approaching a finite endpoint has a limit and can be continued. By analyticity the constant value persists along the entire positive orbit, including beyond the patch. Its absolute value is bounded by a constant times $\|f_i\|^2$, an integrable function. Hence it is zero. The first part of the proof applies.
\end{proof}

\paragraph{From witnesses to fixed generic data.}
For the first condition choose at one tuple $n_0n_L$ residual outer products equal to the matrix units, and one more equal to the negative all-ones matrix. These are rank one. Realize each by choosing its input and adding the prescribed residual to the prediction. Their sum vanishes and the input covariance is positive definite. Extra samples may have zero coefficient in Lemma~\ref{lem:bracket-data}. Fix one nonzero bracket minor. It is polynomial in the data and weights. Requiring one of its coefficients as a polynomial in the weights to be nonzero suffices for genericity in the data.

For the second condition choose a different witness. Given a nonzero input and target for $i$, multiply both by $c\ne0,\pm1$ to obtain example $j$. Then $f_j=c^2 f_i$ identically and
\[
 A_{ij}=(c^4-c^2)DQ_i f_i.
\]
Apply Lemma~\ref{lem:one-drift}. In regular coordinates, derivatives along the balance level are rational differential operators in the weights, as in~\eqref{eq:jet}. Full span in every relative patch is equivalent to full span of all such derivatives at the center by analyticity. Select a finite basis and clear the chart denominators in its determinant. The same coefficient argument gives a nonempty Zariski open set of data. Its intersection with the first such set is nonempty. This proves sufficiency of the generic data count, with no claim of minimality.

\subsection{Proof of Theorem~\ref{thm:order}}\label{nav:proof-of-theorem-getrefnumber-thm-order}

We use a simple limiting argument. Suppose maps $P_j=I+\epsilon_j X+o(\epsilon_j)$ approximate a smooth vector field $X$, with $\epsilon_j\downarrow0$ and the remainder uniform on compact subpatches. If $g$ is continuous and $g\circ P_j-g=o(\epsilon_j)$ uniformly there, then $g$ is invariant along the local flow of $X$. Indeed, $\lfloor t/\epsilon_j\rfloor$ iterations converge to that flow on a smaller flow tube by the Euler estimate, and the accumulated discrepancy tends to zero. Positive-time equality gives negative-time equality by starting at the earlier point. This argument avoids differentiating $g$.

Set $\delta=1/m$, with $\delta=0$ for flow, and let $P_i(h)$ denote one presentation of example $i$. Direct Taylor expansion gives
\begin{align}
 P_i(h)W &= W+h f_i+\tfrac12(1-\delta)h^2 Df_i f_i+O(h^3),\label{eq:macro}\\
 C(P_i(h)W)-C(W)&=\delta h^2 Q_i+\tfrac12\delta(1-\delta)h^3 DQ_i f_i+O(\delta h^4).\label{eq:macro-c}
\end{align}
For the second line sum the exact drift of the $m$ microsteps, evaluating the first-order term at times $k h/m$, $0\le k<m$. The state at microstep $k$ differs from $W+(kh/m)f_i$ by $O(h^2)$ uniformly. Bounded derivatives on a common compact set give the same estimates with a fixed number of spatial derivatives. In particular, the remainder in~\eqref{eq:macro-c} keeps its factor $\delta$ even when $m$ grows.

The epoch maps are uniformly close to the identity in $C^1$ and have local inverses on common smaller balls. Apply~\eqref{eq:macro} to the two orders. The self terms cancel, yielding~\eqref{eq:swap-horizontal} for the comparison map. For~\eqref{eq:swap-normal}, the leading balance drift of the second example is evaluated at a point displaced by $hf_i$ or $hf_j$. This leaves $\delta h^3 A_{ij}$ after subtraction. A common suffix receives a difference of order $h^2$, so its additional contribution to the balance difference is $O(\delta h^4)$. Composing with the inverse of one order changes the base point by $O(h)$ and affects only the remainders. The inverse is used solely to compare endpoints.

Apply the limiting argument first with $\epsilon_j=h_j^2$. The resulting invariance under the primary bracket flows and the first rank condition give local constancy on balance levels by the argument of Lemma~\ref{lem:move}. On a regular product chart in this generic patch write $g=\gamma(C)$. For flow this proves the assertion there.

For steps choose $D'$ pair values witnessing the second condition, at nearby points of this same level. Take smooth sections $s_a(c)$ of $C$ through those points and denote the corresponding comparison maps by $P_a$. For $c$ near the base value the maps $c\mapsto C(P_a(s_a(c)))$ preserve $\gamma$. By~\eqref{eq:swap-normal} their leading fields are $A_{i_a j_a}(s_a(c))$ on scale $h^3/m$. These are independent at the center. Applying the limiting argument again and composing the local flows shows that $\gamma$ is locally constant.

For general widths, the full tangential rank transfers from an orthonormally embedded reduced witness since the ambient regular level still has dimension $D$. Polynomial nonvanishing and the analytic-slice argument of Lemma~\ref{lem:laws} extend the flow statement to every regular point. For finite steps the comparison can be made entirely within each fixed support slice. A nonzero polynomial in the reduced coordinates witnesses both rank conditions. The segment and deficient-stack arguments in Appendix~\ref{sec:step-laws} extend constancy on those slices to the asserted local factorization at every point. The converse is immediate. Exact flow preserves $C$, and by~\eqref{eq:support} sufficiently short epochs of steps preserve the listed planes.

\subsection{Sharp orders for a fixed statistic}\label{app:sensitivity}

On the regular locus with full excess stacks, the support map is a smooth function of the balances by~\eqref{eq:imC}. It has full Grassmann rank by independent variation of the stacks. Choose coordinates consisting of the plane coordinates, the other independent balance coordinates, and coordinates within levels. Take a product of open balls in these coordinates, with closure inside a larger chart. In~\eqref{eq:three-scales} use the supremum over the indicated starts and endpoints in this product.

Local Lipschitz continuity on a neighborhood of the compact closure gives a uniform Lipschitz constant there. If it factors through the balance coordinates in the box, the factor is also Lipschitz by evaluating on a fixed section. Equations~\eqref{eq:swap-horizontal} and~\eqref{eq:swap-normal} give the upper estimates, including for an exchange later in an epoch since the common prefix merely changes the start. A failure of either uniform lower bound supplies a sequence on which the discrepancy is little-oh of the corresponding scale. Apply the preceding limiting argument on smaller interior boxes. In the first case $g$ must factor locally through $C$. In the second it must be constant locally along support slices. The connected coordinate sections give the corresponding factorization on the entire box, a contradiction in each case.

\section{Refining each presentation into shorter steps}\label{app:refine}

This appendix proves Theorem~\ref{thm:refine} and the resulting reachable-volume scaling.

\subsection{Proof of Theorem~\ref{thm:refine}}\label{nav:proof-of-theorem-getrefnumber-thm-refine}

Keep the word of examples fixed and work in a compact neighborhood of its reference trajectory. Write $\delta=1/m$. There is a smooth function $V(u)$ such that, locally in the duration parameters,
\begin{align}
 W_m(u)&=W_\infty(u)+\delta V(u)+O(\delta^2),\label{eq:refine-weight}\\
 C(W_m(u))&=C(W_{\rm start})+\delta\mathcal Q(u)+O(\delta^2).\label{eq:refine-balance}
\end{align}
Both remainders hold in $C^1$. To see the first statement, rescale a presentation of length $t$ to $[0,1]$ and compare one microstep with the time-$\delta$ flow of
\[
 t f-\tfrac12\delta t^2 Df\,f .
\]
Their Taylor expansions agree through degree two in $\delta$, including derivatives in the initial state and in $t$. Telescoping $m$ local errors of order $\delta^3$ with bounded growth gives global error $O(\delta^2)$, also for the variational equations. The modified flow depends smoothly on $\delta$ \citep[see also][]{smith}. A fixed finite composition gives~\eqref{eq:refine-weight}. For the second statement sum the exact increments $\delta^2t^2 C(f)$ and use the first-order accuracy of the state and its derivatives in the resulting Riemann sum. The invariance of $C$ under each exact flow is why~\eqref{eq:accum} needs no transport between presentations.

Order the domain as $(\ker T_\infty)^\perp\oplus\ker T_\infty$. Split the target by $\im T_\infty$ and its orthogonal complement. In the resulting orthonormal bases the matrix has the form
\[
 T_m=\begin{pmatrix}H&0\\0&0\end{pmatrix}
        +\delta\begin{pmatrix}H_{11}&H_{12}\\H_{21}&H_{22}\end{pmatrix}+O(\delta^2),
 \qquad H\in\GL(D).
\]
Apply left and right infinitesimal orthogonal rotations, with respective lower-left and upper-right generators $-H_{21}H^{-1}$ and $-H^{-1}H_{12}$. Exponentiating at time $\delta$ eliminates the first-order off-diagonal blocks. The singular-value perturbation inequality then gives the $D'$ small singular values as $\delta\sigma_j(H_{22})+O(\delta^2)$, including repeated or zero coefficients.

By~\eqref{eq:refine-weight}--\eqref{eq:refine-balance}, $DC(W_\infty(u))V(u)=\mathcal Q(u)$. Differentiating at zero on $\ker T_\infty$ removes the term involving $D^2C$. The projection of $DV$ onto $(\ker L_C)^\perp$ is therefore $L_C^\dagger D\mathcal Q$ on that kernel. This identifies $H_{22}$ as a map into $(\ker L_C)^\perp$. Its rank is $D'$ exactly when $D_u(W_\infty,\mathcal Q)(0)$ has rank $D+D'$, since $\rk T_\infty=D$ and $L_C^\dagger$ is injective.

\paragraph{The product constraint.}
Let $J_m=DF(W_m(0))$. Since $DC\,DF^*=0$, the image of $J_\infty^*$ lies in $\im T_\infty$. Hence $\rk(J_\infty T_\infty)=r_F$, also the rank of $J_m T_m$ for sufficiently large $m$. The spaces $E_m=\ker(J_mT_m)$ admit orthonormal identifications with $E_\infty$ having first-order expansions in $\delta$. For instance, use a fixed independent set of rows to construct the orthogonal projectors and take the polar factor of the projected basis. In these coordinates the kernel of the restricted limit map is still $\ker T_\infty$ and its image is $\ker L_C\cap\ker J_\infty$.

On that kernel the first-order output belongs to $\ker J_\infty$ by differentiating the constraint. The moving basis contributes only vectors in $\im T_\infty$, so the projection onto $\im L_C^*$ is unchanged. This is the entire orthogonal complement of $\ker L_C\cap\ker J_\infty$ \emph{within} $\ker J_\infty$. Thus exactly the same small block occurs, with the leading index shifted down by $r_F$. Equivalently one can restrict the output to the smoothly varying spaces $\ker J_m$ before applying the block argument.

\subsection{Volume at fixed schedule scale}\label{app:volume}
Choose smooth coordinates $(x,C)$ at the limiting endpoint, where $x$ has $D$ coordinates. If all $\beta_j$ are positive, the maps
\[
 u\longmapsto \left(x(W_m(u)),\ m\big(C(W_m(u))-C(W_{\rm start})\big)\right)
\]
converge in $C^1$ to a submersion at zero. Restrict to $\ds$ domain directions giving an invertible limiting derivative. The inverse function theorem with uniform constants gives a ball of fixed radius in the rescaled image about the nominal point, for sufficiently large $m$. The image of a sufficiently small fixed schedule neighborhood is also uniformly bounded in these coordinates. Undoing the scaling shows that its volume on the support is $\Theta(m^{-D'})$. Since $DF$ restricted to $\ker DC$ has rank $r_F$, one can include $r_F$ independent product coordinates in $x$. Slicing the ball and the bounding box at their nominal product gives the same exponent for the intrinsic volume on the product level. This argument holds at fixed durations as $m$ increases. Its constants can deteriorate for short durations.

\section{One sequence of complete epochs}\label{app:epochs}

The previous theorem tests a given training schedule. We now prove that the rank criterion can be realized by a word of permutations, simultaneously for all numbers of microsteps. Here and below $D$ and $D'$ are the tangential and balance dimensions on the reduced support, respectively.

\begin{theorem}[Equal durations at every slot]\label{thm:word}
Assume the first rank condition of Appendix~\ref{app:data-conditions} and that some example has nonzero input and target. Let $b_*=\max(2D-1,2D')$. There exists one list of at most
\[
  1+\ds (b_*+1)^2(b_*+2)/2
\]
complete epochs, independent of the start, $h$ and $m$. At generic reduced starts, for all sufficiently small common nominal durations $h>0$, the exposure-constrained endpoint derivative has rank $D$ for flow and $\ds$ for every finite $m$. Its smallest positive singular value for finite $m$ is at least $c(W) h^{b_*}/m$. All coefficients in~\eqref{eq:beta} are positive for each such fixed $h$.
\end{theorem}

The bound is an existence estimate. Two passes can already suffice, as in Section~\ref{sec:example}. A proof that simply combined columns measured along unrelated trajectories would not suffice for this theorem.

\subsection{Column operations on separate words}\label{nav:column-operations-on-separate-words}
Adjoin $s$ exposure coordinates and let $P_i(h)$ add $h e_i$ to them as it advances the weights. The infinitesimal field is $X_i=(f_i,e_i)$. For a local diffeomorphism $P$, write $P^*Z=(DP)^{-1}Z\circ P$. Pull every duration column of a word back to the start by the inverse spatial derivative of the entire word. Its suffix cancels, leaving the pullback by the preceding prefix of
\[
 c_i=(DP_i)^{-1}\partial_hP_i=X_i-\delta h(Df_i f_i,0)+O(h^2).
\]
All these columns are independent of the initial exposure values. Their exposure components are $e_i$.

First allow linear combinations from different words. Comparing the column of $j$ in the first slot with its column immediately after $i$ gives $h([f_i,f_j],0)+O(h^2)$ up to sign. Next, the difference of the pullbacks by two complete epochs whose first two slots are exchanged acts on $Z$ by
\[
 h^2[([f_i,f_j],0),Z]+O(h^3)
\]
up to sign. This follows by expanding the two products of pullbacks in opposite orders. Prepending the alternatives to a column combination thus applies a primary bracket to its leading field and raises the order by two.

For the normal directions, put the nonzero example $i$ last in one epoch and first in the next. Subtract its second column from its first. Before the common prefix is applied the difference is
\begin{equation}\label{eq:double}
 c_i-P_i^*c_i=\tfrac12\delta h^2\big([f_i,Df_i f_i],0\big)+O(\delta h^3).
\end{equation}
Indeed, through order two the pullback of a field is that for the time-$h$ flow of $X_i-\frac12\delta h(Df_i f_i,0)$, by~\eqref{eq:macro}. Applying this to $c_i$ gives~\eqref{eq:double}. At $\delta=0$ the columns agree exactly. Uniform remainder bounds are given below. The common prefix is identity to order zero.

Differentiating $DC f_i=0$ gives $DC\,Df_i f_i=-2Q_i$. It follows that the projection by $DC$ of the coefficient of $\delta h^2$ in~\eqref{eq:double} is $-DQ_i f_i$. Further prepended differences differentiate this projection by the corresponding primary bracket, since $DC[A,Z]=A(DC\,Z)$ whenever $A C=0$.

\paragraph{Orders needed for a basis.}
Over the rational function field of the reduced weight entries, start with the primary brackets and repeatedly add brackets with them. Once the span stops growing, the product rule and Jacobi identity imply that it contains every iterated bracket. By the first rank condition this gives $D$ independent leading tangential fields at orders at most $2D-1$.

Start similarly with $v_i=DQ_i f_i$ and take successive derivatives along primary brackets. If a covector annihilates all the resulting values at a generic point, it annihilates every derivative of $v_i$ there along the level. Indeed, iterated brackets give a local frame and act by sums of compositions of primary fields. Differentiating the coefficients in a coordinate representation in this frame introduces only shorter derivatives. Analyticity would give annihilation on a relative patch, contradicting Lemma~\ref{lem:one-drift}. Again a plateau in the rational span persists by the product rule. The starting rank is at least one. We obtain $D'$ independent normal projections at orders at most $2+2(D'-1)$.

\subsection{Realizing the columns along a single trajectory}\label{nav:realizing-the-columns-along-a-single-trajectory}
We retain coefficients through degree $b_*$ in $h$. Let $\mathcal A$ be the ring of truncated sums $\sum_{j=0}^{b_*} h^j p_j(\delta)$ with $\deg p_j\le j$ over the rational function field in the reduced weights. Its dimension over that field is $b_0=(b_*+1)(b_*+2)/2$.

All column expansions belong to this ring. To see the degree bound for a presentation, let $T_t$ act by substitution of $W+t f_i(W)$ into a function. In $(I+(T_{h/m}-I))^m$, a term of degree $j>0$ has a coefficient involving $\binom{m}{a}m^{-j}$ for $1\le a\le j$, of degree at most $j-1$ in $\delta$. The constant term in $\delta$ gives the flow coefficient by convergence. Differentiation in a duration loses one power of $h$. Composition, spatial differentiation and inversion with an invertible constant term respect the stated bounds.

Let $\mathcal V$ be the $\mathcal A$-module of all pulled-back column expansions of complete-epoch words. Prepending an epoch acts by an additive pullback $T$ that transforms coefficients by substitution. It preserves $\mathcal V$ and $T-I$ raises order by at least one. Therefore the finite geometric series in $I-T$ is an inverse on $\mathcal V$. Substitution in the coefficient ring is similarly invertible. In particular every complete prefix maps $\mathcal V$ onto itself.

The module is generated by words of at most $b_*+1$ epochs. Expand the prefix before the epoch containing the column as a product of $I+(T-I)$. Terms with more than $b_*$ differences vanish. Each remaining term is a signed sum over subsequences of at most $b_*$ preceding epochs and the final epoch. Now begin with any full epoch. Its exposure coordinates alone give $s b_0$ dimensions over the rational function field. If the module of the current word is smaller than $\mathcal V$, some suffix of at most $b_*+1$ epochs increases its dimension, since the current prefix acts invertibly on the full module. Earlier pulled-back columns are unchanged. The ambient dimension is $(\ds+s)b_0$, giving the claimed bound.

\subsection{Uniformity over the microstep count}\label{nav:uniformity-over-the-microstep-count}
Evaluate the finite relations off their poles and the vanishing sets of the chosen minors. The combinations of columns of the resulting one word have errors $O(h^{b_*+1})$ relative to the desired combinations. After applying $DC$ at the start the errors are $O(\delta h^{b_*+1})$. For details, on a small complex disk in $h$, the finitely many word maps and their derivatives remain bounded on a smaller weight neighborhood. The Euler and flow maps differ by $O(\delta)$ there, by summing $m$ local errors of size $O(1/m^2)$. Cauchy estimates on smaller disks give the same for derivatives. Inverse spatial derivatives are bounded since the maps are close to the identity. The coefficients of the truncated relations differ by $O(\delta)$ from their values at zero. At $\delta=0$ every pulled-back weight column is exactly tangent to the initial level. The additional factor follows by applying the Cauchy remainder estimate to the normal error, whose first $b_*+1$ Taylor coefficients vanish. This argument also gives the uniform remainder in~\eqref{eq:double}.

Use linear coordinates at the start given by the exposures, $D$ coordinates on the balance tangent extended by a fixed complement, and the $D'$ rows of $DC/\delta$. Divide the selected combinations by their indicated powers of $h$. The exposure columns have the identity as their exposure block. The tangential combinations have independent leading horizontal columns and lower block $O(h)$, since their leading fields are independent of $\delta$. The normal combinations have independent leading lower block and bounded upper block. The resulting square matrix has a uniformly bounded inverse. Undoing the scaling and pullback yields a right inverse of norm $O(mh^{-b_*})$. In particular, solving for any weight increment with zero exposure increment gives the asserted constrained rank and bound. At $\delta=0$ the exposure and horizontal columns alone give rank $D$ under the constraint. For fixed small $h$, the lower bound excludes any additional singular value of order $o(1/m)$ in Theorem~\ref{thm:refine}.

\section{Continuous reweighting on a fixed sample}\label{sec:training}

The two classifications allow the loss to vary freely. A fixed training set can impose extra constraints, as happens with some symmetries under squared loss \citep{galley}. Lie brackets have been used to predict the effect of swapping two training phases \citep{sweeney}. Here we fix a set of labeled examples and vary only their weights. For the flow we additionally keep the cumulative weight of every example fixed. We also describe what can be concluded for finite mixtures if their totals are allowed to vary.

\subsection{Local reachability with equal cumulative weights}\label{nav:local-reachability-with-equal-cumulative-weights}

Let $(x_j,y_j)_{j=1}^s$ be fixed, and let $u(t)$ take values in the interior of the probability simplex. Weighted gradient flow for the losses $\tfrac12\|F(W)x_j-y_j\|^2$ has the form
\begin{equation}\label{eq:data}
 \begin{aligned}
 A_W u&=\sum_j u_j(y_j-F(W)x_j)x_j\T,\\
 \dot W&=J_W^* A_Wu(t).
 \end{aligned}
\end{equation}
Define $d_F=n_0n_L$, $E=\{u\in\R^s:\sum_j u_j=0\}$ and
\[
 K_W=J_W J_W^*.
\]
A subscript $*$ means evaluation at the starting tuple $W_*$.

\begin{theorem}[Prescribed cumulative weights]\label{thm:fixed}
Suppose that at $W_*$,
\begin{equation}\label{eq:state}
 \rk DC=R,\quad \rk J=d_F,\quad \LL=\ker DC .
\end{equation}
Let $\pi$ be a strictly positive probability vector such that
\begin{equation}\label{eq:residual}
 A_*\pi=0,\qquad A_* E=\R^{n_L\times n_0}.
\end{equation}
For every $T>0$, a relative neighborhood of $W_*$ in $C^{-1}(C_*)$ is reachable by~\eqref{eq:data} with piecewise smooth, strictly positive probability weights satisfying
\[
 \int_0^T u(t)\,\dd t=T\pi .
\]
The neighborhood can be chosen with trajectories in any prescribed neighborhood of $W_*$. Among reachable states near $W_*$, those with $F=F_*$ form a manifold of dimension $N-R-d_F$.
\end{theorem}

Constant weights $\pi$ keep $W_*$ fixed. The residual outer products in~\eqref{eq:residual} span product space despite their zero weighted mean. Indeed any $c$ has the same image as $c-(\sum_j c_j)\pi\in E$. This span requires $s\ge d_F+1$ and excludes interpolation. It also implies
\[
 S:=\sum_j\pi_j x_jx_j\T\succ0 ,
\]
since a null vector would be killed by every matrix in $A_* E$. Full rank of $DF$ in~\eqref{eq:state} is an extra hypothesis. A bottleneck can prevent it.

\begin{proof}
We use the second half of the interval to reach the desired state. We reserve the first half for a loop that returns exactly to $W_*$ and corrects the cumulative weights.

\emph{Implementing signed fields.}
By~\eqref{eq:residual}, $A_W|_E$ has a smooth local right inverse $B_W$ with values in $E$. For a matrix control $H$ set
\begin{equation}\label{eq:right-inverse}
 u=\pi+B_W(H-A_W\pi).
\end{equation}
This gives $\dot W=Y_H(W)$ and strictly positive weights near $(W_*,0)$. Locally $\|\dot W\|\le c\|H\|$ for some $c$. For fixed $T$, as $\|H\|_\infty\to0$ on the second half, $W$ stays uniformly close to $W_*$ and the weight integral tends to $(T/2)\pi$.

By Lemma~\ref{lem:move}, even with an arbitrarily small control bound, a neighborhood in the balance level can be reached in less than $T/2$ time. Fill the remaining time with $H=0$.

\emph{Correcting all integrals.}
Write $t_0=T/2$ and choose a smooth $f$ on $[0,t_0]$ with zero endpoints and $\int f>0$. For a small constant matrix $Z$, follow
\[
 W(t)=\exp(f(t)Y_Z)(W_*) .
\]
This loop has $H=f'(t)Z$. In~\eqref{eq:right-inverse} add
$(I_E-B_W A_W|_E)k$ with small constant $k\in\ker(A_*|_E)$. This addition has no effect on the trajectory. The derivative at $(Z,k)=0$ of the loop's excess weight integral over $t_0\pi$ is
\begin{equation}\label{eq:loop}
 (Z,k)\longmapsto \Big(\int_0^{t_0} f\Big)B_*[(K_*Z)S]+t_0 k .
\end{equation}
Indeed $\delta W=fJ_{W_*}^*Z$ and $\delta(A_W\pi)=-f(K_*Z)S$. The integral of $f'$ vanishes, and the derivative of $B_W$ multiplies a zero vector at the reference loop.

Both $K_*$ and $S$ are positive definite, and $E$ is the direct sum of $\im B_*$ and $\ker(A_*|_E)$. Thus~\eqref{eq:loop} is an isomorphism onto $E$. The inverse function theorem supplies every small correction while preserving positivity. Choose the control bound on the second half small enough and prepend the corresponding correction loop. Once constructed, these weights can be recorded as functions of time.

Finally, $J_*$ maps $\ker DC(W_*)$ onto product space, since it sends $J_{W_*}^*H$ to $K_*H$. The submersion theorem on the balance level gives the claimed dimension.
\end{proof}

\subsection{Observing changes in the response operator}\label{sec:response}

For a new product loss with gradient $H$, the instantaneous product velocity is $-K_WH$. Thus $K_W$ specifies the response to every future gradient at this instant. In coordinates it is the neural tangent kernel for the outputs on the standard input basis \citep{jacot}. The scalar rate of decrease of that loss gives only $\langle H,K_WH\rangle$.

\begin{theorem}[Visible directions for three factors]\label{thm:response}
For widths $(p,r,p,p)$ with $r\ge p\ge2$, the differential of $(C,F,K)$ is injective at generic weights. At any point with this injectivity and the hypotheses of Theorem~\ref{thm:fixed}, the locally reachable responses with $C=C_*$, $F=F_*$ and the prescribed cumulative weights have dimension
\begin{equation}\label{eq:qpr}
 q(p,r)=2pr-b(r)+b((r-2p)_+)-b(p).
\end{equation}
Locally on that joint level, distinct parameter tuples give distinct response operators.
\end{theorem}

To see why the full operator is informative, write
\[
 A=W_1\T W_1,\quad B=W_3W_3\T,\quad
 M=W_3W_2W_2\T W_3\T.
\]
When $W_3$ is invertible,
\begin{equation}\label{eq:kernel}
 K(H)=MH+BHA+H F\T B^{-1} F.
\end{equation}
Only the middle term acts on both sides. When $\delta K=0$, projection onto traceless symmetric matrices in both tensor factors restricts $\delta A,\delta B$ to scalings and scalar shifts. The other terms, the product, and the traces of the balances remove this ambiguity. The remaining variations are rotations that must commute with the balances. Appendix~\ref{sec:inj} derives~\eqref{eq:kernel} and proves that they act trivially at generic weights.

The dimension follows from Theorem~\ref{thm:fixed} because $N=2pr+p^2$ and $R=b(r)-b((r-2p)_+)+b(p)$. In particular,
\[
 q(p,r+1)-q(p,r)=(2p-r-1)_+ .
\]
The response dimension reaches $3p(p-1)/2$ at $r=2p-1$. The first redundant balance entry appears later, at $r=2p+1$.

The earlier witness $(I_3,2I_3,3I_3)$ illustrates why injectivity needs its own hypothesis. Both balances are scalar there. A rotation of the first hidden basis preserves $C,F$ and also $K$ by orthogonal invariance of the metric. This gives a nonzero kernel of $D(C,F,K)$ despite full Lie rank on the level.

For any specified initialization the pointwise hypotheses must be checked. At matched $F$ the same mixtures give identical $A_Wu$. Under~\eqref{eq:residual} positive mixtures near $\pi$ realize a basis of these matrices. The corresponding velocities from repeated probes of the same state determine $K$.

\subsection{Finite steps using the same examples}\label{sec:mixtures}

Condition~\eqref{eq:residual} also relates the finite update theorem to fixed labels. A simultaneous step on the weighted loss at any fixed rate $\eta>0$ has effective control $\eta A_W u$. For all sufficiently small $H$ and all $W$ near $W_*$, the choice
\begin{equation}\label{eq:step-mixture}
 u=\pi+B_W(H/\eta-A_W\pi)
\end{equation}
is a strictly positive probability vector and realizes $T_H(W)$. Conversely, for $W$ near $W_*$, mixtures close to $\pi$ give small effective controls. Testing one neighborhood of $\pi$ for every nearby start thus gives exactly the step laws in Theorem~\ref{thm:main}. All nearby sequences of small controls can use the same labeled examples.

Equation~\eqref{eq:step-mixture} allows the cumulative weights to vary. The loop in Theorem~\ref{thm:fixed} is a flow argument. The volume obstruction in~\eqref{eq:volume} illustrates why a nontrivial finite excursion need not admit an exact return.

\section{Recovering directions from the response operator}\label{sec:inj}

We prove Theorem~\ref{thm:response}. All genericity statements in the first part of the proof concern real tuples of sizes $(p,r,p,p)$ with $r\ge p\ge2$. We use ordinary transpose, including in algebraic identities.

\subsection{Three symmetric matrices from the operator}\label{nav:three-symmetric-matrices-from-the-operator}

Suppose $F$ and $W_3$ are invertible. This is a nonempty Zariski open condition, as one can transmit all $p$ input coordinates. Define
\[
 A=W_1\T W_1,\quad B=W_3W_3\T,\quad M=W_3 W_2 W_2\T W_3\T,
 \qquad U=F\T B^{-1}F,\qquad V=F\T B^{-2}F.
\]
By~\eqref{eq:grad}, the contributions to $JJ^*H$ from the three layers are $MH$, $BHA$ and $H(W_2W_1)\T (W_2W_1)=HU$. This proves~\eqref{eq:kernel}.

Take a variation with $\delta C=\delta F=\delta K=0$. For a symmetric matrix $T$ put $T^\circ=T-(\tr T/p)I$.
Linear operators acting by $H\mapsto LHR$ correspond to tensors $L\otimes R$ in the row-major vectorization when $R$ is symmetric. Projecting both factors of $\delta K$ onto the traceless symmetric matrices gives
\[
 (\delta B)^\circ\otimes A^\circ + B^\circ\otimes(\delta A)^\circ=0 .
\]
Generically $A^\circ,B^\circ$ are nonzero. Applying all linear functionals killing $B^\circ$ to the first factor forces $(\delta B)^\circ$ to be proportional to $B^\circ$, and substitution fixes the opposite scaling on the second factor. Thus for some real $s,x,y$,
\[
 \delta A=sA+xI,\qquad \delta B=-sB+yI .
\]
Since $\delta F=0$, the inverse derivative gives $\delta U=sU-yV$. The entire operator equation now reads
\begin{equation}\label{eq:recover}
 (\delta M+xB)H+H\bigl[sU+y(A-V)\bigr]=0
 \qquad\text{for every }H\in\R^{p\times p}.
\end{equation}
Putting $H=I$ shows the coefficients are negatives of one another, so the right coefficient commutes with all matrices. It must be scalar.

The three matrices $I,U,A-V$ are generically linearly independent. Indeed take $F=I$, a positive definite nonscalar diagonal $B$, and a positive definite $A$ with a nonzero off-diagonal entry. Then $I,U$ are independent and diagonal, while $A-V$ has a nonzero off-diagonal entry. These choices are realized by any $W_1$ with Gram $A$, $W_3=B^{1/2}$ and $W_2=W_3^{-1}(W_1\T W_1)^{-1}W_1\T$. They also witness both required nonscalar conditions. Clearing denominators in a nonzero minor proves genericity.

It follows that $s=y=0$. Summing the traces of the two balances gives $\tr A-\tr B$. Its variation is zero, so $px=0$. Equation~\eqref{eq:recover} therefore yields
\[
 \delta A=\delta B=\delta M=0.
\]

\subsection{Eliminating the remaining rotations}\label{nav:eliminating-the-remaining-rotations}

The equation $\delta B=0$ implies $\delta W_3=-W_3\Omega_2$ with $\Omega_2$ skew. Consider the stack
\[
 Z=[W_1, (W_3W_2)\T]\in\R^{r\times 2p},
 \qquad Z\T Z=\begin{pmatrix}A&F\T\\F&M\end{pmatrix}.
\]
Its Gram variation vanishes. The stack is generically of maximal rank. For fixed invertible $W_3$ its two blocks can be chosen independently.

We use the following elementary fact. For a maximal-rank rectangular $Z$, a variation with $Z\T\delta Z+(\delta Z)\T Z=0$ has the form $\Omega Z$ for a skew $\Omega$. To see this, change orthonormal bases to put $Z$ in singular value form. At full column rank write $Z=(\Sigma\;0)\T$ with $\Sigma$ positive diagonal and partition $\delta Z$ vertically into $D_1,D_2$. The equation says $D_1\Sigma^{-1}$ is skew. For example, take
\[
 \Omega=\begin{pmatrix}
 D_1\Sigma^{-1} & -\Sigma^{-1}D_2\T\\
 D_2\Sigma^{-1} & 0
 \end{pmatrix}.
\]
 At full row rank use $Z=[\Sigma,0]$ and $\delta Z=[D_1,D_2]$. Then $D_2=0$ and $\Omega=D_1\Sigma^{-1}$ is skew.

Consequently $\delta Z=\Omega_1 Z$, and all factor velocities are of the form
\[
 \delta W_1=\Omega_1 W_1,\qquad
 \delta W_2=\Omega_2 W_2-W_2\Omega_1,\qquad
 \delta W_3=-W_3\Omega_2 .
\]
Their action on the balances is $\delta C_i=[\Omega_i,C_i]$. A skew matrix commuting with a real symmetric matrix acts within its eigenspaces and is zero on each one-dimensional eigenspace.

Generically $C_2$ has simple spectrum, and $C_1$ has distinct nonzero eigenvalues and a kernel of dimension $h=(r-2p)_+$. For $C_2$, take $W_2W_2\T$ positive diagonal with distinct entries and $W_3=I$. For $C_1$ take the positive diagonal supports of $W_1W_1\T$ and $W_2\T W_2$ to have size $p$ each and overlap as little as possible. Choose the diagonal values to make all nonzero differences distinct on their union of size $r-h$. The characteristic polynomial of $C_1$ always has a factor $t^h$ by the rank bound. A nonzero constant term and discriminant after division certify the desired spectrum. Each condition holds on a nonempty Zariski open set, so all of them hold simultaneously on such a set.

It follows that $\Omega_2=0$ and $\Omega_1$ acts only on $\ker C_1$. The latter contains $(\im W_1+\im W_2\T)^\perp=(\im Z)^\perp$ and is equal to it by the dimension count. Hence $\Omega_1 Z=0$ and all variations vanish. This proves injectivity of $D(C,F,K)$.

At a point where~\eqref{eq:state} and~\eqref{eq:residual} hold, Theorem~\ref{thm:fixed} supplies a neighborhood in the joint level of $C,F$ of dimension $q(p,r)$. The restriction of $DK$ to its tangent space is injective whenever $D(C,F,K)$ is injective. Selecting $q(p,r)$ independent output coordinates and applying the inverse function theorem gives a local embedding. This proves the remaining claims of Theorem~\ref{thm:response}.

\section{Which changes can future predictions distinguish?}\label{app:observable}

\subsection{The ambiguity of the instantaneous response}\label{nav:the-ambiguity-of-the-instantaneous-response}
For any hidden orthogonal matrices $O_i$ and identity endpoint matrices, the action $W_i\mapsto O_i W_i O_{i-1}\T$ preserves $F$ and commutes with~\eqref{eq:grad}. It also acts transitively on the choices of the excess planes. In particular any step law determined by predictions under common future controls is locally constant. One can use small rotations to realize every nearby choice of planes.

For Theorem~\ref{thm:observed} we work on a fixed reduced support of widths $(p,a,p,p)$. Nearby choices of the support are equivalent under the preceding action. At a generic point $W_3$ is invertible and $[W_1,W_2\T]$ has full row rank. The action of the two remaining orthogonal groups has trivial stabilizer. Indeed $W_3$ fixes the second basis and the full-row-rank stack then fixes the first. Its orbits have dimension $d_{\rm rot}$.

Use the symmetric matrices
\[
 A=W_1\T W_1,\quad B=W_3 W_3\T,\quad M=W_3W_2 W_2\T W_3\T .
\]
In this subsection $M$ denotes a symmetric matrix, and we write $Z=[W_1,W_2\T]$ for the incident stack. By~\eqref{eq:kernel} (derived in Appendix~\ref{sec:inj}), $K(H)=MH+BHA+HF\T B^{-1}F$. Using the second orthogonal change of basis, take $W_3=B^{1/2}$. Then $Z\T Z$ is determined by $A,B,M,F$ since its lower blocks are $W_3^{-1} F$ and $W_3^{-1} M W_3\mT$. Equal Grams are equivalent under the first orthogonal action.

Here is the differential argument. Projecting the two tensor factors of $\dot K$ onto the traceless symmetric matrices, as detailed in Appendix~\ref{sec:inj}, gives
\[
 \dot A=sA+xI,\qquad \dot B=-sB+yI
\]
when $\dot K=0$ at a generic point. If also $\dot F=0$, equation~\eqref{eq:recover} of Appendix~\ref{sec:inj} implies that
$sF\T B^{-1}F+y(A-F\T B^{-2}F)$ is scalar. The three matrices $I,F\T B^{-1}F,A-F\T B^{-2}F$ are generically independent by the witness in Appendix~\ref{sec:inj}. This part of that calculation uses no balance constraint. Thus $s=y=0$, $\dot M=-xB$ and
\[
 \frac{\dd}{\dd t}(Z\T Z)=xJ_0,\qquad J_0=\diag(I_p,-I_p).
\]
A zero Gram variation of a full-row-rank $Z$ has the form $\dot Z=\Omega Z$ with $\Omega$ skew. Indeed, evaluating the variation on a vector in $\ker Z$ gives $\dot Z\ker Z=0$ since $Z\T$ is injective. Thus $\dot Z$ factors through $Z$, and the Gram equation forces skew symmetry.

Below saturation $\ker Z$ has positive dimension. Every Gram variation restricts to zero on $\ker Z\times\ker Z$. Generically $ZJ_0Z\T$ is invertible, as seen by taking independent coordinate rows of $Z$. The restriction of $J_0$ to $\ker Z$ is then nondegenerate, because the orthogonal complement for the form is $J_0\im Z\T$ and the intersection is zero. This forces $x=0$. At saturation the shift of Theorem~\ref{thm:shift} realizes every small $x$. The rotations and this shift are independent since the shift changes $\tr A$. Their local orbit exhausts the level of $(F,K)$ by the constant rank theorem.

\subsection{From local rank to future products}\label{nav:from-local-rank-to-future-products}
Products along all common flows determine $K$ by differentiation at time zero, since the matrix units suffice for the product controls. One-step products for arbitrarily small rank-one controls do so as well. Conversely rotations and the scalar shift preserve all these observations. When the scalar shift is available, equation~\eqref{eq:cubic} removes its one-dimensional ambiguity after a second step. Thus a finite set of one- and two-step products attains the asserted rank. To justify finiteness, the span of the differentials of the one-step readouts is a finite-dimensional closed space containing their control derivatives at zero. Select a basis, and append a single two-step test with nonzero derivative on the shift when needed. Rotations preserve all further products. Since $DF$ is onto generically, restriction to a fixed product removes exactly $p^2$ directions. This proves Theorem~\ref{thm:observed}.

The shift changes genuine flow invariants. The nonzero eigenvalues of $ZJ_0Z\T$ are those of $J_0 Z\T Z$, which move together by $c$. The neighboring balances, when present, each change by $-cI$. Thus even a rotation-invariant function of the balances need not be readable from all future flow predictions.

\subsection{The measured one- and two-step tests}\label{app:measured-obs}
Let $T$ be the paired endpoint differential at $h=1/256$ and one step per presentation. For each of the first twelve examples in the recorded order, start afresh at that endpoint, apply one update with the same $h$, and differentiate its product with respect to the original duration parameters. Stack these twelve derivatives with the current product derivative. Finally append the derivative of the product obtained by applying the first two examples in sequence. At every one of the 35 starts, reducing the entries modulo $1{,}000{,}003$ gives the ranks below. The instantaneous column uses the derivative of $(F,K)$ in place of the one-step panel.
\begin{center}
\begin{tabular}{@{}crrrrr@{}}
\toprule
$r$ & $\rk T$ & Current product & Instantaneous & One step & Two steps\\
\midrule
3 &27&9&21&21&21\\
4 &33&9&24&24&24\\
5 &39&9&26&26&26\\
6--9&45&9&26&26&27\\
\bottomrule
\end{tabular}
\end{center}
Full incident and product ranks are tested at the starts and endpoints. The dimension bounds from the orthogonal action and the explicit shift give matching upper bounds. The same ranks for the observations are attained on the reduced weight space at the initial factors. The exact tests use the derivative recursion in Appendix~\ref{app:paired} with no further duration variation in the future steps.

At saturation $T$ is onto the fixed support. The inverse function theorem therefore realizes $Z\mapsto Z(Z\T Z)^{-1/2}(Z\T Z+cJ_0)^{1/2}$ at the endpoint by varying the two durations for each image, for every sufficiently small $c$. This keeps both runs inside the positive-duration region. The first twelve tests span all dimensions allowed by the one-step upper bound. The additional test gains one dimension, hence must have a nonzero derivative along the shift since the rotation directions remain invisible. Equation~\eqref{eq:cubic} then gives an exact distinction for every sufficiently small nonzero $c$.

For comparison, the flow endpoint lies on the starting balance level. One can also certify injectivity of the response there whenever $D(C,F,K)$ has full rank. Appendix~\ref{app:auxdata} uses a separate continuous reweighting experiment to test this condition at the starting product. We do not infer a flow response rank at a different endpoint solely from the rank of its weight derivative.

\section{Fixed-data protocol and verification}\label{sec:protocol}

This appendix specifies the digit preprocessing, initializations, exact algebraic checks, and numerical integration protocols used in Section~\ref{sec:example} and Appendix~\ref{app:auxdata}.

\subsection{Preprocessing and initial factors}\label{nav:preprocessing-and-initial-factors}

We use the $8\times8$ optical digit images distributed with scikit-learn \citep{digits,sklearn}. Within each class $0,1,2$ we independently permute the indices and take the first of four nearly equal parts, allocating remainders to the earlier parts. This yields $45$, $46$ and $45$ examples, respectively, for a total of $s=136$. We draw five such samples with random seeds $0$ to $4$. The same sample and coordinates are used for every width and both integration tolerances within a sample. The samples may overlap. No example outside the selected sample enters the least-squares fit or the reweighting calculation.

For the selected raw matrix $X_{\rm raw}\in\R^{s\times64}$, let $V_3$ contain its first three right singular vectors and $\Sigma_3$ the corresponding singular values on the diagonal. We use the uncentered transformation
\[
 X=\sqrt{s}\,X_{\rm raw}V_3\Sigma_3^{-1},\qquad
 Y_{j,:}=\sqrt{3}\,e_{\mathrm{class}(j)}\T,\qquad
 F_{\rm ls}=Y\T X(X\T X)^{-1},
\]
where $e_0,e_1,e_2$ are the three coordinate vectors. In exact arithmetic $X\T X/s=I$. The rows of $X,Y$ supply $x_j\T,y_j\T$.

Write $F_{\rm ls}=U\Sigma V\T$. In each of the three layers place $\Sigma^{1/3}$ in the leading $3\times3$ block and zero the other entries. Multiply the first factor on the right by $V\T$ and the last on the left by $U$. For each intermediate width $d$ in input order, draw a $d\times d$ matrix of independent standard normal entries, take its orthogonal factor $Q$ from QR decomposition and form
\[
 G=Q\diag\left(\exp\left(0.4\left(\frac{2j}{d-1}-1\right)\right)\right)_{j=0}^{d-1}Q\T .
\]
Replace the adjacent pair by $(G W_i,W_{i+1}G^{-1})$. This keeps the product fixed and allows nonzero balances. The pseudorandom generator is NumPy's PCG64. For a sample seed $s_0$, initialization and control perturbations start separate streams with seeds $s_0+1729$ and $s_0+827$, respectively, reset at each width.

\subsection{Exact stationary representatives and ranks}\label{app:exact-data}

Floating-point least squares and a product of three floating-point factors need not coincide exactly. To check the algebraic hypotheses without a numerical rank tolerance, interpret each stored entry of $X,Y,W_1,W_2,W_3$ as a dyadic rational. Recompute $F_{\rm ls}$ with rational arithmetic and form
\[
 \widehat W_3=F_{\rm ls}(W_2W_1)^{-1}.
\]
For all 35 initial tuples the exact inverse exists, and the largest entrywise change in the last factor is less than $3.1\times10^{-15}$. The rational normal equations imply $A_*\pi=0$ at the stationary representative with $\pi_j=1/s$. This step certifies hypotheses at explicit nearby states. All numerical integrations start at the original floating-point factorization.

We check ranks modulo the prime $1\,000\,003$ after verifying invertibility of all required denominators. A nonzero minor over this field certifies a nonzero rational minor. In each sample the $9\times s$ matrix of vectorized residual outer products has rank nine at the exact stationary product. Its product with $\mathbf1$ is zero, so the same rank holds on $E$.

The residual test can be replayed from aggregate moments. With row-major vectorization, put
\[
 t_j=\operatorname{vec}\!\left(\begin{bmatrix}x_j\\y_j\end{bmatrix}x_j\T\right),
 \quad T=\sum_j t_jt_j\T,\quad D_0=[-F_{\rm ls},I_3]\otimes I_3.
\]
Reshaping $\sum_j t_j$ gives the stacked matrices $X\T X,Y\T X$ needed to recompute $F_{\rm ls}$. The residual columns are $D_0 t_j$. The $9\times9$ Gram matrix $D_0TD_0\T$ has full rank modulo the prime on every sample, which certifies the required span. These aggregate moments and the exact initial factors fix the inputs to the check independently of floating-point libraries.

For each tuple form the nine gradient columns $g_j=Y_{H_j}$ for the matrix units $H_j$, and the 36 columns
\[
 D Y_{H_k}[g_j]-D Y_{H_j}[g_k],\qquad j<k.
\]
Use~\eqref{eq:grad} and the product rule directly. For the joint differential, if $G=[g_1,\ldots,g_9]$, then $J=G\T$ and
$\delta K=(\delta G)\T G+G\T(\delta G)$. The ranks in Table~\ref{tab:exact} hold for the original dyadic factors and for the stationary representatives. The upper bounds are respectively Lemma~\ref{lem:rank}, the product dimension, tangency to the balances at rank $R$, and the parameter count. Thus every rank shown is exact. Exact stationarity is asserted only at the stationary representatives.

A separate calculation over the prime field of order $65\,537$ gives the same ranks. We construct $J$ with Kronecker products and use~\eqref{eq:kernel} with $U=(W_2W_1)\T(W_2W_1)$ for the response. Along any affine parameter line all entries of $C,F,K$ and $J$ are polynomials of degree at most four. We therefore compute each directional derivative exactly by
\[
 P'(0)=\bigl[P(-2)-8P(-1)+8P(1)-P(2)\bigr]/12 .
\]
This identity follows by testing the five monomials of degree at most four. The second calculation uses finite-field elimination in FLINT.

\begin{table}[ht]
\centering
\caption{Exact ranks at the five initializations per width, both before and after the rational correction. The bracket column includes the nine original gradients.}
\label{tab:exact}
\begin{tabular}{@{}rrrrr@{}}
\toprule
$r$ & $DC$ & $DF$ & Gradients and first brackets & $D(C,F,K)$\\
\midrule
3 & 12 & 9 & 15 & 27 \\
4 & 16 & 9 & 17 & 33 \\
5 & 21 & 9 & 18 & 39 \\
6 & 27 & 9 & 18 & 45 \\
7 & 33 & 9 & 18 & 51 \\
8 & 39 & 9 & 18 & 57 \\
9 & 45 & 9 & 18 & 63 \\
\bottomrule
\end{tabular}
\end{table}

\subsection{Exact endpoint ranks for finite updates}\label{app:data-step}

We use the first $\lceil\ds/5\rceil$ matrix units in row-major order, as in Appendix~\ref{app:witness}. For $r>6$ we work with all $6r+9$ physical weight entries. We evaluate the control Jacobian for every prefix of the sequence at each original start and stationary representative in both prime fields of Appendix~\ref{app:exact-data}. The modular ranks at prefix length $j$ are $\min(5j,\ds)$ in all cases. Theorem~\ref{thm:step-rank} gives the matching real upper bounds, so these are exact real ranks. They are also attainable by arbitrarily small steps by the same polynomial rescaling as in Appendix~\ref{app:witness}.

For an independent calculation, at a single step with $H=ax\T$, put $u_L=a$, $u_i=W_{i+1}\T u_{i+1}$ for $i<L$, $v_1=x$, $v_i=W_{i-1}v_{i-1}$ for $i>1$. Then $W_i^+=W_i+u_iv_i\T$. To pull a covector with blocks $T_i$ back from the updated tuple, start at $s_0=0,t_{L+1}=0$ and compute
\[
 s_i=T_i v_i+W_i s_{i-1},\qquad t_i=T_i\T u_i+W_i\T t_{i+1}
\]
in increasing and decreasing order respectively. The old weight covector is $T_i+u_i s_{i-1}\T+t_{i+1}v_i\T$, and the control covectors are $s_L,t_1$. These identities follow by pairing the differential of $W_i^+$ with $T_i$. Iterating backwards from the coordinate covectors at the endpoint gives the same Jacobian as the direct recurrence, entry by entry.

These checks concern the existence of rank witnesses at the chosen starts. The matrix units are substitutions into a polynomial. No singular-value or effect-size bound for the resulting small finite steps follows from the modular ranks.

\subsection{Positive weights, endpoint correction and sensitivities}\label{nav:positive-weights-endpoint-correction-and-sensitivities}

In the floating-point calculation let $P$ be the computed least-squares target and set
\[
 R_0=\left[\operatorname{vec}((y_j-Px_j)x_j\T)\right]_{j=1}^s,\qquad
 U_0=\left(R_0\left(I-\frac{\mathbf1\mathbf1\T}{s}\right)\right)^\dagger ,
\]
with row-major vectorization and the Moore--Penrose inverse. The matrix $U_0$ maps nine control coordinates into zero-sum weight perturbations. The spectral condition number of $R_0$ lies between $8.62$ and $10.18$ across samples. The checks $\|R_0U_0-I\|_F<10^{-12}$ and $\|\mathbf1\T U_0\|_2<10^{-12}$ hold on each sample.

For each of six independent standard normal vectors $c_j\in\R^9$, rescale so that $s\|U_0c_j\|_\infty=0.55$. Each pair consists of the two weights $\pi+U_0c_j,\pi-U_0c_j$ in this order, each applied for $0.25$ time units, where $\pi=\mathbf1/s$. Use the same rule of opposite deviations for the last pair with an adjustable vector $z$ initialized at zero. The total time is $3.5$. All final schedules have strictly positive weights. In floating-point arithmetic the maximum of $\|s\overline u-\mathbf1\|_2$ is below $1.1\times 10^{-15}$, with $\overline u$ the time average of the weights.

Let $c$ concatenate the first six controls and denote the endpoint by $W(c,z)$. Write $G(W)=J_W^*$ in matrix coordinates. For each segment and each control variation we integrate the state and sensitivity together, using
\[
 \dot W=G(W)A_Wu,\qquad
 \delta\dot W=DG(W)[\delta W]A_Wu+
 G(W)\left(A_W\delta u-(J_W\delta W)\sum_j u_j x_jx_j\T\right),
\]
with the natural identification between matrices and their vectors. The initial state variation is zero. On the current segment $\delta u$ is the corresponding signed $U_0\delta c_j$ or $U_0\delta z$. The free variables in the sensitivity calculation are the actual rescaled control coordinates, so their differentials range over all 54 coordinates.

Let $T_c=\partial_c W$ and $T_z=\partial_z W$. The nine-dimensional Newton correction uses
\[
 z\leftarrow z-(J_W T_z)^{-1}\operatorname{vec}(F(W)-P).
\]
All runs used three updates before satisfying the stopping rule $\|F(W)-P\|_F<2\times10^{-13}$. Differentiation of the endpoint constraint gives
\[
 E_W=T_c-T_z(J_W T_z)^{-1}J_W T_c,\qquad E_K=DK_W E_W .
\]
We use complex-step differentiation with step $10^{-20}$ on the polynomial expressions for $C$ and $K$, keeping ordinary transposes. The two DOP853 integrations per sample and width have relative tolerances $10^{-10}$ and $3\times10^{-13}$, with absolute tolerances one hundredth as large. Calculations use double precision. We count singular values above $10^{-9}$.

Across all integrations, $\|J_W E_W\|_F<9.0\times10^{-17}$ and $\|DC(W) E_W\|_F<7.4\times10^{-13}$. For the state differentials $E_W$, the minimum $\sigma_q$ is above $3.7\times10^{-5}$ and the maximum $\sigma_{q+1}$ is below $2.5\times10^{-13}$.  These thresholds refer to the chosen coordinates and units.

\paragraph{Directional check.}
For sample zero, at every width, draw the same unit direction $v\in\R^{54}$ by normalizing a standard Gaussian draw with seed 612. Use the linearized correction $\delta z=-(J_W T_z)^{-1}J_W T_cv$. Reintegrate the state alone with RK45 at relative tolerance $3\times10^{-13}$ and absolute tolerance $3\times10^{-15}$, at both $(c,z)\pm10^{-5}(v,\delta z)$. The correction is linearized for these centered differences, with no further Newton solve. Reconstruct $K$ from the nine gradient evaluations. The relative discrepancies between the centered differences and $E_Wv,E_Kv$, normalized by the norms of the centered differences, are below $1.1\times10^{-6}$ and $2.3\times10^{-6}$ respectively. This tests one direction per width on one sample. It does not certify the numerical rank of the endpoint map.

\subsection{Two passes with matched exposure}\label{app:paired}

Use the original numerical starts and the exact binary64 input and target values from Appendix~\ref{sec:protocol}. Apply a permutation of the 136 examples from a fresh PCG64 generator initialized with the sample seed. Follow this list by its reversal. For $h=1/256$ let example $i$ have duration $h+u_i$ in the first pass and $h-u_i$ in the second. All durations are positive for $\|u\|_\infty<h$. We differentiate the endpoint in $u$ at zero. For the flow this means solving each singleton gradient flow for the indicated duration. For the steps it means a simultaneous Euler update with that learning rate.

Write $z=(U,V,W)$ for the tuple, $F(z)=WVU$, $g(z)=F(z)x$, $b=y-g(z)$ and $f(z)=Dg(z)^*b$ on one segment. Let $T$ be the endpoint differential and $B=DF\,T$. For finite steps the variation matrix $S$ is updated along with the old state by
\[
 z^+=z+hf(z),\qquad S^+=(I+hDf(z))S\pm f(z)e_i\T ,
\]
starting at $S=0$. At both primes $1{,}000{,}003$ and $65{,}537$, the final $T$ reaches $\ds$ and $B$ reaches nine. All denominators are powers of two. A nonzero minor modulo either prime proves the corresponding lower bound over the reals. The upper bound is the dimension of the fixed initial support space, since~\eqref{eq:support} prevents expansion of an incident span even at large steps.

An additional check concerns short durations. Denote the fields in the first pass by $f_i$. For either training rule the $i$th column of the differential is
\[
 T_i(h)=2h\sum_{j>i}\big(Df_j f_i-Df_i f_j\big)(z_0)+O(h^2).
\]
The zeroth-order terms cancel. Each intervening example occurs twice and contributes its bracket with $f_i$, while the two terms belonging to the repeated example cancel. For the flow the extra self-derivative terms in the individual Taylor expansions cancel as well. The displayed coefficient matrix has rank $D$ and its product derivative rank nine at both primes, attaining both flow bounds. Hence these flow ranks also hold for all sufficiently small positive $h$. For finite steps the nonzero endpoint minors at $1/256$ are polynomial in $h$, so their ranks persist except at finitely many $h$.

\paragraph{Certifying the real flow at the displayed duration.}
Rescale each segment to $t\in[0,1]$ and use
\[
 z'=hf(z),\qquad S'=hDf(z)S.
\]
At the end of the segment add $\pm f(z)e_i\T$ to $S$. This is differentiation with respect to the final time of an autonomous flow. We propagate either a selection of $D$ independent columns suggested by pivoted QR or, at width seven, all columns. A numerical integrator proposes degree-13 polynomials $p,Q$ for state and variation. With 96-bit ball arithmetic \citep{arb} we enclose the complete polynomial residuals $p'-hf(p)$ and $Q'-hDf(p)Q$ on the interval, including terms beyond degree 13. Call their norm bounds $a,c$. We use Euclidean norms on tuples, Frobenius norms on matrices and induced norms on derivatives.

Take a state tube of radius $\rho=2^{-20}$ around $p$. Let $M$ bound the largest factor norm there and put $G=\|x\|$. The product rule gives
\[
 \|Dg\|\le A=\sqrt3 M^2G,\qquad \|D^2 g\|\le B_2=2MG,\qquad \|D^3g\|\le 6G .
\]
For the second bound, the matrix of ordered cross terms between the three factors has zeros on its diagonal and ones elsewhere, hence operator norm two. For $M_b=\sup_t\|b(p(t))\|+A\rho$, the Jacobian of $f$ is the sum of $-Dg^*Dg$ and the contraction of $D^2g$ with $b$. Consequently
\[
 \lambda_{\max}(Df)\le\mu=B_2 M_b,\qquad
 \|Df\|\le L=A^2+\mu,\qquad \|D^2f\|\le J=3AB_2+6G M_b .
\]
For incoming state and derivative error bounds $e,v$, the differential inequality for the Euclidean norm and Gr\"onwall's inequality give
\[
 e_+=e^{h\mu}(e+a),\qquad
 v_+=e^{h\mu}\big(v+c+hJ e_+\sup_t\|Q(t)\|_F\big).
\]
At each step $e_+<\rho$ certifies the tube by a first-exit argument. For an included duration column add $Le_+$ to $v_+$ at the jump. The final product derivative error is at most $\sqrt3 M^2v+2Me\|\widehat T\|_F$ for the approximate endpoint derivative $\widehat T$.

\paragraph{From enclosures to exact ranks.}
For each proposed thin singular value decomposition, let $\delta<1$ bound both orthogonality defects in Frobenius norm and $\epsilon$ bound the decomposition residual plus the input error. Each ordered candidate singular value $d_i$ then gives the enclosure $[(1-\delta)d_i-\epsilon,(1+\delta)d_i+\epsilon]$, by the singular value bounds on the two outer factors and the additive perturbation bound. Positive lower endpoints certify the claimed ranks from below. The same calculation certifies that $[U,V\T]$ has maximal rank and $W$ is invertible at the endpoint. In particular $DC$ has rank $R$, since the first balance differential attains its maximal rank and varying $W$ alone spans the second balance. Conservation gives the matching upper bound $D$.

For both training rules, $B$ is onto. Thus $\ker B$ is tangent to the local level set of the unperturbed endpoint product, and $\rk(T|_{\ker B})=\rk T-9$. The flow spectrum at width seven in Figure~\ref{fig:geometry} uses the tighter of two DOP853 integrations (relative tolerances $10^{-10}$ and $2\times10^{-12}$, absolute tolerances one percent as large). Across the five samples, the smallest positive singular value exceeds $0.00449$ for flow. For $m=1,8,64$ the numerical minima are $3.20\times10^{-7}$, $3.55\times10^{-8}$ and $4.37\times10^{-9}$, respectively. For the separate $m=32$ comparison over all 35 starts reported in Section~\ref{sec:example}, the numerical coefficients $\beta_j$ use eight fourth-order Runge--Kutta subintervals per presentation, an SVD basis of $\ker T_\infty$, and a pseudoinverse with relative cutoff $10^{-10}$. For flow and $m=1$, a complex-step directional calculation using a separate implementation and RK45 for the flow gave relative errors below $2.3\times10^{-12}$ on the flow and $2.9\times10^{-15}$ on the steps.

\section{Additional checks at the digit initializations}\label{app:auxdata}

Section~\ref{sec:example} compares two passes of individual examples. Here we verify the assumptions of Appendix~\ref{sec:training} at the same initializations and study a different constraint under positive continuous mixtures. We require the endpoint product to return to the \emph{initial} product.

\paragraph{Data and initial conditions.}
We use the five stratified samples of 136 digit images and initial factorizations of Appendix~\ref{sec:protocol}, with baseline uniform example weights.

\paragraph{Verifying the starting conditions.}
For each numerical start we also construct an exactly stationary representative. We interpret the processed inputs, targets and first two factors as exact binary rationals and recompute the least-squares map. Each entry of the required last factor changes by less than $3.1\times10^{-15}$ (Appendix~\ref{app:exact-data}). All 35 representatives satisfy~\eqref{eq:state},~\eqref{eq:residual} and injectivity of $D(C,F,K)$ by exact arithmetic. The nine fields and 36 pairwise brackets span $D$ dimensions.

At every original start and stationary representative the endpoint ranks after $j$ steps, up to their maximum $\ds$, are $\min(5j,\ds)$. For $r=3$ these are $5,10,15,20,25,27$. The certificates in Appendix~\ref{app:data-step} allow arbitrarily small controls. At each stationary representative,~\eqref{eq:step-mixture} realizes these ranks within a family of positive mixtures. The length bound applies only to rank-one effective controls. Unrestricted mixtures can supply more directions per step.

\paragraph{Returning to the starting predictor.}
We use the original numerical starts. Each segment pair applies a deviation from uniform followed by its negative for the same duration. The average weight of every example is therefore fixed by construction. Each pair is parameterized by nine scalars (Appendix~\ref{sec:protocol}), so six pairs supply $54$ free scalar controls. A seventh pair has nine controls adjusted by Newton iteration to restore the nine product entries. Each segment lasts $0.25$ time units. The smallest example weight is $45\%$ of uniform, up to rounding.

Let $E_W$ be the differential of the endpoint in the first six pairs, including the implicit adjustment of the last pair. The differential of the full response is $E_K=DK\,E_W$. Both come from the variational equations without projecting onto a predicted tangent space.

\paragraph{Flow results.}
Both $\rk E_W$ and $\rk E_K$ equal $q(3,r)$ on all five samples at both integration tolerances ($10^{-10}$ and $3\times10^{-13}$, see Appendix~\ref{sec:protocol}), using a $10^{-9}$ singular value cutoff. Across the 70 integrations the product mismatch from the least-squares target was below $2.12\times10^{-15}$ in Frobenius norm. The joint balance drift was below $1.21\times10^{-14}$. For $E_K$, the last singular value counted was always above $7.9\times10^{-7}$ and the next always below $9.5\times10^{-13}$. A separate directional check on the first sample at all seven widths gave relative errors below $2.3\times10^{-6}$ (Appendix~\ref{sec:protocol}).

\paragraph{Effect size.}
The relative changes in $K$ ranged from about $1.35\times10^{-6}$ to $1.04\times10^{-5}$. The singular values resolve the dimension of the derivative. Even with every predicted direction visible, a particular schedule can leave the response nearly unchanged. This comparison concerns continuous mixtures. It does not measure generalization performance.

\section{Enclosing the accumulated balance derivative}\label{app:refine-cert}

The two-pass certificate in Appendix~\ref{app:paired} establishes the rank of the exact flow. To test Theorem~\ref{thm:refine}, we also enclose $D_u\mathcal Q$. A fourth-order Runge--Kutta integration and pivoted QR suggest $\ds$ columns of the derivative of $u\mapsto(W_\infty(u),\mathcal Q(u))$ at zero. Only the validated computation below determines their independence. We keep both copies of off-diagonal balance entries and use the original weight coordinates, including at overwide layers. These choices preserve rank.

Use the state and variation polynomials $p,Q$ of Appendix~\ref{app:paired} on one time-rescaled segment. In this computation use 112-bit ball arithmetic, and use the same residual and tube bounds as for the flow. Denote the uniform state and variation errors up to the end of the segment, before the final-time derivative jump, by $e_+,v_+$. Let $a,c$ bound the two full polynomial defects, $L_f$ bound $\|Df\|$ and $J_f$ bound $\|D^2f\|$. On the entire segment we then have
\[
 \|p'-hf(w)\|\le \epsilon=a+hL_f e_+,\qquad
 \|Q'-hDf(w)S\|_F\le \nu=c+h\big(L_f v_++J_f e_+\sup\|Q\|_F\big),
\]
where $w$ and $S$ denote the true state and variation propagated to the given time. Take $b,d$ bounding $\|p'\|,\|Q'\|_F$. Integrate $DC(p')Q'$ with coefficient moments $\int_0^1 x^{i+j}\,\dd x=1/(i+j+1)$. Since the bilinear product for $C$ has norm at most 2, the propagated contribution has error at most $4(\epsilon d+(b+\epsilon)\nu)$.

At the varied presentation add, in its duration column and with the appropriate sign,
\[
 \frac1h\left(\int_0^1 C(p'(x))\,\dd x+C(p'(1))\right).
\]
These two terms differentiate the prefactor and the upper integration limit in~\eqref{eq:accum}. Their error together is bounded by $4\epsilon(2b+\epsilon)/h$. Variations from earlier presentations are already included in $Q$. Sum the drift-derivative errors and combine the result in quadrature with the final error in $T_\infty$. The singular-value enclosure of Appendix~\ref{app:paired} gives a positive lower bound for each of the 35 proposed sets of columns. The smallest lower bound exceeds $3.39\times10^{-9}$. It concerns the selected columns, not the size of a coefficient $\beta_j$.

For the data conditions in Appendix~\ref{app:data-conditions} use the first 24 examples of each fixed list. The 276 bracket columns have rank $D$ modulo $1{,}000{,}003$ at all 35 starts. Below saturation the $A_{ij}$ have rank $D'$. At saturation they have rank $D'-1$ and the missing trace can be supplied by one derivative along the level. In the initial frame of Appendix~\ref{app:parity}, with the covector held fixed,
\[
 \lambda_0(D A_{ij} f_i)=4 q(G_i,G_j)
\]
on the first balance block, with $\lambda_0$, $q$ and $\{A,B\}=AB+BA$ as in Appendix~\ref{app:parity}, and $\dot D_{j;i}$ the derivative of $D(G_j)$ along $f_i$. Indeed $DQ_j f_i$ on that block is $M(\{X(G_i),D(G_j)\}+\dot D_{j;i})M\T$, with $\dot D_{j;i}$ block diagonal and traceless. The middle matrix is identically traceless. Differentiating the two outer matrices gives the displayed trace since $\{X(G_i),D(G_i)\}=0$. The first pair has nonzero residue in every saturated case. This derivative belongs to the span of values on each relative patch. The fixed-data genericity claims follow by the same polynomial-minor argument as in Appendix~\ref{app:order}.

\section{Short durations and the effect of reversal}\label{app:parity}

The limit in Theorem~\ref{thm:refine} holds at fixed durations. We now let the common duration $h$ tend to zero, uniformly over finite $m$. This analysis concerns the derivative in the \emph{absolute} time changes $u_i$. Using relative changes $u_i/h$ adds one power of $h$ to every order. Write $\delta=1/m$.

\subsection{Two leading derivatives}\label{nav:two-leading-derivatives}
For arbitrary permutations in the two passes let $I_i$ be the list strictly between the two occurrences of example $i$, with multiplicities. Evaluate the following columns at the common starting tuple.
\begin{align}
 L_i^{(1)}&=\sum_{j\in I_i}(Df_j f_i-Df_i f_j),&
 L_i^{(2)}&=-DQ_i f_i+\sum_{j\in I_i}(DQ_j f_i-2DQ_i f_j).\label{eq:two-leads}
\end{align}
If $T_m=D_u W_m(0)$, then
\begin{equation}\label{eq:leading-derivatives}
 T_m=h L^{(1)}+O(h^2),\qquad
 m\,DC(W_m(0))T_m=h^2L^{(2)}+O(h^3).
\end{equation}
The first identity follows by differentiating the composition of~\eqref{eq:macro}. In the second calculation, the contribution of slot $a$ of duration $t_a$ to the rescaled balance change through total degree three is
\[
 t_a^2\left(Q_a+\sum_{b<a}t_b DQ_a f_b+\tfrac12(1-\delta)t_a DQ_a f_a\right).
\]
Subscripts on fields here refer to the examples in the indicated slots. The derivatives of the two self-duration terms cancel. Differentiating the two prefactors gives $-2DQ_i(f_i+\sum_{j\in I_i}f_j)$, in units of $h^2$. Differentiating the incoming states gives $DQ_i f_i+\sum_{j\in I_i}DQ_j f_i$. This proves the formula. In particular neither leading derivative depends on $m$.

\subsection{The missing linear functional}\label{nav:the-missing-linear-functional}
Fix one saturated interface. Use $M_0$ for the initial incident stack, $S_0$ for any left inverse of $M_0$, and write $M=M_0 Z$. Initially $Z=I$. With $J_0,X,D(G)$ as in Theorem~\ref{thm:shift}, a microstep multiplies $Z$ on the right by $I+\Delta X(G)$. The exact rescaled balance change in this frame is
\begin{equation}\label{eq:frame-drift}
 m(ZJ_0Z\T-J_0)=m\sum_a\Delta_a^2 Z_{a-}D(G_a)Z_{a-}\T ,
\end{equation}
where here $a$ ranges over microsteps. Each $D(G)$ and each of its first variations is traceless. Multiplying a block diagonal matrix by an off-diagonal one also gives trace zero. Consequently
\[
 \lambda_0(P)=\tr(S_0 P S_0\T)
\]
annihilates the rows of $L^{(2)}$ at this interface, in the sense that its contraction with each projected column vanishes. It is nonzero on the reduced balance space. This missing direction is present even at equality of the hidden width and the sum of its neighbors, where there are no excess plane coordinates.

The argument supplies an upper bound, not an exact count for every architecture. For example the possible products on either side of a deeper interface can restrict $G$ to a proper subspace. If the column ranges of the incident velocities there lie in a common space $E$ at the start, the compression of every $DQ_i f_j$ to $E^\perp\times E^\perp$ vanishes, by differentiating a quadratic product. Additional dependencies may therefore arise.

\subsection{Reflection of the centered prefix}\label{nav:reflection-of-the-centered-prefix}
Write $z_i=u_i/h$ and denote the relative duration of slot $a$ by $\tau_a=1\pm z_i$. Use $G_a$ at the initial tuple and set
\[
 P_a=\sum_{b<a}\tau_b G_b,\qquad T=\sum_b\tau_b G_b=2\sum_iG_i,\qquad
 q(P,G)=\tr(PP\T GG\T)-\tr(P\T P G\T G).
\]
Here $a,b$ index whole presentations. The form $q$ is symmetric in its arguments and satisfies $q(P+sG,G)=q(P,G)$ by cyclic invariance of trace.

To order two in $h$, the block diagonal of $Z_{a-}\T Z_{a-}$ in~\eqref{eq:frame-drift} is
\[
 I+2h^2 X(P)^2-\sum_{b<a}\Delta_b^2 X(G_b)^2 ,
\]
where in this line $hP=\sum_{b<a}\Delta_bG_b$ sums the actual microstep prefix with controls evaluated at the start. First variations of the controls enter only the off-diagonal blocks at this order. Taking the trace of~\eqref{eq:frame-drift}, increments from the same presentation drop out by the shift identity for $q$. The coefficient of $h^4$ is
\begin{equation}\label{eq:prefix-four}
 2\sum_a\tau_a^2 q(P_a,G_a)
 -\delta\sum_{b<a}\tau_a^2\tau_b^2 q(G_b,G_a),
\end{equation}
now in whole presentations. There are no terms of smaller degree.

A scalar entry may vary while giving no new independent direction. To remove such a dependence use the linear row
\[
 \lambda_h(P)=\tr\big((I-hX(T))S_0 P S_0\T\big).
\]
Its degree-four expression replaces $2q(P_a,G_a)$ in~\eqref{eq:prefix-four} by
$2q(P_a-T/2,G_a)-q(T,G_a)/2$. Indeed the linear metric correction subtracts
$\tr(X(T)\{X(P_a),D(G_a)\})$, with $\{A,B\}=AB+BA$. If the second pass reverses the first, reflecting the word and sending $z$ to $-z$ changes $P_a-T/2$ to its negative up to a multiple of $G_a$. The pair sum is invariant by symmetry of $q$. The degree-four expression is therefore even in $z$. Its derivative at zero vanishes. Since $\partial_u=h^{-1}\partial_z$, we obtain
\begin{equation}\label{eq:late-trace}
 m\,\lambda_h(D_u C)=O(h^4)
\end{equation}
on this block, with no stationarity assumption. A cubic derivative of the uncentered trace can be a combination of preceding rows.

\subsection{A uniform leading-rank test in the number of microsteps}\label{nav:a-uniform-leading-rank-test-in-the-number-of-microsteps}

For a reversed second pass, restrict~\eqref{eq:late-trace} to
$\mathcal Z=\ker L^{(1)}\cap\ker L^{(2)}$. We show its degree-four coefficient on this kernel is $c_0+\delta^2 c_2$. To prove the assertion consider the scalar
\[
 b(W,h,z,\delta)=\delta^{-1}\tr\left(B_0^{-1}(ZJ_0Z\T-J_0)B_0\mT\right),
 \qquad B_0=(I+Z)/2,
\]
where $W$ denotes the starting tuple and $Z$ is the final relative matrix. The binomial argument in Appendix~\ref{app:epochs} bounds the degree in $\delta$ of the coefficient of $h^j$ in $Z$ by $j-1$ for $j>0$. The bound persists under formal inversion about the identity. Since the unscaled numerator vanishes at $\delta=0$, the coefficient in $b$ has degree at most $j-2$ for $j\ge2$.

This scalar begins at degree four and the derivative of that coefficient in $z$ vanishes at zero. To see the latter, the metric $B_0\mT B_0^{-1}$ begins with $I-hX(T)$. The only new term at degree four pairs its second-order term with $\sum\tau_a^2 D(G_a)$. The block diagonal of the second-order coefficient of $Z+Z\T$ equals
$X(T)^2-\delta\sum\tau_a^2 X(G_a)^2$. Its derivative at zero vanishes, as does that of the balance term. Thus the previous reflection argument applies.

If $W'$ is the endpoint, formal reversal gives
\[
 b(W,h,z,\delta)=b(W',-h,-z,-\delta).
\]
Indeed a slot with both negative duration and formally negated microstep count has the original microstep map raised to the negative power. The binomial expansion gives the inverse series. Reversal of the whole word replaces $Z$ by $Z^{-1}$. Since $B_0(Z^{-1})=Z^{-1}B_0(Z)$, the trace before division changes sign. Only the power series identity is used here. Now $W'=W+2h\sum_i f_i(W)+O(h^2)$, with no $z$ dependence in degree one. The degree-four derivative vanishes identically at every nearby start. Differentiating the reversal identity at $z=0$ therefore makes the degree-five derivative even in $\delta$. Its polynomial degree is at most three, leaving only degrees zero and two.

On $\mathcal Z$, $\partial_z Z=O(h^3)$ and $\partial_z(ZJ_0Z\T)=O(\delta h^4)$ by~\eqref{eq:leading-derivatives}. The cubic coefficient $A$ of $\partial_z Z$ satisfies $AJ_0+J_0 A\T=0$, so its diagonal blocks are skew. Its metric variation therefore has zero contraction with the leading block diagonal balance change. The metric difference of order two against the derivative of that change contributes only in degree six or higher. Thus the degree-five derivative of $b$ agrees on $\mathcal Z$ with the derivative computed with the linear row $\lambda_h$ at that degree. Dividing by $h$ proves the claim.

\subsection{Exact lower bounds at the digit starts}\label{app:order-exact}
We used the five numerical starts at each width, their exactly stationary representatives from Appendix~\ref{app:exact-data}, and the numerical starts with the last factor halved. These 105 cases use the same measured inputs and labels. All rank lower bounds below are certified modulo $1{,}000{,}003$ on rational inputs. The necessary inverses are nonsingular in that field.
\begin{itemize}
\item At widths 3--5, the stack of $L^{(1)},L^{(2)}$ has rank $\ds$ in all 45 cases. At widths 6--9 the two arrays have ranks 18 and 26, respectively, and joint rank 44 in all 60 cases. In each case the product derivative applied to $L^{(1)}$ has rank nine.
\item In every saturated case, restricting $c_0,c_2$ to four tested combinations in the modular common kernel gives rank two. The preceding stack attains its proven upper bound in the finite field, so its pivot denominators can be chosen to be units. Equivalently, appending both coefficient rows increases its rank by two over the rationals. This proves that $c_0+\delta^2c_2$ is nonzero on the common kernel for all $\delta\in[0,1]$.
\item Exchanging the first two entries of the reversed list, exchanging positions 69 and 70, or taking the permutation given by PCG64 seed 888 yields joint rank 45 after adding the centered cubic row in every saturated case. That row is independent of $\delta$ since the derivative of the symmetric pair sum in~\eqref{eq:prefix-four} vanishes for matched exposure. Exchanging the last two entries fails the cubic test at all 20 stationary starts. Repeating the first permutation at a stationary start gives joint leading rank just nine. Indeed $\sum f_i=0$ and $I_i$ contains every other example once. Then $L_i^{(1)}=(\sum Df_j)f_i$ and $L_i^{(2)}=(\sum DQ_j)f_i$.
\end{itemize}

For the degree-five calculation it suffices to use $G_a+hDG_a[\sum_{b<a}\alpha_b f_b]$, with $\alpha_b=\Delta_b/h$ and microstep indices, in the fourth-order trace calculation. Products of three off-diagonal factors have zero trace against the diagonal drift. The metric correction uses the off-diagonal part of the second-order prefix, also determined by these first variations. The implementation interpolates at $m=1,2,3,4$ and checks $m=5$. A separate implementation propagates the actual dual Taylor coefficients of Euler updates through degree five for 18 combinations of start, ordering and count. This check uses arbitrary duration directions, including directions outside $\mathcal Z$.

To pass from ranks to singular-value orders, choose $D$ independent horizontal covectors and $D'$ balance rows at the endpoint. At saturation take $D'-1$ of these modulo $\lambda_0$ and use $\lambda_h$ for the last. These coordinates stay uniformly conditioned for small $h$. Divide the respective rows by $h$, $\delta h^2$, and, when present, $\delta h^4$ for reversal or $\delta h^3$ for the successful exchanges. The limiting matrix has full row rank uniformly in $\delta$ by the tests above. A bounded right inverse and a bounded norm give matching lower and upper singular-value bounds. A fixed product removes nine of the leading rows by choosing independent product entries among the horizontal coordinates. The same split restricts the remaining derivative to their kernel.

\subsection{Why the delay can disappear in the observations}\label{app:observable-scale}
In reduced coordinates at the saturated first layer, $\lambda_0(P)=\tr((M_0M_0\T)^{-1}P)$. Its value on a rotation variation $[\Omega,C_1]$ vanishes for every skew $\Omega$ exactly when $C_1$ commutes with $M_0M_0\T$. This is equivalent to commutation of $W_1W_1\T$ and $W_2\T W_2$. At full stack rank their images intersect only in zero. Commuting symmetric matrices with trivially intersecting images have orthogonal images, which would give $W_2 W_1=0$. This is impossible for the invertible products here. Thus the single missing balance functional does not annihilate all rotation directions.

At generic simple balance spectra, the infinitesimal rotations in the reduced network are independent through $DC$. The shift, when present, changes the traces as well. The observable maps of Theorem~\ref{thm:observed} consequently inject the horizontal block. In the balance target the hyperplane supplied by the second block plus the rotations spans the full space. Passing to the observation therefore gives all additional observable directions at order $h^2/m$. Explicitly, the observation differential modulo its image of $\ker DC$ factors through $DC$, with kernel the balance images of the observationally invisible directions. These spaces have locally constant ranks. In smoothly chosen bases the projected leading rows are thus the projection of $L^{(2)}$ to this quotient. At the measured starts the stack of $L^{(1)}$ with the derivatives of the first $r_i$ power traces on $L^{(2)}$ at each hidden layer reaches $\ds-d_{\rm rot}$. This certifies both simple active spectra and full projected rank modulo rotations. The delayed weight singular value and the scalar shift detected only after two future steps describe distinct effects.

For Figure~\ref{fig:reorder} the first pass is fixed and the second uses the permutations of the first list generated using NumPy PCG64 seeds 0 through 31. For each order separately, restrict the weight derivative and the derivative of $K$ to the nullspace of that order's own product derivative. Take the last positive singular value at the respective predicted rank. The point for each width and sample uses the two coordinatewise medians across the 32 ratios to reversal. The pooled ratios reported in the text use all individual comparisons. Their interquartile ranges for the weight sensitivity are $[1.649,2.565]$ at saturation and $[0.719,0.901]$ below it. These order comparisons use floating-point arithmetic.

\section{Reproducing the exact finite checks}\label{app:checks}
The proofs in this paper are independent of the finite checks here. We construct exact Lie rank witnesses on a grid of architectures, check algebraic identities in the induction and count the laws of networks with weight decay, ReLU units and trained biases. All these calculations use integer or finite-field arithmetic.

\subsection{A finite Lie rank certificate}\label{app:taylor}
The range of widths and depths is the one used for the linear Lie rank tests
by \citet[Appendix~J]{mgp}. For each depth $L=2,\ldots,5$ take every
profile in $\{2,3,4,5,6\}^{L+1}$. Reversing the profile and transposing each
factor is a Euclidean isometry carrying $F$ to $F\T$, relabeling the controls
and reversing and negating the balances. Thus one representative of each
reversal pair suffices.

For an initial point $\theta_0$ and a matrix polynomial $H(t)$, compute formal
Taylor series for
\begin{equation}\label{eq:taylor}
 \dot\theta=Y_{H(t)}(\theta),\qquad
 \dot z=-D Y_{H(t)}(\theta)\T z,\qquad
 A(t)z_0=DF(\theta(t))\,z(t),\qquad z(0)=z_0 .
\end{equation}
Here $\theta(0)=\theta_0$ and $z_0$ ranges over the parameter space, identified
with its dual. The matrix $A(t)$ has one row per product entry and one column
per parameter. For any time-dependent field $T$ the pairing obeys
\[
 \frac{\dd}{\dd t}\langle T(t,\theta(t)),z(t)\rangle
 =\big\langle \partial_t T+[Y_{H(t)},T],z(t)\big\rangle .
\]
Apply this recursively starting with $T=Y_{E_{ab}}$.
Each row of each Taylor coefficient of $A$ belongs, after transpose, to
$\LL(\theta_0)$, because the time derivatives of the control remain linear
combinations of constant controls. Coefficients from multiple paths can be
stacked when they have the same $\theta_0$.

\paragraph{Series recursion.}
Write $z(t)=Z_*(t)z_0$ with $Z_*(0)=I_N$ and let $[t^k]$ denote coefficient
extraction. At step $k$ compute
\begin{align*}
 [t^k]A &= [t^k]\bigl(DF(\theta)Z_*\bigr),\\
 (k+1)[t^{k+1}]\theta &= [t^k]Y_{H(t)}(\theta),\\
 (k+1)[t^{k+1}]Z_* &= -[t^k]\bigl(DY_{H(t)}(\theta)\T Z_*\bigr).
\end{align*}
The right sides use only terms through order $k$. In one implementation
the pair $(\theta,Z_*)$ passes through matrix products by the first variation
rule $\delta(AB)=\delta A\, B+A\,\delta B$. The adjoint equation can use
this same rule with a minus sign because the Jacobian of a constant-control
gradient is symmetric.

We compute modulo the prime $1009$. Initial weights and control
coefficients are residues lifted to integers. The Taylor recursion divides
only by positive integers up to the computed order, all below $1009$.
A nonzero minor modulo $1009$ therefore witnesses a nonzero rational minor
and hence the same lower bound over $\R$.
We also check that $DC$ has rank $R$ modulo $1009$ and annihilates the certified directions. Every representative attains $N-R$ (Table~\ref{tab:grid}).

\begin{table}[ht]
\centering
\caption{Exact Lie rank witnesses for all width profiles with entries from two to six. Each representative reaches the predicted rank.}
\label{tab:grid}
\begin{tabular}{@{}rrrrr@{}}
\toprule
Depth & All profiles & Representatives & Two paths & Highest order\\
\midrule
2 & 125 & 75 & 0 & 2\\
3 & 625 & 325 & 0 & 6\\
4 & 3\,125 & 1\,625 & 2 & 10\\
5 & 15\,625 & 7\,875 & 91 & 15\\
\midrule
Total & 19\,500 & 9\,900 & 93 & 15\\
\bottomrule
\end{tabular}
\end{table}
The fourth column counts representatives using a second control polynomial under the stopping rule below. The last column gives the maximum Taylor order reached, including the first path when two are used.

\paragraph{Deterministic reconstruction.}
For each representative, start at $u=141$.
Before each entry update $u\leftarrow48271u\bmod 2147483647$ and use
$u\bmod 1009$. Fill the layers in input order, then the control coefficient
matrices in increasing Taylor order, all in row-major order.
The first path has order cap
$\min(48,\max(5,3+\lfloor D/(n_0 n_L-1)\rfloor))$.
Stop as soon as both ranks are attained. If needed, restart at the same weights
and continue the number stream for a second path with the same cap.
All cases succeed with this seed.
A separate reconstruction uses partial products over contiguous layers and full Hessians, and checks ranks by finite-field elimination with FLINT.

\subsection{Algebra and dimension checks}\label{app:algebra}
We multiply block matrices as sums of noncommuting words with transpose and the stated inverse relations.
These checks cover the velocities in Appendix~\ref{app:blocks}, the derivatives
of~\eqref{eq:constraints} and~\eqref{eq:q}, the leading commutator
in Appendix~\ref{sec:word}, and the four-dimensional Killing form and determinant
identities with a symbolic skew matrix. We also check the dimension
polynomials and evaluate the induction count for every profile of depths
two through four and widths two through thirteen, a total of
$12^3+12^4+12^5=271\,296$ profiles. This last sweep checks only the dimension formulas.

\subsection{Weight decay and ReLU networks}\label{app:beyond-checks}
We counted the laws in Section~\ref{sec:beyond} at random weights by exact ranks modulo $1000003$. For flow the rank is that of the example fields and their brackets, which we obtain by closing them under brackets or by transporting the fields along a curve with random controls. For steps it is the rank of the endpoint map at random controls. With weight decay both ranks come from the equations that contain the decay. The counts agree with Theorems~\ref{thm:decay}--\ref{thm:bias} and Proposition~\ref{prop:local-rule} in all tested cases. For deeper ReLU networks we use inputs of dimension two, because all sets of active units can then be enumerated. With biases we use the sets that occur for large inputs. The same program gives the numbers for the examples in Appendix~\ref{app:relu-depth} at the weights stated there and for linear chains with one or two scalar ends. In further tests of linear chains with biases, the list in Theorem~\ref{thm:bias} was also complete when the input or a hidden layer was scalar. We have not proved this.

\subsection{Scope of the formal proof}\label{app:formal}
Lean~4 verifies the maximum rank formula for $DC$ at every width profile and the gradient-flow classification for $C^1$ laws at equal widths. For arbitrary rectangular profiles it verifies the implication from one tuple of Lie rank at least $N-R$ to the classification of $C^1$ laws near every regular point. For gradient flow with pairwise distinct decay coefficients at equal widths of at least two, it verifies that every $C^1$ law is locally constant. For one ReLU layer with inputs of dimension at least two, it verifies that every continuous law of finite steps is locally constant, with and without weight decay. From Section~\ref{sec:symmetry} it verifies Proposition~\ref{prop:angular}, Theorem~\ref{thm:criterion}, Proposition~\ref{prop:second}, Theorem~\ref{thm:transformer} and Theorem~\ref{thm:gains} for all continuous laws. This includes the formulas for the networks and for the conserved quantities, the counts, and the properties of the five activation functions that the proof uses. In Corollary~\ref{cor:one-point} it verifies the second item. For the first and the third item it verifies the completeness near $\theta$ and near $(\theta,0)$ for all $\theta$ outside the zeros of some nonzero analytic function. It does not verify the lists near states with nonzero momentum or the explicit descriptions of the exceptional weights and states. For linear networks of common width $n$ with $L-1\le n(n+1)/2$ it verifies that every continuous law of gradient steps and of Nesterov momentum is constant on every open convex set in its domain. It also verifies the lists for a single attention layer with several heads in Appendix~\ref{app:transformer}.

All other results are proved only in the paper. These include the general rectangular construction, the extension of the flow classifications of linear chains to continuous laws, the finite steps of linear chains with other profiles, the necessity of the bound on $L$ in Proposition~\ref{prop:equal}, momentum in linear chains of general widths, transformers on tokens, the flow of a ReLU layer, decay coefficients that agree in some layers and the results for deeper ReLU networks and for biases. Table~\ref{tab:certified} rests on ball arithmetic and not on Lean.

\newcommand{\paperjump}[3]{%
  \bookmark[level=#1,dest=\getrefbykeydefault{#2}{anchor}{Doc-Start}]{#3}}
\paperjump{0}{intro}{Introduction}
\paperjump{0}{sec:main}{Two complete lists of local laws}
\paperjump{1}{sec:tests}{Testing with individual examples}
\paperjump{1}{sec:one}{The boundary at width one}
\paperjump{0}{sec:mechanism}{How the two classifications arise}
\paperjump{1}{nav:the-two-rank-problems}{The two rank problems}
\paperjump{1}{nav:directions-along-a-balance-level}{Directions along a balance level}
\paperjump{1}{sec:generate}{How rotations generate the missing directions}
\paperjump{1}{sec:compression}{The invariant subspaces and exact compression}
\paperjump{1}{sec:drift-main}{From quadratic changes to full rank}
\paperjump{0}{sec:beyond}{Weight decay and ReLU networks}
\paperjump{0}{sec:symmetry}{Momentum and other architectures}
\paperjump{1}{sec:halves}{Two kinds of symmetry}
\paperjump{1}{sec:criterion}{One count for every rule}
\paperjump{1}{sec:momentum-linear}{Deep linear networks with momentum}
\paperjump{1}{sec:transformer}{Transformers}
\paperjump{0}{sec:order}{Conservation from sample order}
\paperjump{0}{sec:refine}{How fast the extra directions disappear}
\paperjump{0}{sec:observe}{What future predictions can reveal}
\paperjump{1}{sec:observe-three}{A complete count for three factors}
\paperjump{0}{sec:example}{Two passes over handwritten digits}
\paperjump{0}{sec:prior}{Related work}
\paperjump{0}{sec:conclusion}{Conclusion}
\paperjump{0}{sec:impact}{Impact Statement}
\paperjump{0}{sec:disclosure}{AI Disclosure Statement}
\paperjump{0}{nav:bibliography}{References}
\paperjump{0}{sec:rank}{From Lie rank to continuous laws}
\paperjump{1}{nav:from-generic-motion-to-continuous-laws}{From generic motion to continuous laws}
\paperjump{1}{sec:overview}{Rectangular chains by induction}
\paperjump{0}{sec:reduction}{The induction on depth}
\paperjump{1}{sec:shorter}{The shorter chain and a square insertion}
\paperjump{1}{sec:frame}{Frame equations and the vertical algebra}
\paperjump{0}{sec:network}{Realizing the rotations in a rectangular network}
\paperjump{1}{sec:narrow}{The first hidden layer is no wider than the input}
\paperjump{1}{sec:wide}{The first hidden layer is wider than the input}
\paperjump{0}{sec:transport}{Transport and a singular parameter}
\paperjump{1}{sec:rational}{Finite elimination and transport}
\paperjump{1}{sec:pole}{A pair of simple rotations at the pole}
\paperjump{0}{sec:projections}{Why each projection is full}
\paperjump{1}{sec:continuation}{Continuation along a regular path}
\paperjump{1}{sec:hidden}{Sign changes at the first hidden vertex}
\paperjump{1}{sec:signs}{Coordinate rotations and the exceptional dimension four}
\paperjump{0}{sec:separate}{Separating the two frame actions}
\paperjump{1}{sec:quotient}{A test for a common quotient}
\paperjump{1}{sec:nonabelian}{The nonabelian cases}
\paperjump{1}{sec:two}{Two one-dimensional rotation algebras}
\paperjump{0}{sec:copies}{Independent rotations for additional pairs}
\paperjump{1}{sec:metric}{A definite form for one copy}
\paperjump{1}{sec:word}{One bracket distinguishes the copies}
\paperjump{1}{sec:parameters}{Choosing the small positive parameters}
\paperjump{0}{app:blocks}{Block multiplication for the widening step}
\paperjump{0}{app:drift}{Proof of the span of the balance changes}
\paperjump{1}{app:jet}{One connected set of witnesses suffices}
\paperjump{1}{app:shorter-drift}{The shorter profile and its balance level}
\paperjump{1}{app:drift-square}{Square insertion and an extra scalar}
\paperjump{1}{app:drift-level}{Widening on the regular part of one level}
\paperjump{1}{app:drift-expansion}{The limit of the physical drift}
\paperjump{1}{app:forms}{Independence of the column functionals}
\paperjump{1}{app:drift-elimination}{Eliminating linear relations among the limiting drifts}
\paperjump{0}{app:scalar-end}{One scalar end}
\paperjump{1}{app:scalar-flow}{Generic motion}
\paperjump{1}{app:scalar-drift}{Changes of the balances}
\paperjump{0}{sec:steps}{Proofs for simultaneous gradient steps}
\paperjump{1}{nav:rank-of-the-endpoint-map}{Rank of the endpoint map}
\paperjump{1}{sec:step-laws}{Continuous laws at all starts}
\paperjump{1}{sec:six}{Six updates for three square factors}
\paperjump{0}{app:step-proofs}{Finite updates in two and three factors}
\paperjump{1}{app:pair-drift}{A direct calculation of the drift span for two factors}
\paperjump{1}{app:block-width}{The smallest width preserving future products}
\paperjump{1}{app:witness}{Explicit minors for the sharp three-factor example}
\paperjump{0}{app:beyond}{Proofs for weight decay and ReLU networks}
\paperjump{1}{app:remove-decay}{Removing the decay}
\paperjump{1}{app:unequal-decay}{Different coefficients on the two sides of a layer}
\paperjump{1}{app:relu}{A ReLU layer}
\paperjump{1}{app:relu-depth}{ReLU networks of any depth}
\paperjump{1}{app:wide}{Wide random networks}
\paperjump{1}{app:narrow}{Narrow random networks}
\paperjump{1}{app:relu-passes}{Two passes with ReLU networks}
\paperjump{1}{app:bias}{Trained biases}
\paperjump{0}{app:symmetry}{Proofs for momentum and other architectures}
\paperjump{1}{app:free}{Undoing the free motion}
\paperjump{1}{app:criterion}{One rank and every rule}
\paperjump{1}{app:equal}{Equal widths}
\paperjump{1}{app:attention}{Pairs of factors, heads and hidden units}
\paperjump{1}{app:transformer}{Transformers}
\paperjump{1}{app:gains}{Trained gains}
\paperjump{1}{app:certified}{Certified lists}
\paperjump{1}{app:lm-training}{Conserved quantities in the training of a language model}
\paperjump{1}{app:momentum}{Heavy ball in deep linear networks}
\paperjump{1}{app:nesterov}{Nesterov momentum in deep linear networks}
\paperjump{0}{app:order}{Order invariance on a fixed sample}
\paperjump{1}{app:data-conditions}{Two rank conditions}
\paperjump{1}{nav:proof-of-theorem-getrefnumber-thm-order}{Proof of Theorem \getrefnumber{thm:order}}
\paperjump{1}{app:sensitivity}{Sharp orders for a fixed statistic}
\paperjump{0}{app:refine}{Refining each presentation into shorter steps}
\paperjump{1}{nav:proof-of-theorem-getrefnumber-thm-refine}{Proof of Theorem \getrefnumber{thm:refine}}
\paperjump{1}{app:volume}{Volume at fixed schedule scale}
\paperjump{0}{app:epochs}{One sequence of complete epochs}
\paperjump{1}{nav:column-operations-on-separate-words}{Column operations on separate words}
\paperjump{1}{nav:realizing-the-columns-along-a-single-trajectory}{Realizing the columns along a single trajectory}
\paperjump{1}{nav:uniformity-over-the-microstep-count}{Uniformity over the microstep count}
\paperjump{0}{sec:training}{Continuous reweighting on a fixed sample}
\paperjump{1}{nav:local-reachability-with-equal-cumulative-weights}{Local reachability with equal cumulative weights}
\paperjump{1}{sec:response}{Observing changes in the response operator}
\paperjump{1}{sec:mixtures}{Finite steps using the same examples}
\paperjump{0}{sec:inj}{Recovering directions from the response operator}
\paperjump{1}{nav:three-symmetric-matrices-from-the-operator}{Three symmetric matrices from the operator}
\paperjump{1}{nav:eliminating-the-remaining-rotations}{Eliminating the remaining rotations}
\paperjump{0}{app:observable}{Which changes can future predictions distinguish?}
\paperjump{1}{nav:the-ambiguity-of-the-instantaneous-response}{The ambiguity of the instantaneous response}
\paperjump{1}{nav:from-local-rank-to-future-products}{From local rank to future products}
\paperjump{1}{app:measured-obs}{The measured one- and two-step tests}
\paperjump{0}{sec:protocol}{Fixed-data protocol and verification}
\paperjump{1}{nav:preprocessing-and-initial-factors}{Preprocessing and initial factors}
\paperjump{1}{app:exact-data}{Exact stationary representatives and ranks}
\paperjump{1}{app:data-step}{Exact endpoint ranks for finite updates}
\paperjump{1}{nav:positive-weights-endpoint-correction-and-sensitivities}{Positive weights, endpoint correction and sensitivities}
\paperjump{1}{app:paired}{Two passes with matched exposure}
\paperjump{0}{app:auxdata}{Additional checks at the digit initializations}
\paperjump{0}{app:refine-cert}{Enclosing the accumulated balance derivative}
\paperjump{0}{app:parity}{Short durations and the effect of reversal}
\paperjump{1}{nav:two-leading-derivatives}{Two leading derivatives}
\paperjump{1}{nav:the-missing-linear-functional}{The missing linear functional}
\paperjump{1}{nav:reflection-of-the-centered-prefix}{Reflection of the centered prefix}
\paperjump{1}{nav:a-uniform-leading-rank-test-in-the-number-of-microsteps}{A uniform leading-rank test in the number of microsteps}
\paperjump{1}{app:order-exact}{Exact lower bounds at the digit starts}
\paperjump{1}{app:observable-scale}{Why the delay can disappear in the observations}
\paperjump{0}{app:checks}{Reproducing the exact finite checks}
\paperjump{1}{app:taylor}{A finite Lie rank certificate}
\paperjump{1}{app:algebra}{Algebra and dimension checks}
\paperjump{1}{app:beyond-checks}{Weight decay and ReLU networks}
\paperjump{1}{app:formal}{Scope of the formal proof}

\end{document}